%% file: Main.tex
\documentclass[twoside,phd]{iitkgp}

\usepackage{graphicx}
\usepackage{paralist, tabularx}
\usepackage[centertags]{amsmath}
\usepackage{csquotes}
\usepackage{enumerate}
\usepackage{rotating}
\usepackage{times}
\usepackage{cite}
\usepackage[normalem]{ulem}
\usepackage[table,xcdraw]{xcolor}
\usepackage{bbold}
\usepackage{bm}
\usepackage{graphicx}
\usepackage{color}
\usepackage{multirow}
\usepackage{float}
\usepackage[labelfont=bf,labelsep=space,font=footnotesize]{caption}
\usepackage[font=footnotesize]{subcaption}
\usepackage{amsfonts,amssymb,amsthm}
\usepackage{chngcntr}
\usepackage{adjustbox}
\usepackage{hhline}
\usepackage{pifont}
\usepackage{booktabs}

\usepackage{soul}
\setul{}{1pt}
\usepackage{epigraph}

\epigraphsize{\small}
\usepackage{etoolbox}
\makeatletter
\patchcmd{\epigraph}{\@epitext{#1}}{\itshape\@epitext{#1}}{}{}
\makeatother

\usepackage{lscape}
\usepackage[bottom]{footmisc}
\usepackage[titletoc]{appendix}
\newcolumntype{P}[1]{>{\centering\arraybackslash}p{#1}}
\newcolumntype{M}[1]{>{\centering\arraybackslash}m{#1}}

\usepackage{fancyhdr}
  \renewcommand{\chaptermark}[1]{\markboth{\chaptername \ \thechapter \ \ #1}{}}
  \renewcommand{\sectionmark}[1]{\markright{\thesection \ \ #1}}

\usepackage{caption}
\DeclareCaptionFormat{suggested}{\singlespace \textbf{#1}\textbf{#2}#3 \doublespace}
\let\markeverypar\everypar
\newtoks\everypar
\everypar\markeverypar
\markeverypar{\the\everypar\looseness=-1\relax}

\usepackage{cite}

\usepackage{makeidx}
\makeindex

\usepackage[hyphens]{url}
\usepackage[bookmarksnumbered,pdfpagelabels=true,plainpages=false,colorlinks=true,
            linkcolor=black,citecolor=black,urlcolor=black]{hyperref}
\usepackage[hyphenbreaks]{breakurl}

\usepackage{comment}
\usepackage{tikz}
\usepackage{tikz-cd}

\usepackage{moresize}

\DeclareMathAlphabet\mathbfcal{OMS}{cmsy}{b}{n}
\newcolumntype{P}[1]{>{\centeringarraybackslash}p{#1}}

\newcommand{\fpdm}{\textbf{\emph{FastDoc}}}
\newcommand{\rbe}{$\text{RoBERTa}_{\text{BASE}}$~}
\newcommand{\bert}{$\text{BERT}_{\text{BASE}}$~}
\newcommand{\emrb}{$\text{EManuals}_{\text{RoBERTa}}$~}
\newcommand{\emrbx}{$\text{EManuals}_{\text{RoBERTa}}$}
\newcommand{\embert}{$\text{EManuals}_{\text{BERT}}$~}

\newcommand{\scifact}{\textsc{SciFact}\xspace}
\newcommand{\scibert}{\textsc{SciBERT}\xspace}

\newcommand{\componenttwo}{\textsc{RationaleSelection}\xspace}

\newcommand{\noteng}[1]{\textcolor{red}{NG: #1}}
\newcommand{\tb}[1]{\textcolor{blue}{ #1}}
\newcommand{\abhic}[1]{\textcolor{black}{ #1}}

\usepackage[ruled,vlined,linesnumbered,noresetcount]{algorithm2e}   
\usepackage{multirow}

\usepackage[numbers]{natbib}

\newcommand{\clsm}{{$\textsc{ClMsm}$}}

\newcommand{\clsmCLBold}{{$\textsc{\textbf{ClMsm}}{\mathbf{(CL)}}$}}

\newcommand{\clsmMSMBold}{{$\textsc{\textbf{ClMsm}}{\mathbf{(MSM)}}$}}

\newcommand{\clsmCascBold}{{$\textsc{\textbf{ClMsm}}{\mathbf{(CAS.)}}$}}

\newcommand{\clsmRandBold}{{$\textsc{\textbf{ClMsm}}{\mathbf{(RS)}}$}}

\newcommand{\clsmEasyBold}{{$\textsc{\textbf{ClMsm}}{\mathbf{(EASY)}}$}}

\newcommand{\thesistitle}{Continual In-Domain Pre-training of Transformers to solve Domain-Specific NLP Tasks}
\definecolor{aureolin}{rgb}{0.99, 0.93, 0.0}
\colorlet{lightaureolin}{aureolin!50}
\definecolor{lightgreen}{RGB}{217,255,179}
\definecolor{darkgreen}{RGB}{0,0,0}
\definecolor{darkgreen2}{RGB}{0,0,0}

\definecolor{blush}{rgb}{255, 99,71}

\usepackage{soul} 

  \Year{2025}
  \Month{May}
  \Author{\textbf{Abhilash Nandy}}
  \degree{Doctor of Philosophy}
  \TitleTop{\textbf{Continual In-Domain Pre-training of Transformers to solve}}
  \TitleBottom{\textbf{Domain-Specific NLP Tasks}}

\AdvisorA{Prof. Niloy Ganguly}
\AdvisorB{Prof. Pawan Goyal}

\input{Front_Matter/declarations}

\input{Front_Matter/acknowledgements}
\input{Front_Matter/curriculumvita}

\input{Front_Matter/abstract}

\fussy

\begin{document}

 \frontmatter


\makepreliminarypages

\singlespace

 \tableofcontents
 \clearemptydoublepage

%

 \listoffigures
 \clearemptydoublepage

 \listoftables
 \clearemptydoublepage


 \onehalfspace

\mainmatter
\addtolength{\parskip}{0.7\baselineskip}

\abovedisplayskip=13pt
\belowdisplayskip=13pt

\clearemptydoublepage
\include{Front_Matter/introduction}
%
\clearemptydoublepage

\chapter{\textcolor{black}{Related Work}}
\chaptermark{\textcolor{black}{Related Work}}
\label{chap:related}
\input{Front_Matter/related}

\clearemptydoublepage
\include{Main_Matter/FirstWork}

\clearemptydoublepage
\include{Main_Matter/SecondWork}

\clearemptydoublepage
\include{Main_Matter/ThirdWork}

\clearemptydoublepage

\chapter{\textcolor{black}{Conclusion}}
\chaptermark{\textcolor{black}{Conclusion}}
\label{chap:conclusion}
\input{Back_Matter/conclusion}

We next provide a highlight of our research contributions corresponding to each chapter and finally discuss limitations and the potential impact this work may have in inducing further research in the area.

\section{Summary of contributions}

\input{Back_Matter/summary-of-contrib}

\section{Future Research Directions}

\input{Back_Matter/future-reserach-directions}

\input{Back_Matter/chap-wise-future-directions}


\clearemptydoublepage
\bibliographystyle{abbrv}
\bibliography{Main.bib, anthology.bib}
\clearemptydoublepage


\normalsize \backmatter \singlespace


\chapter{Publications from the Thesis}
The publications are listed in reverse chronological order.
\input{Back_Matter/thesis_publications}
\clearemptydoublepage

\include{Back_Matter/all_publications}
\clearemptydoublepage

\phantomsection \addcontentsline{toc}{chapter}{Index}
\renewcommand{\baselinestretch}{1} \small \normalsize

\end{document}

%% file: Front_Matter/declarations.tex
\Approval{
\singlespace
\hspace{9cm}
Date:\hspace{.6cm} $05$ $/ \ $$05$$  \ /$ $2025$  \\  \\
Certified that the thesis entitled {\bf ``\thesistitle''} 
submitted by Abhilash Nandy to the Indian Institute
of Technology, Kharagpur, for the award of the degree of Doctor of Philosophy
has been accepted by the external examiners and that the student has successfully
defended the thesis in the viva-voce examination held today.

\vspace{0.5in}

\vspace{1in}
\noindent
(Member of DSC)~~~~~\hfill(Member of DSC)~~~~~\hfill(Member of DSC)

\vspace{0.3in}
\vspace{0.7in}
\noindent
(Supervisor)\hspace{2.5cm}  ~~~~~~~(Joint Supervisor)

\vspace{0.3in}

\vspace{0.7in}
\noindent
(External Examiner)\hspace{2cm}(Chairman)\hfill ~~~~~~~
}

\Certificate{

\noindent%
{\em This is to certify that the thesis entitled} {\bf {\em``\thesistitle''}}, {\em submitted by Abhilash Nandy to the Indian Institute of Technology, 
Kharagpur, for the partial fulfillment of the award of the degree of Doctor of Philosophy in Computer Science and Engineering, is a record of bona fide 
research work carried out by him under my supervision and guidance.}
{\em The thesis in my opinion, is worthy of consideration for the award of the degree of Doctor of Philosophy in 
accordance with the regulations of the Institute. To the best of my knowledge, the results embodied in this thesis 
have not been submitted to any other University or Institute for the award of any other Degree or Diploma.} 

\signaturebox{Niloy Ganguly\\ Professor\\ Department of Computer \\Science and Engineering,\\ IIT Kharagpur}
\signaturebox{Pawan Goyal\\ Professor\\ Department of Computer \\Science and Engineering,\\ IIT Kharagpur}

\datebox~~~~~~~ 
}

\Declaration{
\noindent
I certify that
\begin{enumerate}

\item[a.]   the work contained in this thesis is original and has been done by me under the guidance of my supervisors.
\item[b.]   the work has not been submitted to any other Institute for any degree or diploma.
\item[c.]  I have followed the guidelines provided by the Institute in preparing the \mbox{thesis}.
\item[d.]   I have conformed to the norms and guidelines given in the Ethical Code of Conduct of the Institute.
\item[e.]   whenever I have used materials (data, theoretical analysis, figures, and text) from other sources, I have given due credit to them by citing them in the text of the thesis and giving their details in the references. Further, I have taken permission from the copyright owners of the sources, whenever necessary.

\end{enumerate}

\vspace{0.6in}

\hfill Abhilash Nandy ~ ~ ~
}

%% file: Front_Matter/acknowledgements.tex
\Acknowledgments{
	\color{black}

\noindent I extend my profound gratitude to my family for their unwavering support of my decision to pursue a research degree. Their constant encouragement has been an invaluable source of motivation throughout my Ph.D journey. 

I am deeply indebted to my supervisors, Prof. Niloy Ganguly and Prof. Pawan Goyal, for their invaluable guidance and help regarding the learning process of publishing research work and collaborating with fellow researchers. Their mentorship has significantly enhanced my understanding, critical thinking, problem formulation, and communication skills, providing me with the tools necessary to comprehend and address the various challenges inherent in the research process. I would also like to acknowledge my other collaborators at IIT Kharagpur (faculty members and research scholars) with whom I got the opportunity to discuss exciting research problems and explore various cutting-edge technologies in the NLP domain.

I am also grateful to all members of the Complex Networks Research Group and the Department of Computer Science and Engineering at IIT Kharagpur for their continuous support and guidance throughout my academic journey. I would like to specially mention my close friends at IIT Kharagpur such as Soumyadeep, Anurag, Bishal, Kiran, Punyajoy, Mainak, and Pretam, who warmly welcomed me after my long stay in Germany and made the Kharagpur campus feel like a home once again.

I would like to acknowledge Prof. Wolfgang Nejdl of L3S Research Center, Leibniz University Hannover, Germany, for providing me the opportunity to be a part of the Leibniz AI Future Lab, an institution with a visionary approach to applying artificial intelligence in precision medicine and other domain-specific applications. I am grateful to my fellow Ph.D. colleagues and collaborators at L3S Research Center for fostering a stimulating and welcoming environment, especially during my long stay in Germany and throughout the challenges posed by the COVID-19 pandemic. 

Finally, I would like to acknowledge PMRF for funding my Ph.D. research. I want to acknowledge PMRF and L3S Research Center for funding my conference travel and registration expenses for presenting my accepted papers.

 \medskip

\vspace{1 in} 
\noindent
 Abhilash Nandy\\
IIT Kharagpur, India\\

}

%% file: Front_Matter/curriculumvita.tex
\Biography {

\noindent Abhilash Nandy is a Ph.D. Student, who is also a Prime Minister Research Fellow in the Department of Computer Science and Engineering at IIT Kharagpur, supervised by Prof. Niloy Ganguly and Prof. Pawan Goyal. He is part of the Complex Networks Research Group (CNeRG) at IIT Kharagpur. His research focuses on building new frameworks for Procedural Comprehension, Question Answering, and exploring methods for training LLMs in several downstream domain-specific applications. 
He has worked as a Visiting Researcher at the Leibniz AI Future Lab, L3S Research Center in Germany, with Prof. Wolfgang Nejdl, on developing artificial intelligence applications for several domains such as Customer Support, Scientific, and Legal Domains. He worked there in making domain-specific pre-training more efficient. Prior to Ph.D., he received his B. Tech Degree in Electronics and Electrical Communication Engineering in 2019 from Indian Institute of Technology Kharagpur, Kharagpur, West Bengal, India.

\singlespace
\begin{center}
	\vspace{0.3cm}
	{\bfseries {\large Publications from the Thesis}}
	\vspace{0.3cm}
\end{center}

\thispagestyle{empty}

\begin{enumerate}
    \item Abhilash Nandy, Manav Nitin Kapadnis, Sohan Patnaik, Yash Parag Butala, Pawan Goyal, Niloy Ganguly, \textit{FastDoc: Domain-Specific Fast Continual Pre-training Technique using Document-Level Metadata and Taxonomy}, in the Transactions on Machine Learning Research, 2024, issn: 2835-8856

    \item Abhilash Nandy, Yash Kulkarni, Pawan Goyal, Niloy Ganguly, \textit{Order-Based Pre-training Strategies for Procedural Text Understanding}, in the 62nd Conference of the North American Chapter of the Association for Computational Linguistics: Human Language Technologies, pages: 821 - 828, June 16–21, 2024, Mexico City, Mexico, doi:10.18653/v1/2024.naacl-short.74 
    
    \item Abhilash Nandy, Manav Kapadnis, Pawan Goyal, Niloy Ganguly, \textit{CLMSM: A Multi-Task Learning Framework for Pre-training on Procedural Text}, in Findings of the 33rd Conference on Empirical Methods in Natural Language Processing (EMNLP), pages: 8793–8806, December 6–10, 2023, Singapore, doi:10.18653/v1/2023.findings-emnlp.589 

    \item Abhilash Nandy, Soumya Sharma, Shubham Maddhashiya, Kapil Sachdeva, Pawan Goyal, Niloy Ganguly, \textit{Question Answering over Electronic Devices: A New Benchmark Dataset and a Multi-Task Learning based QA Framework}, in Findings of the 31st Conference on Empirical Methods in Natural Language Processing (EMNLP), pages: 4600-4609, 7-11 November 2021, Online, \\doi: 10.18653/v1/2021.findings-emnlp.392 
\end{enumerate}

\singlespace
\begin{center}
	\vspace{0.5cm}
	{\bfseries {\large Other Publications}}
	\vspace{0.3cm}
\end{center}

\thispagestyle{empty}

\begin{enumerate}

        \item Abhilash Nandy, Yash Agarwal, Ashish Patwa, Millon Madhur Das, Aman Bansal, Ankit Raj, Pawan Goyal, Niloy Ganguly, \textit{YesBut: A High-Quality Annotated Multimodal Dataset for evaluating Satire Comprehension capability of Vision-Language Models} in the 34th Conference on Empirical Methods in Natural Language Processing (EMNLP), pages 16878 – 16895, November 12–16, 2024, Miami, Florida, USA, doi: 10.18653/v1/2024.emnlp-main.937

        \item Ankan Mullick, Sombit Bose, Abhilash Nandy, Gajula Sai Chaitanya, Pawan Goyal, \textit{A Pointer Network based Approach for Joint Extraction and Detection of Multi-Label Multi-Class Intents} in Findings of the 34th Conference on Empirical Methods in Natural Language Processing (EMNLP), pages 15664 – 15680, November 12–16, 2024, Miami, Florida, USA, \\doi: 10.18653/v1/2024.findings-emnlp.919
	
\end{enumerate}

}

%% file: Front_Matter/abstract.tex
\Abstract{\input{Front_Matter/abstract-text}

\color{black}

\vspace{3 mm}
\noindent\textbf{Keywords:} Domain Adaptation, Natural Language Processing, Incorporation of Domain Knowledge, Efficient Pre-training, Procedural Text, Question Answering
}

%% file: Front_Matter/abstract-text.tex
\color{black}
 In this thesis, we hypothesize that for optimal performance in domain-specific language understanding tasks, we require more sophisticated (domain-adaptation) techniques instead of simple fine-tuning. Domain adaptation techniques are crucial for achieving superior performance in natural language processing (NLP) tasks. The `domain shift' issue is addressed, as  the training data distribution of open-domain models differs significantly from the downstream datasets of a specific domain. While standard domain adaptation techniques are designed to address such domain shift issues, they prove inadequate when applied to domains such as Customer Support, Scientific Papers, and Law due to limited availability of annotated data and the need to incorporate structured domain knowledge into deep learning models. The thesis addresses this research gap by developing novel in-domain pre-training  techniques optimized for domain-specific language understanding across several domain-specific tasks.


The first work focuses on developing an automated question answering system for E-Manuals—technical documents that provide device instructions and specifications but are often lengthy and challenging to navigate. It addresses unique challenges such as answers dispersed across multiple, non-contiguous sections and long-range dependencies arising from hierarchical instructions. Due to limited domain-specific labeled data and the formal language style of manuals, the approach involves pre-training RoBERTa on a large, newly curated corpus of over 300,000 E-Manuals, inspired by domain-adaptive models like BioBERT~\cite{biobert} and FinBERT~\cite{finbert}. The system, EMQAP, employs a multi-task learning framework that jointly performs section retrieval and answer extraction, tailored to handle the peculiarities of E-Manual texts. To support evaluation, the work introduces multiple expert-annotated QA datasets and real consumer queries. Experimental results show that EMQAP achieves substantial gains over baselines, demonstrating the benefits of domain-specific pre-training and multi-task learning in instructional text question answering. The second work  focuses on enhancing procedural text understanding by introducing novel pre-training methods that exploit the sequential order of steps as a supervision signal, while also proposing a contrastive learning cum masked step modeling framework, \clsm. It addresses the entity tracking task, requiring models to capture how entities’ states change across procedural steps, as well as the action alignment task, requiring fine-grained alignment of actions across different procedures. Inspired by successes in order-aware learning in video and NLP tasks \cite{jigsaw, albert}, the work compares methods like Permutation Classification, Skip-Clip, and Embedding Regression, alongside \clsm’s multi-task learning setup that combines contrastive learning using metadata (hard triplets) and masked step modeling to learn both global and local contexts in procedural text. Experiments on domain-specific (NPN-Cooking \cite{npn_paper}, ARA \cite{recipe_alignment}) and open-domain (ProPara \cite{propara-paper}) datasets show consistent gains over baselines and large language models, underscoring the value of leveraging step-wise order and procedural-specific pre-training objectives for improved downstream performance. The third and final work focuses on the \fpdm\ framework, which replaces traditional local context-based pre-training objectives (MLM, NSP) with document-level supervision using document similarity learning and hierarchical classification tasks, leveraging domain-specific metadata and taxonomy \citep{metadata1, metadata2, metadata3, taxonomy1, taxonomy2}. It uses a hierarchical architecture \citep{hibert}, with the lower-level encoder initialized using a frozen sentence transformer (sBERT/sRoBERTa \citep{sbert}) and the higher-level encoder initialized from pre-trained BERT/RoBERTa, allowing direct use of sentence embeddings to enable longer input contexts and significant reductions in compute. The framework is tested across customer support QA \citep{nandy-etal-2021-question-answering}, scientific papers \citep{scibert, scicite, chemprot, scierc, bc5cdr, jnlpba, ncbi}, and legal contracts \citep{cuad}, showing comparable or better downstream task performance with 500x lower compute than typical MLM-based methods. \fpdm\ also generalizes across model sizes and remains robust against catastrophic forgetting in continual in-domain pre-training \citep{dontstop, empmultidomain}.


%% file: Front_Matter/introduction.tex
\chapter{\textcolor{black}{Introduction}}
\chaptermark{\textcolor{black}{Introduction}}
\label{chap:introduction}

\input{Front_Matter/intro-first-part}

\section{Background}\label{sec:backgrounddomainadaptation}

\input{Front_Matter/background.tex}

Despite these advancements, challenges remain in effectively integrating structured domain-specific knowledge into deep learning models. Issues such as data privacy, the dynamic nature of in-domain knowledge, etc. are ongoing concerns. Additionally, ensuring that models are transparent and interpretable to end-users is crucial for their adoption and deployment. 

\input{Front_Matter/questions.tex}

\input{Front_Matter/chap-wise-objectives}

\input{Front_Matter/Contributions.tex}
\input{Front_Matter/organization.tex}

%% file: Front_Matter/intro-first-part.tex
The rapid advancement of artificial intelligence (AI) and natural language processing (NLP) technologies, particularly with the advent of Large Language Models (LLMs), has brought transformative potential to several domains such as Scientific Research, Finance, Law, etc. AI and NLP are gaining significant traction across diverse workflows: (i) demonstrating their ability to reduce burnout and cognitive burden in professionals~\cite{Chen2024}, (ii) generating tailored messages for better engagement and communication with clients or stakeholders, (iii) improving outcome prediction based on domain-specific electronic records, and (iv) performing comparably to expert reviewers in predicting critical events and decision points~\cite{williams2024}. 

However, despite these promising applications, the full potential of NLP in specialized domains remains untapped due to the lack of effective Domain Adaptation strategies for adapting or customizing open-domain AI models—both small and large language models—to specific professional contexts. Simple fine-tuning fails to address the domain shift issue when transferring models to specialized domains. This is a critical gap, as domain-specific knowledge is essential for ensuring these models' accuracy, trustworthiness, and practical utility in real-world settings. The development of domain adaptation techniques for specialized domains is particularly challenging due to: (i) significant data distribution shifts and high variance even within domain-specific datasets based on their sources, (ii) lack of or limited labeled data for training, (iii) high annotation costs due to the requirement of domain experts and interdisciplinary efforts to build annotation guidelines, and (iv) compute and data-intensive domain-specific training required.

We aim to address this research gap in the thesis by \textbf{developing novel approaches to efficiently and effectively adapt open-domain AI models (primarily small and large language models) to domain-specific NLP Tasks}. We focus on a plethora of tasks such as question-answering, clause extraction, sentence classification, named entity recognition, etc. on several domains such as Customer Support, Scientific Papers, Legal Contracts and Procedural Texts.

%% file: Front_Matter/background.tex
\color{black}
Here, we first discuss the existing studies on domain adaptation techniques designed for several domains, followed by techniques for incorporating domain-specific knowledge into deep learning models.

The research challenges for designing domain adaptation techniques for domain-specific language understanding tasks span issues such as specialized terminologies and abbreviations, the necessity for precise modeling of long-range dependencies, and the heterogeneous nature of data formats and structures. NLP systems often struggle with the domain shift arising from differences between open-domain corpora and domain-specific datasets, which limits their generalization capabilities. For example, E-Manuals pose unique challenges like highly formal language, scattered answers across hierarchical instructions, and sparse labeled data, all of which require specialized domain-adaptation strategies to enable accurate question answering. Additionally, procedural texts, such as recipes or stepwise processes, demand models capable of capturing fine-grained action alignment and dynamic entity state tracking, aspects not typically encountered in general-purpose NLP datasets. This complexity is compounded by the diverse input structures, including multi-document formats and metadata-rich contexts, which necessitate sophisticated techniques for bridging the gap between domain-agnostic pre-training and domain-specific applications. Consequently, this thesis investigates innovative domain-adaptation methods—such as domain-specific pre-training using large curated corpora, leveraging procedural order as supervision, and integrating hierarchical classification with metadata-based objectives—to enable robust and efficient NLP systems tailored to domain-specific tasks across customer support, scientific, legal, and procedural domains.

\definecolor{darkgreen}{RGB}{0,0,0}
\definecolor{darkgreen2}{RGB}{0,0,0}

\textcolor{darkgreen2}{Standard domain adaptation techniques are fundamentally limited because they primarily assume that domain shift is superficial - i.e., a change in input distribution - while the underlying task semantics and reasoning processes remain unchanged. In contrast, these domains exhibit structural shifts that affect not only the distribution $p(x)$, but also the conditional relationship $p(y|x)$ and the nature of reasoning required to arrive at correct outputs. Furthermore, existing approaches typically rely on the availability of labeled target-domain data or weak supervision, which is often scarce or expensive in such specialized settings. Crucially, they also fail to incorporate structured domain knowledge - such as ontologies, procedural workflows, and logical constraints - since standard objectives (e.g., next-token prediction or task-specific loss) do not explicitly encode these relationships. As a result, methods based solely on fine-tuning or representation alignment can at best reshape existing knowledge but cannot compensate for knowledge that is absent from a model pre-trained on open-domain data. This limitation motivates the need for in-domain pretraining, which leverages large-scale unlabeled corpora to internalize domain-specific structures, reasoning patterns, and entity relationships prior to task-specific adaptation, thereby enabling more robust and semantically grounded language understanding.}
 
 Another significant aspect is the need for efficient and computationally feasible domain adaptation techniques, particularly in scenarios where large-scale in-domain pre-training is often constrained by limited computational resources. For instance, while domain-specific pre-training can greatly enhance the accuracy of NLP models in tasks like customer support QA, scientific information retrieval, or legal document analysis, it typically requires significant GPU/TPU resources and extensive data curation. To address this, the \fpdm\ framework introduced in this thesis emphasizes computational efficiency by leveraging hierarchical classification with document-level supervision, thus reducing the reliance on resource-intensive MLM-based objectives. This aligns with the observations of previous works~\cite{metadata1, metadata2, metadata3}, which stress the importance of incorporating domain-specific metadata and hierarchical structures to reduce computational overhead. Nevertheless, there remain challenges in balancing computational cost with performance, particularly when integrating structured domain knowledge into general-purpose language models. This is compounded by issues of catastrophic forgetting during continual in-domain pre-training, which can hinder the generalizability of the adapted models~\cite{dontstop, empmultidomain}. Therefore, the thesis tackles the dual challenge of computational feasibility and domain-specific performance, paving the way for resource-efficient yet highly accurate domain adaptation techniques.


Incorporating domain knowledge into deep learning models and large language models (LLMs) is a growing area of research aiming to enhance model performance. Several strategies have been proposed and explored in the literature: 

\noindent \textbf{Knowledge Graphs and Ontologies.} Knowledge graphs, which represent entities as nodes and their relationships among them as edges, are increasingly used to embed structured domain knowledge into models. By integrating ontologies, models can leverage rich semantic relationships, improving their ability to learn better representations and generate more accurate and relevant information~\cite{Stephen_Gilbert_2024,Alessio_Molinari_2022}. 

\noindent \textbf{Pretraining with Domain-specific Data.} Pretraining (large) language models on large corpora of domain-specific literature  allow these models, like BioBERT, FinBERT, SciBERT, etc. to capture domain-specific language patterns and terminologies. This method has been shown to improve the performance of models on domain-specific benchmarks.

\noindent \textbf{Fine-tuning with Expert Annotations.} Fine-tuning models on datasets annotated by domain-specific experts can further refine their understanding of complex concepts. This process involves adjusting model parameters to better align with expert knowledge, thereby enhancing the model's ability to perform specific tasks~\cite{Aaron_Lawson_McLean_2024,Simone_Kresevic_2024}. However, a major limitation is that these works rely on expert annotations, which could be time-consuming and expensive to obtain.

\noindent \textbf{Hybrid Models.} Combining deep learning with rule-based systems or traditional machine learning approaches can leverage the strengths of both methodologies. Hybrid models can incorporate explicit domain-specific rules and guidelines, providing a framework for integrating structured knowledge with data-driven insights. This approach can improve model robustness and interpretability, particularly in critical applications (e.g. clinical decision support systems~\cite{Eugenio_Cesario_2023} in the medical domain).

\noindent \textbf{Attention Mechanisms and Interpretability.} Attention mechanisms in neural networks can be tailored to focus on relevant parts of the input data, guided by structured medical knowledge. This improves model accuracy and enhances interpretability, allowing end-users to understand the rationale behind model predictions~\cite{Taolin_Zhang_2021,Ning_Liu_2019}.

%% file: Front_Matter/questions.tex
\color{black}
\section{Objectives}\label{Sec: RQs}

\begin{table*}[!ht]
    \centering
    \scalebox{0.8}{
    \begin{tabular}{p{2.5cm}p{4.5cm}p{4.5cm}p{4.5cm}}
    \hline
        \textbf{Property} & \textbf{Chapter 3} & \textbf{Chapter 4} & \textbf{Chapter 5}\\ \hline
         Chapter Title& Self-Supervised Continual Domain-Specific Pre-training & Self and Weakly-Supervised Domain-Specific Continual Pre-training for improving Procedural Comprehension & Compute-Efficient Self and Weakly-Supervised Domain-Specific Continual Pre-training \\ \hline
         Type of supervision & Self-supervised & Self + Weakly-supervised & Weakly-supervised\\ \hline
         Input Data Type& Factual + Instructional text & Instructional text & Factual + Instructional text \\ \hline
         Level of Supervision & token-level & step and procedure-level & document-level\\ \hline
         Impact or Utility& Improved QA performance, Dataset contribution
 & Improved procedural comprehension, Dataset Contribution
 & Faster Pretraining, Improved performance\\ \hline
         Evaluation Tasks& Retrieval, Question Answering & Entity Tracking, Action Alignment & QA, NER, Clause Extraction, Sentence Classification, etc.\\ \hline
    \end{tabular}}
    \caption{Overview of the three contributory chapters to show they connect to achieve the over-arching thesis objective of developing novel domain adaptation techniques using domain-specific continual pre-training across various domains and benchmarks}
    \label{tab:connect-thesis-chapters}
\end{table*}

The primary objective of this thesis is to develop and evaluate novel self-supervised and weakly-supervised continual pre-training techniques that enhance domain-specific language understanding in specialized technical domains such as electronic device manuals, procedural texts, and related document collections. This research addresses the challenges of effectively adapting large language models to capture domain-specific knowledge, improve procedural comprehension, and reduce computational costs during continual pre-training. Our focus is on designing multi-task learning frameworks and metadata-driven approaches that enable efficient and robust adaptation across diverse domains. The methods are evaluated primarily on English datasets tailored to these domains, with detailed analyses of their effectiveness and generalizability, as further explained in detail in Table~\ref{tab:connect-thesis-chapters}.

%% file: Front_Matter/chap-wise-objectives.tex
\subsection*{Chapter-wise Motivation and Objectives}
Here, we discuss the motivation and specific objectives of the research problems explored in the three contributory chapters of the thesis.

\subsubsection*{Self-Supervised Continual Domain-Specific Pre-training (Chapter 3)}

\noindent \textbf{Question Answering over Electronic Devices: A New Benchmark Dataset and a Multi-Task Learning based QA Framework.} With the growing need for providing precise and timely answers to users interacting with complex instructional content such as E-manuals and technical documents, it has become increasingly important to develop automatic question answering (QA) systems tailored to these domains. However, while open-domain factoid QA has seen considerable progress, the field of QA from instructional corpora remains relatively underexplored. This is primarily due to the lack of large-scale, high-quality benchmark datasets and the inherent complexity of instructional texts, which typically involve longer, more assertive sentences and require answers derived from multiple non-contiguous parts of a document. Consequently, there is a strong demand to build resources and robust models that can understand and retrieve accurate information from instructional texts to address user queries efficiently. Therefore, the objectives of this research work are as follows:

\begin{itemize}
    \item To address the lack of existing resources in the E-Manual domain, our first objective is to create a comprehensive pre-training corpus of 307,957 E-Manuals, known as the E-Manual Corpus.

    \item Our second objective is to generate a diverse and substantial set of QA datasets for this domain. We achieve this through a multi-pronged approach, involving: (a) expert manual annotation of two datasets with 904 and 950 questions respectively, (b) collection of 1,028 questions from the Amazon Question Answering Forum, and (c) compiling 10 question-answer pairs each for 40 different devices.

    \item Our third objective is to develop EMQAP (E-Manual Question Answering Pipeline), which builds upon a domain-specific pre-trained RoBERTa architecture and employs a multi-task learning framework to effectively retrieve answers within E-Manuals.
\end{itemize}

\subsubsection*{Self and Weakly-Supervised Domain-Specific Continual Pre-training for improving Procedural Comprehension (Chapter 4)}

\noindent \textbf{\clsm: A Multi-Task Learning Framework for Pre-training on Procedural Text.} Procedural texts such as recipes, instructional manuals, and how-to guides are a fundamental source of structured, goal-oriented information. However, despite their prevalence, the development of robust language understanding models that can handle the unique challenges of procedural text—like fine-grained tracking of entities and actions across multiple steps—remains underexplored. Existing models often lack the domain-specific understanding required to capture the subtle distinctions and step-wise dependencies inherent in such texts. This gap is particularly significant given the growing need to automate tasks like entity tracking, action alignment, and procedural reasoning across various domains. As a result, there is a clear need for frameworks that can continually learn from domain-specific procedural data and generalize to related tasks beyond the immediate domain. Therefore, the objectives of this research work are as follows:
\begin{itemize}
    \item Our first objective is to address the gap in domain-specific pre-training for procedural reasoning tasks by proposing \clsm, a novel continual pre-training framework that leverages contrastive learning (CL) and masked step modeling (MSM) to learn fine-grained procedural contexts and step-wise entity interactions.

    \item Our second objective is to create an effective domain-specific pre-training dataset using recipes as the procedural corpus, given their step-wise structure and suitability for capturing procedural reasoning patterns.

    \item Our third objective is to evaluate the performance of the \clsm\ framework on downstream tasks that require procedural reasoning, including entity tracking and action alignment, using both domain-specific (NPN-Cooking) and open-domain (ProPara) datasets, as well as a specialized action alignment dataset (ARA).

    \item Our final objective is to conduct an extensive ablation study to understand the contributions of different design choices in our framework—such as the benefits of multi-task learning, step-level masking versus random span masking, and the use of hard triplets in contrastive learning.
\end{itemize}

\noindent \textbf{Order-Based Pre-training Strategies for Procedural Text Understanding.} Procedural texts, such as cooking recipes and instructional manuals, present unique challenges for natural language understanding due to their inherently ordered structure and the evolving states of entities across successive steps. Traditional language models, often trained on open-domain corpora, lack the explicit understanding of these procedural sequences, limiting their ability to track entity states and predict step-wise transitions accurately. This is especially critical in tasks like entity tracking, where comprehending the sequential nature of instructions is essential for capturing the transformations of ingredients, tools, or other entities. As a result, there is a pressing need for pre-training methods that can effectively leverage the sequential order of procedural texts to build robust, domain-aware models. Therefore, the objectives of this research work are as follows:
\begin{itemize}
    \item Our first objective is to address the gap in pre-training techniques for procedural texts by focusing on the sequential order of steps, which is a key characteristic of procedures but is largely ignored in existing pre-training methods.
    \item Our second objective is to develop and compare several novel order-as-supervision pre-training methods—including Permutation Classification, Skip-Clip, and Embedding Regression—to learn and leverage the inherent step-wise order in procedural texts.
    \item Our third objective is to apply these pre-training methods to tackle the Entity Tracking Task, which requires predicting the changing states of entities across different steps in a procedure—a non-trivial and challenging procedural reasoning problem.
    \item Our final objective is to demonstrate the effectiveness of these pre-training methods by evaluating them on two downstream Entity Tracking datasets—NPN-Cooking (recipe domain) and ProPara (open domain)—and showing significant improvements over existing baselines and SoTA LLMs.
\end{itemize}

\subsubsection*{Compute-Efficient Self and Weakly-Supervised Domain-Specific Continual Pre-training (Chapter 5)}
\noindent \textbf{\fpdm: Domain-Specific Fast Continual Pre-training Technique using Document-Level Metadata and Taxonomy.} In today’s world, domain-specific document collections—such as customer support logs, scientific literature, and legal texts—are increasingly relied upon for specialized information retrieval and question answering. While transformer-based language models have demonstrated impressive performance in general open-domain scenarios, their effectiveness in these domain-specific applications often requires expensive and computationally intensive continual pre-training strategies. This challenge is further compounded by the long-document nature of many domain-specific corpora, making it crucial to find scalable approaches for efficient model adaptation. Consequently, there is a critical need for methods that can harness document-level metadata and domain-specific taxonomies as rich supervision signals to guide continual pre-training, all while reducing computational overhead and preserving model robustness. Therefore, the objectives of this research work are as follows:

\begin{itemize}
    \item Our first objective is to address the computational challenges of traditional domain-specific continual pre-training approaches (which rely on local context-based objectives like MLM and NSP) by replacing them with efficient document-level supervision tasks that incorporate domain-specific metadata and taxonomy. 

    \item Our second objective is to develop and implement a \fpdm\ pre-training framework that uses a triplet-based document similarity task and a hierarchical classification task (leveraging hierarchical categories from domain-specific taxonomies) for more robust domain-specific representation learning.
    \item Finally, we aim to demonstrate the generalizability and effectiveness of the \fpdm\ framework across diverse domains—Customer Support, Scientific Papers, and the Legal Domain—showing significant reductions in pre-training compute (atleast $\approx500x$) while maintaining or surpassing performance on a range of downstream tasks.
\end{itemize}

%% file: Front_Matter/Contributions.tex
\color{black}

\section{Contributions and Scope}
 Here, we describe the contributions of each chapter of the thesis. These contributions collectively advance the state-of-the-art domain adaptation techniques across domains, addressing critical challenges and paving the way for more effective applications of NLP in several domains such as Customer Support, Scientific Papers, Law, etc. 

\subsection*{Self-Supervised Continual Domain-Specific Pre-training}

\noindent \textbf{Question Answering over Electronic Devices: A New Benchmark Dataset and a Multi-Task Learning based QA Framework [Findings of EMNLP 2021]:} Here we develop EMQAP, an end-to-end question answering pipeline specifically designed for E-manuals. Our main contribution includes creating a large-scale E-manual corpus of over 300,000 manuals, pretraining RoBERTa on this domain-specific data, and curating expert and community-based QA datasets to evaluate the system. EMQAP achieves a remarkable improvement over existing state-of-the-art methods, demonstrating its superior performance and versatility.

\subsection*{Self and Weakly-Supervised Domain-Specific Continual Pre-training for improving Procedural Comprehension}

\noindent \textbf{CLMSM: A Multi-Task Learning Framework for Pre-training on Procedural Text [Findings of EMNLP 2023].} Here we develop \clsm, a domain-specific continual pre-training framework that learns from a large collection of procedural recipes. The main contribution is a multi-task learning approach combining contrastive learning with hard triplets and a novel Mask-Step Modelling objective to capture fine-grained entity differences and step-wise procedural context. \clsm\ outperforms baseline methods on in-domain recipe tasks and generalizes effectively to open-domain procedural NLP datasets.

\noindent \textbf{Order-Based Pre-training Strategies for Procedural Text Understanding [NAACL 2024].} Here we develop sequence-based pre-training methods that leverage the order of procedural text to improve procedural understanding in NLP tasks. Our main contribution is a comparative study of several order-as-supervision transformer pre-training techniques, such as Permutation Classification, Embedding Regression, and Skip-Clip, which enhance entity tracking by modeling stepwise changes in entity states. These methods outperform strong baselines and state-of-the-art LLMs, achieving up to $1.6\%$ improvement on the NPN-Cooking dataset and $7–9\%$ gains on the open-domain ProPara dataset.

\subsection*{Compute-Efficient Self and Weakly-Supervised Domain-Specific Continual Pre-training}

\noindent \textbf{\fpdm: Domain-Specific Fast Continual Pre-training Technique using Document-Level Metadata and Taxonomy [TMLR, 2024].} Here we develop \fpdm, a fast metadata-driven pre-training framework that uses document-level supervision instead of traditional token-level objectives. The key contribution is integrating a triplet-based similarity task and hierarchical taxonomy classification within a hierarchical encoder architecture, enabling efficient training while capturing rich document-level signals. \fpdm\ achieves substantial compute reductions and matches or exceeds state-of-the-art performance across diverse domains such as customer support, scientific literature, and legal contracts, while also mitigating catastrophic forgetting during continual domain adaptation.

\subsection*{Scope}

The scope of this thesis is the development and evaluation of self-supervised and weakly-supervised continual pre-training techniques tailored for domain-specific language understanding, focusing on electronic device manuals, procedural texts, and technical document collections. It covers novel multi-task learning frameworks and metadata-driven pre-training strategies to improve model performance and efficiency in these domains. The work is limited to English-language datasets and does not extend to other expert domains or multilingual settings. While the thesis thoroughly evaluates proposed methods against strong baselines and large language models, real-world deployment and in-depth ethical analysis are beyond its scope. The research primarily targets advancing efficient and effective domain-specific continual pre-training methods.

%% file: Front_Matter/organization.tex
\color{black}
\section{Organization of the thesis}\label{Sec: Organization}
A brief description of the chapters of the thesis is as follows:
\begin{itemize}
    \item \textbf{Chapter 1} describes the background and objectives of the thesis, followed by explaining the contributions and scope of the thesis.

	\item \textbf{Chapter 2} covers existing studies and research background related to the objectives of the thesis.
 
	\item \textbf{Chapter 3} describes the development of EMQAP, a domain-specific QA system that integrates a domain-adapted RoBERTa and Multi-Task Learning for section retrieval and answer extraction, showing notable gains over baselines and improving the usability of complex E-Manuals.
 
	\item \textbf{Chapter 4} describes a hybrid approach, \clsm, which combines domain contrastive learning and masked step modeling with novel sequence-order supervision to improve understanding of procedural text, achieving superior performance on action alignment and entity tracking tasks.
 
	\item \textbf{Chapter 5} describes \fpdm, a lightweight, document-level pre-training framework that combines triplet similarity and hierarchical taxonomy classification to reduce compute and improve performance across customer support, scientific literature, and legal contracts, while also mitigating catastrophic forgetting during domain adaptation. 

  \item {\bf Chapter 6} concludes the thesis by summarizing the key contributions and discussing this work's limitations and potential impact to induce further research in this area.
\end{itemize}
\color{black}

%% file: Front_Matter/related.tex
\color{black}
Here, we will cover the existing works and research background related to domain adaptation techniques for NLP and then describe the related works corresponding to individual chapters.

\section{Domain Adaptation Techniques in NLP}

Domain-adaptation techniques significantly enhance natural language processing (NLP) tasks by addressing the challenge of transferring knowledge from a source domain to a target domain, which often has limited labeled data. Adversarial training is a domain adaptation method where the model learns domain-invariant features. This approach effectively improves the generalizability of NLP models across different datasets by reducing the discrepancy between source and target domains~\cite{Xin_Liu_2023}. Additionally, adversarial training can be combined with other methods (e.g. self-training) to further improve performance by iteratively updating the model with pseudo-labeled data from the target domain~\cite{Wenxu_Wang_2023}. Another significant contribution of domain-adaptation techniques is fine-tuning pretrained language models on specific target domains. This method leverages the vast parametric knowledge encoded in large-scale pretrained models, allowing for efficient adaptation to new tasks with  annotated data points~\cite{Tian_Li_2022}. The fine-tuning process helps capture domain-specific patterns, improving the model's ability to represent contextual information.
Multi-task learning could also be used for Domain adaptation, where models are simultaneously trained on multiple related tasks. This approach allows for sharing representations across tasks, leading to improved performance on the target task by leveraging auxiliary information from related tasks~\cite{Bhavitvya_Malik_2023}. Finally, domain-adaptation techniques also include the use of data augmentation techniques, which synthetically expand the training dataset by generating variations of existing data. This helps mitigate data scarcity issue in the target domain and enhances the robustness and adaptability capabilities of the deep learning model~\cite{Amit_Kumar_2022}. 


Neuro-symbolic approaches and incorporation of knowledge in large language models is garnering research interest, particularly showing improved performance on knowledge-intensive tasks. Knowledge Infused Decoding~\cite{liu2022knowledge} incorporates external knowledge during the decoding step of LLMs and leads to better factual accuracy. Wijesiriwardene et al.~\cite{wijesiriwardene2023} highlighted the need of neuro-symbolic approaches for more complex genres of analogical reasoning known as pragmatic analogies, where extensive knowledge is necessary beyond lexical co-occurrence statistics that LLM is built on. While these advancements show the promise of knowledge infusion and neuro-symbolic techniques, challenges remain in balancing complexity and efficiency.

In summary, domain-adaptation techniques enhance NLP tasks by enabling models to effectively transfer knowledge across domains, improve generalization, and adapt to unseen domains with limited labeled data. These techniques are essential for developing robust NLP systems capable of performing well in diverse and evolving contexts.

\section{Self-Supervised Continual Domain-Specific Pre-training}

\subsection*{Question Answering over Electronic Devices: A New Benchmark Dataset and a Multi-Task Learning based QA Framework}

\noindent \textbf{Domain-Specific Pre-training. }The standard pre-training of language models like BERT \cite{bert} and RoBERTa \cite{roberta} typically involves large-scale, general-domain corpora such as Wikipedia and BooksCorpus. However, domain-specific applications often suffer from a mismatch between the domain of pre-training and that of downstream tasks. This has motivated extensive research into domain-specific pre-training, where transformer-based models are further pre-trained on unlabelled corpora more relevant to the target domain. Notable examples include BioBERT \cite{biobert} for biomedical text, SciBERT \cite{scibert} for scientific publications, LegalBERT \cite{legalbert} for legal texts, and FinBERT \cite{finbert} for financial documents. These efforts demonstrate that adapting pre-training to domain-specific data improves downstream task performance by aligning the language model’s representations with the domain's unique terminology, style, and knowledge structures.

A significant challenge in this paradigm is the limited availability of domain-specific labeled data \cite{finbert}, and the prevalence of formal, structured language in many specialized domains \cite{scibert,legalbert}. These factors often necessitate relying on large, unlabeled domain corpora for continued pre-training, leveraging unsupervised objectives such as masked language modeling (MLM) or causal language modeling (CLM). Motivated by these findings, in this work, we curated a comprehensive and diverse corpus of 307,957 electronic manuals, termed the E-Manual Corpus, and utilized it for further pre-training of the $RoBERTa_{BASE}$ model (henceforth referred to as ``RoBERTa''). This pre-training step aims to imbue the model with a deeper understanding of the formal syntax, operational instructions, and technical vocabulary typical of electronic manuals, which we hypothesize will enhance performance on downstream tasks such as section retrieval and answer retrieval. 

\noindent \textbf{Question Answering in Document Collections. }Question Answering (QA) has been extensively studied in the NLP community, spanning a wide range of tasks from extractive QA on structured datasets like SQuAD \cite{squad} to multi-document QA and open-domain QA. In the context of large document collections, QA systems are typically divided into two key components: (1) Section Retrieval (SR): Identifying the most relevant segment or section of the document that likely contains the answer (2) Answer Retrieval (AR): Extracting the precise answer from the retrieved section. Four prominent paradigms have emerged in the literature for integrating these two components: (1) \textbf{Two-Stage Pipeline:} In this approach, the SR step relies on traditional information retrieval (IR) methods (e.g., TF-IDF, BM25) or lightweight neural retrievers, followed by an extractive AR model \cite{twostage}. This modular architecture allows flexibility and interpretability in the retrieval process (2) \textbf{End-to-End Learning:} Recent work has explored end-to-end frameworks, such as REALM \cite{realm} and models in \cite{end2end}, where the retrieval and answer extraction components are jointly trained. These systems learn to directly map questions to answers by incorporating the retrieval signal into the learning objective (3) \textbf{Span-Based Answer Extraction:} Inspired by early datasets like SQuAD \cite{squad}, this approach treats QA as a span prediction task—predicting a single contiguous span or multiple spans \cite{long_multiple_spans, simple_multi_span} within a candidate context (4) \textbf{Multi-Task Learning (MTL):} Another promising direction is to treat SR and AR as two tasks within a unified MTL framework, sharing feature extraction layers \cite{retrieveread}. For example, \citep{retrieveread} demonstrated that simultaneous training on both tasks promotes a hierarchical understanding of document-level and token-level relevance, leading to more robust QA models.

Despite these advances, these methods predominantly assume that answers are contiguous spans within the retrieved context. However, in electronic manuals, answers often appear in non-contiguous segments or lists, which poses challenges for purely span-based extractors. Consequently, while we adopt the MTL paradigm due to its promise in building a joint understanding of section-level and answer-level relevance, we introduce custom adaptations to address the peculiar non-contiguous answer patterns in the E-Manual corpus. Our modifications extend the MTL framework to better accommodate the fragmented nature of answers in technical documentation.

 \section{Self and Weakly-Supervised Domain-Specific Continual Pre-training for improving Procedural Comprehension}

 \subsection*{\clsm: A Multi-Task Learning Framework for Pre-training on Procedural Text}

 \noindent \textbf{Procedural Text and Reasoning. }Procedural text comprises structured, step-by-step instructions designed to accomplish specific tasks. It appears in diverse domains, such as culinary recipes \cite{recipe1M_paper, bien-etal-2020-recipenlg, Chandu2019StoryboardingOR, bodhiswatta_paper, npn_paper}, electronic manuals \cite{nandy-etal-2021-question-answering}, and scientific processes \cite{propara-paper}. Effective understanding of procedural text involves procedural reasoning, which requires modeling the dynamic interactions between entities (e.g., ingredients, devices) and the actions applied to them across the various steps of the procedure.

Recent work has explored the challenges of entity tracking—modeling how entities evolve throughout the procedure—and action alignment—associating each action step with relevant entities \cite{propara-paper, xpad, TSLM, recipe_alignment}. For example, the ProPara dataset \cite{propara-paper} benchmarks models on their ability to track state changes of entities in scientific processes, while RecipeNLG \cite{bien-etal-2020-recipenlg} and Recipe1M \cite{recipe1M_paper} facilitate entity-action alignment within cooking recipes.

However, these efforts have highlighted persistent gaps in capturing both local step-wise contexts and global procedural consistency simultaneously. While entity tracking models like XPAD \cite{xpad} and TSLM \cite{TSLM} effectively localize state changes, they struggle with maintaining global procedural coherence. Moreover, existing action alignment approaches \cite{recipe_alignment} primarily operate on shallow or partially aligned representations, limiting their effectiveness in complex, multi-step procedures.

\noindent \textbf{Limitations of Pre-training for Procedural Text. }The prevailing self-supervised pre-training paradigms—such as Masked Language Modeling (MLM) \cite{bertpaper, roberta-paper}, Next Sentence Prediction (NSP) \cite{bertpaper}, and text denoising \cite{t5, bart}—have demonstrated strong performance on standard NLP tasks, including Question Answering (QA), Named Entity Recognition (NER), and Natural Language Inference (NLI) \cite{contextanalysis, longrange}. These methods focus on learning local contexts and syntactic dependencies, often at the level of sentence pairs or short-range discourse.

Nevertheless, these pre-training objectives are not inherently designed to capture the procedural, step-wise dependencies required for entity tracking and action alignment in procedural texts \cite{propara-paper, xpad}. They typically fail to represent the holistic interplay of actions and entities across multi-step procedures, as the self-supervision signals (e.g., random token masking) do not explicitly encode the evolving state of the procedure or its broader narrative flow.

Although prior work has demonstrated the effectiveness of domain-specific pre-training in areas like biomedical \cite{biobert}, scientific \cite{scibert}, and financial \cite{finbert} domains, there has been limited systematic investigation into procedural domain-specific pre-training. In particular, no existing studies thoroughly examine how tailored pre-training objectives aligned with procedural reasoning—such as entity state tracking and action-context alignment—might enhance performance on procedural NLP tasks. This gap motivates our exploration of leveraging large procedural corpora and task-relevant pre-training strategies to better model the unique challenges of procedural text understanding.

 \subsection*{Order-Based Pre-training Strategies for Procedural Text Understanding}

Understanding procedural text poses unique challenges, as it requires accurately modeling the dynamic evolution of entities and anticipating the implicit effects of actions on them across steps. Several studies have addressed these challenges by proposing models that explicitly capture sentence-level or entity-level interactions. For instance, \citep{slm} introduced Sentence-level Language Modeling (SLM), employing a hierarchical transformer to learn contextualized sentence representations by reconstructing the original order of a shuffled sentence sequence. This approach highlighted the significance of global sequential context for understanding procedural narratives.

Building on the need for entity-level modeling, \citep{ien} proposed the Interactive Entity Network (IEN), which utilizes a recurrent network with memory to track entity states across steps and capture different types of entity interactions. Additionally, \citep{Zhang_2021} explored the incorporation of external knowledge into a BERT-based model to improve entity tracking in procedural texts, demonstrating that enriching entity representations with domain-specific knowledge can aid in modeling state changes more accurately.

However, while these works have advanced procedural text understanding through specialized architectures and external signals, they do not systematically investigate pre-training strategies that directly consider the sequential order of procedural steps. Current pre-training methods (e.g., Masked Language Modeling, Next Sentence Prediction) predominantly focus on token-level or sentence-pair relationships and overlook the inherent ordering and evolving interactions within procedural texts. This gap motivates our investigation into designing order-aware pre-training objectives tailored to the step-wise nature of procedural texts, with the aim of capturing both local and global dependencies more effectively for downstream tasks such as entity tracking and action alignment.

\section{Compute-Efficient Self and Weakly-Supervised Domain-Specific Continual Pre-training}

\subsection*{\fpdm: Domain-Specific Fast Continual Pre-training Technique using Document-Level Metadata and Taxonomy}

\noindent \textbf{Representation Learning using self-supervised learning methods:} In recent times, downstream tasks in NLP use representation learning techniques where transformers are pre-trained on large text corpora using self-supervised learning methods like NSP \citep{bert}, MLM \citep{bert, roberta}, contrastive learning \citep{declutr, consert, cline, specter}, etc. before fine-tuning on downstream tasks. There are models pre-trained on 
domain-specific corpora such as E-Manuals \citep{nandy-etal-2021-question-answering}, legal texts \citep{legalbert}, bio-medical documents \citep{biobert}, etc.  

\noindent \textbf{Supervised Pre-training:} \citep{feng2022rethinking} proposes supervised pre-training on Leave-One-Out KNN that improves transfer to downstream tasks. CLMSM \citep{clmsm} uses recipe metadata as supervision signal for pre-training. MVP \citep{mvp} leverages labeled data from a corpus across 11 tasks for pre-training, by unifying the data into text-to-text format. The paper also states that - unsupervised pre-training likely incorporates noise that affects the downstream performance, making supervised pre-training a better alternative. CLIP \citep{clip} utilizes the pre-training task of predicting which caption goes with which image (natural language supervision), which is an efficient way to learn image representations. 

\noindent \textbf{Incorporating hierarchical information for enhancing representations:} Hierarchical information in the form of taxonomy and ontology has been used by some works to enhance learned representations. \citep{vbnet} introduces a Variational Bayes entity representation model that leverages additional hierarchical and relational information. \citep{bayesianhier} also uses a similar Bayesian approach to produce better representations, especially for rare words. 

\noindent \textbf{Intra-document Contrastive Learning:}  DeCLUTR \citep{declutr} uses a DistilRoBERTa-base \citep{distilbert} encoder. Spans overlapping or subsuming each other are considered as similar inputs, and other spans are considered as dissimilar inputs. InfoNCE Loss Function \citep{infonce1} brings representations of similar spans closer and pushes representations of dissimilar spans farther away. ConSERT \citep{consert} also uses contrastive loss, but it performs sentence augmentation using adversarial attack \citep{adversarialattack}, token shuffling, etc. It considers a sentence and its augmented counterpart to be similar, and any other sentence pair as dissimilar. CLINE \citep{cline}  
creates similar and dissimilar samples from a sentence by replacing some word(s) with their synonyms and antonyms using WordNet \citep{wordnet} and then uses contrastive loss.

\noindent \textbf{Inter-document contrastive learning:} SPECTER \citep{specter} uses a triplet margin loss to pull similar documents closer to each other, and dissimilar ones are pushed away. The document representations are obtained using a transformer encoder. However, their encoder is only able to encode a maximum of $512$ tokens of a document. 
SDR \citep{sdr} uses a self-supervised method by combining MLM loss and Contrastive Loss to learn document similarity. LinkBERT \citep{linkbert} adds a Document Relation Prediction Objective to MLM during pre-training, where the task is to predict whether two segments are contiguous, random, or from linked documents. CDLM \citep{cdlm} leverages document-level supervision by applying MLM over a set of related documents using Longformer \citep{longformer}. These works are in line with our work, but they are 
unable to tackle the important technical challenges of large input size and scalability and in turn, suffer from the problems of limited input size and high pre-training compute.
 
\color{black}

%% file: Main_Matter/FirstWork.tex
\chapter{Self-Supervised Continual Domain-Specific Pre-training}
\chaptermark{Self-Supervised Continual Domain-Specific Pre-training}
\label{chap:sup-domain-adapt-med}

This chapter focuses on the challenges of understanding and navigating complex instructional text found in Electronic Manuals (E-Manuals). To address these challenges, we develop a domain-specific Question Answering (QA) system called EMQAP. EMQAP integrates a domain-specific RoBERTa language model with a Multi-Task Learning (MTL) framework, enabling it to jointly perform section retrieval and answer extraction. In the absence of suitable existing datasets, we curate a comprehensive corpus of E-Manuals and several related QA datasets. Our approach leverages domain-specific pre-training and innovative MTL strategies, yielding notable performance improvements compared to established baselines. This work highlights the promise of domain-specific language models and QA pipelines in enhancing the accessibility and usability of instructional content.

\section{Question Answering over Electronic Devices: A New Benchmark Dataset and a Multi-Task Learning based QA Framework}
\sectionmark{Question Answering over Electronic Devices}
\label{sec:second-work}

\input{Main_Matter/FirstCustomerSuppQA}
\section{Chapter Discussion}

Chapter~\ref{chap:sup-domain-adapt-med} demonstrates the feasibility and advantages of combining domain-specific pre-training with a multi-task learning framework for electronic manual question answering. We observe that pre-training RoBERTa on the large E-Manual Corpus of 307,957 manuals substantially improves the model’s understanding of formal instructional syntax and rare domain vocabulary. Our EMQAP pipeline—comprising unsupervised section retrieval followed by a joint section- and answer-level extraction model—yields marked gains in Exact Match, S+WMS, and ROUGE-L F1 compared to strong baselines. Moreover, the multi-task setup encourages shared representations that simultaneously enhance section relevance scoring and non-contiguous answer span prediction. 

%% file: Main_Matter/FirstCustomerSuppQA.tex
Answering questions asked from instructional corpora such as E-manuals, recipe books, etc., has been far less studied than open-domain factoid context-based question answering. 
This can be primarily attributed to the absence of standard benchmark datasets. In this work we meticulously create a large amount of data connected with E-manuals and develop suitable algorithm to exploit it. We collect \textbf{E-Manual Corpus}, a huge corpus of 307,957 E-manuals and pretrain RoBERTa on this large corpus. We create various benchmark QA datasets which include question answer pairs curated by experts based upon two E-manuals,  real user questions from Community Question Answering Forum pertaining to E-manuals etc. 
We introduce {\bf EMQAP (E-Manual Question Answering Pipeline)} 
that answers questions pertaining to  electronics devices.  
Built upon the pretrained RoBERTa, it harbors a  
 supervised multi-task learning framework which efficiently performs the dual tasks of identifying the section in the E-manual where the answer can be found and the exact answer span within that section. 
For E-Manual annotated question-answer pairs, we show an improvement of about 40\% in ROUGE-L F1 scores over the most competitive baseline. We perform a detailed ablation study and establish the versatility of EMQAP across different circumstances. The code and datasets are shared at~\url{https://github.com/abhi1nandy2/EMNLP-2021-Findings}, and the corresponding project website is~\url{https://sites.google.com/view/emanualqa/home}.

\subsection{Introduction}

\begin{figure}[H]
    \centering
    \includegraphics[width=0.5\linewidth]{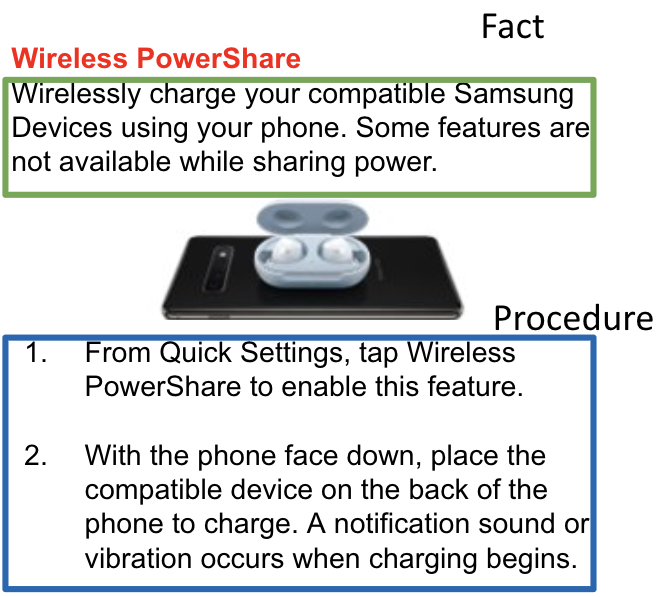}
    \caption{\textcolor{darkgreen2}{Illustration highlighting the distinction between factual and procedural data - where the actual data describes the feature (“Wireless PowerShare” and its constraints), while the procedural data outlines the step-by-step instructions required to use it.}}
    \label{fig:fact-vs-proc}
\end{figure}

An E-Manual, or Electronic Manual, is a document that provides technical support to the consumers of a product by giving instructions and procedures to operate the device along with know-how of its specifications (\textcolor{darkgreen2}{Factual data differs from procedural data, and this is shown by examples in Figure \ref{fig:fact-vs-proc}}). It is often difficult to find the relevant instructions from an E-manual; hence, an automated question answering support to use the information present in the E-manual effectively would be of great help. 

E-Manuals typically provide lengthy instructions structured in a sequential fashion explaining various uses of a device. This often poses a challenge in building a question answering system because the answer to a question may come from multiple disjointed portions within a section of the E-Manual.  
Due to the instructional nature of E-Manuals, we also find that often adjacent instructions are not related to each other but may be related to a parental instruction leading to long-range dependencies in context. This, therefore, deems a {\bf domain-specific natural language understanding} which may, in turn, suffer from lack of domain-specific labeled data ~\cite{finbert} and presence of formal syntax in the corpus \cite{scibert,legalbert}. These challenges have led recent works to pre-train the state-of-the-art transformer models on unlabelled domain-specific corpora \cite{biobert,finbert,scibert,legalbert}. Inspired by such works,  we painstakingly collect {\bf E-Manual Corpus: a huge corpus of 307,957 E-manuals}\footnote{\url{www.manualsonline.com}} 
and pre-train the transformer-based language model, RoBERTa\_{BASE}\footnote{Note that, in this work, unless otherwise specified, `RoBERTa' would just mean `RoBERTa\_{BASE}'} on the corpus (Section \ref{pretrain-strategies}).  
A {\bf question answering system} needs to 
select the relevant section of the E-Manual, which contains the answer to the given question ({\bf section retrieval (SR)}) and subsequently, 
extract the answer from that relevant section ({\bf answer retrieval (AR)}). There are currently four main types of approaches in state-of-the-art literature that utilize the SR and AR systems (1). ~\citep{twostage} uses a two-stage training pipeline where the SR model consists of an unsupervised Information Retrieval (IR) method like TF-IDF or BM25, followed by an extractive AR model; (2) an end-to-end learning setup of SR cascaded by AR  ~\cite{realm,end2end}; (3) single-span \cite{squad} or multi-span~\cite{long_multiple_spans, simple_multi_span} answers given questions and corresponding candidate contexts as inputs and (4) a Multi-task Learning (MTL) Framework, where SR and AR are the two underlying tasks ~\cite{retrieveread};  \citep{retrieveread} performs MTL using separate SR and AR pipelines sharing feature extraction layers. The simultaneous training of SR and AR using MTL helps the model build a combined and hierarchical understanding of Question Answering at a global (section) and a local (sentence/token) level. However, these methods apply a span-based selection approach for extracting answers, whereas the answers to questions on E-Manuals are usually non-contiguous; hence while we principally use  this {\bf multi-task learning (MTL)} framework, we make some customization to accommodate the peculiarity of the data. 

Summing up, the work makes the following contributions: 
\textbf{(1)} Since no data is available for the E-Manual domain, we create a huge corpus for pretraining containing 307,957 E-Manuals known as the E-Manual Corpus.
\textbf{(2)} Since no QA dataset is available for this domain, we apply multi-pronged strategy to create  a large enough corpus of  Question Answering (QA) datasets: two datasets {\bf manually annotated by experts} containing {\bf 904 and 950 questions} respectively, and another collected from {\bf Amazon Question Answering Forum containing 1,028 questions} and a set of {\bf 10 question-answer pairs for 40 different devices each} (Section \ref{corpora-and-datasets}).
\textbf{(3)} {EMQAP (E-Manual Question Answering Pipeline)} develops on two basic pillars -  a domain-specific {\bf pre-trained RoBERTa architecture} and a {\bf multi-task learning framework}. 

In the next section we discuss in detail the different types of data rigorously created. 
The system design is discussed in detail in Section \ref{Methodology},  followed by the experimental results
in Section \ref{experiments-results}.
The experimental results emphatically establish that the performance of EMQAP is way superior to its nearest baseline. 


    

\if{0} In this work, we make the following contributions - (1) Exploring various methods and strategies of pre-training on a domain-specific corpus of E-Manuals. (2) coming up with a novel transformer-based multi-task learning architecture. (3) Analyzing the difficulty of answering annotated questions and real-life questions asked by consumers. \fi 

\subsection{Corpus and Datasets}
\label{corpora-and-datasets}


In this section, we  elaborate the corpus of E-Manuals and the benchmark datasets  we create. These datasets  are used for pre-training and to test the performance  of the QA algorithms. 
\subsubsection{Creating the  corpus of E-Manuals used for pre-training}\label{emanuals-corpus}
\begin{figure}[H]
    \centering
    \includegraphics[width=0.64\linewidth]{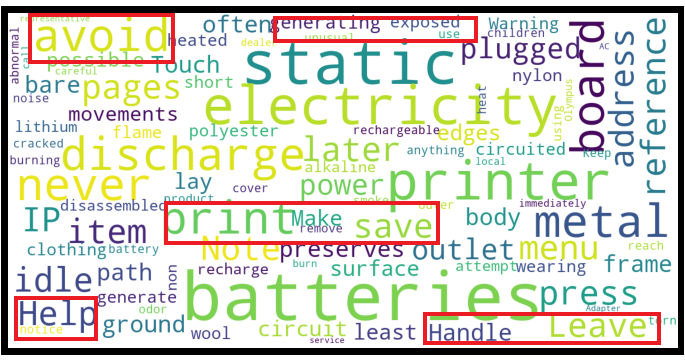}
    \caption{Word Cloud for the most frequently occurring terms in sampled paragraphs. The red boxes enclose verbs containing the instructional and assertive nature of the sentences. eg: "avoid", "help", "handle", "leave", "print".}
    \label{fig:wordcloud}
\end{figure}

To perform pre-training, we create a large text corpus of E-Manuals by collecting and pre-processing text from $307,957$ pdf files downloaded from source\footnote{\url{www.manualsonline.com}} - Each PDF is read in a hierarchical manner (PDF $\rightarrow$ block $\rightarrow$ span) to keep the order of the text intact, and the images are ignored (if any). The `PyMuPDF'\footnote{\url{https://pypi.org/project/PyMuPDF/}} python package is used for reading the PDFs. We remove the table of contents and all the non-Unicode and non-ASCII characters from the E-manuals. We concatenate the cleaned text of all the E-Manuals, thus collecting a total of $11,653,755$ paragraphs, each having an average of $4.4$ sentences. All these pdf files serve as manuals for several categories of products and services, such as baby care, kitchen appliances, electronic goods, personal care, lawn, garden, etc. The variety prevents over-fitting to the E-Manuals of a specific product type. The details of the dataset have been summarized in Table~\ref{tab:pre-train-corpus}.
On plotting the  word cloud for the most frequently occurring terms (as in Fig. \ref{fig:wordcloud}), it is found that words that make sentences instructional and assertive  e,g,. "avoid", "help", "handle", "leave", "print" are prominent.

\begin{table}[H]
\centering
\begin{tabular}{l|c}
\multicolumn{1}{c|}{\textbf{Property}} & \textbf{Value}  \\ \hline
No. of E-Manuals                    & 307,957         \\
No. of paragraphs                   & 11,653,755      \\
No. of sentences per paragraph      & 4.4             \\
No. of words per sentence           & 20.2            \\
Total number of words                  & $\sim$1 Billion \\
Size of corpus (in GB)                 & $\sim$11 GB    
\end{tabular}
\caption{Details of the E-Manual pre-training corpus used in terms of property-value pairs}
\label{tab:pre-train-corpus}
\end{table}




\subsection*{Question Answering Dataset}

We create datasets of different types  which can act as   benchmarks to test the performance of a E-Manual Question Answering  algorithm   under  varied  circumstances. We consider two most popular categories of consumer items, mobile and smart TV. For each of these categories, we take a representative E-manual and employ experts to curate questions covering all sections of these manuals.  We also check what are the questions raised by smart TV users on online forums. Finally, we expand our domain to 40 devices of different categories and collect a small representative QA for them to check the versatility of the algorithm. 
For all our datasets, we decided to choose a single brand to have some sort of consistency across E-manuals, incidentally we chose `Samsung' due to the following reasons - (1) Samsung manufactures a variety of models of smartphones, Televisions and other electronic goods. (2) E-Manuals of Samsung are easily available\footnote{\url{https://www.samsung.com/us/support/downloads/}} in HTML as well as PDF formats, and are very well organized. (3) A large number of user forum questions are available in Amazon, which makes study of consumer question forums possible. However, other popular brands could also be chosen, we believe that would not make much of a difference.  (4) According to Gartner, Samsung is ranked $\#1$ in terms of Digital IQ~\footnote{\url{https://www.gartner.com/en/marketing/insights/daily-insights/top-10-consumer-electronics-brands-in-digital-3}}
\footnote{\url{https://www.gartner.com/en/marketing/insights/daily-insights/top-10-consumer-electronics-brands-in\%2Ddigital-4}}
\footnote{\url{https://www.gartner.com/en/marketing/research/digital-iq-index-consumer-electronics-us-2020}}, which may be treated as a proxy of how a brand is able to integrate in the smart technology ecosystem. 
However, other popular brands could also be chosen, we believe that would not make much of a difference.  
Note, except for TechQA Dataset~\cite{techqa} which is built from questions regarding general software based technical support and hardly contains any question pertaining to E-manual, to the best of our knowledge, no such similar dataset is  available. 


\subsubsection{Question Answering Dataset from E-Manual}
\label{qna-datasets}
\begin{figure*}[h]
    \centering
    \includegraphics[width=0.9\textwidth]{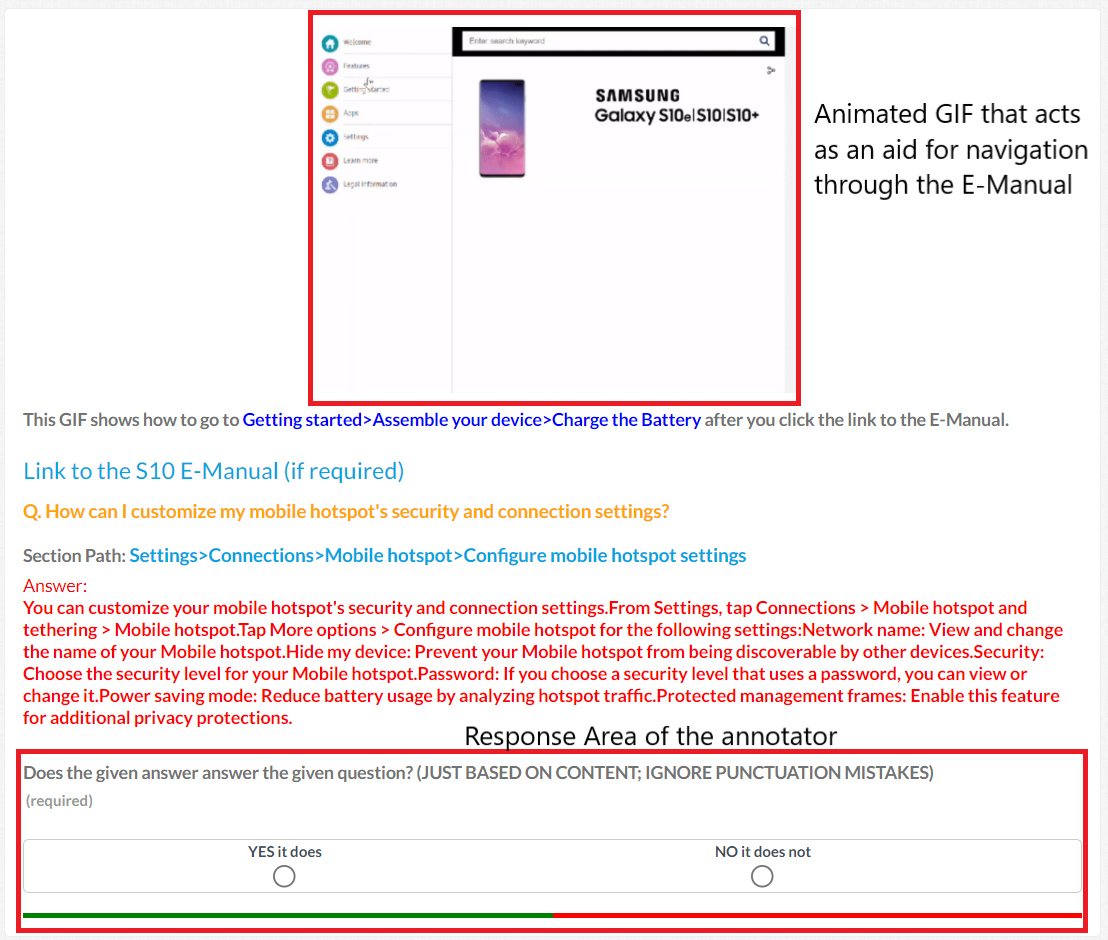}
    \caption{User Interface for the crowdworker}
    \label{fig:my_label}
\end{figure*}

We have selected E-Manual of a Samsung S10 phone~\cite{s10-manual}and a Samsung Smart TV/remote~\cite{Tv-remote-manual} and created corresponding question-answer datasets with the help of expert annotators.   
Each section is carefully read by an annotator~\footnote{\url{http://www.tika-data.com/}} and she has accordingly posed questions and  marked certain sentences from the section as the answer.   An E-Manual’s sections were split among $3$ annotators to reduce cognitive load. The annotators were non-native but fluent English speakers. 
Annotators also curated   {\bf paraphrased questions}  where an already existing question is expressed differently, e.g., "How do I turn off sound notifications?" is paraphrased as "How can I mute all notification sound?". A crowdsource based quality assessment of the  annotations is conducted and is found to be satisfactory - In order to evaluate the quality of the expert annotations, we use the crowdsourcing platform Appen~\footnote{\url{https://client.appen.com/}} to launch two crowdsource surveys - one of S10 QA Dataset and other for Smart TV/Remote QA. $100$ QA pairs each are randomly sampled from the S10 QA and the Smart TV/Remote QA Dataset separately, and corresponding to these pairs, questions, sections containing their answers, the answers annotated by the expert annotators and the E-Manual are given to crowdworkers. Each worker needs to decide if the annotated answer satisfactorily answers the corresponding question. $3$ judgements are considered per question, and the workers that finish an annotation in less than $3$ minutes are flagged, thus avoiding spam. The crowdworkers answer using an interface illustrated in Fig. \ref{fig:my_label}.

Also, there are three levels of crowdworkers mentioned in Appen -
\textbf{Level 1} - Fastest Throughput: All qualified contributors
\textbf{Level 2} - Higher Quality: Smaller group of more experienced, higher accuracy contributors
\textbf{Level 3} - Highest Quality: Smallest group of most experienced, highest accuracy contributors
We select the `Level 3' of crowdworkers to ensure that the annotation quality of the crowdworkers performing the survey is not compromised with. Table \ref{tab:survey} shows the results of the survey, showing that for more than 95\% of the samples, majority of crowdworkers agree with the expert annotation in both the surveys. Also, the quality of the surveys in terms of clarity and ease of job is quite good based on the ratings given by some crowdworkers.

\begin{table}[H]
\centering
\begin{tabular}{lcc}
\multicolumn{1}{l}{\textbf{\begin{tabular}[c]{@{}l@{}}Measure of the agreement between \\ crowdworkers and experts\end{tabular}}}      & S10 &  Smart TV/Remote   \\ \hline
\multicolumn{1}{l|}{\begin{tabular}[c]{@{}l@{}}No. of crowdworkers (excluding flagged\\ ones)\end{tabular}}                        & 116 & 210   \\
\multicolumn{1}{l|}{\begin{tabular}[c]{@{}l@{}}No. of randomly chosen samples\\ from the S10 QA Dataset\end{tabular}}              & 100 & 100  \\
\multicolumn{1}{l|}{\begin{tabular}[c]{@{}l@{}}No. of samples where all crowdworkers\\ agree with each other and the expert\end{tabular}} & 73 & 76 \\
\multicolumn{1}{l|}{\begin{tabular}[c]{@{}l@{}}No. of samples where majority of\\ crowdworkers agree with the expert\end{tabular}} & 96   & 100 \\ \hline
\multicolumn{1}{l}{\textbf{\begin{tabular}[c]{@{}l@{}}Quality of the crowdsource survey as \\ rated by some crowdworkers\end{tabular}}}  & S10 &  Smart TV/Remote  \\ \hline
\multicolumn{1}{l|}{No. of crowdworkers who rated}                                                                                 & 13   & 8 \\
\multicolumn{1}{l|}{Average rating for clarity}                                                                                    & 3.6/5 & 4.5/5 \\
\multicolumn{1}{l|}{Average rating for ease of job}                                                                                & 3.3/5 & 4.3/5
\end{tabular}
\caption{Results of the crowdsource survey}
\label{tab:survey}
\end{table}

The stats of our datasets along with the TechQA Dataset~\cite{techqa} are presented  in Table~\ref{tab:datasets}. 

\begin{table}[t]
\centering
\tiny
\begin{tabular}{l|lcccccccl}
\multicolumn{1}{c|}{\textbf{Dataset}} &
  \multicolumn{1}{c}{\textbf{Domain}} &
  \textbf{\begin{tabular}[c]{@{}c@{}}No. of\\QA pairs\end{tabular}} &
  \textbf{\begin{tabular}[c]{@{}c@{}c@{}}\%age of\\factual\\questions\end{tabular}} &
  \textbf{\begin{tabular}[c]{@{}c@{}c@{}}\%age of\\procedural\\questions\end{tabular}} &
  \textbf{\begin{tabular}[c]{@{}c@{}c@{}}\%age of\\questions asking\\feature location\end{tabular}} &  
  \textbf{\begin{tabular}[c]{@{}c@{}c@{}}\%age of\\paraphrased\\questions\end{tabular}} &  
  \textbf{\begin{tabular}[c]{@{}c@{}c@{}}Avg\\Question\\Length\end{tabular}} &
  \textbf{\begin{tabular}[c]{@{}c@{}c@{}}Avg.\\Answer\\Length\end{tabular}} &
  \textbf{\begin{tabular}[c]{@{}c@{}}Answer\\Type\end{tabular}} \\ 
  \hline
\begin{tabular}[c]{@{}l@{}}TechQA\\ \cite{techqa}\end{tabular} &
  \begin{tabular}[c]{@{}l@{}}Technical\\ Support\end{tabular} &
  1,400 &
  22.75 &
  32.64 &
  0.88 &
  0 &
  52.5 &
  45 &
  \begin{tabular}[c]{@{}l@{}}Single Span,\\ long answer\end{tabular} \\ \hline  
\begin{tabular}[c]{@{}l@{}}S10 QA\end{tabular} &
  E-Manual &
  904 &
  7.08 &
  48.34 &
  7.3 &
  33.52 &  
  9.4 &
  48.4 &   
  \begin{tabular}[c]{@{}l@{}}Multi Span,\\ long answer\end{tabular} \\ \hline
\begin{tabular}[c]{@{}l@{}}Smart TV/Remote QA\end{tabular} &
  \begin{tabular}[c]{@{}l@{}}E-Manual\end{tabular} &
  950 &
  14.26 &
  51.74 &
  3.03 &
  30.35 &
  11 &
  61.5 &   
  \begin{tabular}[c]{@{}l@{}}Multi Span,\\ long answer\end{tabular} \\ \hline
\begin{tabular}[c]{@{}l@{}}Smart TV/Remote\\ Amazon Consumer Questions\end{tabular} &
  \begin{tabular}[c]{@{}l@{}}User\\ Forum\end{tabular} &
  1,028 &
  12.35 &
  37.06 &
  0.97 &
  0 &
  12.84 &
  20.41 &   
  \begin{tabular}[c]{@{}l@{}}Multi Span,\\ long answer\end{tabular} 
\end{tabular}
\caption{Description of our datasets and the TechQA Dataset. The \% showing various categories (including the paraphrase) does not sum upto to 100 as some questions cannot be classified into one of the three categories. The categories of the paraphrase is not shown as they roughly follow the similar distribution of the unique questions.}
\vspace{-6mm}
\label{tab:datasets}
\end{table}

\begin{figure}[H]
    \centering
    \includegraphics[scale=0.9]{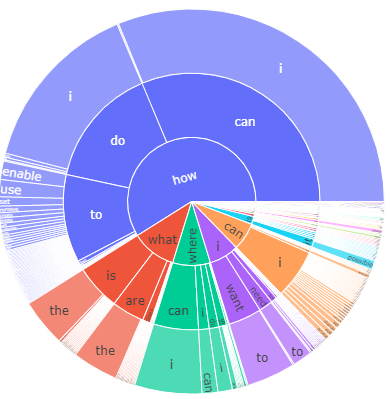}
    \caption{Distribution of questions covered in S10 QA Dataset w.r.t their first three tokens.}
    \label{fig:q_distr}
\end{figure}

\definecolor{darkgreen}{RGB}{0,0,0}
\definecolor{darkgreen2}{RGB}{0,0,0}

\begin{table}[H]
\centering
\footnotesize
\begin{tabular}{lcccccccc}
\toprule
 & \multicolumn{1}{c}{\textbf{Multi-span}} 
 & \multicolumn{2}{c}{\textbf{Span Location (\%)}} 
 & \multicolumn{5}{c}{\textbf{Spans per Question}} \\
\cmidrule(lr){2-2} \cmidrule(lr){3-4} \cmidrule(lr){5-9}
\textbf{Dataset} 
& \textbf{(\%)} 
& \textbf{Cross-sec} 
& \textbf{Within-sec} 
& \textbf{Avg} 
& \textbf{Med} 
& \textbf{Min} 
& \textbf{Max} 
& \textbf{Avg Ans (w)} \\
\midrule
S10 & 82.0 & 26.0 & 74.0 & 2.72 & 2 & 1 & 8 & 42.1 \\
Smart TV/Remote & 93.6 & 83.8 & 16.2 & 5.14 & 4 & 1 & 20 & 66.1 \\
\bottomrule
\end{tabular}
\caption{\textcolor{darkgreen}{Multi-span characteristics of EMQAP datasets. We report the percentage of multi-span questions, whether spans occur across or within sections, and the distribution of spans per question.}}
\label{tab:emqap_span_stats}
\end{table}

Most of the questions belong to one of these three categories - (a). about facts regarding device operations, which we refer to as ``Factual". (`what', `which', `why', `when' type questions) (b). on \textit{how} to carry out a specific operation referred as ``Procedural" (`how', `can' type questions) (c) asking the location of a particular feature (`where' type questions).
We show 
the distribution of questions w.r.t the first three tokens for Samsung S10 in Fig.~\ref{fig:q_distr}. It shows that more than $50\%$ of the questions are `how' type questions (`how can', `how to' etc.), while `what', `where' and `can' type questions also have a significant percentage. There are also a few questions, which start with `I want to', `I need to', which start with the end user's desired functionality followed by a question (``I want to switch on Bluetooth. What should I do?'').  

\textcolor{darkgreen}{Table~\ref{tab:emqap_span_stats} summarizes the multi-span characteristics of the EMQAP datasets. A large proportion of questions require answers composed of multiple non-contiguous spans, accounting for 82.0\% of questions in S10 and 93.6\% in Smart TV/Remote. However, the datasets differ in how these spans are distributed across the document. In S10, most multi-span answers remain within a single section (74.0\%), whereas Smart TV/Remote questions predominantly require aggregating information across different sections (83.8\%). Correspondingly, Smart TV/Remote exhibits a higher span density, with an average of 5.14 spans per question (median 4), compared to 2.72 spans (median 2) for S10. Answers in Smart TV/Remote are also longer on average (66.1 words vs. 42.1 words), reflecting the need to synthesize information from multiple parts of the document.}

\subsubsection{Questions from the real consumers}
\label{reallife}

The QA dataset of the Samsung Smart TV manual is used to sanitize a community-based question answering dataset described next. 
Questions are extracted from question answering forum (where well-formed answers are available) of the different Samsung Smart TV models sold on amazon. 
Annotators are asked to certify 
whether a question is answerable by solely using the E-Manual of the product. The dataset has a total of $3,000$ such questions, out of which $1,028$ are certified as answerable.  
Also, for each question, they were asked to select the most similar question from the manually annotated QA dataset created for Samsung Smart TV/Remote.  This would provide paraphrases for the relevant Consumer Questions, and the Consumer Question-Annotated Question pairs so formed are referred to as the CQ-AQ Dataset. The CQ-AQ Dataset covers $312$ of the  annotated answers in the Smart TV/Remote QA Dataset, hence have the answer from the e-manual as the \textbf{ANNotated-Ground Truth (ANN-GT)}. The other Ground Truth for a CQ-AQ pair is the answer from the Amazon Community Question Answering (CQA) Forum corresponding to the CQ, which is the CQA-Ground Truth (CQA-GT). 
We thus create a dataset consisting of $1028$ tuples, where each tuple consists of  [CQ-AQ, ANN-GT, CQA-GT].  


\subsubsection{Questions spanning across several devices}
\label{dataset_other_emanuals}

In this step, we curate $10$ generic Question-Answer pairs for $40$ devices on Amazon~\footnote{$13$ Samsung Galaxy Mobile Phones, $9$ other Samsung Mobile Phones, $15$ Samsung Tablets and $3$ Samsung Smart Watches}.  We sample $10$ questions from the S10 QA Dataset that would apply to a broad suite of devices. These $10$ questions are sampled so that their corresponding annotated answers are from different sections of the E-Manual, and $1$ is factual, $8$ are procedural, and $1$ is asking the location of a feature. These $10$  questions are listed as follows -

\begin{enumerate}
\item Does it use a sim card? 
\item How do I switch off the device?
\item Does it use a SD port?
\item Does this device offer Wi-Fi calling ?
\item How can I change the device language ?
\item How can I set the brightness level ?
\item How can I hide the notifications ?
\item How can I change the Font size ?
\item How can I use stopwatch? 
\item How do I setup tones on my device?
\end{enumerate}

\begin{figure}[H]
    \centering
    \includegraphics[width=0.7\textwidth]{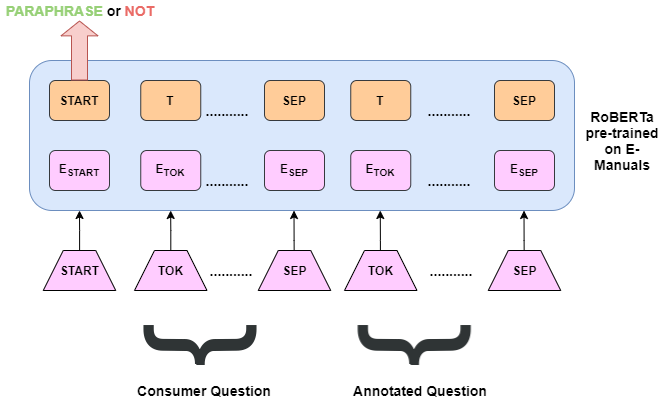}
    \caption{Question Paraphrase Detector}
    
    \label{fig:q_paraphrase}
\end{figure}

We consider 40 devices of different types. 
For each device, for each of the $10$ sample questions, the most relevant question is selected from the Amazon QA for that device using the CQ-AQ Paraphrase Detector - This is used for detecting Amazon User-Forum Questions that are answerable, by detecting whether it is a paraphrase of the most similar Annotated Question or not. For this, the CQ-AQ Paraphrase Dataset is split into train, validation and test sets in the ratio of $8:2:1$ for training and evaluating a \textbf{question paraphrase detector} - this is a RoBERTa Sequential Classification Model (initialized by weights of RoBERTa pre-trained on E-Manuals), as shown in Fig.~\ref{fig:q_paraphrase}. This method gives a high precision of $0.932$, and a high recall of $0.814$.

The answer corresponding to each question from Amazon is taken as the ground truth answer. Thus, we have 10 question pairs and a corresponding set of $10$ answers as the dataset for each of the $40$ devices. 

\subsection{Methodology}
\label{Methodology}


\begin{figure*}[t]
	\centering
	\subfloat[EMQAP: Pre-training and Multi-Task Learning]{%
		\centering 
\includegraphics[scale=0.32]{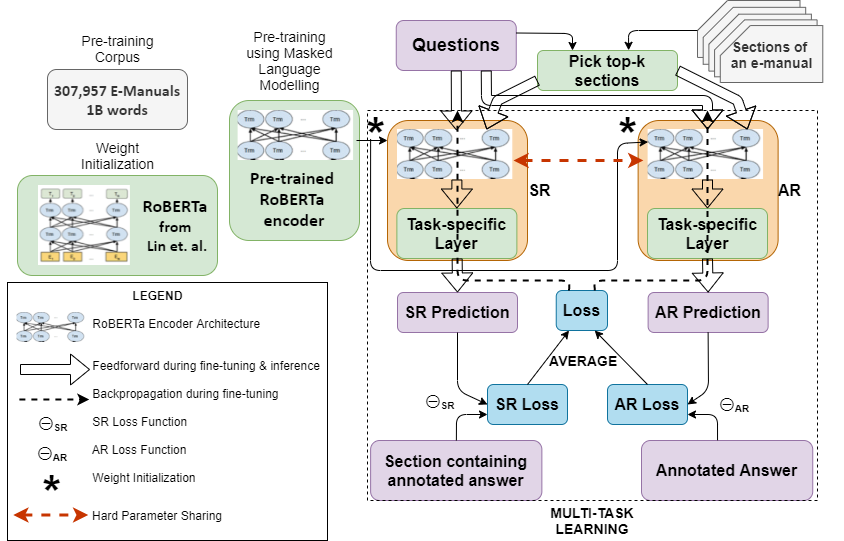} \label{1attrev}}
	\subfloat[Inference of EMQAP]{%
		\centering 
		\includegraphics[scale=0.32]{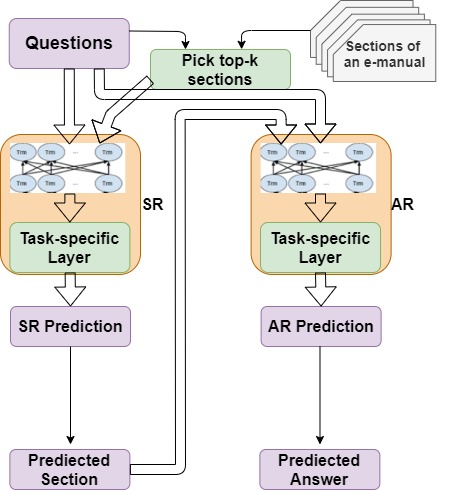} \label{1attadd}}\\
	\caption{EMQAP: RoBERTa architecture is used for pre-training with E-manuals, and its weights are used to initialize the SR and AR models of the MTL framework. A question along with the top $K$ relevant sections 
	form inputs to the SR and AR modules of the MTL Framework during training, and an average of the AR and SR losses is backpropagated through the whole framework. {\bf During inference}, once top-$k$ sections are retrieved from the unsupervised IR, the SR module outputs the most relevant section for the question; the question along with this predicted section are sent as input to the AR module, which finally predicts the answer to the question.}
	\label{fig:emqap-pipeline}
\end{figure*}

In this section, we describe each step from the pipeline of {\bf EMQAP}.  
The pipeline consists of two major
steps (a). {\bf pre-training} the E-manual and (b). {\bf multi-task learning} framework to select the answer. 
However, before employing multi-task learning, the first step is to reduce the pipeline's search space and provide it with only a few candidate sections for a question. We use an {\bf unsupervised IR} method that accepts a question and all sections of the E-Manual as input and provides similarity scores for each question-section as output - Given an E-Manual, our first step is to reduce the pipeline's search space and provide it with only a few candidate sections for a question. We use an unsupervised IR method that accepts a question and all sections of the E-Manual as input and provides similarity scores for each question-section as output. We select the $K$ highest scoring sections, which possibly contain the answer.
Experiments show that the best way of representing question-section is by TF-IDF. Thus we create TF-IDF vector representations of questions and sections and calculate the cosine similarity of each question-section pair. However, we make an enhancement by augmenting a section with probable questions that can be answered by that section  ~\cite{Nogueira2019DocumentEB}. These questions are generated by a pre-trained T5 (Text-to-Text Transfer Transformer) \cite{raffel2019exploring} model, which takes the section as input and outputs a list of questions that are answerable by that section.  This augmentation results in the re-weighting of the terms, especially the terms which act as anchor when  questions are framed  receive more weights.   We find this leads to improved retrieval of top $K$ sections. We name this improvisation as TF-IDF + T5.

\begin{algorithm}[H]
\scriptsize
\SetAlgoLined
\DontPrintSemicolon
    \SetKwFunction{FMain}{Main}
    \SetKwFunction{FPreTraining}{Pre-Training}
    \SetKwFunction{FMTL}{MultiTaskLearning}
    \SetKwFunction{FIR}{InformationRetrieval}
    \SetKwFunction{FRC}{ReadingComprehension}
    \SetKwProg{Fn}{Function}{:}{}
    \Fn{\FPreTraining{$corpus, RoBERTa$}} {
    $model$ = initializeWeights($RoBERTa$, weights from \cite{roberta}) \;
    $pre\textnormal{-}trainedModel$ \textnormal{=} MaskedLanguageModeling($model$, $corpus$) \;
    \KwRet $pre\textnormal{-}trainedModel$ \;
    }
    \;
    \Fn{\FMTL{$pre\textnormal{-}trained\textnormal{-}model$, $Annotated\textnormal{-}QnA$, $E\textnormal{-}Manual$)}}{
    $copy\textnormal{-}weights$($pre\textnormal{-}trained\textnormal{-}model$.$encoder$, $supervised\textnormal{-}IR$.$encoder$) \;
    $copy\textnormal{-}weights$($pre\textnormal{-}trained\textnormal{-}model$.$encoder$, $supervised\textnormal{-}RC$.$encoder$) \;
    //batch fine-tuning \;
    \For{$QnA\textnormal{-}batch$ \textnormal{in} $Annotated\textnormal{-}QnA$}{
    $questions$, $annotated\textnormal{-}answers$ = $QnA\textnormal{-}batch$ \;
    $topK\textnormal{-}sections\textnormal{-}batch$ = [$unsupervised\textnormal{-}IR$($question$, $E\textnormal{-}Manual$) for $question$ in $questions$] \;
    $IR\textnormal{-}prediction$ = $supervised\textnormal{-}IR$($questions$, $topK\textnormal{-}sections\textnormal{-}batch$) \;
    $RC\textnormal{-}prediction$ = $supervised\textnormal{-}RC$($questions$, $topK\textnormal{-}sections\textnormal{-}batch$) \;
    $IR\textnormal{-}Loss$ = $Loss\textnormal{-}Function$($IR\textnormal{-}prediction$, $sections\textnormal{-}containing\textnormal{-}annotated\textnormal{-}answers$) \;
    $RC\textnormal{-}Loss$ = $Loss\textnormal{-}Function$($RC\textnormal{-}prediction$, $annotated\textnormal{-}answers$) \;
    $Loss$ = $average$($IR\textnormal{-}Loss$, $RC\textnormal{-}Loss$) \;
    $Back\textnormal{-}propagate$($Loss$, $supervised\textnormal{-}IR$, $supervised\textnormal{-}RC$) \;
    }
    \KwRet $supervised\textnormal{-}IR$, $supervised\textnormal{-}RC$
    }
    \;
    \Fn{\FMain{}}{
    extract $listOfEManualURLS$ from \url{www.manualsonline.com} \;
    $corpus$ = $createCorpus$($listOfEManualURLS$) \;
    $pre\textnormal{-}trainedModel$ \textnormal{=} $preTraining$($corpus$, $RoBERTa$) \;
    $supervised\textnormal{-}IR$, $supervised\textnormal{-}RC$ = $MultiTaskLearning$($pre\textnormal{-}trainedModel$, $AnnotatedQnA$, $E\textnormal{-}Manual$) \;
    \textnormal{//inference, given a question and the E-Manual from which the question is asked.} \;
    $topK\textnormal{-}sections$ \textnormal{=} $unsupervised\textnormal{-}IR$($question$, $E\textnormal{-}Manual$) \;
    $pred\textnormal{-}section$ \textnormal{=} $argmax$($supervised\textnormal{-}IR$($question$, $topK\textnormal{-}sections$)) \;
    $pred\textnormal{-}answer$ = $hard\textnormal{-}classifier$($supervised\textnormal{-}RC$($question$, $pred\textnormal{-}section$)) \;
    \KwRet $pred\textnormal{-}answer$ \;
    }
\caption{EMQAP Pipeline}
\label{algo1}
\end{algorithm}

The flow of the entire EMQAP is depicted in Fig. \ref{fig:emqap-pipeline}. 
 The steps are also presented as  Algorithm \ref{algo1}. 
 

 \subsubsection{Pre-training on the E-Manuals corpus}\label{pretrain-strategies} 
 A huge corpus of E-Manuals is used to pre-train the RoBERTa transformer using masked language modeling by masking $15\%$ of the tokens in each input string to enhance the domain-specific knowledge of our language model. Note, the base "RoBERTa" transformer architecture is already initialized by weights obtained by pre-training it on Wikipedia, and BooksCorpus  ~\cite{roberta}. 

We apply the following two pre-training strategies to efficiently capture both the generic and domain-specific knowledge required to answer a question. 
(a).  Using a learning rate that linearly decreases by a constant factor (LRD) from one layer to the next, with the outermost language modeling head layer having the maximum learning rate, as in \citep{empiricalmodelswitch}. This 
enforces a constraint that outer layers adapt more to the E-Manual domain, while the inner layers' weights do not change much, thus restricting them to retain the knowledge of the generic domain primarily. (b). Using elastic weight consolidation (EWC) \cite{ewc,empiricalmodelswitch} to mitigate catastrophic forgetting while switching from the generic domain on which original "RoBERTa" was pre-trained to the domain of E-Manuals.  
A batch size of $64$ is used. Since our corpus size (11GB) is quite small compared to the datasets used for pre-training in \citep{roberta}, we use a smaller batch size than used in \citep{roberta}. However, the number of tokens per sentence is $20.2$, which ensures that a batch has a large number of tokens even with a smaller batch size. 
We pre-train for $1$ epoch since the training loss reaches a plateau, and does not reduce further at the end of the epoch. This is as per the justifications put forward by ~\citep{one_epoch}.  (1) Single epoch ensures better diversity in the samples processed as compared to multi-epoch training thus preventing overfitting (2) Sampling from the training data matches the underlying data distribution in single epoch (3). RoBERTa has about $125M$ parameters. 
In our case, the number of batches is close to $80,000$, and the number of tokens (T) in the pre-training E-Manuals corpus is close to $1B$, making the ratio $T/P \approx 8$, which satisfies the optimal conditions for pre-training for one epoch as per ~\citep{one_epoch}. 

We wanted to have a subjective analysis as to how pre-training  helped the model learn better domain-specific context. 
We compared the model with off-the-shelf RoBERTa Model. Top $100$ most frequent words (excluding stopwords and numbers) present in the first $100,000$ lines of the EManuals Corpus are taken. 
For each word, top $5$ neighbours (based on cosine distance) are calculated for each model. The word and its neighbours are much more contextually related (through manual analysis) in case of  RoBERTa pretrained on E-Manuals, showing that, pre-training on E-Manuals enhances the context and meaning of domain-specific words.
$10$ such samples are shown in Table~\ref{tab:word_embeds}.


\begin{table}[H]
\centering
\resizebox{0.7\textwidth}{!}{%
\begin{tabular}{l|l|l} \hline
\textbf{Word} &
  \textbf{\begin{tabular}[c]{@{}l@{}}Top 5 nearest neighbours \\ for RoBERTa\end{tabular}} &
  \textbf{\begin{tabular}[c]{@{}l@{}}Top 5 nearest neighbours for \\ RoBERTa pre-trained \\ on E-Manuals\end{tabular}} \\ \hline
key &
  \textbf{button}, ip, must, field, note &
  \begin{tabular}[c]{@{}l@{}}\textbf{press}, note, \textbf{click}, \textbf{button}, \\ parameter\end{tabular} \\
address &
  \begin{tabular}[c]{@{}l@{}}support, phone, message,\\ button, change\end{tabular} &
  \begin{tabular}[c]{@{}l@{}}name, \textbf{server}, \textbf{message}, \\ \textbf{network}, local\end{tabular} \\
port &
  \begin{tabular}[c]{@{}l@{}}operation, enabled, must, \\ unit, enable\end{tabular} &
  \textbf{ports}, \textbf{ip}, \textbf{server}, \textbf{device}, unit \\
support &
  \begin{tabular}[c]{@{}l@{}}control, description, address, \\ ports, settings\end{tabular} &
  \begin{tabular}[c]{@{}l@{}}\textbf{information}, \textbf{service}, \textbf{call},\\  \textbf{3com}, \textbf{web}\end{tabular} \\
switch &
  \begin{tabular}[c]{@{}l@{}}operation, \textbf{change}, enabled,\\  unit, \textbf{button}\end{tabular} &
  \begin{tabular}[c]{@{}l@{}}\textbf{ip}, \textbf{ethernet}, \textbf{protocol},\\  \textbf{remote}, \textbf{telephone}\end{tabular} \\
enabled &
  \begin{tabular}[c]{@{}l@{}}\textbf{enable}, enter, ui, operation,\\  guide\end{tabular} &
  \begin{tabular}[c]{@{}l@{}}\textbf{connected}, \textbf{enable}, device, \\ \textbf{configured}, setting\end{tabular} \\
change &
  one, call, time, \textbf{switch}, click &
  enter, enable, \textbf{new}, set, access \\
click &
  \begin{tabular}[c]{@{}l@{}}change, call, check, view, \\ time\end{tabular} &
  \textbf{press}, \textbf{key}, \textbf{button}, enable, ip \\
button &
  \begin{tabular}[c]{@{}l@{}}\textbf{phone}, local, may, figure,\\  \textbf{switch}\end{tabular} &
  \begin{tabular}[c]{@{}l@{}}\textbf{click}, \textbf{key}, \textbf{remote}, displays,\\  \textbf{router}\end{tabular} \\
figure &
  \begin{tabular}[c]{@{}l@{}}button, \textbf{table}, may, local, \\ unit\end{tabular} &
  \textbf{data}, \textbf{example}, \textbf{see}, \textbf{line}, guide \\\hline
\end{tabular}%
}
\caption{5 nearest neighbors for domain specific words, where the words are represented as the output given by the last hidden layer of either RoBERTa from \cite{roberta} or RoBERTa pre-trained on the corpus of E-Manuals, further compressed into a 3-D vector using PCA \cite{pca}. For each word, most related neighbours are highlighted in \textbf{bold}}
\vspace{-6mm}
\label{tab:word_embeds}
\end{table}


\subsubsection{A Multi-Task Learning Approach for SR and AR} \label{novel_mtl}

In our MTL framework, SR and AR models are sequential classification networks that consist of a RoBERTa encoder followed by a task-specific classification layer.  The objective of the SR model is to retrieve the section which is most relevant to the question. 
The objective of the AR model is to retrieve the answer to the question from that section. For this, we use two settings - sentence-wise and token-wise classification. 

Both SR and AR branches share the feature extraction layers of the "RoBERTa" architecture. It is well known that such a `hard parameter sharing' approach \cite{hard_parameter_sharing}  greatly reduces the problem of overfitting. Each branch has a task-specific (here task refers to one of SR or AR) binary classification layer at the end, where the output is $2$ dimensional for the SR as well as the sentence-wise AR, whereas, the output has a dimension of $(n_{t} \times 2)$ in case of the token-wise AR, where $n_t$ represents the number of tokens in the input section. 

Our architecture used has similarity with \citep{retrieveread}; however, ours is an improved shared transformer architecture with self-attention and skip connections~\cite{vaswani2017attention}, as compared to their shared Long Short-Term Memory (LSTM) \cite{lstm} layers. 
Also, we predict non-contiguous sentences and non-contiguous spans, which makes the task difficult due to the need for detecting long-range dependencies, and thus improves the answer retrieval as compared to \citep{retrieveread}. The underlying domain-specific pre-training of RoBERTa provides the architecture the necessary boost to capture such difficult constraints. 

\textbf{Training: }Given a question, we perform the following feed-forward approach for each section retrieved by the unsupervised IR method. 
During sentence-wise classification, the AR model takes the question, and a sentence from the current section as input, and the SR model takes the question and the current section as input. Whereas, during token-wise classification, the AR and SR models both take the question and the current section as input. The targets are to set to 1 or 0 as per the relevance of the sentences/tokens.
During backpropagation, the multi-task loss $L_{MT}$ is the average of the loss for SR and AR (similar to \citep{ernie2.0}).

\subsection{Experiments and Results}
\label{experiments-results}
To assess the efficiency of EMQAP, we first evaluate the performance of the unsupervised retrieval algorithm followed by the MTL Framework on the datasets specifically curated  in Sections~\ref{qna-datasets} --~\ref{dataset_other_emanuals}. 

We evaluate the performance of our proposed unsupervised IR algorithm  {\bf TF-IDF + T5} ({\em detailed in Section \ref{Methodology}}) with different baselines. 

\noindent{\bf Baselines:} We evaluate several baselines, such as - 
    (a). Jaccard Similarity (\textbf{Jaccard Sim}) and Word Count Vector Similarity (\textbf{Count Vec Sim}) between the tokens of a question and the sections.
    (b). {\bf Cosine similarity} between averaged pre-trained neural word embedding vectors such as \textbf{word2vec}~\cite{word2vec}, \textbf{GloVe}~\cite{GloVe}, and \textbf{FastText}~\cite{fastText} of the tokens of a question and the sections.
    (c). {\bf Cosine similarity} between the sparse vectors generated using \textbf{TF-IDF} on tokens of a question and the sections.    
    (d). {\bf Cosine similarity} between pre-trained neural sentence vectors like \textbf{InferSent}~\cite{InferSent}  of a question and the sections.


\begin{table}[H]
\centering
\begin{tabular}{|c|c|c|c|}
\hline
                       & \textbf{Hits@1} & \textbf{Hits@5} & \textbf{Hits@10} \\ \hline
\textbf{InferSent} & 0.033           & 0.1           & 0.156            \\ \hline
\textbf{Jaccarrd Sim} & 0.222           & 0.422           & 0.467            \\ \hline
\textbf{Count Vec Sim}        & 0.333           & 0.6           & 0.633            \\ \hline
\textbf{GloVe Sim}   & 0.256  & 0.567  & 0.711   \\ \hline
\textbf{fasttext\_sim} & 0.356           & 0.711           & 0.756            \\ \hline
\textbf{word2vec\_sim} & 0.333           & 0.711           & 0.767            \\ \hline
\textbf{TF-IDF}        & 0.511           & 0.889           & 0.911            \\ \hline
\textbf{TF-IDF + T5}   & \textbf{0.533}  & \textbf{0.911}  & \textbf{0.934}   \\ \hline
\end{tabular}
\caption{Unsupervised Information Retrieval Methods evaluated on S10 QA.}
\label{table_unsup_IR}
\end{table}

\noindent{\bf Results:} We evaluate Hits@$K$ that is, the fraction of the number of times the section relevant to a question appears in the top $K$ sections for the baselines and
(\textbf{TF-IDF+T5}) and report the results  in the Table \ref{table_unsup_IR} for the test set of $90$ questions of the S10 QA dataset.  As can be seen, the proposed \textbf{TF-IDF+T5}   gives the best Hits@$K$ for $K =  {1, 5, 10}$ values = {$0.533$, $0.911$, $0.934$}. 


\subsubsection{ Experimental Setup} We set the unsupervised IR method to {\bf TF-IDF + T5}.  Also, we take top $K = 10$ sections retrieved given a question as input to the supervised method, since one achieves almost
$94\%$ HIT when the top-$10$ retrieved sections are considered.   
The MTL network fine-tunes the pretrained model using the S10 dataset. 
The fine-tuning is done with a batch size of $32$, and early stopping is applied using the validation loss. 
The Samsung S10 dataset, which consists of $904$ question-answer pairs with $303$ paraphrased question pairs  is divided into three sets - $634$ samples in the training set, $180$ samples in the validation set, and $90$ samples in the test set. The division ensures the paraphrased questions all fall in the same set.  [The test datasets are a bit different in Sec. \ref{eval_emqap_cqa}]

\subsubsection{ Metrics} We use the following metrics for evaluation of the {\bf MTL} framework.  
 \textbf{(a). Exact Match} - Fraction of times the  predicted answer and ground truth exactly match.
 \textbf{(b). ROUGE-L \cite{lin-2004-rouge}} - F-measure metric designed for evaluation of translation and summarization. It is evaluated based on the longest common subsequence (LCS) between the actual answer and the answer predicted by a question-answering method.
   \textbf{(c). Sentence and Word Mover Similarity \cite{clark2019sentence}} - In the case of the S+WMS metric, the GloVe word embeddings~\cite{GloVe} are weighted by the word frequencies, and the sentence embeddings (obtained by averaging the GloVe word Embeddings) are weighted by the sentence lengths, and a bag of words and sentence embeddings is created. To obtain the similarity value, a linear programming solution is used to measure the distance a predicted answer's embedding has to be moved to match the actual answer. 

\subsubsection{Evaluating MTL framework}
\label{subsection:MTLEv}

\noindent{\bf Baselines:}
{We compare EMQAP with other baselines such as}\\
(A)  \textit{Method based on efficient passage retrieval}
\noindent \textbf{Dense Passage Retrieval (DPR)}~\cite{dpr}: A dual BERT~\cite{bert} encoder framework is used for retrieving relevant sections, and after retrieving the relevant sections, it assigns a passage selection score to each passage. Finally, a span selection method selects the span from  the section with the highest score as the answer. We fine-tune the dual-encoder framework and the span selector on our dataset.


\noindent (B)  \textit{Methods with efficient answer retrieval}

\noindent \textbf{Technical Answer Prediction (TAP)}~\cite{techqa}: \textbf{TAP} uses a cascaded architecture, where a \textbf{document ranker} ranks the top documents (here, sections) according to an assigned score, and the section with the highest score is passed to a \textbf{span selector}, which predicts the answer span. This baseline is of significance, as it has been used for the TechQA Dataset, which is the closest  to our dataset in terms of the domain.. Both the \textbf{document ranker} and the \textbf{span selector} are based on the \textbf{BERT-BASE-UNCASED} architecture, and we fine-tune both of these on S10 QA training dataset. 

\noindent \textbf{MultiSpan} \cite{simple_multi_span}: This method solves Question Answering using a sequence tagger based on the RoBERTa~\cite{roberta} architecture (we use RoBERTa-BASE architecture, as opposed to RoBERTa-LARGE as mentioned in the work). It predicts for each token  whether it is part of the answer. For a question, the most relevant section is extracted using an IR method, and the sequence tagger is then fine-tuned using our QA Dataset. This method is of significance, as it predicts multiple spans as the answer, which matches the nature of our QA dataset.


\noindent{\bf Results:} 
Table~\ref{tab:paper_baselines} enlists the exact match, ROUGE-L precision, recall, F1 and S+WMS scores  of these baselines, along with those of sentence-wise and token-wise classification version of EMQAP.  \textbf{MultiSpan} has the highest ROUGE-L precision, and \textbf{EMQAP-S} is a close second. \textbf{TAP} is the best baseline when ROUGE-L F1 Scores and S+WMS scores are compared. However, \textbf{EMQAP-S} and \textbf{EMQAP-T} perform significantly better than \textbf{TAP}, both having p-values of approx. $0.029$. EMQAP beats all baselines, when it comes to exact match (almost no algorithm could retrieve even a single exact ground truth), S+WMS, ROUGE-L recall and F1-Scores for the following reasons - (1) The \textbf{DPR} method, although having an efficient passage retrieval, cannot select multiple spans.  
(2) Although \textbf{TAP} performs well on TechQA Dataset, it performs inferior to our method, as it cannot handle multiple spans. However, it performs better than other baselines overall, as it can give a long span as an answer, by splitting a document/section into two inputs, and later concatenating the $<START>$ token representations (3) Although \textbf{MultiSpan} can extract multiple spans as answers from a section, answer spans present in our dataset have many tokens, which  could not be handled by a Sequence Tagging Method, hence giving high ROUGE-L precision, but poor metrics otherwise. \textbf{DPR} and \textbf{MultiSpan} tend to predict very short answers, which can explain their low recall. We present examples of different question types and their predictions by the baselines along with  ground truths in Table~\ref{table:examples_1}.


\begin{table}[H]
\centering
\resizebox{0.5\textwidth}{!}{%
\begin{tabular}{l|lllll}
\textbf{MODEL} & \textbf{EM} & \textbf{P} & \textbf{R} & \textbf{F1} & \textbf{S+WMS}\\ \hline
DPR     & 0       & 0.646      & 0.174      & 0.256 & 0.021       \\
TAP & 0.133    & 0.448           &    0.466        &  0.426           & 0.284\\
MultiSpan & 0      &  \textbf{0.938}          &  0.14          & 0.226  & 0.014          \\
\textbf{EMQAP-T} & 0.156                                                 & 0.577              & 0.682  & 0.588  & 0.34 \\  
\textbf{EMQAP-S} & \textbf{0.311} & 0.801      & \textbf{0.541}      & \textbf{0.604}    & \textbf{0.354}  
\end{tabular}%
}
\caption{Comparison of state-of-the-art models with EMQAP. (EMQAP-S and EMQAP-T are the Sentence-Wise and Token-Wise Classification variants, respectively)}
\label{tab:paper_baselines}
\end{table}

\begin{table}[H]
\tiny
\centering
\begin{tabular}{|c|l|l|}
\hline
\textbf{Question} &
  \begin{tabular}[c]{@{}l@{}}How can I turn on and turn off fast wireless charging?\end{tabular} &
  \begin{tabular}[c]{@{}l@{}}Where can I find an option to setup separate app sound?\end{tabular} \\ \hline
\textbf{\begin{tabular}[c]{@{}c@{}}Ground\\ Truth\\ Answer\end{tabular}} &
  \begin{tabular}[c]{@{}l@{}}From Settings, tap Device care > Battery \\ for options. Fast wireless charging -\\ Enable or disable fast wireless \\ charging when using a supported charger.\end{tabular} &
  \begin{tabular}[c]{@{}l@{}}You can play media sound on a speaker or headphones separate from \\ the rest of the sounds on your device. Connect to a Bluetooth device \\ to make this option available in the Audio device menu. From Settings \\ tap Sounds and vibration > Separate app sound. Tap Turn on now to \\ enable Separate app sound and then set the following options - App > \\ Choose an app to play its sound on a separate audio device. Audio \\ device - Choose the audio device that you want the app's sound \\ to be played on\end{tabular}
  \\ \hline
\textbf{EMQAP} &
  \begin{tabular}[c]{@{}l@{}}From Settings tap Device care > Battery \\ for options. Battery PowerShare - Enable wireless \\ charging of supported devices with your device's \\ battery. Fast cable charging - Enable or disable \\ fast cable charging when connected to a supported \\ charger \end{tabular} &
  \begin{tabular}[c]{@{}l@{}}You can play media sound on a speaker or headphones separate from \\ the rest of the sounds on your device. Connect to a Bluetooth device \\ to make this option available in the Audio device menu. From Settings \\ tap Sounds and vibration > Separate app sound. Tap Turn on now to \\ enable Separate app sound and then set the following options - App > \\ Choose an app to play its sound on a separate audio device. Audio \\ device - Choose the audio device that you want the app's sound \\ to be played on\end{tabular} 
  \\ \hline
\textbf{\begin{tabular}[c]{@{}c@{}}DPR\end{tabular}} &
  \begin{tabular}[c]{@{}l@{}}depending on device condition\\ or surrounding environment\end{tabular} &
  \begin{tabular}[c]{@{}l@{}}Settings\end{tabular} \\ \hline
\textbf{\begin{tabular}[c]{@{}c@{}}MultiSpan\end{tabular}} &
  \begin{tabular}[c]{@{}l@{}}Enable \\\end{tabular} &
  \begin{tabular}[c]{@{}l@{}}Audio device menu\end{tabular} \\ \hline
\textbf{\begin{tabular}[c]{@{}c@{}}TAP\end{tabular}} &
  \begin{tabular}[c]{@{}l@{}}Select a power mode to extend battery life. App power \\management : Configure battery usage for apps that are \\used infrequently. Wireless PowerShare : Enable wireless \\charging of supported devices with your devices battery. \\Fast cable charging : Enable or disable fast cable charging\\ when connected to a supported charger. Fast wireless\\ charging : Enable or disable fast wireless \\charging when using a supported charger.\end{tabular} &
  \begin{tabular}[c]{@{}l@{}}make this option available in the Audio device\\ menu. From Settings, tap Sounds and vibration > Separate\\ app sound . Tap Turn on now to enable Separate app\\ sound, and then set the following options: App : \\Choose an app to play its sound on a separate\\ audio device. Audio device : Choose\\ the audio device that you want the apps sound to be played on.\end{tabular} \\ \hline
\multicolumn{1}{|l|}{\textbf{Remarks}} &
  \begin{tabular}[c]{@{}l@{}}For complex procedural questions, EMQAP and TAP \\give the answer closest to the ground truth.\end{tabular} &
  \begin{tabular}[c]{@{}l@{}}For `where' type questions, (asking the location of a particular \\ feature), EMQAP again performs very well as compared \\ to the other baselines.\end{tabular} 
  \\ \hline
\end{tabular}
\caption{Examples of question-answer pairs from the Samsung S10 QA Dataset and predictions by EMQAP (sentence-wise classification) and baselines with remarks, explaining the predictions.}
\label{table:examples_1}
\end{table}

\subsubsection{Evaluating Pretraining techniques}
\label{mtl-experiments}

The pretrained model can be trained with different  learning rates and decay. 
Here we consider 
    \textbf{(a). FT RB}: Fine-Tuning RoBERTa~\cite{roberta}
    \textbf{(b). SLR (Same Learning Rate)}: pre-train RoBERTa on E-Manuals with Learning Rate of $5\times10^{-5}$ across all layers
    \textbf{(c). LRD (Learning Rate Decay)}: pre-train RoBERTa on E-Manuals with Learning Rate decaying linearly across layers by a factor of $2.6$, the maximum learning rate being $5\times10^{-4}$.
    \textbf{(d). EWC}: pre-train RoBERTa on E-Manuals with Elastic Weight Consolidation (EWC)
    \textbf{(e). EWC+LRD}: Combination of \textbf{EWC} and \textbf{LRD}. The strategies $c,d,$ and $e$ have been discussed in detail in Section~\ref{pretrain-strategies}. 
    Note as mentioned in Section~\ref{pretrain-strategies} EMQAP uses  \textbf{EWC+LRD}.

The efficacy of each of the  pre-trained model can be evaluated from the performance in QA system. To solely concentrate on the pre-training performance, we consider a sequential model SQP (instead of MTL) where an SR system is followed by an AR system, and each system is trained separately. Both the SR and the AR architectures are the same as that of the SR and AR branches of the MTL framework described in Section \ref{novel_mtl}.


\begin{table*}[!ht]
\centering
\small
\resizebox{\textwidth}{!}{%
\begin{tabular}{l|ccccc|ccccc}
\hline
\multicolumn{1}{l}{} & \multicolumn{5}{c}{\textbf{Sentence-Wise Classification}} & \multicolumn{5}{c}{\textbf{Token-Wise Classification}}                                                                                                                                                                                                                                                    \\ \hline
\multicolumn{1}{c|}{\textbf{MODEL}}                                                                                                      & \textbf{\begin{tabular}[c]{@{}c@{}}EM\end{tabular}} & \textbf{P} & \textbf{R} & \textbf{F1}   & \textbf{S+WMS} & \textbf{\begin{tabular}[c]{@{}c@{}}EM\end{tabular}} & \textbf{P} & \textbf{R} & \textbf{F1} & \textbf{S+WMS} \\ \hline
\multicolumn{1}{l|}{\begin{tabular}[c]{@{}l@{}}SQP(FT RB)\end{tabular}}                                             & 0.178                                                          & 0.696              & 0.457           & 0.506                    & 0.273                                                    &0.133*& \textbf{0.59}      & 0.602           & 0.566                    & 0.335   \\ \hline
 \multicolumn{1}{l|}{\begin{tabular}[c]{@{}l@{}}SQP(SLR)\end{tabular}}             & 0.156                                                          & 0.733              & 0.473           & 0.522                    & 0.246                  & 0.033                                                          &0.587*& 0.668           & 0.579          & 0.302       \\ \hline
 \multicolumn{1}{l|}{\begin{tabular}[c]{@{}l@{}}SQP(LRD)\end{tabular}} & 0.256                                                          & 0.783              & 0.507           & 0.57           & 0.321       & 0.089                                                          & 0.559              & 0.603           & 0.539          & 0.295     \\ \hline
 \multicolumn{1}{l|}{\begin{tabular}[c]{@{}l@{}}SQP(EWC)\end{tabular}} & 0.233                                                          & 0.763              & 0.511           & 0.552         & 0.285        & 0.1                                                            & 0.554              & 0.634           & 0.575          & 0.314    \\ \hline
 \multicolumn{1}{l|}{\begin{tabular}[c]{@{}l@{}}SQP(EWC+LRD)\end{tabular}}               &0.278*&0.791*&0.523*&0.592*&0.33*                 &0.133*& 0.574              &0.673*&0.583*&0.337* \\ \hline
   \multicolumn{1}{l|}{\begin{tabular}[c]{@{}l@{}}EMQAP\end{tabular}}               & \textbf{0.311}                                                 & \textbf{0.801}              & \textbf{0.541}  & \textbf{0.604}  & \textbf{0.354}                  & \textbf{0.156}                                                 & 0.577              & \textbf{0.682}  & \textbf{0.588}  & \textbf{0.34}\\ \hline
\end{tabular}
}
\caption{QA Evaluation on S10. "TF-IDF+T5" is applied by all the listed methods to select the top-10 relevant sections per question. EM stands for fraction of Exact Match. P(Precision), R(Recall) and F1 scores correspond to ROUGE-L~\cite{lin-2004-rouge}. Best result for each metric is in \textbf{bold}, while the second best is marked with $^*$} 
\label{results-1}
\end{table*}

\noindent {\bf Results:} The results are shown in Table~\ref{results-1}. Among the sentence-wise and the token-wise classification variants, the \textbf{SQP(EWC+LRD)} gives the best results considering exact match, ROUGE-L F1 and S+WMS scores, while the SQP(SLR) and the SQP(FT RB) variants perform the poorest among the lot, which is consistent with the results in~\citep{empiricalmodelswitch}. It only produces short answers, hence have a high precision but is poor on all other counts.
Also important to note that each EWC and LRD contribute to the improvement in performance as performance of SQP with either EWC or LRD is inferior than when combined. Thus the result provides justification of using \textbf{EWC+LRD} for EMQAP.

\noindent{\bf Results: MTL over sequential learning:}
EMQAP using the \textbf{EWC+LRD} pre-training technique performs better than the best variant in all these three metric values compared to the respective sentence/token-wise classification regime. Overall, EMQAP performs better than best variant significantly with a p-value of $0.047$. 
Also, the sentence-wise model gives a higher precision, while a token-wise model gives a higher recall. This could be attributed to the sentence-wise model, in general, giving a subset of the ground truth, while the token-wise model predicting more tokens than were in the ground truth. Another metric in which sentence-wise models perform better than Token-wise classification models is Exact Match, as the token-wise models tend to miss out on some tokens in each sentence of the predicted answer. 
We present examples of different question types and their predictions by the variants along with  ground truths in Table \ref{table:examples}. 

\begin{table}[H]
\tiny
\centering
\begin{tabular}{|c|l|l|}
\hline
\textbf{Question} &
  \begin{tabular}[c]{@{}l@{}}How can I turn on and turn off fast wireless charging?\end{tabular} &
  \begin{tabular}[c]{@{}l@{}}Where can I find an option to setup separate app sound?\end{tabular} 
  \\ \hline
\textbf{\begin{tabular}[c]{@{}c@{}}Ground\\ Truth\\ Answer\end{tabular}} &
  \begin{tabular}[c]{@{}l@{}}From Settings, tap Device care > Battery \\ for options. Fast wireless charging -\\ Enable or disable fast wireless \\ charging when using a supported charger.\end{tabular} &
  \begin{tabular}[c]{@{}l@{}}You can play media sound on a speaker or headphones separate from \\ the rest of the sounds on your device. Connect to a Bluetooth device \\ to make this option available in the Audio device menu. From Settings \\ tap Sounds and vibration > Separate app sound. Tap Turn on now to \\ enable Separate app sound and then set the following options - App > \\ Choose an app to play its sound on a separate audio device. Audio \\ device - Choose the audio device that you want the app's sound \\ to be played on\end{tabular}
  \\ \hline
\textbf{EMQAP} &
  \begin{tabular}[c]{@{}l@{}}From Settings tap Device care > Battery \\ for options. Battery PowerShare - Enable wireless \\ charging of supported devices with your device's \\ battery. Fast cable charging - Enable or disable \\ fast cable charging when connected to a supported \\ charger \end{tabular} &
  \begin{tabular}[c]{@{}l@{}}You can play media sound on a speaker or headphones separate from \\ the rest of the sounds on your device. Connect to a Bluetooth device \\ to make this option available in the Audio device menu. From Settings \\ tap Sounds and vibration > Separate app sound. Tap Turn on now to \\ enable Separate app sound and then set the following options - App > \\ Choose an app to play its sound on a separate audio device. Audio \\ device - Choose the audio device that you want the app's sound \\ to be played on\end{tabular} 
  \\ \hline
\textbf{\begin{tabular}[c]{@{}c@{}}SQP(EWC\\ +\\ LRD)\end{tabular}} &
  \begin{tabular}[c]{@{}l@{}}From Settings tap Device care > Battery for options.\end{tabular} &
  \begin{tabular}[c]{@{}l@{}}Connect to a Bluetooth device to make this option available in the \\ Audio device menu. From Settings tap Sounds and vibration > \\ Separate app sound. Tap Turn on now to enable Separate app sound \\ and then set the following options\end{tabular} 
  \\ \hline
\textbf{SQP(SLR)} &
  \begin{tabular}[c]{@{}l@{}}From Settings, tap Device care > Battery for options. \\ Battery usage - View power usage by app and service. \\ Power mode - Select a power life > App > power \\ management. Configure Power.\end{tabular} &
  From Settings tap and 
  \\ \hline
\multicolumn{1}{|l|}{\textbf{Remarks}} &
  \begin{tabular}[c]{@{}l@{}}For complex procedural questions, EMQAP \\give the answer closest to the ground truth.\end{tabular} &
  \begin{tabular}[c]{@{}l@{}}For `where' type questions, (asking the location of a particular \\ feature), EMQAP again performs very well as compared \\ to the other two variants.\end{tabular}
  \\ \hline
\end{tabular}
\caption{Examples of question-answer pairs from the Samsung S10 QA Dataset and predictions by EMQAP and two variants (sentence-wise classification in AR model), with remarks, explaining the predictions.}
\label{table:examples}
\end{table}

\textcolor{darkgreen2}{All in all, the proposed system addresses the need to collate information from disjointed portions of a single document through several specialized mechanisms: (1) Multi-Task Learning (MTL) Framework: EMQAP uses an MTL approach that simultaneously performs Section Retrieval (SR) and Answer Retrieval (AR). This allows the model to build a hierarchical understanding of the document at both a global (section) and local (sentence/token) level (2) Non-Contiguous Answer Extraction: Unlike traditional span-based models that look for a single continuous block of text, EMQAP is customized to predict non-contiguous sentences and spans. This is crucial for electronic manuals where a complete answer might involve several distinct steps or instructions separated by other text. (3) Capturing Long-Range Dependencies: We note that adjacent instructions in manuals are often unrelated but may share a "parental" instruction. By pre-training RoBERTa on a massive domain-specific corpus (307,957 manuals), the model learns to capture these long-range dependencies and formal syntax better than general-purpose models.}

\textcolor{darkgreen2}{While the current framework is primarily evaluated on its ability to retrieve answers from a single representative E-manual (such as for a specific Mobile or Smart TV model), it utilizes a retrieval-based pipeline that could theoretically be extended to multiple documents - (1) Unsupervised IR Stage: The pipeline first uses TF-IDF augmented with T5-generated questions to narrow the search space from the entire manual (or collection of manuals) to the top K relevant sections (2) Supervised Refinement: The MTL framework then identifies the single most relevant section from that candidate list to extract the answer.}

\subsubsection{Evaluating Smart TV annotated on CQA Forums}
\label{eval_emqap_cqa}

\begin{table}[H]
\small
\centering
\begin{tabular}{|c|c|c|c|c|c}
\hline
\textbf{GT} & \textbf{EM} & \textbf{P} & \textbf{R} & \textbf{F1} & \multicolumn{1}{c|}{\textbf{S+WMS}} \\ \hline
AGT & 0.304 & 0.778 & 0.522 & 0.582 & \multicolumn{1}{c|}{0.332} \\ \hline
CGT & 0.049 & 0.362 & 0.297 & 0.306 & \multicolumn{1}{c|}{0.278} \\ \hline
\end{tabular}
\caption{QA Evaluation on questions from CQA against corresponding answers from E-Manual of Samsung Smart TV as well as CQA. AGT is short for ANN-GT and CGT is short for CQA-GT ("TF-IDF+T5" is applied before all of the listed methods to select the top-10 relevant sections per question)}
\label{results-2}
\end{table}


We use the CQ-AQ Paraphrase dataset described in Section~\ref{reallife}. 
The $1028$ pairs of answerable questions 
and corresponding annotated answers from the manual (ANN-GT) and answers from CQA Forums (CQA-GT) are used to evaluate EMQAP. 

\noindent{\textbf{Results :}} The results obtained are tabulated in Table~\ref{results-2}. It is found that the results obtained on ANN-GT of Smart TV is inferior to that obtained on tested on S10 in Table \ref{results-1}. This happens because EMQAP is specifically fine-tuned on S10. However, we find that the performance deteriorates only a bit, pointing to the versatility of the fine-tuning. 

It is found that the Exact Match and ROUGE-L F1-Scores are not as good for the ground truths of CQA-GT as compared to ANN-GT, which could be due to different kinds of n-grams present in CQA-GT and ANN-GT, as CQA-GT has a lot of personal opinions from users in addition to the actual solution to the problem being posed in the question, while, ANN-GT, being annotated from the E-Manual, is more impersonal and informative.  However, the Mover Similarity Metrics for ANN-GT and CQA-GT are comparable which suggests  that ANN-GT and CQA-GT are semantically similar. Hence, the  Forum data can also act as a good ground truth, which we use in the next experiment.

\subsubsection{Evaluation  on several devices} 
\label{general}
  EMQAP is evaluated on the set of $10$ annotated questions for each device,  the details of which are provided in Section~\ref{dataset_other_emanuals}. 
  The averaged S+WMS Scores for the $4$ categories (here, sentence-wise classification is used) are tabulated in Table~\ref{other_devices}.   The mobile phones and tablets give similar results, as they have similar functionalities as S10, whereas smartwatches do not fair as well, as their functionalities differ from that of S10. 
  SQP(EWC+LRD) performance is inferior reiterating the importance of MTL. 

\begin{table}[H]
\small
\centering
\begin{tabular}{|c|c|c|c|c|}
\hline
\begin{tabular}[c]{@{}c@{}}\textbf{Sentence}\\\textbf{Wise}\\\textbf{Classification}\end{tabular} &
  \begin{tabular}[c]{@{}c@{}}Samsung\\ Galaxy\\ Mobile\\ Phones\end{tabular} &
  \begin{tabular}[c]{@{}c@{}}Other\\ Samsung\\ Mobile\\ Phones\end{tabular} &
  \begin{tabular}[c]{@{}c@{}}Samsung\\ Tablets\end{tabular} &
  \begin{tabular}[c]{@{}c@{}}Samsung\\ Smart\\Watches\end{tabular} \\ \hline
MTL (EMQAP) & \textbf{0.282} & \textbf{0.275} & \textbf{0.265} & \textbf{0.213} \\ \hline
SQP(EWC+LRD)       &0.264&0.261&0.255&0.206\\ \hline
\end{tabular}
\caption{Average S+WMS scores on CQA Forum for $4$ categories across $40$ devices for EMQAP and variants, fine-tuned on S10 dataset. Best result for each category is in \textbf{bold}, while the second best is marked with $^*$}
\label{other_devices}
\end{table}

\subsection{Conclusion}
In this work, we worked on a far less studied problem of question answering from E-Manuals. 
In order to work the subject, a pre-condition was to create benchmark datasets which we painstakingly developed. We created a large corpus from E-manuals which was used in pre-training a RoBERTa architecture. This in turn  helped in developing 
a domain-specific natural language understanding; the fruits of which can be observed in the huge improvement in performance  over competing baselines.  
We believe that the E-manuals specific QA dataset is extensive and well-rounded and will help the community in various ways.  

%% file: Main_Matter/SecondWork.tex
\chapter{Self and Weakly-Supervised Domain-Specific Continual Pre-training for improving Procedural Comprehension}
\chaptermark{Domain-Specific Pre-training for improving Procedural Comprehension}
\label{chap:unsup-domain-adapt-med}

This chapter addresses the challenges of understanding procedural text—sequences of ordered instructions requiring both local step comprehension and global consistency of entity states and actions. To bridge the gap left by conventional token-level pre-training objectives, we introduce \clsm, a hybrid framework that leverages contrastive learning on domain metadata and masked step modeling within a hierarchical encoder. In parallel, we explore novel “order-as-supervision” objectives—permutation classification, skip-clip detection, and embedding regression—that explicitly train models to recognize and reconstruct step sequences. We pre-train on large recipe corpora and fine-tune across entity-tracking benchmarks and an action-alignment dataset. Our combined approach consistently outperforms MLM-based baselines and state-of-the-art language models, demonstrating improvement on action alignment and notable gains on entity tracking tasks. These results highlight the effectiveness of document-level contrastive signals and sequence-order supervision in capturing the nuanced reasoning required by procedural text.

\section{CLMSM: A Multi-Task Learning Framework for Pre-training on Procedural Text}
\input{Main_Matter/SecondCLMSM}



\section{Order-Based Pre-training Strategies for Procedural Text Understanding}
\input{Main_Matter/SecondOrderProc}


\section{Chapter Discussion}
Chapter~\ref{chap:unsup-domain-adapt-med} highlights the benefits of customized pre-training frameworks that leverage the unique characteristics of procedural texts. By comparing the proposed \clsm\ framework, which combines Contrastive Learning and Masked Step Modeling, with order-based pre-training methods such as Permutation Classification, Skip-Clip, and Embedding Regression, we show that domain-specific metadata and sequential order information can be powerful supervision signals for procedural understanding. We find that \clsm\ improves entity tracking and action alignment across domain-specific and open-domain tasks, while order-based pre-training provides complementary improvements, particularly in capturing the sequential nature of procedural steps. 

Our analysis underscores the importance of leveraging both global procedural similarity and local step-wise order to improve downstream reasoning, setting the stage for future work on generalizing procedural representations across diverse domains and tasks. \textcolor{darkgreen2}{When considered jointly, works in Chapter 4 demonstrate that incremental task-specific improvements - whether architectural or data-driven - yield diminishing returns in the absence of deeper domain grounding. In particular, while both works achieve gains within the task, they rely on general-purpose pretrained representations and do not explicitly encode domain-specific structures or knowledge. This reinforces the central thesis argument that task-level optimization alone is insufficient for robust domain-specific language understanding, and that meaningful gains require in-domain pretraining to internalize domain semantics, reasoning patterns, and latent structure beyond what can be captured through isolated task formulations.}


%% file: Main_Matter/SecondCLMSM.tex
In this work, we propose \clsm, a domain-specific, continual pre-training framework, that learns from a large set of procedural recipes. \clsm\ uses a Multi-Task Learning Framework to optimize two objectives - a) Contrastive Learning using hard triplets to learn fine-grained differences across entities in the procedures, and b) a novel Mask-Step Modelling objective to learn step-wise context of a procedure. We test the performance of \clsm\ on the downstream tasks of tracking entities and aligning actions between two procedures on three datasets, one of which is an open-domain dataset not conforming with the pre-training dataset. We show that \clsm\ not only outperforms baselines on recipes (in-domain) but is also able to generalize to open-domain procedural NLP tasks.       

\subsection{Introduction}

Procedural text consists of a set of instructions that provide information in a step-by-step format to accomplish a task. Procedural text can be found in different domains such as recipes \cite{recipe1M_paper, bien-etal-2020-recipenlg, Chandu2019StoryboardingOR,bodhiswatta_paper, npn_paper}, E-Manuals \cite{nandy-etal-2021-question-answering}, scientific processes \cite{propara-paper}, etc. \abhic{Procedural reasoning requires understanding the interaction between participating entities and actions associated with such entities in procedures.} Recent works have made attempts at tracking entities \cite{propara-paper, xpad, TSLM} and aligning actions \cite{recipe_alignment} across the different steps of procedures to evaluate procedural reasoning. 
The performance of these tasks can possibly be enhanced 
by specialized pre-training on large procedural corpora, such that the pre-training objectives are aligned with the downstream tasks at hand. However, none of the prior art has studied the effects of pre-training to solve such procedural NLP tasks thoroughly.



Current self-supervised pre-training techniques such as Masked Language Modeling (MLM) \cite{roberta-paper, bertpaper}, Next Sentence Prediction (NSP) \cite{bertpaper}, text denoising \cite{t5, bart}, etc. have been shown to perform well on downstream NLP tasks such as Question Answering (QA), Named Entity Recognition (NER), Natural Language Inference (NLI), etc. \abhic{While such methods could capture local contexts proficiently \cite{contextanalysis, longrange}, these methods fail in capturing procedural, step-wise contexts required for tracking entities and aligning actions in procedural texts \cite{propara-paper, xpad} as the learning objectives do not consider the context of the entire procedure, and the interaction between entities and actions.}



To address these challenges, in this work, we propose \clsm\footnote{\textbf{C}ontrastive \textbf{L}earning cum \textbf{M}asked \textbf{S}tep \textbf{M}odeling}, which is a combination of {\em Contrastive Learning} (CL) using domain-specific metadata, and a self-supervised {\em Masked Step Modeling} (MSM) to perform domain-specific continual pre-training for procedural text. 
\abhic{We use CL with hard triplets \cite{specter, impr_specter} which enables learning fine-grained contexts associated with participating entities and actions, by pulling representations of highly similar procedures closer and pushing representations of slightly dis-similar procedures further away from each other.  Prior works on instructional video understanding such as \citep{videotaskformer} have also shown to benefit from the use of MSM in learning step-wise representations to capture global context of the entire video. Inspired from such works, we incorporate MSM for procedural text. MSM considers a step as a single entity and learns step-wise context, as it predicts tokens of randomly masked step(s), given the other steps of the procedure.}  
We pre-train our model in the recipe domain, as recipes provide step-wise instructions on how to make a dish, making them an ideal candidate for pre-training. 


We experiment with various downstream procedural reasoning tasks that require understanding of the changes in states of entities across steps of the procedure, triggered due to actions carried out in each step. 
The first task of tracking the movement of constituent entities through a procedure is carried out on the NPN-Cooking Dataset \cite{npn_paper} of the recipe domain, and ProPara Dataset \cite{propara-paper} of the open-domain (to evaluate the generalizability of domain-specific pre-training), while the second task is to align actions across different recipes of the ARA dataset \cite{recipe_alignment}.
We show that \clsm\ performs better than several baselines when evaluated on domain-specific as well as open-domain downstream tasks. Specifically, \clsm\ provides performance improvements of $1.28\%$, $2.56\%$, and $4.28\%$ on the NPN-Cooking, ProPara, and ARA action alignment datasets, respectively. Our extensive ablation study suggests that a) the proposed multi-task learning framework outperforms using any one of the two objectives or using these objectives sequentially, b) masking an entire step is much more effective than masking a random span, and c) the use of hard triplets during CL is much more effective than easy triplets.  


The remainder of the work is organized as follows: We begin by introducing the proposed pre-training framework in Section \ref{sec: pretraining}, followed by the experimental setup in Section \ref{downstream}, and a description of the datasets, fine-tuning, and evaluation frameworks used for the two downstream tasks, along with experiments, results and analysis in Sections \ref{task_1_track_ents} and \ref{task_2_align_actions}. 

Finally, we conclude with a summary of our findings in Section \ref{sec:connclusion}. The code and models used in this work are available on Github \footnote{\url{https://github.com/manavkapadnis/CLMSM_EMNLP_2023}}. 

\subsection{Pre-training}
\label{sec: pretraining}

\begin{figure*}[t]
    \centering

		 \includegraphics[width=\textwidth]{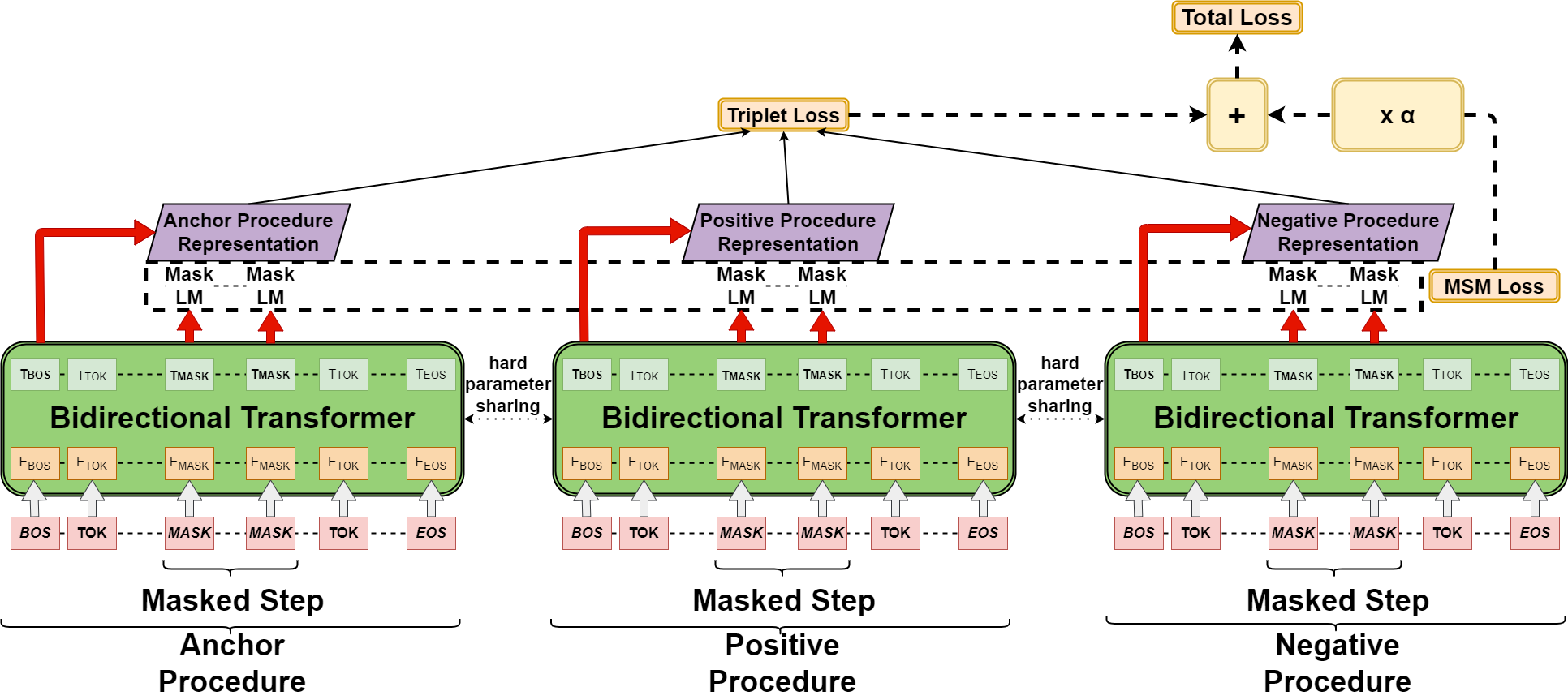} 

    \caption{\clsm\ pre-training framework: Step-Masking and Contrastive Learning objectives are used. MSM Loss obtained by masking step(s) in each recipe is linearly combined with Triplet Loss, and total loss is backpropagated. }
    \label{fig:clsm}
\end{figure*}

\clsm\ follows a Multi-Task Learning (MTL) framework, where CL and MSM are performed simultaneously on 3 input procedures per training sample (as shown in Figure \ref{fig:clsm}). In this section, we first describe the CL and MSM methods, followed by a detailed description of the \clsm\ framework, ending with the details of pre-training in the domain of recipes.

\subsubsection{Contrastive Learning using procedure similarity (CL)}

As shown in Figure \ref{fig:clsm}, we use a Triplet Network \cite{specter, impr_specter}, where three procedures serve as inputs for three bidirectional encoders (such as BERT \cite{bertpaper}, RoBERTa \cite{roberta-paper}), the first (Anchor) and the second (Positive) procedures being similar, and the first (Anchor) and the third (Negative) procedures being dissimilar (based on metadata). Note that we use hard triplets to learn fine-grained similarities and differences in entities and actions across procedures. The encoders have hard parameter sharing~\cite{hard_parameter_sharing}. The three encoded representations are used to formulate a triplet margin loss function, denoted by $\mathcal{L}_{t}$. Mathematically,
        \begin{equation}
            \text{ $\mathcal{L}_{t} = max\{d(P_1, P_2) - d(P_1, P_3) + 1, 0\}$}
        \end{equation}
        where $P_1, P_2, P_3$ refer to the representations of the three procedures, and $d(.,.)$ represents the L2 norm distance.

\subsubsection{Mask-Step Modeling (MSM)}

Here, we formulate a self-supervised multiple-masked token prediction task. Given a procedure (a procedure comprises multiple steps,  a step comprises one or more sentences), 
tokens of randomly selected \abhic{$M (\ge 1)$ step(s) are masked} and the task is to predict all such masked tokens.

In \clsm, each input procedure (with tokens of random step(s) masked) is passed through a Bidirectional Transformer. The MSM Loss function $\mathcal{L}_{MSM}$ is the sum of the MLM Loss \cite{bertpaper, roberta-paper} over all the masked tokens, for all the $N$ input procedures per training sample (here, $N=3$, as in Figure \ref{fig:clsm}). Mathematically,

\begin{equation}
            \mathcal{L}_{MSM} = \sum_{i=1}^{N}\sum_{j\in{\mathcal{S}_i}}\mathcal{L}_{MLM}(i, j),
\end{equation}

where $\mathcal{S}_i$ is the set of masked token indices in the $i^{th}$ input procedure, and $\mathcal{L}_{MLM}(i, j)$ is the MLM Loss for predicting the $j^{th}$ masked token, given the $i^{th}$ input procedure. 

\subsubsection{\clsm\ Framework}
\clsm\ framework is shown in Figure \ref{fig:clsm}. Here, MSM and CL are both carried out simultaneously in an MTL setting for $K$ epochs, and the Transformer obtained after pre-training is used for fine-tuning. Intuitively, \clsm\ learns the step-wise and fine-grained procedural contexts simultaneously via MSM and CL, respectively.

The loss $\mathcal{L}$ (referred to as ‘Total Loss’ in Figure \ref{fig:clsm}) backpropagated during pre-training is the sum of the triplet margin loss 
and scaled step masking loss. Mathematically,

\begin{equation}
    \mathcal{L} = \mathcal{L}_{t} + {\alpha} * \mathcal{L}_{MSM},
\label{eqn:total_loss}
\end{equation}
where $\alpha$ is a positive scaling constant for $\mathcal{L}_{MSM}$. 
\vspace{-1.5mm}
\subsubsection{Pre-training in the Recipe Domain}
\label{pretr_details}
The pre-training data contain over $2.8$ million recipes from $4$ different sources, described in detail as follows -

\begin{enumerate} 
\item \textbf{Recipe1M+ dataset} \cite{recipe1M_paper}: This dataset consists of 1 million textual cooking recipes extracted from popularly available cooking websites such as cookingpad.com\\, recipes.com, and foodnetwork.com amongst others. They include recipes of all the cuisines unlike \cite{chinese_recipes} which only contain recipes of Chinese cuisine. 

\item \textbf{RecipeNLG dataset} \cite{bien-etal-2020-recipenlg}: This dataset was further built on top of Recipe1M+ dataset. Deduplication of the dataset was carried out in order to remove similar samples using the cosine similarity score, which was calculated pairwise upon the TF-IDF representation of the recipe ingredients and instructions. In the end, the dataset added an additional 1.6 million recipes to our corpus.

\item \cite{bodhiswatta_paper}: They collect recipes along with their user reviews for a duration of the past 18 years and further filter them using a certain set of rules to create a dataset of about 180,000 recipes and 700,000 reviews which could be used as recipe metadata in future experimentation. 

\item \cite{Chandu2019StoryboardingOR} : This dataset was scraped from how-to blog websites such as instructables.com and snapguide.com, comprising step-wise instructions of various how-to activities like games, crafts, etc. This a relatively small dataset comprising of around 33K recipes.

\end{enumerate}

\begin{table}[H]
\centering
\resizebox{0.7\textwidth}{!}{
\begin{tabular}{|l|c|cc|}
\hline
{ \textbf{Dataset}} &
  { \textbf{Number of Recipes}} &
  \multicolumn{2}{c|}{\textbf{Number of words}} \\ \hline  &                    & \multicolumn{1}{c|}{\textbf{(only steps)}} & \textbf{(only ingredients)} \\ \hline
\textbf{Recipe1M+} & 1,029,720          & \multicolumn{1}{c|}{137,364,594}       & 54,523,219\\
\textbf{RecipeNLG}                        & 1,643,098          & \multicolumn{1}{c|}{147,281,977}           & 73,655,858 \\
\textbf{\cite{bodhiswatta_paper}}         & 179,217            & \multicolumn{1}{c|}{23,774,704}            & 3,834,978 \\
\textbf{\cite{Chandu2019StoryboardingOR}} & 33,720             & \multicolumn{1}{c|}{26,243,714}            & -  \\ \hline
\textbf{Total}                            & \textbf{2,885,755} & \multicolumn{1}{c|}{\textbf{334,664,989}}  & \textbf{132,014,055}  \\ \hline
\end{tabular}}
\caption{Statistics of Recipe Corpus}
\label{tab:corpus_statistics}
\end{table}

Table \ref{tab:corpus_statistics} shows the statistics of the pre-training corpus containing over $2.8$ million recipes.

\begin{figure}[H]
    \centering
    \includegraphics[width=\textwidth]{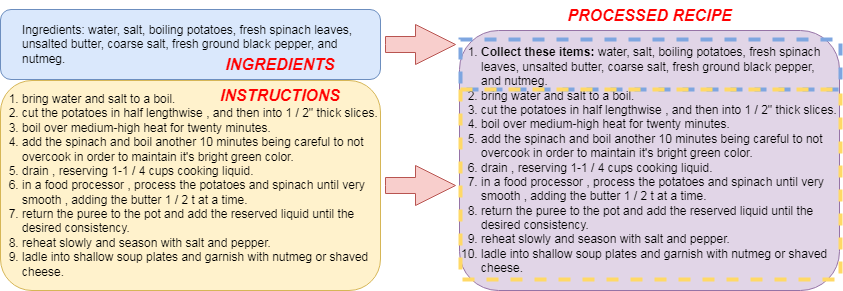}
    \caption{Modifying a recipe by adding ingredients as a step at the top of the original recipe}
    \label{fig:recipe_proc}
\end{figure}

We further filter the dataset to remove recipes that contain less than 4 steps, which results in $2,537,065$ recipes. 
Since a recipe contains a list of ingredients in addition to the steps (procedure) for making the dish, we modify the recipe by adding the list of ingredients as a step before the original steps of the recipe. We randomly choose from $20$ manually curated templates\footnote{a large number of templates is used to provide variety to this added step across recipes}  to convert the list of ingredients to a step (E.g. ``Collect these items: \{ingredients separated by commas\}", ``Buy these ingredients from the supermarket: \{ingredients separated by commas\}", etc.). An example of such a modification of a recipe is shown in Figure \ref{fig:recipe_proc}.

\begin{figure}[!thb]
    \centering
    \includegraphics[width=0.9\textwidth]{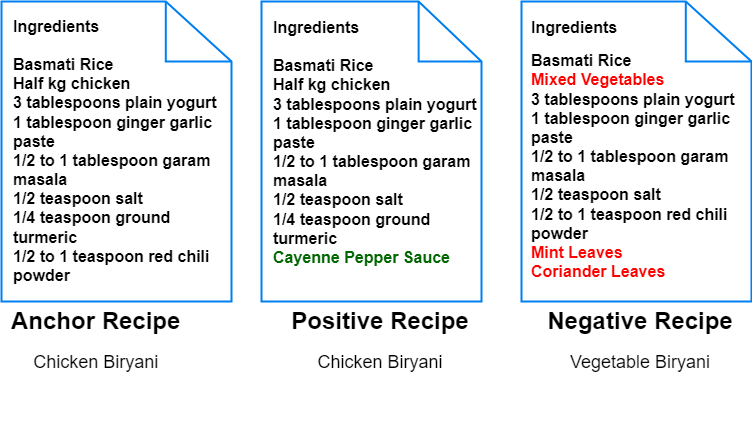}
    \caption{Ingredients of the anchor, positive, and negative recipes of a triplet. Ingredients in black are common in all recipes, those in {\color[HTML]{009901} green} and {\color[HTML]{FE0000} red} are non-common ingredients in positive and negative recipes respectively} 
    \label{fig:recipe_triplet_ents}
\end{figure}

To apply MSM, the number of  steps masked per recipe is taken randomly as $M = 1$ or $2$ in our experiments\footnote{\textcolor{darkgreen}{For $M=1, 2$, the percentage of masked tokens is $\approx12.4\%$ and $\approx21\%$ respectively, which is comparable to conventional MLM, which replaces $15\%$ of tokens in case of BERT and RoBERTa. Hence, we believe that it is a good choice}}. We propose the following heuristic as a sampling procedure of \abhic{hard triplets} for CL - Given a recipe as an anchor, a triplet is sampled by considering a different recipe of the same dish as a positive, and a recipe of a ``similar" dish as a negative. 
For a given recipe, a set of recipes of ``similar" dishes can be filtered in the following way - (1) We take the given recipe name\footnote{the term ``recipe name'' refers to the name of the dish}, and find the top 20 most similar recipe names in the corpus based on cosine similarity between pre-trained Sentence Transformer \cite{sbert} embeddings. (2) This is followed by filtering the recipe names that have common noun phrase root (for example, if banana \textbf{smoothie} is given, strawberry \textbf{smoothie} is similar)\footnote{used \texttt{chunk.root.text} (\url{https://spacy.io/usage/linguistic-features\#noun-chunks}) - MIT License}.
We provide an example of anchor, positive, and negative recipes in Figure \ref{fig:recipe_triplet_ents}.  We observe that (1) most of the ingredients are common, making the anchor and positive highly similar, and the anchor and negative marginally dissimilar, and (2) non-common ingredients with the negative sample are thus discriminative (e.g. Chicken and Mixed vegetables); CL loss helps \clsm\ to quickly learn those fine-grained features.  

\noindent \textbf{Pre-training Setup: }Prior to applying \clsm, the bi-directional transformer is pre-trained on the corpus of recipes via MLM, as in \citep{roberta-paper}. In \clsm, we use a batch size of 32 
along with AdamW optimizer \cite{adamw} with an initial learning rate of $5\times10^{-5}$, which linearly decays to $0$. \clsm\ is pre-trained using MSM and CL simultaneously on $2$ Tesla V100 GPUs for $K = 1$ epoch. 

\begin{table}[H]
\centering
\resizebox{0.64\textwidth}{!}{%
\begin{tabular}{c|cc}
\hline
 \begin{tabular}[c]{@{}c@{}}\clsm\\\textbf{ENCODER}\\\textbf{ARCHITECTURE}\end{tabular} &
  \begin{tabular}[c]{@{}c@{}}\textbf{NUMBER OF}\\\textbf{TRAINABLE}\\\textbf{PARAMETERS}\end{tabular} &
  \begin{tabular}[c]{@{}c@{}}\textbf{NUMBER OF}\\\textbf{GPU-HOURS}\end{tabular} \\ \hline
BERT-BASE-UNCASED   & 397,089,198          & $\approx$14                \\
RoBERTa-BASE & 488,126,475          & $\approx$16                    \\
RoBERTa-LARGE & 1,217,495,307         & $\approx$40          \\ \hline
\end{tabular}%
}
\caption{Number of trainable parameters in \clsm\ for different encoder architectures and the corresponding pre-training compute in terms of GPU-HOURS}
\label{tab:compute_params}
\end{table}

Table \ref{tab:compute_params} shows the number of trainable parameters in \clsm\ for $3$ different encoder architectures and the corresponding pre-training compute in terms of GPU-HOURS (number of GPUs used multiplied by the training time in hours).  

We scale down the MSM loss to bring both the MSM and CL losses in the same range, by setting the coefficient $\alpha$ in Equation \ref{eqn:total_loss} (for getting the total loss)  to $0.05$. 

\subsection{Experimental Setup}
\label{downstream}

\begin{figure}[H]
    \centering
    \includegraphics[width=\linewidth]{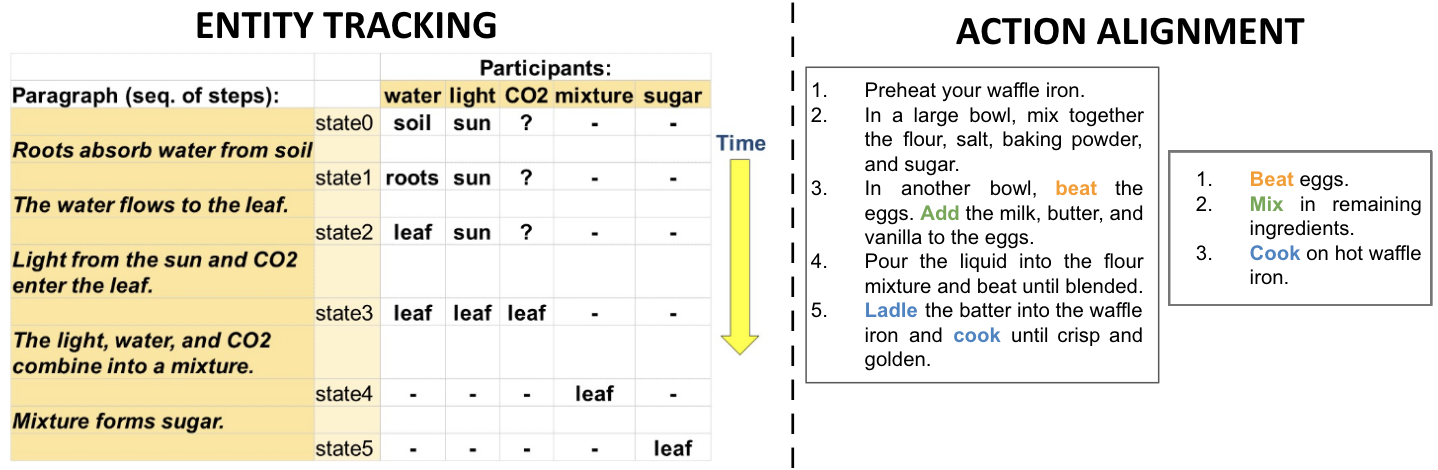}
    \caption{\textcolor{darkgreen2}{Examples for Entity Tracking and Recipe Action Alignment Tasks}}
    \label{fig:procedural-tasks}
\end{figure}

We evaluate \clsm\ on the tasks of {\bf entity tracking} and {\bf recipe action alignment}\footnote{Datasets are in the English Language} (\textcolor{darkgreen2}{examples for the tasks are displayed in Figure \ref{fig:procedural-tasks}}).

We assess the performance of \clsm\  vis-a-vis baselines and various variations of \clsm, and list inferences that can be drawn. Note that, from here onwards, the subscript in any model notation represents the encoder used (RB - RoBERTa-BASE, RL - RoBERTa-LARGE, BERT - BERT-BASE-UNCASED).

\subsubsection{\clsm\ Variations}

For all the tasks we consider the following variations of \clsm\ for comparison as baselines - (1) \clsmCLBold\ uses only the CL pre-training objective (2) \clsmMSMBold\ uses only the MSM pre-training objective (3) \clsmCascBold\ uses a cascaded framework (CAS.) instead of MTL, i.e, it performs CL followed by MSM, instead of optimizing both the objectives simultaneously. (4) \clsmRandBold\ uses a variation of MSM by masking random spans instead of step(s). This variation is used to establish the utility of step-masking as a supervision signal for procedural text. For a fair comparison, we mask the same percentage of tokens when masking random spans and when masking step(s). (5) \clsmEasyBold\ uses easy triplets instead of hard triplets to see if fine-grained differences between anchor and negative procedures are indeed helpful. For sampling easy triplets, the positive recipe name is similar to the anchor recipe name (definition of ``similar'' is mentioned in Section \ref{pretr_details}), and the negative recipe name is not similar to the anchor recipe name. 



\subsection{Experimental Details: Tracking Entities}
\label{task_1_track_ents}

For the task of entity tracking, we evaluate on (1) NPN-Cooking Dataset in the recipe domain to see how helpful domain-specific training is for {\bf in-domain} tasks, and (2) Propara Dataset in the {\bf open-domain} to see how generalizable a domain-specific pre-trained model is.

\subsubsection{Problem Definition: Tracking Entity}
On execution of a step in a procedure, an {\bf entity} can have three predefined \textbf{locations}: non-existence, unknown-location, or known-location, where the ``known location" is expressed by a span of text describing where the entity is. At the beginning of the procedure, each entity is assigned a location. Besides the location, each entity is also assigned a {\bf status}. At the step where the entity
first appears, it gets a status of \textbf{created}. If the location changes, the status changes to \textbf{moved} and once the entity ceases to exist, then the status assigned is \textbf{destroyed}. 
An entity that has not been created till now or has been destroyed has no status.

We elaborate on it using an example. The procedural text of photosynthesis is described in Table \ref{tab:propara_example} which contains a list of steps. Each row in the table represents a step in the procedure, with the first column containing the sentences that describe each step, and the remaining columns containing information about entities involved in the process and their locations after each step. The location of the entities ``Before the process starts" is their initial location and is not affected by the process. Considering the entity ``water", it is in the soil before the procedure begins, and \textbf{moves} to the root after execution of the first step, stays in the leaf after the second and third steps. The fourth step converts the water, light, and CO2 into a mixture, and thus, water ceases to exist thereafter. Thus, ``water" is \textbf{destroyed} and ``mixture" is \textbf{created} in the fourth step.

Formally, given a procedure $P$ consisting of a list of $n$ steps $P = \{p_1, ..., p_n\}$, 
the entity tracking task identifies the location $L$ and the status $S$ of entity $e$ at step $p_i$ $\forall(i)$. 
Mathematically,
%
    $(S, L) = F(e, p_i).$

\begin{table}[t]
\centering
\resizebox{\columnwidth}{!}
{ 
\begin{tabular}{|p{0.375\columnwidth}|p{0.125\columnwidth}|p{0.125\columnwidth}|p{0.125\columnwidth}|p{0.125\columnwidth}|p{0.125\columnwidth}|}
\hline
 &
  \multicolumn{5}{c|}{Entities} \\ \hline
Procedure &
  \multicolumn{1}{c|}{Water} &
  \multicolumn{1}{c|}{Light} &
  \multicolumn{1}{c|}{CO2} &
  \multicolumn{1}{c|}{Mixture} &
  \multicolumn{1}{c|}{Sugar} \\ \hline
(Before the process starts) &
  \multicolumn{1}{c|}{Soil (K)} &
  \multicolumn{1}{c|}{Sun (K)} &
  \multicolumn{1}{c|}{$\emptyset$ (U)} &
  \multicolumn{1}{c|}{$\emptyset$ (N)} &
  \multicolumn{1}{c|}{$\emptyset$ (N)}\\ \hline
Roots absorb water from soil &
  \multicolumn{1}{c|}{Root (K)} &
  \multicolumn{1}{c|}{Sun (K)} &
  \multicolumn{1}{c|}{$\emptyset$ (U)} &
  \multicolumn{1}{c|}{$\emptyset$ (N)} &
  \multicolumn{1}{c|}{$\emptyset$ (N)}\\ \hline
The water flows to the leaf &
  \multicolumn{1}{c|}{Leaf (K)} &
  \multicolumn{1}{c|}{Sun (K)} &
  \multicolumn{1}{c|}{$\emptyset$ (U)} &
  \multicolumn{1}{c|}{$\emptyset$ (N)} &
  \multicolumn{1}{c|}{$\emptyset$ (N)}\\ \hline Light from the sun and CO2 enter the leaf &
  \multicolumn{1}{c|}{Leaf (K)} &
  \multicolumn{1}{c|}{Leaf (K)} &
  \multicolumn{1}{c|}{Leaf (K)} &
  \multicolumn{1}{c|}{$\emptyset$ (N)} &
  \multicolumn{1}{c|}{$\emptyset$ (N)}\\ \hline
Water, light, and CO2 combine into a mixture &
  \multicolumn{1}{c|}{$\emptyset$ (N)} &
  \multicolumn{1}{c|}{$\emptyset$ (N)} &
  \multicolumn{1}{c|}{$\emptyset$ (N)} &
  \multicolumn{1}{c|}{Leaf (K)} &
  \multicolumn{1}{c|}{$\emptyset$ (N)}\\ \hline
Mixture forms sugar &
  \multicolumn{1}{c|}{$\emptyset$ (N)} &
  \multicolumn{1}{c|}{$\emptyset$ (N)} &
  \multicolumn{1}{c|}{$\emptyset$ (N)} &
  \multicolumn{1}{c|}{$\emptyset$ (N)} &
  \multicolumn{1}{c|}{Leaf (K)}\\ \hline
\end{tabular}%
}
\caption{An annotated sample from the ProPara dataset. "$\emptyset$" means the location of the entity is undefined. The location of the entity in each step is represented within brackets (`K' - known-location, `U' - unknown-location, `N' - non-existence) }
\label{tab:propara_example}
\end{table}

\subsubsection{Fine-tuning}
\label{entity_tracking_FT}

The transformer model provides a step-dependent entity representation which is used to output the status and location of the entity.
The status is derived using a 
linear classification module. 
To predict the location of an entity 
the approach of Span-Based Question Answering is followed, whereby a location span is output. 
Sum of Cross-entropy losses pertaining to the location and status prediction is used to fine-tune the model.

The fine-tuning is carried out in two stages as recommended by \citep{TSLM} - 
Fine-tuning is first done on the SQuAD 2.0 Dataset - The SQuAD 2.0 dataset \cite{squadv2} is a span-based open-domain reading comprehension dataset that consists of $130,319$ training, $11,873$ dev, and $8,862$ test QA pairs. The hyperparameters used in this process are the same as those mentioned in \citep{squadv2}. 
 
 Then, it is fine-tuned on one of the two target datasets. The hyper-parameters used for fine-tuning are described as follows -

 \noindent \textbf{Hyperparameters for NPN-Cooking Dataset: }The hyperparameters used for fine-tuning are the same as that used in the default implementation of \cite{TSLM} - SGD optimizer \cite{SGD} with $1\times10^{-6}$ as the learning rate and a scheduler with a coefficient of $0.5$ to update the parameters every $10$ steps. 

\noindent \textbf{Hyperparameters for ProPara Dataset: }The hyperparameters used for fine-tuning are same as that used in the default implementation of \cite{TSLM}, - SGD optimizer \cite{SGD} with $3\times10^{-4}$ as the learning rate and a scheduler with a coefficient of $0.5$ to update the parameters every $50$ steps. 

\subsubsection{Common Baselines}

The following baselines have been shown to work satisfactorily well for both in-domain and open-domain downstream tasks in prior works, and are hence common for both ProPara and NPN-Cooking Datasets - (a) \textbf{KG-MRC} \cite{KGMRC} uses a dynamic knowledge graph of entities and predicts locations by utilizing reading comprehension models and identifying spans of text (b) \textbf{DYNAPRO} \cite{dynapro} is an end-to-end neural model that predicts entity attributes and their state transitions. It uses pre-trained language models to obtain the representation of an entity at each step, identify entity attributes for current and previous steps, and develop an attribute-aware representation of the procedural context. It then uses entity-aware and attribute-aware representations to predict transitions at each step (c) $\mathbf{RECIPES_{RB}}$ is a model obtained after pre-training RoBERTa-BASE on the corpus of recipes using MLM,  fine-tuned as described in Section \ref{entity_tracking_FT}. 



\subsubsection{Entity Tracking on NPN-Cooking Dataset} 

The NPN-Cooking\footnote{\textbf{NPN} stands for \textbf{N}eural \textbf{P}rocess \textbf{N}etworks} dataset \cite{npn_paper} 
consists of $65,816$ training, $175$ development, and $700$ evaluation recipes\footnote{This dataset is a subset of the larger ``Now You're Cooking" dataset \cite{now_you_are_cooking_dataset}.}. The dataset consists of Human Annotations corresponding to changes in the status and location of the entities throughout the procedure. 

\noindent \textbf{Evaluation Metrics}

The model is evaluated on the accuracy of the predicted locations at steps where the location of the ingredients change. The status prediction component of the model is not employed in this evaluation (as in \citep{TSLM}). 



\noindent \textbf{Dataset-specific Baseline}

We use Neural Process Network Model (\textbf{NPN-Model}) \cite{npn_paper} as a baseline, which converts a sentence to a vector using a GRU-based sentence encoder. The vector representation is then used by an action selector and entity selector to choose the actions and entities in the step. A simulation module applies the chosen actions to the chosen entities by indexing the action and entity state embeddings. Finally, the state predictors make predictions about the new state of the entities if a state change has occurred.

\noindent \textbf{Results}
We compare  \clsm$_{RB}$ (pre-trained \clsm\ model with RoBERTa-BASE ($RB$) encoder) with the  Baselines and \clsm\ Variations. The results are shown in Table \ref{tab:npn-baselines}. 

\noindent \textbf{Comparison with Baselines: } We can infer that - (1) \clsm$_{RB}$ gives significantly better test accuracy ($p < 0.05$) than all baselines, performing $1.28\%$ better than the best baseline ($RECIPES_{RB}$). This suggests that the pre-training objectives are helpful. (2) $RECIPES_{RB}$ is the best baseline due to domain-specific pre-training (3) DYNAPRO uses an end-to-end neural architecture and a pre-trained language model to get entity representations and performs better than NPN-Model and KG-MRC, but performs worse than $RECIPES_{RB}$ due to lack of in-domain knowledge before fine-tuning. (4)  NPN-Model (which is a data-specific baseline) and KG-MRC give poor results due to the lack of an end-to-end neural architecture and prior knowledge through pre-trained models. 

\noindent \textbf{Comparison with \clsm\ Variations: }We can infer that - (1) \clsm$_{RB}$ performs better than \clsm$_{RB}(CAS.)$, \clsm$_{RB}(RS)$, and \clsm$_{RB}(EASY)$, suggesting that performing MTL on CL (using hard triplets) and MSM objectives is indeed helpful for downstream in-domain Enity Tracking (2) \clsm$_{RB}$ performs only slightly inferior compared to when using the objectives individually in \clsm$_{RB}(CL)$ and \clsm$_{RB}(MSM)$, with a minimal drop of $0.78\%$ and $1.12\%$ respectively. As pre-training and fine-tuning are performed in the same domain, 
the simple framework of using a single loss is sufficient. We shall see later that in case of ProPara, where pre-training and fine-tuning are carried out in different domains, combination of the two losses in \clsm\ is helpful in enhancing performance.

\textcolor{darkgreen2}{The gains from CLMSM are not incidental - they arise because its pre-training objectives are structurally aligned with the requirements of entity tracking. Standard objectives like MLM capture only local token-level co-occurrence, and thus fail to model how entities evolve across steps in a procedure. In contrast, the proposed framework introduces two complementary inductive biases.}

\textcolor{darkgreen2}{First, contrastive learning (CL) with domain-specific metadata forces the model to learn fine-grained entity distinctions by pulling together representations of procedurally similar instances and pushing apart subtly different ones. This effectively sharpens the model’s ability to differentiate entity states and roles, which is central to tracking entities across steps. Importantly, the use of hard triplets ensures that the model learns discriminative features at the level of entity-action interactions rather than superficial lexical similarity.}

\textcolor{darkgreen2}{Second, masked step modeling (MSM) shifts the learning signal from token-level prediction to step-level reasoning. By masking entire steps and predicting them from the remaining context, the model is explicitly trained to encode the global procedural structure and dependencies between steps. This is crucial because entity tracking fundamentally requires modeling how actions in one step causally affect entity states in subsequent steps - something standard MLM objectives are not designed to capture.}

\textcolor{darkgreen2}{Crucially, these two objectives are complementary: CL enforces entity-level discriminability, while MSM enforces temporal and structural coherence across steps. Their joint optimization leads to representations that simultaneously encode who the entities are and how they evolve over time, which directly matches the demands of entity tracking tasks. This alignment explains both the improved in-domain performance and the observed generalization to out-of-domain procedural datasets.}

\begin{table}[!htb]
\centering
\resizebox{0.4\textwidth}{!}{
\begin{tabular}{l|c}
\hline
 & \multicolumn{1}{c}{\textbf{\begin{tabular}[c]{@{}c@{}}TEST\\ ACCURACY\end{tabular}}} \\ \hline
NPN-Model    & 51.3           \\
KG-MRC       & 51.6           \\
DYNAPRO      & 62.9           \\
$\text{RECIPES}_\text{RB}$ & 63.8          \\
\hline
\clsm$_{RB}(CL)$   & 65.13        \\
\clsm$_{RB}(MSM)$ &       \textbf{65.35}   \\
\clsm$_{RB}(CAS.)$  & 63.99 \\
\clsm$_{RB}(RS)$  & 63.46 \\ 
\clsm$_{RB}(EASY)$  & 63.68 \\ \hline
\clsm$_{RB}$  & 64.62 \\ \hline
\end{tabular}%
}
\caption{Results when fine-tuned on the NPN-Cooking Dataset - Baselines and \clsm\ Variations vs. \clsm} 
\label{tab:npn-baselines}
\end{table}

\subsubsection{Entity Tracking on ProPara Dataset} 

The ProPara Dataset \cite{propara-paper} 
consists of  $488$ human-authored procedures (split 80/10/10 into train/dev/test) with $81k$ annotations regarding the changing states (existence and location) of entities in those paragraphs, with the goal of predicting such changes.
We focus on evaluating the \textbf{entity state tracking} task in this work.


\noindent \textbf{Evaluation Metrics}
The model is evaluated three-ways corresponding to 
a given entity \emph{e}. They are: \textbf{Category 1}: which of the three transitions - created, destroyed, or moved undergone by an entity~\emph{e} over the lifetime of a procedure; \textbf{Category 2}: the steps at which \emph{e} is created, destroyed, and/or moved;  and \textbf{Category 3}: the location (span of text) which indicates  \emph{e}'s creation, destruction or movement. We also report the average of the 3 evaluation metric scores. 

\noindent \textbf{Dataset-specific Baselines}

We use the following dataset-specific baselines - (a) \textbf{ProComp} \cite{rule-based-procomp} uses rules to map the effects of each sentence on the world state (b) \textbf{feature-based} \cite{propara-paper} method uses a classifier to predict the status change type and a CRF model to predict the locations (c) \textbf{ProLocal} \cite{propara-paper} makes local predictions about state changes and locations based on each sentence and then globally propagates these changes using a persistence rule (d) \textbf{ProGlobal} \cite{propara-paper} uses bilinear attention over the entire procedure and distance values to make predictions about state changes and locations, taking into account the previous steps and current representation of the entity. 
(e) \textbf{EntNet} \cite{entnet}  consists of a fixed number of memory cells, each with its own gated recurrent network processor that can update the cell's value based on input. Memory cells are intended to represent entities and have a gating mechanism that only modifies cells related to the entities.  
(f) \textbf{QRN} \cite{QRN} is a single recurrent unit that simplifies the recurrent update process while maintaining the ability to model sequential data. It treats steps in a procedure as a sequence of state-changing triggers and transforms the original query into a more informed query as it processes each trigger. 
(g) \textbf{NCET} \cite{ncet} uses entity mentions and verb information to predict entity states and track entity-location pairs using an LSTM. It updates entity representations based on each sentence and connects sentences with the LSTM. To ensure the consistency of its predictions, \textbf{NCET} uses a neural CRF layer over the changing entity representations (h) $\mathbf{RECIPES_{RL}}$ is similar to $\mathbf{RECIPES_{RB}}$, except that, RoBERTa-LARGE is used instead of RoBERTa-BASE. 

\noindent \textbf{Results}

We compare 
\clsm$_{RB}$ and
 \clsm$_{RL}$ (\clsm\  with an encoder having RoBERTa-LARGE architecture)\footnote{We use RoBERTa-LARGE based models here similar to \citep{TSLM}} with Baselines and \clsm\ Variations. The results are shown in Table \ref{tab:propara-baselines}. Additionally, we compare \clsm\ with much larger LLMs (Large Language Models).


\noindent \textbf{Comparison with Baselines: }We can infer that - (1) \clsm$_{RL}$ performs the best w.r.t Cat. 1, Cat. 2, and average Scores, even though  \clsm\ is pre-trained on domain-specific corpora (which is different from the domain of the  ProPara Dataset). \clsm$_{RL}$ gives a significant improvement ($p < 0.05$) of $2.56\%$ over the best baseline (DYNAPRO) in terms of average category score. (2) \clsm$_{RB}$ outperforms $5$ baselines on all $3$ metrics, and gives better Average Score than $8$ baselines. (3) NCET and DYNAPRO achieve high evaluation metrics, as NCET uses extra action/verb information, while DYNAPRO uses an open-domain pre-trained language model in its framework. This is the reason behind these models performing better than $RECIPES_{RB}$, which is pre-trained on recipes. DYNAPRO especially gives a high Cat. 3 Score due to an additional Bi-LSTM that smoothens predicted locations across steps, while adding additional fine-tuning overhead.
 (4) KG-MRC performs well, as it builds a dynamic Knowledge Graph of entities and states, which then becomes a structured input to the MRC, making it easier to figure out the entity's state. (5) EntNet and QRN perform poorly, as they both follow very simple recurrent update mechanisms, that are not complex enough to understand procedures effectively. (6) ProGlobal shows a considerable improvement in the Cat. 3 Score, as it attends across the entire procedure, thus having better global consistency. (7) ProLocal performs slightly better, but the improvement in the Cat. 3 Score (corresponding to the location of an entity) is negligible. This can be due to ProLocal making local predictions, thus having poor global consistency. (8) Rule-based and Feature-based baselines perform poorly, as they cannot generalize well to the unseen vocabulary in the test set.


\noindent \textbf{Comparison with \clsm\ Variations: } (1) \clsm$_{RB}$ gives the best Average Score, giving an improvement of $1.73\%$ compared to the best variant \clsm$_{RB}(CAS.)$, suggesting that MTL is essential in enhancing downstream task performance. (2) \clsm$_{RB}$ outperforms all the variants on average score, and  $2$ out of $5$ variations on all $3$ metrics. It falters on Cat.3 score. The impact of MSM seems to be high on determining Cat.3 score whereby \clsm\ with only MSM or MSM employed {\em after} CL performs better. (3) \clsm$_{RB}(RS)$ gives the best Cat. 3 Score among the \clsm\ Variations and \clsm$_{RB}$. This might be attributed to random span masking being helpful in extracting location spans.

\begin{table}[H]
\centering
\resizebox{0.7\columnwidth}{!}{%
\begin{tabular}{l|ccc|c}
\hline
 &
  \begin{tabular}[c]{@{}c@{}}\textbf{TEST}\\ \textbf{CAT. 1}\\ \textbf{SCORE}\end{tabular} &
  \begin{tabular}[c]{@{}c@{}}\textbf{TEST}\\ \textbf{CAT. 2}\\ \textbf{SCORE}\end{tabular} &
  \begin{tabular}[c]{@{}c@{}}\textbf{TEST}\\ \textbf{CAT. 3}\\ \textbf{SCORE}\end{tabular} &
  \begin{tabular}[c]{@{}c@{}}\textbf{AVERAGE}\\ \textbf{SCORE}\end{tabular} \\ \hline
Rule-based    & 57.14         & 20.33          & 2.4 & 26.62            \\
Feature-based & 58.64         & 20.82          & 9.66    & 29.71       \\
ProLocal      & 62.7          & 30.5           & 10.4    & 34.53       \\
ProGlobal     & 63            & 36.4           & 35.9    & 45.1       \\
EntNet        & 51.6          & 18.8           & 7.8     & 26.07       \\
QRN           & 52.4          & 15.5           & 10.9    & 26.27   \\
KG-MRC           & 62.9 & 40.0 & 38.2  & 47.03         \\
NCET & 73.7 & 47.1 & 41.0 & 53.93 \\
DYNAPRO & 72.4 & 49.3 & \textbf{44.5} & 55.4 \\
$\text{RECIPES}_{\text{RB}}$  & 71.33         & 34.11          & 30.86    & 45.43      \\ 
$\text{RECIPES}_{\text{RL}}$  & 74.58 &	47.53 &	38.37     & 53.49     \\
\hline

\clsm$_{RB}(CL)$   & 67.8          & 35.62          & 33.61  & 45.68        \\
\clsm$_{RB}(MSM)$ & 67.09         & 36.83          & 34.03 &  45.98         \\

\clsm$_{RB}(CAS.)$ &   67.94	& 36.85	& 35.94 & 46.91 \\
\clsm$_{RB}(RS)$ &   65.4	& 28.57	& 38.25 & 44.07 \\
\clsm$_{RB}(EASY)$ &   68.22	& 35.7	& 32.1 & 45.34 \\
\hline
\clsm$_{RB}$       & 69.92 & 39.35          & 33.89 & 47.72          \\


\clsm$_{RL}$       & \textbf{77.26}	& \textbf{54.86} &	38.34 & \textbf{56.82}    \\
\hline
\end{tabular}%
}
\caption{Results when fine-tuned on the ProPara Dataset - Baselines and \clsm\ Variations vs. \clsm}
\label{tab:propara-baselines}
\end{table}

Additionally, we analyze why \clsm\ pre-trained on recipes performs well on open-domain tasks based on attention weights. We observe the attention weights between the question and the steps of the open-domain as well as in-domain procedures for the transformer obtained after fine-tuning \clsm\ on the open-domain ProPara Dataset.

\begin{figure}[H]
	\centering
	\captionsetup{justification=centering}
	\subfloat[]{%
		\centering 
\includegraphics[width=0.35\textwidth]{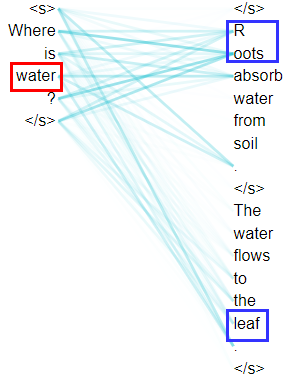} \label{propara1}}
\vrule
	\subfloat[]{%
		\centering 
\includegraphics[width=0.32\textwidth]{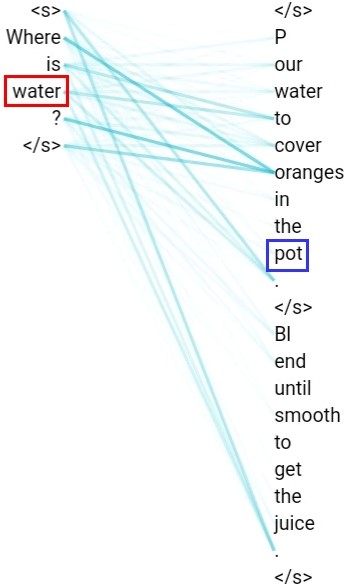} \label{npn1}}
\captionsetup{justification   = raggedright,
              singlelinecheck = false}
	\caption{Attention weights between question and procedure steps for Layer $19$, Attention Head $8$. Self-attention is represented as lines connecting tokens, and the line weights reflect attention scores}
	\label{fig:attn}
\end{figure}

Figure \ref{fig:attn} shows the attention weights. Figure \ref{propara1} shows the attention weights in layer $19$ of the transformer corresponding to tracking the location of the entity ``water" in the first two steps of photosynthesis, taken from the open-domain ProPara Dataset. Figure \ref{npn1} shows the attention weights for the same layer and attention head corresponding to tracking the location of the entity ``water" in the first two steps of the Orange Juice recipe, which is an in-domain procedure. 

From Figure \ref{fig:attn}, we can infer the following similarities between the open-domain and in-domain scenarios - When considering an inner transformer layer in between (here Layer 19), the question shows high attention towards a location or an entity closer to the beginning of the procedure. For instance, in the open-domain case, the question attends highly to the location ``Roots", while in the in-domain case, it attends highly to the entity ``oranges". 

Hence, this example shows that there is a similarity in the attention maps between the open-domain and in-domain cases, which leads to improved performance in both cases. This similarity might stem from the similarity in the structures of procedures across domains, which could be a potential direction of future work.

\noindent \textbf{Comparison with LLMs: } We compare with the following LLM baselines (in Table \ref{tab:propara-llms}) - (1) Open-source LLMs such as Falcon-7B (pre-trained LLM) and Falcon-7B-Instruct (instruction-fine-tuned Falcon-7B) \cite{falcon} (2) OpenAI's GPT-3.5 \cite{gpt35turbo} and  GPT-4 \cite{openai2023gpt4, eloundou2023gpts} models. The LLMs are used in a 1-shot and 3-shot In-Context Learning Setting  \cite{icl}.

\begin{table}[!thb]
\centering
\resizebox{0.8\columnwidth}{!}{%
\begin{tabular}{l|ccc|c}
\hline
 &
  \begin{tabular}[c]{@{}c@{}}\textbf{TEST}\\ \textbf{CAT. 1}\\ \textbf{SCORE}\end{tabular} &
  \begin{tabular}[c]{@{}c@{}}\textbf{TEST}\\ \textbf{CAT. 2}\\ \textbf{SCORE}\end{tabular} &
  \begin{tabular}[c]{@{}c@{}}\textbf{TEST}\\ \textbf{CAT. 3}\\ \textbf{SCORE}\end{tabular} &
  \begin{tabular}[c]{@{}c@{}}\textbf{AVERAGE}\\ \textbf{SCORE}\end{tabular} \\ \hline
Falcon-7B (1-shot) & 50.42 & 7.11 & 4.79 & 20.77\\
Falcon-7B (3-shot) & 50.85 & 7.73 & 5.3 & 21.29\\
Falcon-7B-Instruct (1-shot) & 50.42 & 5.42 & 0.38 & 18.74\\
Falcon-7B-Instruct (3-shot) & 48.44 & 3.15 & 1.94 & 17.84\\
GPT-3.5 (1-shot) & 53.25 & 24.66 & 11.37 & 29.76 \\
GPT-3.5 (3-shot) & 62.43 & 34.66 & 15.81 & 37.63 \\
GPT-4 (1-shot) & 57.2 & 31.08 & 17.03 &  35.10\\
GPT-4 (3-shot) & 73.87 & \textbf{57.7} & 26.78 & 52.78\\
\hline
\clsm$_{RB}$       & 69.92 & 39.35          & 33.89 & 47.72          \\


\clsm$_{RL}$       & \textbf{77.26}	& 54.86 &	\textbf{38.34} & \textbf{56.82}    \\
\hline
\end{tabular}%
}
\caption{Results on the ProPara Dataset - LLMs vs. \clsm}
\label{tab:propara-llms-clsm}
\end{table}

Table \ref{tab:propara-llms-clsm} shows that - (1) even though Falcon-7B and Falcon-7B-Instruct have almost 6x and 14x the number of parameters compared to \clsm$_{RB}$ and \clsm$_{RL}$ respectively, perform considerably worse in comparison (2) both \clsm$_{RB}$ and \clsm$_{RL}$ still outperform GPT-3.5 in both settings, and GPT-4 in 1-shot setting on all 4 metrics. (3) when it comes to GPT-4 in a 3-shot setting, \clsm$_{RL}$ still beats GPT-4 (3-shot) in Cat. 1, Cat. 3, and Average Scores, and is a close second in Cat 2 Score (4) \clsm\ is a highly capable model with a well-tailored pre-training scheme, even though its number of parameters and pre-training data is just a small fraction of that of GPT-3.5 and GPT-4.

\noindent \textbf{Performance Analysis: \clsm\ and $\mathbf{RECIPES_{RL}}$ }
\label{quant_analysis_ent_track}

We present a case study to elaborate the functioning of \clsm\ vis-a-vis the most efficient baseline $RECIPES_{RL}$. Also, we present detailed quantitative results elaborating the difference between the two closely competing models. 
\begin{table*}[!htb]
\centering
\resizebox{\textwidth}{!}{%
\begin{tabular}{l|cccc|cccc|cccc}
\hline
 &
  \multicolumn{4}{c|}{Ground Truth} &
  \multicolumn{4}{c|}{\clsm$_{RL}$} &
  \multicolumn{4}{c}{$RECIPES_{RL}$} \\ \hline
Procedure &
  seedling &
  \begin{tabular}[c]{@{}c@{}}root\\ system\end{tabular} &
  tree &
  \begin{tabular}[c]{@{}c@{}}material\\ for new\\ growth\end{tabular} &
  seedling &
  \begin{tabular}[c]{@{}c@{}}root\\ system\end{tabular} &
  tree &
  \begin{tabular}[c]{@{}c@{}}material\\ for new\\ growth\end{tabular} &
  seedling &
  \begin{tabular}[c]{@{}c@{}}root\\ system\end{tabular} &
  tree &
  \begin{tabular}[c]{@{}c@{}}material\\ for new\\ growth\end{tabular} \\ \hline
(Before the process starts) &
  ground &
  - &
  - &
  - &
  {\color[HTML]{FE0000} -} &
  {\color[HTML]{009901} -} &
  {\color[HTML]{009901} -} &
  {\color[HTML]{009901} -} &
  {\color[HTML]{FE0000} -} &
  {\color[HTML]{009901} -} &
  {\color[HTML]{009901} -} &
  {\color[HTML]{009901} -} \\
1. A seedling is grown in the ground. &
  ground &
  - &
  - &
  - &
  {\color[HTML]{009901} ground} &
  {\color[HTML]{009901} -} &
  {\color[HTML]{009901} -} &
  {\color[HTML]{009901} -} &
  {\color[HTML]{009901} ground} &
  {\color[HTML]{009901} -} &
  {\color[HTML]{009901} -} &
  {\color[HTML]{009901} -} \\
\begin{tabular}[c]{@{}l@{}}2. The seedling grows bigger, and forms\\  its root system.\end{tabular} &
  ground &
  ground &
  - &
  - &
  {\color[HTML]{009901} ground} &
  {\color[HTML]{009901} ground} &
  {\color[HTML]{009901} -} &
  {\color[HTML]{009901} -} &
  {\color[HTML]{FE0000} -} &
  {\color[HTML]{FE0000} seed} &
  {\color[HTML]{009901} -} &
  {\color[HTML]{009901} -} \\
\begin{tabular}[c]{@{}l@{}}3. The roots start to gain more nourishment \\ as the tree grows.\end{tabular} &
  ground &
  ground &
  ground &
  - &
  {\color[HTML]{009901} ground} &
  {\color[HTML]{009901} ground} &
  {\color[HTML]{009901} ground} &
  {\color[HTML]{009901} -} &
  {\color[HTML]{FE0000} -} &
  {\color[HTML]{FE0000} tree} &
  {\color[HTML]{009901} ground} &
  {\color[HTML]{009901} -} \\
\begin{tabular}[c]{@{}l@{}}4. The tree starts to attract animals and plants\\  that will grant it more nourishment.\end{tabular} &
  ground &
  ground &
  ground &
  - &
  {\color[HTML]{009901} ground} &
  {\color[HTML]{009901} ground} &
  {\color[HTML]{009901} ground} &
  {\color[HTML]{009901} -} &
  {\color[HTML]{FE0000} -} &
  {\color[HTML]{009901} ground} &
  {\color[HTML]{009901} ground} &
  {\color[HTML]{009901} -} \\
5. The tree matures. &
  ground &
  ground &
  ground &
  - &
  {\color[HTML]{FE0000} -} &
  {\color[HTML]{009901} ground} &
  {\color[HTML]{009901} ground} &
  {\color[HTML]{009901} -} &
  {\color[HTML]{FE0000} -} &
  {\color[HTML]{009901} ground} &
  {\color[HTML]{009901} ground} &
  {\color[HTML]{009901} -} \\
\begin{tabular}[c]{@{}l@{}}6. After a number of years the tree will \\ grow old and die, becoming material \\ for new growth.\end{tabular} &
  ground &
  ground &
  - &
  ground &
  {\color[HTML]{FE0000} -} &
  {\color[HTML]{009901} ground} &
  {\color[HTML]{009901} -} &
  {\color[HTML]{FE0000} tree} &
  {\color[HTML]{FE0000} -} &
  {\color[HTML]{009901} ground} &
  {\color[HTML]{009901} -} &
  {\color[HTML]{FE0000} tree} \\ \hline
\end{tabular}%
}
\caption{Analysis of the ground truth and the predictions of \clsm\ vs. a well-performing baseline on a sample from the ProPara Dataset. \clsm\ is able to predict the ground truth location ``ground" in most steps, even though ``ground" is mentioned only once in the first step}
\label{tab:propara_preds-clsm}
\end{table*}

\noindent \textbf{Case Study. }
Table \ref{tab:propara_preds-clsm} shows the ground truth annotations and the predictions of \clsm$_{RL}$ and $RECIPES_{RL}$ on a procedure from the ProPara Dataset that describes the process of the growth of a tree. We can infer that - (1) $RECIPES_{RL}$ tends to predict a location span in the same step as the entity (while the actual location might be present in some other step), which suggests that $RECIPES_{RL}$ is not able to focus on long-range contexts across steps (2) \clsm\ is able to better understand long-range contexts. E.g. in the case of the entities ``seedling'' and ``root system'', \clsm\ correctly predicts the location corresponding to the ground truth ``ground" for most steps (unlike $RECIPES_{RL}$), even though ``ground" is mentioned only once in the first step of the procedure. This is because \clsm\ learns local as well as global procedural contexts during pre-training. Hence, \clsm\ performs better than $RECIPES_{RL}$ for tracking entities whose locations are implicit in nature, i.e., the location at the current step requires retention of knowledge from a step far in the past.



\noindent \textbf{Quantitative Comparison.} 
\label{quant_analysis_ent_track}
We perform a quantitative analysis of the type of predictions made by \clsm\ and the $RECIPES_{RL}$ baseline on the ProPara Test set. We found that (1) \clsm\ is able to correctly predict the statuses of ``non-existence" and ``known-location" of an entity $81.37\%$ and $70.1\%$ of the times respectively, which is better than $RECIPES_{RL}$, which does so $77.59\%$ and $67.68\%$ of the times. (2) When the location of the entity is known, \clsm\ predicts the span of the location with $49.04\%$ partial match and $37.62\%$ exact match, while $RECIPES_{RL}$ falls behind again, with $48.39\%$ partial match, and $36.17\%$ exact match. Thus, \clsm\ performs better than $RECIPES_{RL}$ in cases where the entity's location is known, as well as, when the entity does not exist.

\subsection{Experimental Details:  Aligning Actions}
\label{task_2_align_actions}
As mentioned in \citep{recipe_alignment}, action alignment implies each action in one recipe being independently assigned to an action in another similar recipe or left unassigned. Given two similar recipes $R_1$ (source recipe) and $R_2$ (target recipe), we need to decide for each step in $R_1$ the aligning step in the $R_2$,  by mapping the word token corresponding to an action in $R_1$ to one or more word tokens corresponding to the same action in $R2$. However, some actions in the source recipe may not be aligned with actions in the target recipe. 

An example of the task is explained as follows - Let $R_1$ and $R_2$ be recipes to make waffles. We observe the alignment of the step \emph{``\textbf{Ladle} the batter into the waffle iron and \textbf{cook} [...]''} in $R_1$ with the step \emph{``\textbf{Spoon} the batter into \textbf{preheated} waffle iron in batches and \textbf{cook} [..]''} in $R_2$ (Words in \textbf{bold} are the actions). 
The relationship between the specific actions of ``Ladle'' in $R_1$ and ``Spoon'' in $R_2$ as well as between both instances of ``cook'' may not be easy to capture when using a coarse-grained sentence alignment, which makes the task challenging. 

This is treated as an alignment problem where each action in the source recipe is independently aligned to an action in the target recipe or left unaligned. The task uses a two-block architecture with an encoder that generates an encoding vector for each action in the recipe and a scorer that predicts the alignment target for each action using one-versus-all classification. The encoder is an extended model that incorporates structural information about the recipe graph. The scorer uses a multi-layer perceptron to compute scores for the alignment of each source action to every target action, including a "None" target representing no alignment. 
The model is trained using a cross-entropy loss function with updates only on incorrect predictions to avoid overfitting.


\subsubsection{Aligned Recipe Actions (ARA) Dataset} The ARA dataset \cite{recipe_alignment} consists of same recipes written by different authors, thus the same recipe might have different number of steps.  
Thus the recipes in this dataset are lexically different, however semantically similar. 
The dataset is an extension of crowdsourced annotations for action alignments between recipes from a subset of \cite{lin-etal-2020-recipe} dataset. The dataset includes 110 recipes for 10 different dishes, with approximately 11 lexically distinct writeups for each dish. These recipes have been annotated with 1592 action pairs through crowdsourcing. $10$ fold cross-validation is performed, with recipes of $1$ dish acting as the test set each time.




\subsubsection{Results}

\begin{table}[H]
\centering
\resizebox{0.44\textwidth}{!}{%
\begin{tabular}{l|c}
\hline
 & \multicolumn{1}{c}{\textbf{\begin{tabular}[c]{@{}c@{}}TEST\\ ACCURACY\end{tabular}}} \\ \hline
$\text{RECIPES}_{\text{BERT}}$ & 64.22          \\ \hline
\clsm$_{BERT}(CL)$ & 55.96 \\
\clsm$_{BERT}(MSM)$ & 61.47 \\
\clsm$_{BERT}(CAS.)$ & 55.96 \\
\clsm$_{BERT}(RS)$ & 54.31 \\
\clsm$_{BERT}(EASY)$ & 57.06 \\

\hline
\clsm$_{BERT}$  & \textbf{66.97} \\ \hline
\end{tabular}
}
\caption{Results when fine-tuned on the ARA Dataset - Baselines vs. \clsm}
\label{tab:ara-baselines}
\end{table}

We compare \clsm$_{BERT}$ 
with the baseline $\mathbf{RECIPES_{BERT}}$ (BERT-BASE-UNCASED pre-trained on the pre-training corpus of recipes using MLM)  
and \clsm\ Variations. Note that we use models with BERT-BASE-UNCASED architecture similar to \citep{recipe_alignment}, which proposed the task. The evaluation (test accuracy) is based on the fraction of exact matches between the ground truth and the predicted action tokens on the test set. The results are shown in Table \ref{tab:ara-baselines}.

\noindent \textbf{Comparison with Baseline: }\clsm$_{BERT}$ performs significantly better ($p < 0.05$), showing an improvement of about $4.28\%$ over the baseline $\mathbf{RECIPES_{BERT}}$. This considerable improvement is obtained intuitively due to CL on hard triplets (capturing similarity between entities of the recipes helps in aligning actions across recipes) and MSM (predicting a masked step given other steps implicitly helps learn similarity of actions across different steps).

\noindent \textbf{Comparison with \clsm\ Variations: } We can infer that - (1) \clsm$_{BERT}$ outperforms all the variations, as using an MTL framework on the proposed pre-training objectives enhances downstream action alignment performance, and (2) \clsm$_{BERT}(MSM)$ performs the best among all the variations, as MSM helps capture step-wise procedural context, helping in action alignment.

\subsection{Conclusion}
\label{sec:connclusion}
In this work, we propose \clsm, a novel pre-training framework specialized for procedural data, that builds upon the dual power of Contrastive Learning and Masked Step Modeling. The CL framework (with hard triplets) helps understand the identities (entities and actions) which drive a process, and MSM helps to learn an atomic unit of a process.  \clsm\ achieves better results than the state-of-the-art models in various procedural tasks involving tracking entities in a procedure and aligning actions between procedures. More importantly, even though \clsm\ is pre-trained on recipes, it shows improvement on an open-domain procedural task on ProPara Dataset, thus showing its generalizability. We perform an extensive ablation study with various possible variants and show why the exact design of CL and MSM (within the pre-training framework) is befitting for the tasks at hand.  
We believe that our proposed solution can be extended to utilize pre-training data from multiple domains containing procedural text.

%% file: Main_Matter/SecondOrderProc.tex

In this work, we propose sequence-based pre-training methods to enhance procedural understanding in natural language processing. Procedural text, containing sequential instructions to accomplish a task, is difficult to understand due to the changing attributes of entities in the context. We focus on recipes, which are commonly represented as ordered instructions, and use this order as a supervision signal.
Our work is one of the first to compare several `order-as-supervision' transformer pre-training methods, including Permutation Classification, Embedding Regression, and Skip-Clip, and shows that these methods give improved results compared to the baselines and SoTA LLMs on two downstream Entity-Tracking datasets: NPN-Cooking dataset in recipe domain and ProPara dataset in open domain. Our proposed methods address the non-trivial Entity Tracking Task that requires prediction of entity states across procedure steps, which requires understanding the order of steps. These methods show an improvement over the best baseline by $1.6\%$ and $7$-$9\%$ on NPN-Cooking and ProPara Datasets respectively across metrics.\footnote{Code is available at \url{https://github.com/abhi1nandy2/Order_As_Supervision}}

\subsection{Introduction}
Procedural text comprises a series of sequential instructions aimed at guiding individuals through a task by presenting information in a step-by-step manner. A procedure describes a step-wise interaction between multiple participating entities and their attribute changes. For instance, "Photosynthesis" as a procedure consists of interaction between entities such as water, light, CO2, sugar, etc. Recently, there has been an increase in the number of studies in NLP that use procedural texts. Procedural text is common in natural language in recipes \cite{recipe1M_paper, bien-etal-2020-recipenlg, Chandu2019StoryboardingOR,bodhiswatta_paper, npn_paper}, how-to guides \cite{nandy-etal-2021-question-answering}, and scientific processes \cite{propara-paper}. In this study, we focus on recipes as they are commonly represented as ordered instructions. We utilize this order as a supervision signal to develop customized pre-training techniques to solve non-trivial tasks that require anticipating the implicit effects of actions on entities.

Understanding procedural text is difficult due to the changing attributes of entities in the context. Previous works such as \citep{slm} used Sentence-level Language Modeling (SLM) to learn contextualized sentence-level representation by training a hierarchical transformer to reconstruct the original order of a shuffled sequence, \citep{ien} proposed Interactive Entity Network (IEN) to model different types of entity interactions using a recurrent network with memory for state tracking, and \citep{Zhang_2021} combined external knowledge with a BERT model to improve entity tracking.  However, such works do not compare pre-training techniques which consider sequential order of the steps of the procedure. 


In this work, we try to solve the non-trivial Entity Tracking Task that requires prediction of entity states across procedure steps. Solving such a task requires understanding the \textit{sequential nature/order of the steps}. Explicitly learning the order within data has been shown to enhance performance of tasks such as Video Representation Learning, solving Jigsaw Puzzles to learn image representations \citep{jigsaw}, etc. Similarly, ALBERT \cite{albert} shows that sentence-order prediction between two sentences is a useful pre-training objective to improve performance on various downstream NLP tasks. Inspired by such works, our work is one of the first to introduce and compare several novel `order-as-supervision' pre-training methods such as Permutation Classification, Skip-Clip, and Embedding Regression to enhance procedural understanding. These pre-training methods give a significant improvement of $1.6\%$ and $7-9\%$ compared to baselines across metrics on two downstream Entity-Tracking datasets, namely, NPN-Cooking dataset \cite{npn_paper} in the recipe domain and ProPara dataset \cite{propara-paper} in the open domain. Our methods also outperform SoTA LLMs in terms of Average Accuracy on ProPara. 

\subsection{Pre-training Methods}
\label{sec:pretrain}

We propose three new pre-training methods that help in learning sequential context for procedural texts: {\sl Permutation Classification}, {\sl Embedding Regression}, and {\sl Skip-Clip}. For all the methods, a set of recipes with the same number of steps are sampled. Such a recipe of $N$ steps can be represented by \(x = (x_{1}, x_{2}, . . ., x_{N})\).

\begin{figure*}[t]
\centering
\includegraphics[width=0.9\textwidth]{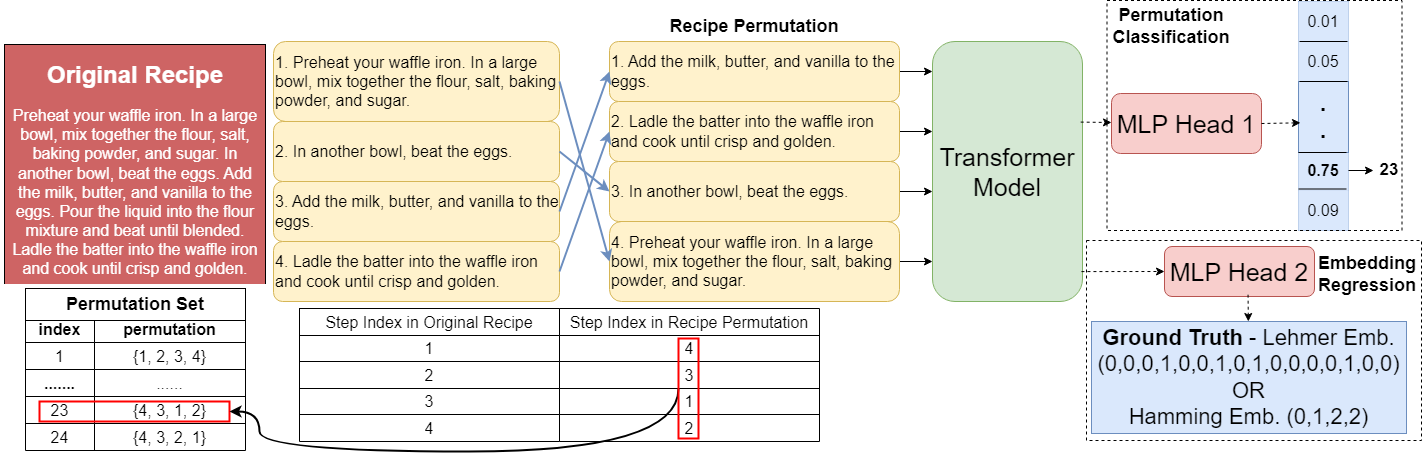}
\caption{Permutation Classification and Embedding Regression for a 4-step recipe. Recipe steps are reordered via a randomly chosen permutation from a predefined permutation set and then fed to the transformer model. The Permutation Classification Task is to predict the index of the chosen permutation which in this case is 23, and Embedding Regression Task is to predict the corresponding Lehmer/Hamming Embedding.}
\label{fig:permclassfn}
\end{figure*}

\subsubsection{Permutation Classification} 
In this method, the original recipe is shuffled by permuting its steps by some index permutation \(\psi_{i} = (\psi_{i1}, \psi_{i2}, . . ., \psi_{iN})\). The set of all possible permutations \(\psi^{*}\) contains \(N\)! elements. If, for example, \(N\) = 9 the total number of possible permutations equals 9! = 362,880. For practical reasons, as a pre-processing step, we reduce the set of all possible permutations by sampling a set \(\psi\) of maximally diverse permutations from \(\psi^{*}\). Following \citep{jigsaw},  we iteratively include the permutation with the maximum Hamming distance to the already chosen ones. For every recipe, we select a random permutation from this set and assign its index as a label. To solve the permutation classification task, we input the permuted sequence into a transformer and use the \(<s>\) (classification token) embedding to perform sequence multi-class classification. The number of output classes is equal to the size of the permutation set. Figure \ref{fig:permclassfn} shows the Permutation Classification Architecture.

\subsubsection{Embedding Regression} 
Following \citep{emb_reg}, we modify the permutation classification method defined above. Thus, instead of predicting the index, we convert the permutation into an embedding vector and perform a regression task on this embedding. We experiment with 2 different embedding constructions, considering \(\psi\) as a permutation of length $N$ - Hamming and Lehmer Embedding. Hamming Embedding ($h$) is a vector of size $N^2$ formed by concatenating one-hot vectors for each value of the permutation - $h_{N.i+j} = I\{\psi(i) = j\}$, where $I$ is the Identity Function. Lehmer Embedding ($l$) is a vector of size $N$, where the value at $i^{th}$ index is the number of indices less than $i$ with a greater permutation value - \(l_{i} = \#\{j: j<i, \psi(j)>\psi(i)\}_{1 \leq i \leq N}\). E.g. for the permutation (4,3,1,2) the Hamming Embedding is (0,0,0,1,0,0,1,0,1,0,0,0,0,1,0,0) and Lehmer Embedding is (0,1,2,2). We use Mean Squared Error (MSE) as the loss function. It can be theoretically shown that minimizing this loss on the selected embeddings is equivalent to optimizing a ranking metric like Kendall’s Tau \cite{kendalltau} or Hamming \cite{hamming} distance. Figure \ref{fig:permclassfn} shows the Embedding Regression Architecture.

\subsubsection{Skip-Clip} 
\begin{figure*}[t]
\centering
\includegraphics[width=0.9\textwidth]{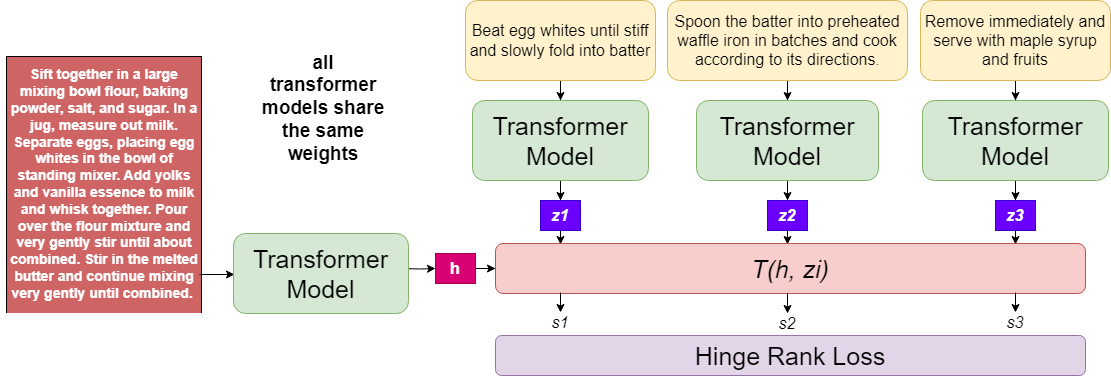}
\caption{Skip-Clip model with a 6-step context and 3 target steps. The task is to rank the target steps based on scores obtained from a scoring function and their order in the recipe using hinge rank loss.}
\label{fig:skipclip}
\end{figure*}

In this method inspired by \citep{skipclip}, given the first few steps as the context, other steps closer to the context have more similar representations to that of the context than the ones that are farther. 
Here, we sample the first \(K\) steps of a recipe with \(N\) steps, as the context \(c = (x_{1}, x_{2}, . . ., x_{K})\) and randomly sample \(M\) target steps \((x_{t_1}, x_{t_2}, . . ., x_{t_M})\), where \(t_i\) is the index in the original recipe for the $i^{th}$ target step, with \(M,K<N\) and \(t_1>K\). Using transformer model \(f\), we get latent representations of the context \(h = f(c)\) and each step in the target, \(z_{i} = f(x_{t_i})\). We also define a scoring function, \(\Gamma(h, z_i)\), e.g. cosine similarity, representing the relationship between the context and the target steps. The objective is hinge rank loss formulated as:
\(L = \sum_{i=1}^{M-1} \sum_{j=i+1}^{M} max(0, -\Gamma(h, z_i) + \Gamma(h, z_j) + \delta)\), where the constant \(\delta\) is the margin. Figure \ref{fig:skipclip} shows the Skip-Clip architecture. 

\subsection{Downstream tasks}
Entity Tracking consists of two sub-tasks - entity state and location tracking. Both tasks output the result for every entity at each step of the process. Entity state tracking task is a 4-way classification task that predicts if the entity is created, moved, unchanged, or destroyed at that step of the process. Entity Location tracking is formulated as a span-based question-answering problem that outputs the location of the entity at a particular step taking the entire text of the process as the input. We perform this task on  NPN-Cooking and ProPara datasets\footnote{Datasets are in the English Language}. NPN-Cooking dataset \cite{npn_paper} consists of 65,816 training, 175 development, and 700 evaluation recipes. ProPara Dataset \cite{propara-paper} consists of 488 human-authored procedures (split 80/10/10 into train/dev/test) with 81k annotations regarding changing states (existence and location) of entities in those paragraphs. The model is evaluated in 3 ways corresponding to a given entity $e$. \textbf{Category 1}: which of the three transitions - created, destroyed, or moved undergone by $e$ over the lifetime of a procedure; \textbf{Category 2}: steps at which $e$ is created, destroyed, and/or moved; and \textbf{Category 3}: the location (span of text) which indicates $e$’s creation, destruction or movement. Following \citep{TSLM}, Entity Tracking is formulated as a question-answering problem. Fine-tuning Hyperparameters are the same as in the default open-source implementation\footnote{\url{https://github.com/HLR/TSLM}}.
\subsection{Experiments and Results}
\subsubsection{Pre-training Setup}

\noindent\textbf{Parameter Initialization: }For fast convergence, we initialize the transformer in each pre-training method with RoBERTa-BASE \cite{roberta-paper}.

\noindent \textbf{Compute Details: }Number of trainable parameters for each pre-training method is 488,126,475. We use Tesla V100 GPUs for our experiments. Permutation Classification and Embedding Regression Methods take about 24 GPU-Hours, while Skip-Clip takes about 8 GPU-Hours (GPU-Hours is the number of GPUs used multiplied by the training time in hours).

\noindent\textbf{Dataset: }We use a dataset of 2.5 million+ recipes in total collected from various different sources on the internet such as Recipe1M+ dataset \cite{recipe1m+}, RecipeNLG dataset \cite{recipenlg}, datasets collected by \citep{bodhiswatta_paper} and \citep{Chandu2019StoryboardingOR}. For each recipe in the dataset, a sentence with the ingredients is also added as a step before the original recipe. The dataset is filtered to include recipes with more than 4 steps. The statistics of the dataset is shown in Table \ref{table:data_stats}.

\begin{table}[H]
\centering
\resizebox{0.74\textwidth}{!}{%
\begin{tabular}{|l|l|l|l|}
\hline
\textbf{Dataset}                & \textbf{No. of Recipes} & \textbf{\begin{tabular}[c]{@{}l@{}}No. of words\\ (only steps)\end{tabular}} & \textbf{\begin{tabular}[c]{@{}l@{}}No. of words\\ (only ingredients)\end{tabular}} \\ \hline
\textbf{Recipe1M+}              & 1,029,720               & 137,364,594                                                                  & 54,523,219                                                                         \\ \hline
\textbf{RecipeNLG}              & 1,643,098               & 147,281,977                                                                  & 73,655,858                                                                         \\ \hline
\textbf{Majumder et al. (2019)} & 179,217                 & 23,774,704                                                                   & 3,834,978                                                                          \\ \hline
\textbf{Chandu et al. (2019)}   & 33,720                  & 26,243,714                                                                   & -                                                                                  \\ \hline
\textbf{Total}                  & 2,885,755               & 334,664,989                                                                  & 132,014,055                                                                        \\ \hline
\end{tabular}
}
\caption{Statistics of Pre-training Data}
\label{table:data_stats}
\end{table}

Permutation Classification and Embedding Regression require all recipes to have the same number of steps per recipe. Hence, we use a subset of recipes that have a certain, fixed number of steps. 
\noindent \textbf{Hyperparameters:} We pre-trained for 1 epoch using AdamW optimizer with batch size of 32, learning rate of 5e-5, weight decay of 0.01, and 500 warmup steps.

\begin{table}[!htb]
\centering
\resizebox{0.5\textwidth}{!}{%
\begin{tabular}{|l|r|r|}
\hline
\textbf{Model}                        & \multicolumn{1}{l|}{\textbf{Dev Acc}} & \multicolumn{1}{l|}{\textbf{Test Acc}} \\ \hline
NPN-Model  & -  & 51.3           \\
KG-MRC     & -  & 51.6           \\
DYNAPRO    & -  & 62.9           \\
RoBERTa-BASE                         & \underline{65.07}                                 & 64.28                                  \\ \hline
$Permutation$ $Classfn.$                 & \textbf{65.48}                                 & 64.75                                  \\ \hline

$Emb_{Hamming}$ & 65.03                                 & \underline{64.92}                                  \\ 
$Emb_{Lehmer}$              & 63.96                                 & 64.29                                  \\ \hline
$Skip$-$Clip$          & 63.87                                 & \textbf{65.33}                                  \\ \hline

\end{tabular}
}
\caption{Results on NPN-Cooking Dataset. Numbers in bold and underlined are the highest and the second-highest scores, respectively.}
\label{tab:npn_results}
\end{table}

\begin{table}[t]
\centering
\resizebox{0.7\textwidth}{!}{%
\begin{tabular}{|l|c|c|c|c|c|c|}
\hline
\textbf{Model}                       & \begin{tabular}[c]{@{}c@{}}\textbf{Location}\\\textbf{Acc.}\end{tabular} & \begin{tabular}[c]{@{}c@{}}\textbf{Status}\\\textbf{Acc.}\end{tabular} & \begin{tabular}[c]{@{}c@{}}\textbf{Cat1}\\\textbf{Acc.}\end{tabular} & \begin{tabular}[c]{@{}c@{}}\textbf{Cat2}\\\textbf{Acc.}\end{tabular} & \begin{tabular}[c]{@{}c@{}}\textbf{Cat3}\\\textbf{Acc.}\end{tabular} & \begin{tabular}[c]{@{}c@{}}\textbf{Avg.}\\\textbf{Cat.}\\\textbf{Acc.}\end{tabular} \\ \hline
Rule-based    & -  & - & 57.14         & 20.33          & 2.4     & 26.62       \\
Feature-based & -  & - & 58.64         & 20.82          & 9.66    & 29.71       \\
ProLocal      & -  & - & 62.7          & 30.5           & 10.4    & 34.53       \\
ProGlobal     & -  & - & 63            & 36.4           & 35.9    & 45.1       \\
EntNet        & -  & - & 51.6          & 18.8           & 7.8     & 26.07       \\
QRN           & -  & - & 52.4          & 15.5           & 10.9    & 26.27       \\
RoBERTa-BASE                          & 56.27                                  & 65.71                                & 71.33                              & 31.78                              & 34.05                   & 45.72           \\ \hline
$Permutation$ $Classfn.$                & 57.71                                  & \textbf{70.57}                       & \textbf{73.72}                     & \textbf{43.16}                        & 32.72                        & \textbf{49.87}      \\ \hline


$Emb_{Hamming}$ & 53.05 & 61.36 & 68.5 & 30.43 & \textbf{36.16}                   & 45.03           \\ 
$Emb_{Lehmer}$ & \textbf{60.61}                                  & \underline{68.11}                                & \underline{73.3}                               & \underline{38.82}                              & \underline{35.05}                   & \underline{49.06}           \\ \hline
$Skip$-$Clip$                  & \underline{58.19}&63.4&66.94&34.46&32.73                       & 44.71       \\ \hline
\end{tabular}
}
\caption{Results on ProPara Dataset. Numbers in bold and underlined are the highest and the second-highest scores respectively.}
\label{tab:propara_results}
\end{table}
\subsubsection{Fine-tuning}
We fine-tune and evaluate models pre-trained using techniques mentioned in Section \ref{sec:pretrain} on ProPara and NPN-Cooking Datasets. Note that Embedding Regression has two variants based on the type of embedding used - Hamming Embedding ($Emb_{Hamming}$) and Lehmer Embedding ($Emb_{Lehmer}$). We use hyperparameter grid search on development sets corresponding to each pre-training variant to get the best set of hyperparameters - The set of hyperparameters used for performing Grid Search are mentioned in Tables \ref{tab:hyp1} and \ref{tab:hyp2}.

\begin{table}[!thb]
\centering
\resizebox{0.5\columnwidth}{!}{%
\begin{tabular}{|c|c|}
\hline
\textbf{Hyperparameter}     & \textbf{Set of values} \\ \hline
Number of recipe steps      & \{4, 6, 9\}            \\ \hline
Size of the permutation set & \{2, 10, 50, 100\}     \\ \hline
\end{tabular}%
}
\caption{Set of hyperparameters used for grid search for Permutation Classification and Embedding Regression}
\label{tab:hyp1}
\end{table}

\begin{table}[!thb]
\centering
\resizebox{0.55\columnwidth}{!}{%
\begin{tabular}{|c|c|}
\hline
\textbf{Hyperparameter}     & \textbf{Set of values} \\ \hline
Number of steps used as input context      & \{3, 4\}            \\ \hline
Number of target steps & \{3, 4\}     \\ \hline
\end{tabular}%
}
\caption{Set of hyperparameters used for grid search for Skip-Clip}
\label{tab:hyp2}
\end{table}

The best set of hyperparameters obtained are as follows - (1) \textbf{Permutation Classification: }No. of recipe steps = 6, Size of permutation set = 100 (2) \textbf{Embedding Regression: }No. of recipe steps = 6, Size of permutation set = 50 (3) \textbf{Skip-Clip: }No. of steps used as input context = 4, No. of target steps = 4.



\subsubsection{Baselines}
\textbf{NPN-Cooking Dataset: }We use Neural Process Network Model (\textbf{NPN-Model}) \cite{npn_paper}, \textbf{KG-MRC} \cite{KGMRC}, \textbf{DYNAPRO} \cite{dynapro}, and RoBERTa-BASE \cite{roberta-paper} as baselines.

\noindent \textbf{ProPara Dataset: }We use a \textbf{rule-based} method called \textbf{ProComp} \cite{rule-based-procomp}, a \textbf{feature-based} method \cite{propara-paper} using Logistic Regression and CRF, \textbf{ProLocal} \cite{propara-paper}, \textbf{ProGlobal} \cite{propara-paper}, \textbf{EntNet} \cite{entnet}, \textbf{QRN} \cite{QRN}, and RoBERTa-BASE \cite{roberta-paper} as baselines.

\subsubsection{Analysis of Results}
Table \ref{tab:npn_results} shows results of proposed methods and baselines on NPN-Cooking Dataset. We see that all proposed methods perform better than baselines w.r.t Test Accuracy. Permutation Classification gives the best dev set result, but falls behind on the test set, as classification on $100$ classes leads to overfitting. Skip-Clip gives best test accuracy, with an improvement of $1.6\%$ compared to RoBERTa-BASE, suggesting that predicting next step from a given context helps in Entity Tracking in Recipe Domain. $Emb_{Hamming}$ gives the second-highest test accuracy, showing that predicting permutation as an embedding is useful for this task.

Table \ref{tab:propara_results} shows results of proposed methods and baselines on ProPara. RoBERTa-BASE is the best baseline. Most proposed methods beat baselines. Skip-Clip does not perform as well, suggesting that this pre-training method of predicting a future step in recipes does not transfer to open domain. Permutation Classification and Embedding Regression perform much better. $Emb_{Lehmer}$ performs better on 5 out of 6 metrics compared to $Emb_{Hamming}$. Permutation Classification has the best Status Accuracy and Average Category Score and gives an improvement of $7.4\%$ and $9\%$ respectively compared to RoBERTa-BASE, showing that predicting a permutation helps in a task in another domain. 

\noindent \textbf{Comparison with LLMs: }We compare with the following LLMs in Table \ref{tab:propara-llms} - (1) Open-source LLMs such as Falcon-7B-Instruct (instruction-fine-tuned Falcon-7B) \cite{falcon}, Llama 2-7B-Chat (instruction-fine-tuned Llama 2-7B) \cite{llama2} (2) OpenAI's GPT-3.5 \cite{gpt35turbo}.

\begin{table}[H]
\centering
\resizebox{0.7\columnwidth}{!}{%
\begin{tabular}{l|ccc|c}
\hline
 &
  \begin{tabular}[c]{@{}c@{}}\textbf{Cat1}\\ \textbf{Acc.}\end{tabular} &
  \begin{tabular}[c]{@{}c@{}}\textbf{Cat2}\\ \textbf{Acc.}\end{tabular} &
  \begin{tabular}[c]{@{}c@{}}\textbf{Cat3}\\ \textbf{Acc.}\end{tabular} &
  \begin{tabular}[c]{@{}c@{}}\textbf{Avg. Cat}\\ \textbf{Acc.}\end{tabular} \\ \hline
Falcon-7B-Instruct (1-shot) & 50.42 & 5.42 & 0.38 & 18.74\\
Falcon-7B-Instruct (3-shot) & 48.44 & 3.15 & 1.94 & 17.84\\
Llama 2-7B-Chat (1-shot) & 47.88 & 9.74 & 6.44 & 21.35\\
Llama 2-7B-Chat (3-shot) & 51.27 & 13.98 & 11.97 & 25.74\\
GPT-3.5 (1-shot) & 53.25 & 24.66 & 11.37 & 29.76 \\
GPT-3.5 (3-shot) & 62.43 & 34.66 & 15.81 & 37.63 \\
\hline
$Permutation$ $Classfn.$                              & \textbf{73.72}                     & \textbf{43.16}                        & 32.72                        & \textbf{49.87}      \\ \hline


$Emb_{Hamming}$  & 68.5 & 30.43 & \textbf{36.16}                   & 45.03           \\ 
$Emb_{Lehmer}$                 & \underline{73.3}                               & \underline{38.82}                              & \underline{35.05}                   & \underline{49.06}           \\ \hline
$Skip$-$Clip$                  &66.94&34.46&32.73                       & 44.71       \\ \hline
\end{tabular}%
}
\caption{Results on the ProPara Dataset - LLMs vs. proposed permutation-based methods}
\label{tab:propara-llms}
\end{table}

The LLMs are used in a 1-shot and 3-shot In-Context Learning Setting  \cite{icl}. Table \ref{tab:propara-llms} shows that - (1) even though Falcon-7B-Instruct and Llama 2-7B-Chat have almost 14x the number of parameters compared to the proposed permutation-based methods, they perform considerably worse in comparison (2) the proposed methods outperform GPT-3.5 in 1-shot setting across all metrics, and GPT-3.5 in 3-shot setting across 3 out of 4 metrics, even though the number of parameters and pre-training data is just a small fraction of that of GPT-3.5.

Additionally, we compare predictions of Permutation Classification and well-performing baseline RoBERTa-BASE on a procedure in Table \ref{tab:propara_preds}. 

\begin{table}[H]
\centering
\resizebox{0.8\textwidth}{!}{%
\begin{tabular}{l|c|c|c}
\hline
                             & Ground Truth & \begin{tabular}[c]{@{}c@{}}Permutation\\ Classification\end{tabular} & RoBERTa-BASE                \\ \hline
Procedure                    & flower       & flower                                                               & flower                      \\ \hline
(Before the process starts)  & -            & {\color[HTML]{009901} -}                                             & {\color[HTML]{009901} -}    \\
1. A seed is planted.        & -            & {\color[HTML]{009901} -}                                             & {\color[HTML]{009901} -}    \\
2. It becomes a seedling.    & -            & {\color[HTML]{009901} -}                                             & {\color[HTML]{009901} -}    \\
3. It grows into a tree.     & -            & {\color[HTML]{009901} -}                                             & {\color[HTML]{009901} -}    \\
4. The tree grows flowers.   & tree         & {\color[HTML]{009901} tree}                                          & {\color[HTML]{009901} tree} \\
5. The flowers become fruit. & -            & {\color[HTML]{009901} -}                                             & {\color[HTML]{FE0000} tree} \\
\begin{tabular}[c]{@{}l@{}}6. The fruits contain seeds\\ for new trees.\end{tabular} & - & {\color[HTML]{009901} -} & {\color[HTML]{FE0000} tree} \\ \hline
\end{tabular}%
}
\caption{Analysis of the ground truth and the predictions of Permutation Classification vs. a well-performing baseline on a sample from the ProPara Dataset.}
\label{tab:propara_preds}
\end{table}

We infer that Permutation Classification is able to better predict the step when an entity ceases to exist, compared to the baseline. 

\subsection{Combination of different pre-training strategies}

In this section, we explore sequential combinations of pre-training strategies. As Permutation Classification performs consistently well, we experiment with one of either Skip-Clip, $Emb_{Hamming}$, or $Emb_{Lehmer}$, followed by Permutation Classification.

\begin{table}[!htb]
\centering
\resizebox{0.5\textwidth}{!}{%
\begin{tabular}{|l|r|}
\hline
\textbf{Model}                         & \multicolumn{1}{l|}{\textbf{Test Acc}} \\ \hline
$Permutation$ $Classfn.$                             & 64.75                                  \\ \hline

$Emb_{Hamming}$                      & 64.92                                  \\ 
$Emb_{Lehmer}$                                   & 64.29                                  \\ 
$Skip$-$Clip$                               & \textbf{65.33}                                  \\ \hline
$Emb_{Hamming} + Permutation$ $Classfn.$                      &  61.88       \\  
$Emb_{Lehmer} + Permutation$ $Classfn.$                                   & 62.66                    \\ 
$Skip$-$Clip + Permutation$ $Classfn.$                               &          0.01               \\ \hline

\end{tabular}
}
\caption{Results of sequential combination of different pre-training strategies on NPN-Cooking Dataset.}
\label{tab:npn_results_comb}
\end{table}

\begin{table}[!htb]
\centering
\resizebox{0.64\textwidth}{!}{%
\begin{tabular}{|l|c|c|c|c|}
\hline
\textbf{Model}                        & \begin{tabular}[c]{@{}c@{}}\textbf{Cat1}\\\textbf{Acc.}\end{tabular} & \begin{tabular}[c]{@{}c@{}}\textbf{Cat2}\\\textbf{Acc.}\end{tabular} & \begin{tabular}[c]{@{}c@{}}\textbf{Cat3}\\\textbf{Acc.}\end{tabular} & \begin{tabular}[c]{@{}c@{}}\textbf{Avg.}\\\textbf{Cat.}\\\textbf{Acc.}\end{tabular} \\ \hline

$Permutation$ $Classfn.$                               & \textbf{73.72}                     & \textbf{43.16}                        & 32.72                        & \textbf{49.87}      \\ \hline

$Emb_{Hamming}$ & 68.5 & 30.43 & \textbf{36.16}                   & 45.03           \\ 
$Emb_{Lehmer}$                                & 73.3                               & 38.82                              & 35.05                   & 49.06           \\ 
$Skip$-$Clip$ &66.94&34.46&32.73                       & 44.71       \\ \hline

$Emb_{Hamming} + Permutation$ $Classfn.$ & 63.14 & 22.74 & 34.94 & 40.27  \\ 
$Emb_{Lehmer} + Permutation$ $Classfn.$                                & 59.89 & 23.95 & 33.83 & 39.22                              \\ 
$Skip$-$Clip + Permutation$ $Classfn.$ &  44.63 & 12.44 & 5.44 & 20.84 \\ \hline

\end{tabular}
}
\caption{Results of sequential combination of different pre-training strategies on ProPara Dataset.}
\label{tab:propara_results_comb}
\end{table}

Tables \ref{tab:npn_results_comb} and \ref{tab:propara_results_comb} reveal combinations of pre-training strategies being inferior to using individual strategies, possibly because these strategies use different supervision cues. For instance, while Permutation Classification treats each permutation as an independent target class, Skip-Clip pushes representations of nearby steps closer, and vice versa. Hence, Skip-Clip + Permutation Classification performs poorly. $Emb_{Lehmer}$, unlike Permutation Classification, uses distance between each step before and after permuting as target encoding, hence, different permutations are not independent, making methods slightly inconsistent. $Emb_{Hamming}$, like Permutation Classification, has different targets for each permutation, but has a larger target vector than PC. Hence, $Emb_{Hamming}$ + Permutation Classification is reasonably good, but is inferior to each.

\subsection{Conclusion}
Our work is one of the first to propose order-based in-domain pre-training for procedural data to enhance Entity Tracking performance. We introduce 3 pre-training tasks - Permutation Classification, Embedding Regression, Skip-Clip to learn sequential nature of procedures. Skip-Clip performs best on the in-domain NPN-Cooking Task, while Permutation Classification and Embedding Regression perform best on the open-domain ProPara Task. We believe such methods could be extended to procedures in E-Manuals, manufacturing guides, etc.

%% file: Main_Matter/ThirdWork.tex
\chapter{Compute-Efficient Self and Weakly-Supervised Domain-Specific Continual Pre-training}
\chaptermark{Compute-Efficient Domain-Specific Continual Pre-training}
\label{chap:sup-domain-adapt-gene}

This chapter introduces \fpdm, a fast metadata-driven pre-training framework that replaces traditional token-level objectives with document-level supervision—combining a triplet-based similarity task and hierarchical taxonomy classification—within a hierarchical encoder architecture. We apply \fpdm\ across three domains (customer support, scientific literature, and legal contracts), where it drives substantial reductions in pre-training compute while matching or surpassing performance on question answering, relation extraction, citation intent classification, and contract review. Finally, we demonstrate that \fpdm's lightweight, document-centric training also mitigates catastrophic forgetting during continual domain adaptation.

\section{\fpdm: Domain-Specific Fast Continual Pre-training Technique using Document-Level Metadata and Taxonomy}
\sectionmark{\fpdm: Domain-Specific Fast Continual Pre-training}
\label{sec:genemask}

\input{Main_Matter/ThirdFastDoc}



\section{Chapter Discussion} Chapter~\ref{chap:sup-domain-adapt-gene} highlights the transformative potential of \fpdm, a fast pre-training framework that harnesses domain-specific metadata and taxonomies for domain-adaptive language model development. By replacing conventional local context-based supervision (MLM, NSP, etc.) with document similarity and hierarchical classification objectives, we show that \fpdm\ drastically reduces pre-training compute while preserving downstream performance. Our results across varied domains—customer support, scientific papers, and legal contracts—demonstrate that even with minimal domain-specific pre-training data, leveraging document-level signals leads to robust and generalizable representations. Interestingly, we also find that \fpdm\ exhibits strong resistance to catastrophic forgetting, a persistent issue in continual pre-training paradigms. Together, these findings highlight the promise of document-level signals in scaling up domain-adaptive language models, paving the way for efficient, low-resource pre-training strategies in real-world NLP deployments.

%% file: Main_Matter/ThirdFastDoc.tex
In this work, we propose \fpdm\ (\textbf{Fast} Continual Pre-training Technique using \textbf{Doc}ument Level Metadata and Taxonomy), a novel, compute-efficient framework that utilizes Document metadata and Domain-Specific Taxonomy as supervision signals to continually pre-train transformer encoder on a domain-specific corpus. The main innovation is that during domain-specific pretraining, an open-domain encoder is continually pre-trained using sentence-level embeddings as inputs (to accommodate long documents), however, fine-tuning is done with token-level embeddings as inputs to this encoder.  We perform 
 such domain-specific pre-training on three different domains namely customer support, scientific, and legal domains, and compare performance on 
6 different downstream tasks and 9 different datasets. 
The novel use of document-level supervision along with sentence-level embedding input for pre-training reduces pre-training compute by around $1,000$, $4,500$, and $500$ times compared to MLM and/or NSP in Customer Support, Scientific, and Legal Domains, respectively\footnote{Code and datasets are available at \url{https://github.com/manavkapadnis/FastDoc-Fast-Pre-training-Technique/}}.
The reduced training time does not lead to a deterioration in performance. In fact we show that \fpdm~either outperforms or performs on par with several competitive transformer-based baselines in terms of character-level F1 scores and other automated metrics in the Customer Support, Scientific, and Legal Domains.  Moreover, reduced training aids in mitigating the risk of catastrophic forgetting. Thus, unlike baselines, \fpdm~shows a negligible drop in performance on open domain. 

\subsection{Introduction}






In present times, continual  pre-training \citep{empmultidomain, dontstop} on unlabelled, domain-specific text corpora (such as PubMed articles in medical domain, research papers in Scientific Domain, E-Manuals in Customer Support Domain, etc.) has emerged as an important training strategy in NLP to enable open-domain transformer-based language models 
perform various downstream NLP tasks such as Question Answering (QA), Named Entity Recognition (NER), Natural Language Inference (NLI), etc. on domain-specific datasets \citep{cuad, scibert, nandy-etal-2021-question-answering}.  Most of the pre-training strategies involve variants of Masked Language Modelling (MLM) \citep{roberta}, Next Sentence Prediction (NSP) \citep{bert}, Sentence Order Prediction (SOP) \citep{albert}, etc. that use local sentence/span-level contexts as supervision signals. However, such methods require a lot of pre-training data and compute. For instance -  pre-training of \bert architecture on a $3.17$ billion word corpus was performed on $8$ GPUs for around $40$ days to obtain \scibert ~\citep{scibert}.


MLM-style domain-specific pre-training makes an implicit assumption that the constituent documents are independent of each other, which may not be true always. 
Documents from a particular domain (e.g., customer support, scientific papers, legal proceedings, etc.) may be categorized into different groups by experts in that area, each group containing similar documents. This information is generally stored as either `metadata' of the document \citep{metadata1, metadata2, metadata3}, or in terms of a `taxonomy' \citep{taxonomy1, taxonomy2} of documents.
For example, E-manuals of different versions of a cell phone series are very similar, 
scientific articles written on a particular topic (e.g., pre-training) follow a certain type of taxonomy, legal proceedings on related crimes are similar. 
While few models such as LinkBERT \citep{linkbert}, MetricBERT \citep{metricbert}, etc.  have used 
document metadata as an additional signal, 
no work to the best of our knowledge has \textit{singularly} leveraged taxonomy-based information. 


Contrarily, in this work, we completely replace the local context-based supervision (MLM, NSP, etc.) during pre-training with (a). \ul{document similarity} learning task using the available domain-specific metadata (through a triplet network), and (b).  \ul{hierarchical classification} task that predicts the hierarchical categories corresponding to the domain-specific taxonomy in a supervised manner.  

\begin{figure*}[!thb]
    \centering
    \includegraphics[width=\textwidth]{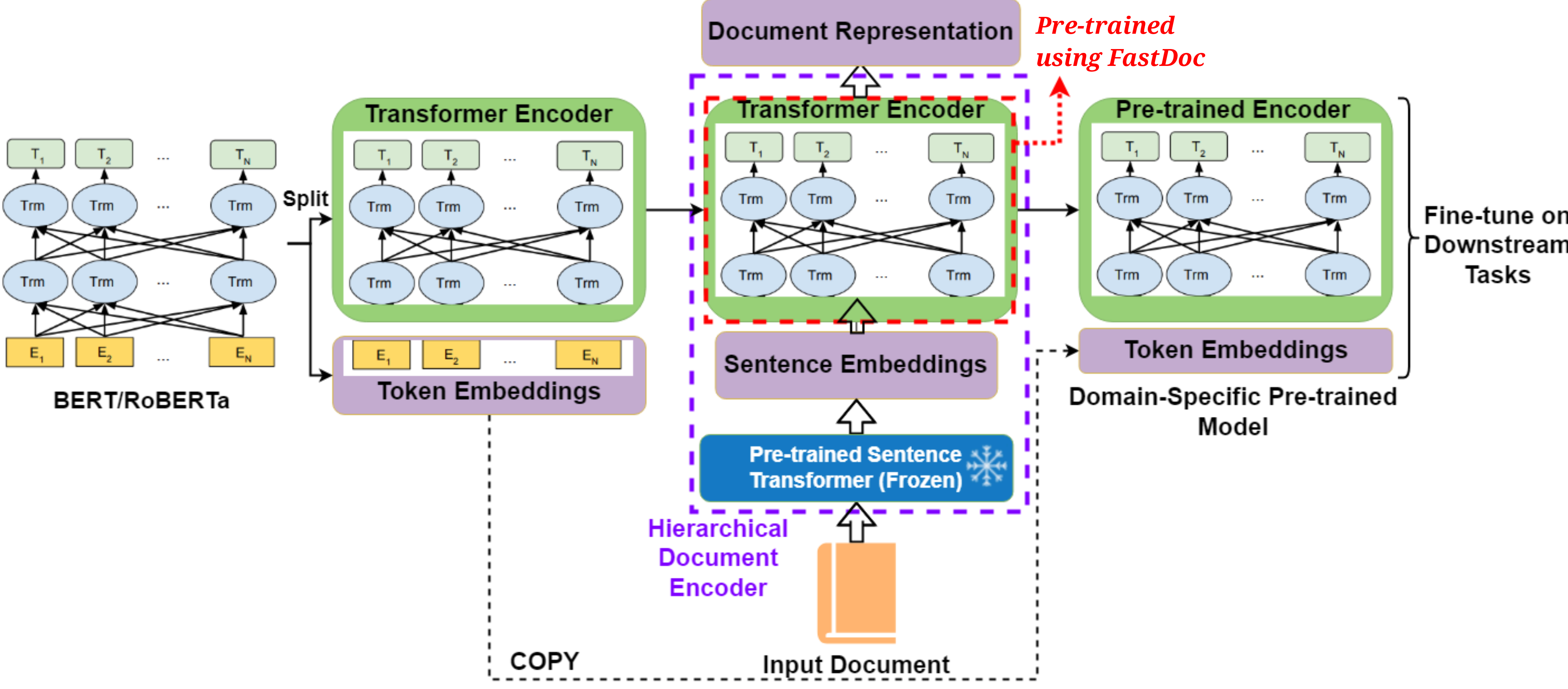}
    \caption{End-to-end training pipeline using \fpdm}
    \label{fig:pipeline}
\end{figure*}

However, to leverage document-level supervision, a robust encoding of documents is required. We use a hierarchical architecture \citep{hibert} and propose various innovations (see Figure \ref{fig:pipeline}) - (a). We initialize the lower-level encoder using a pre-trained sentence transformer (sBERT/sRoBERTa \citep{sbert}) and freeze its weights. We then initialize the higher-level encoder using pre-trained BERT/RoBERTa encoder, which now operates with a sentence embedding input, received via the lower-level encoder. This design choice (inspired by works that initialize a larger encoder through a smaller pre-trained encoder - e.g., Bert2BERT \citep{bert2bert}) helps us to directly work with sentence embeddings as inputs which in turn enables much larger contexts in a single input, and decreases the required pre-training compute by a huge margin. (b). After pre-training,
we use \ul{only the higher-level encoder} for downstream sentence and token-level tasks. As the higher-level encoder was originally pre-trained with token embedding inputs, it can still be fine-tuned with token embedding inputs. We conduct various experiments to analyze this very interesting and surprising aspect of interoperability of token and sentence embedding inputs.


Using these  ideas, we propose \fpdm\
pre-training framework, and apply it to varied NLP tasks across three disparate domains - \textbf{Customer Support}, \textbf{Scientific Papers}, and \textbf{Legal Domain}, to evaluate the generalizability of \fpdm\ across multiple domains\footnote{Continually Pre-training a single model across domains does not give good performance in all domains. That is why there are works for developing models for a particular domain, such as BioBERT \cite{biobert}, SciBERT \cite{scibert}, EManuals-BERT \cite{nandy-etal-2021-question-answering}, Legal-BERT \cite{legalbert}, FinBERT \cite{finbert}}. 
Customer Support requires answering consumer queries related to device maintenance, troubleshooting, etc., and hence, we apply \fpdm\ on two \textbf{Question Answering} tasks. In the domain of scientific papers, we focus on tasks such as extracting important scientific keywords 
\citep{bc5cdr,jnlpba,ncbi}, extracting the type of relation between such keywords 
\citep{chemprot, scierc}, as well as  classifying citation intents \citep{scicite}. In the legal domain, we focus on the task of automating \textit{contract review} 
\citep{cuad}, which involves finding key clauses in legal contracts. 

\begin{figure}[H]
    \centering
    \includegraphics[width=\linewidth]{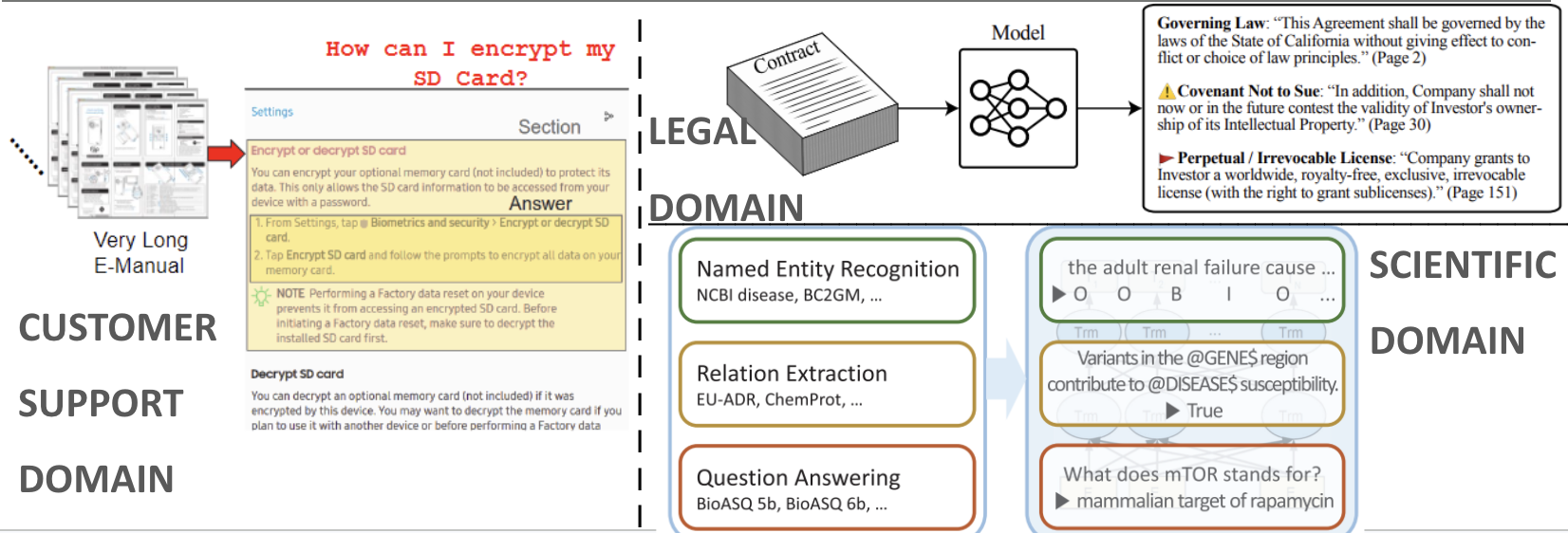}
    \caption{\textcolor{darkgreen2}{Tasks (along with a few examples per task) for evaluating \fpdm\ across three domains: (left) Customer Support with long E-Manual question answering, (right) Legal contracts with clause identification, and Scientific documents with NER, relation extraction, and QA.}}
    \label{fig:fastdoc_domains}
\end{figure}

\textcolor{darkgreen2}{As illustrated in Figure~\ref{fig:fastdoc_domains}, the three domains differ significantly in terms of document structure, length, and reasoning requirements. The Customer Support domain involves extremely long procedural documents (E-Manuals) paired with user queries, requiring localized evidence retrieval for answer extraction. The Scientific domain, on the other hand, operates over dense, terminology-rich text, involving structured prediction tasks such as Named Entity Recognition and Relation Extraction, along with domain-specific Question Answering. In contrast, the Legal domain requires identifying semantically critical clauses from lengthy contracts, often demanding fine-grained understanding of formal and nuanced language. This diversity in tasks and domains provides a comprehensive testbed to evaluate whether FastDoc can learn transferable representations that generalize across heterogeneous document understanding settings.}




{We show that \fpdm~\ul{drastically reduces} (order of 500x) pre-training compute across domains 
while still achieving comparable to  modestly better performance in downstream tasks. 
We further show that the result holds even when we increase model size and consider situations where document metadata and taxonomy may not be explicitly available. 
We also show that the frugal pre-training helps \fpdm\ 
resist catastrophic forgetting so very common when transformers undergo continual in-domain pre-training \citep{dontstop,empmultidomain}.}

\subsection{\fpdm\ Framework}
\label{section:pretrain}

\begin{figure}[H]
    \centering
    \includegraphics[width=0.8\textwidth]{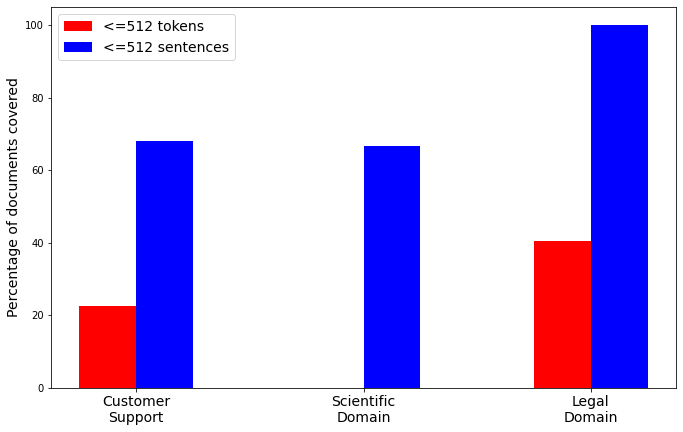}
    \caption{Percentage of documents encoded entirely by RoBERTa-BASE encoder when the input is $512$ tokens vs. $512$ sentences (The \textcolor{red}{red} bar of ``Scientific Domain" has a negligible height, and is hence, not visible.)}
    \label{fig:appendix_token_distro}
\end{figure}

The aim of \fpdm~is to learn robust representations for documents (in specialized domains) using potent document-level supervision signals.  
We treat a document as a sequence of sentences and provide pre-trained sentence embeddings as input. 
This, in turn, helps in accommodating documents that contain more than 512 tokens even using a standard \bert
/\rbe encoder (e.g. from Figure \ref{fig:appendix_token_distro}, we observe that using sentences as inputs enable coverage of around $50\%$ more documents than when tokens are inputs).  

We train the network with two losses. (a). {\sl The first loss} is a contrastive or triplet loss based on the similarity or dissimilarity of a document with a pair of documents; 
(b). {\sl The second loss} is a supervised loss derived while classifying a document to a domain-specific taxonomy.  

\begin{figure}[H]
    \centering
    \includegraphics[width=0.64\textwidth]{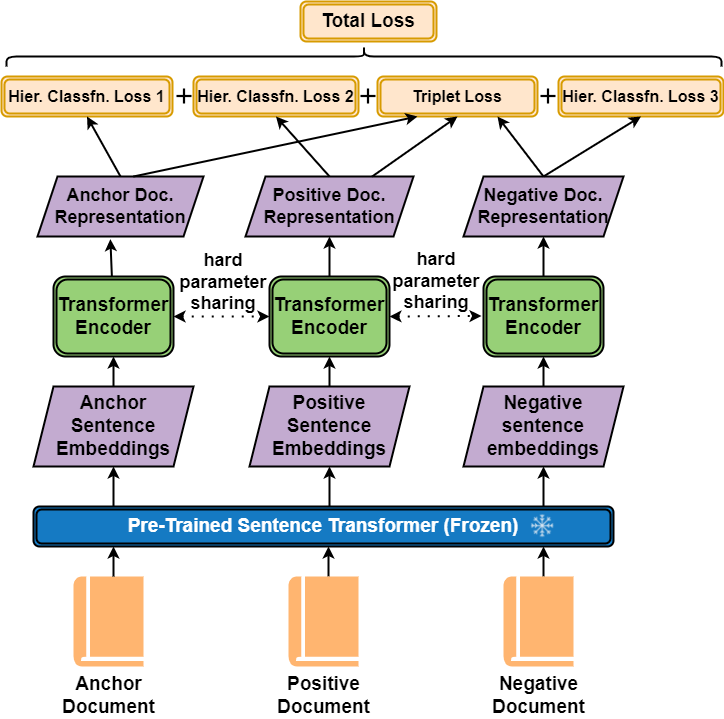}
    \caption{Depiction of \fpdm. Anchor, Positive, and Negative Documents are encoded using a Sentence Transformer, followed by a transformer encoder, to give document representations. A combination of Triplet and Hierarchical Classification Losses is used to get the Total Loss}
    \label{fig:arch}
\end{figure}

Figure \ref{fig:pipeline} depicts the end-to-end training pipeline using the proposed \fpdm\ architecture (detailed pre-training architecture shown in Figure \ref{fig:arch}). 

Typically a {hierarchical document encoder} like HiBERT \citep{hibert} would be a suitable model for encoding documents. It has a lower-level encoder with token inputs and a higher-level encoder with sentence-level inputs. In general, during pre-training, both these encoders need to be tuned (which is computationally expensive) and only the lower-level encoder is utilized for downstream sentence and token-level tasks such as QA, Relation Classification, NER, etc. However, we propose a different, compute-efficient method. The steps in our pipeline are - (a). The pipeline starts using an open-domain pre-trained transformer model (e.g. BERT \citep{bert}/RoBERTa \citep{roberta}) for fast convergence in domain-specific scenarios. (b). Its transformer layers excluding the input token embedding layer are used to initialize the higher-level encoder, while the lower-level encoder is a frozen sBERT/sRoBERTa. The Document representation from this document encoder is obtained by averaging the output context-aware sentence representations from the higher-level encoder. 
(c). The higher-level encoder is (further) pre-trained with document-level supervision using the proposed \fpdm\ Framework on domain-specific documents. (d). Finally, only this higher-level encoder is fine-tuned on downstream tasks, with input token embeddings copied from the open-domain model. 


Our specific design choices help in the following manner - (a) Freezing the sentence embeddings while training the encoder with document-level loss helps in achieving fast pre-training, (b) While a hierarchical encoder could also have used the document-level loss, the lower-level encoder using token inputs would be directly used for fine-tuning, but this encoder would learn less robust pre-training task-specific, semantic features as compared to the higher-level encoder \citep{prob_bert, probe_qa}. Our design trains the higher-level encoder to make the best use of pre-training loss. Next, we describe the pre-training loss functions in great detail.
\subsubsection*{\bf Contrastive Learning using document similarity labels.}
We use a Triplet Network \citep{specter}, where three documents serve as input for three document encoders, the first (anchor) and second (positive) documents being similar, and the first and third (negative) documents being dissimilar (based on metadata). 
 The encoders have hard parameter sharing~\citep{hard_parameter_sharing}. The three encoded representations are used to formulate a triplet margin loss function, denoted by $\mathcal{L}_{t}$. Mathematically,
        \begin{equation}
            \text{ $\mathcal{L}_{t}(D_1, D_2, D_3) = max\{d(D_1, D_2) - d(D_1, D_3) + 1, 0\}$}
            \label{eq:docSim}
        \end{equation}
        where $D_1, D_2, D_3$ refer to the document representations of 
        documents, and $d(.,.)$ represents the L2 norm distance. We use a unit margin in accordance with prior art using the same or similar contrastive loss functions \citep{margin1, margin2}.

Note that we do not use NT-Xent (normalized temperature-scaled cross entropy) Loss Function \citep{ntxent}, which uses multiple negatives for a given (anchor, positive) pair, as using such a large number of negatives would significantly increase the compute (corresponding to the augmentation, forward pass, and backpropagation for a large number of inputs), which defeats \fpdm’s purpose.


\subsubsection*{\bf Hierarchical Classification using Hierarchical Labels. }
Here we try to formulate a Supervised Hierarchical Classification Task based on a domain-specific hierarchical taxonomy. Given a document, the task is to predict the hierarchical categories present in the taxonomy.



In \fpdm, each document's representation
is passed through $H$ classification heads, $H$ being the maximum number of hierarchical levels present in the taxonomy. It may so happen that the hierarchy for a document has less than  $H$ levels. Hence, to  bring uniformity, a `null' class is added to each remaining level. For Hierarchical Classification, Local Classifier per Level (LCL) \citep{hierclassfn} is used, where one multi-class classifier is trained for each level of hierarchy. At each level, a classification head is an MLP layer (followed by SoftMax).
The hierarchical loss function $\mathcal{L}_{hier}$ is the sum of the categorical cross-entropy loss ($CELoss$) over all the $H$ classification heads, for all the $N$ input documents per training sample (in our case, $N = 3$). Mathematically,

{{
\begin{equation}
     \mathcal{L}_{hier} = \sum_{i=1}^{N}\sum_{j=1}^{H}CELoss(x_{ij}, y_{ij}),
\end{equation}
}}
$x_{ij}$ and $y_{ij}$ are  predicted and target class distributions 
respectively, for the $i_{th}$ document, and $j_{th}$ classification head. 

The loss $\mathcal{L}$ 
backpropagated during pre-training is the sum of the triplet margin loss and the hierarchical loss functions. 

\subsection{Pre-training Setup}
\label{sec:pretr_setup}
We represent BERT-based and RoBERTa-based \fpdm\ as $\fpdm_{BERT}$ and $\fpdm_{RoBERTa}$ respectively, along with abbreviation of the domain (Customer Support - \textit{Cus.}, Scientific Domain - \textit{Sci.}, Legal Domain - \textit{Leg.}). The proposed models and domain-specific baselines are pre-trained (in-domain) for $1$ epoch. We use a batch size of $32$, and AdamW optimizer \citep{adamw} with an initial learning rate of $5 \times 10^{-5}$, which linearly decays to $0$. 

We next outline the specifics of the dataset used, its associated taxonomy, metadata leveraged. 
Table \ref{tab:examples_3_domains} shows examples of  sample triplets and hierarchies from each domain.

\if{0}
\begin{table}[!thb]
\centering
\resizebox{0.9\columnwidth}{!}{%
\begin{tabular}{c|c|c}
\hline
\textbf{\begin{tabular}[c]{@{}c@{}}Domain\\ and Data\\ Source\end{tabular}} &
  \textbf{\begin{tabular}[c]{@{}c@{}}Example\\ Triplet\end{tabular}} &
  \textbf{\begin{tabular}[c]{@{}c@{}}Example\\ Hierarchy\end{tabular}} \\ \hline
\textbf{\begin{tabular}[c]{@{}c@{}}Customer\\ Support\\ (E-Manuals\\ Corpus)\end{tabular}} &
  \begin{tabular}[c]{@{}c@{}}(stereo equalizer E-Manual,\\ \ul{stereo equalizer E-Manual,}\\ \textit{blu-ray player E-Manual})\end{tabular} &
  \begin{tabular}[c]{@{}c@{}}Stereo Equalizer - \\ Electronics \textgreater \\ Audio \textgreater Audio \\ Players \& Recorders \\ \textgreater Stereo Systems\end{tabular} \\ \hline
\textbf{\begin{tabular}[c]{@{}c@{}}Scientific\\ Domain\\ (ArXiv)\end{tabular}} &
  \begin{tabular}[c]{@{}c@{}}(Proximal Policy \\ Optimization Algorithms,\\ Generating Natural \\ Adversarial Examples,\\ Autonomous Tracking of \\ Intermittent RF Source \\ Using a UAV Swarm)\end{tabular} &
  \begin{tabular}[c]{@{}c@{}}Generating Natural \\ Adversarial Examples - \\ Computer Science \textgreater \\ Machine Learning\end{tabular} \\ \hline
\textbf{\begin{tabular}[c]{@{}c@{}}Legal\\ Domain\\ (EURLEX57k)\end{tabular}} &
  \begin{tabular}[c]{@{}c@{}}("....import licences....\\ dairy products",\\ "....market research measures\\ ....milk and milk products",\\ "....importations of fishery \\ and aquaculture products....")\end{tabular} &
  \begin{tabular}[c]{@{}c@{}}"....importation of olive\\ oil...." - Agriculture \textgreater \\ Products subject to \\ market organisation \textgreater\\ Oils and fats\end{tabular} \\ \hline
\end{tabular}%
}
\caption{Examples of triplets and hierarchies in the three domains. (When representing triplets, we specify the product category in Customer Support, the paper title in the Scientific Domain, and certain key phrases from each document in the Legal Domain)}
\label{tab:examples_3_domains}
\end{table}
\fi
\begin{table*}[!thb]
\small
\centering
\resizebox{\columnwidth}{!}{%
\begin{tabular}{p{0.2\columnwidth}|p{0.5\columnwidth}|p{0.4\columnwidth}}
\hline
\textbf{Domain, Data Source} &
  \centering\arraybackslash\textbf{Example Triplet} &
  \centering\arraybackslash\textbf{Example Hierarchy} \\ \hline
  Customer Support (E-Manuals Corpus)  &
  stereo equalizer E-Manual,\newline \ul{stereo equalizer E-Manual (of a different brand),}\newline \textit{blu-ray player E-Manual}&
   \textbf{Stereo Equalizer}\newline {Electronics $\rightarrow$ Audio $\rightarrow$ Audio Players \& Recorders  $\rightarrow$ Stereo Systems} \\ \hline
   Scientific Domain (ArXiv) &
  Proximal Policy Optimization Algorithms \newline \ul{Generating Natural Adversarial Examples}\newline \textit{Autonomous Tracking of RF Source  Using a UAV Swarm} &
  \textbf{Generating Natural Adversarial Examples} \newline  {Computer Science $\rightarrow$ Machine Learning} \\ \hline
{Legal Domain\newline (EURLEX57k)} &
  ``$\cdots$import licences $\cdots$ dairy products''\newline \ul{``$\cdots$ market research measures $\cdots$ milk and milk products''} \newline \textit{`` $\cdots$ importations of fishery and aquaculture products''} &
  \textbf{``$\cdots$ importation of olive oil $\cdots$''} \newline Agriculture $\rightarrow$ Products subject to market organisation $\rightarrow$ Oils and fats \\ \hline

\end{tabular}%
}
\caption{Examples of triplets and hierarchies in the 3 domains. (When representing triplets, we specify domain-specific metadata - product category in Customer Support, paper title in the Scientific Domain, and certain key phrases from each document in the Legal Domain) [2nd column] Underlined phrases denote ``positive'' documents; italicized phrases denote ``negative'' documents.}
\label{tab:examples_3_domains}
\end{table*}

\subsubsection{Pre-training in the Customer Support Domain}
\label{cust_supp_pretrain}

\textbf{Dataset and Triplets Chosen.}
We pre-train \fpdm\ on a subset of the E-Manuals Corpus \citep{nandy-etal-2021-question-answering} - we sample $2,000$ E-Manual triplets, such that, the anchor and positive E-Manuals 
belong to the same product category and the anchor and negative E-Manuals belong to different product categories. The amount of data is a mere $3\%$ of the entire E-Manuals Corpus. 

\noindent\textbf{Hierarchy considered.}
Google Product Taxonomy (GPrT)\footnote{\url{https://support.google.com/merchants/answer/6324436?hl=en}} ($5,583$ possible hierarchies across $7$ levels of hierarchy) is used to obtain hierarchical classification labels using (a single) category of an E-Manual.
This allows similar E-manuals (e.g. `TV' and `Monitor') to have more similar hierarchies compared to dissimilar E-Manuals (e.g. `TV' and `Refrigerator'). 
Details on mapping product category to hierarchy are as follows - It may so happen that the product category of the E-Manual does not have an exact match with any leaf category in the GPrT. In that case, we map it to that leaf category,
where  
 cosine similarity of mean word embeddings~\citep{word2vec} of the product category and the hierarchy's last two entities is the highest. This choice gives qualitatively good mapping when measured using human evaluation.



\subsubsection{Pre-training in the Scientific Domain}
\label{scientific_pretrain}

\textbf{Dataset and Triplets Chosen.}
We pre-train \fpdm~on a subset of the ArXiv - 
we sample $2,000$ triplets of scientific papers 
based on the ``primary category'' assigned to the paper, such that, the anchor and positive papers belong to the same category, and the anchor and negative papers belong to different categories. 
For each such triplet, we add another triplet, {where the positive and anchor samples are swapped}. 
The amount of data used is negligible compared to the $1.14M$ Papers used by \scibert\ \citep{scibert} during its pre-training.
Note that several recent works have used citations as a similarity signal \citep{specter,impr_specter,linkbert}. However, a paper might cite another paper that is not similar in terms of the content. Instead, similarity based on ``primary category'' would more intuitively lead to content-based similarity.  

\noindent\textbf{Hierarchy Considered.}
ArXiv Category Taxonomy\footnote{\url{https://arxiv.org/category_taxonomy}} (consisting of $155$ possible hierarchies across $3$ levels of hierarchy) is used to obtain hierarchical classification labels for each document, where each document is already mapped to its corresponding hierarchy via the taxonomy.


\subsubsection{Pre-training in the Legal Domain}
\label{pretrain_legal}
\textbf{Triplets Chosen.}
We pre-train \fpdm\ on a subset of the EURLEX57K dataset \citep{eurlex} of legislative documents - we sample $2,000$ document triplets based on the list of annotated EUROVOC Concepts\footnote{\url{http://eurovoc.europa.eu/}} assigned to each document, such that, the anchor and positive documents have at least $1$ Concept in common, and the anchor and negative documents have no Concepts in common. We double the number of triplets in a way similar to Scientific Domain.  The amount of data used is negligible compared to the $8$GB of legal contracts used for domain-specific pre-training in \citep{cuad}.

\noindent\textbf{Hierarchy Considered.}
The hierarchical class assignments of the documents in the EUR-Lex Dataset \citep{eurlex_darmstadt} 
(consisting of $343$ possible hierarchies across $4$ levels of hierarchy) are used as hierarchical classification labels, where each document is already mapped to its corresponding hierarchy.

\subsection{Downstream Datasets/Tasks}
\label{downstream}

\if{0}


\noteng{From previous section, context-encoder (although document but it can be used for tokens). We would like to leverage this encoder for the specific downstream tasks.We perform the task of QA on datasets of customer support. So strategy to fine-tune the network with annotated qA. Two strategies -- one is open-domain  which would work for everything SQUAD is a dataset which is a generic dataset, dataspecific Fine tuning. }

\fi

 The efficacy of the pre-training framework is tested through its performance in downstream tasks. 
 We describe those tasks and the corresponding datasets used (The names of all tasks, their corresponding datasets, and domains are listed in Table \ref{tab:appendix_datasets}).   
 

\begin{table}[H]
\small
\centering
\begin{tabular}{c|c|c}
\hline
\textbf{Domain} & \textbf{Task}                                                 & \textbf{Dataset} \\ \hline
\multirow{2}{*}{\begin{tabular}[c]{@{}c@{}}Customer\\ Support\end{tabular}} &
  \begin{tabular}[c]{@{}c@{}}single-span\\ QA\end{tabular} &
  TechQA \\ \cline{2-3} 
 &
  \begin{tabular}[c]{@{}c@{}}multi-span\\ QA\end{tabular} &
  \begin{tabular}[c]{@{}c@{}}S10 QA\\ Dataset\end{tabular} \\ \hline
\multirow{6}{*}{\begin{tabular}[c]{@{}c@{}}Scientific\\ Domain\end{tabular}} &
  \multirow{3}{*}{NER} &
  BC5CDR \\
                &                                                               & JNLPBA           \\
                &                                                               & NCBI-D           \\ \cline{2-3} 
 &
  \multirow{2}{*}{\begin{tabular}[c]{@{}c@{}}Relation\\ Classification\end{tabular}} &
  ChemProt \\
                &                                                               & SciERC           \\ \cline{2-3} 
                & \begin{tabular}[c]{@{}c@{}}Text\\ Classification\end{tabular} & SciCite          \\ \hline
\begin{tabular}[c]{@{}c@{}}Legal\\ Domain\end{tabular} &
  \begin{tabular}[c]{@{}c@{}}Contract \\ Review \\ (Span-based\\ Clause\\ Extraction)\end{tabular} &
  CUAD \\ \hline
\end{tabular}%
\caption{List of all the datasets along with their corresponding tasks and domains.}
\label{tab:appendix_datasets}
\end{table}

\subsubsection{Customer Support}
\label{cust_supp_datasets}

We evaluate \ul{Question Answering} Task on two datasets - single span QA on TechQA Dataset 
and multi-span QA on S10 QA Dataset. The S10 QA Dataset~\citep{nandy-etal-2021-question-answering} consists of $904$ question-answer pairs curated from the Samsung S10 Smartphone E-Manual\footnote{\url{https://bit.ly/36bqs5E}}, along with additional information on the section of the E-Manual containing the answer. 
However, the answer might not be a continuous span, i.e., the answer may be present in the form of non-contiguous sentences of a section. The tasks of section and answer retrieval are performed. The dataset is divided in the ratio of 7:2:1 into training, validation, and test sets, respectively.  

\noindent {\bf TechQA Dataset.} TechQA~\citep{techqa} is a span-based QA dataset with questions from a technical discussion forum and the answers annotated using IBM Technotes, which are documents released to resolve specific issues. The dataset has $600$ training, $310$ dev, and $490$ evaluation QA pairs. Each QA pair is provided with the document that contains the answer, along with $50$ candidate Technotes retrieved using Elasticsearch\footnote{\url{https://www.elastic.co/products/elasticsearch}}.

\noindent {\bf Fine-tuning Setup.}
The fine-tuning is carried out in two stages - first on the SQuAD 2.0 Dataset (inspired by \citep{techqa}), 
 and then on task-specific QA datasets.

\noindent \textbf{Fine-tuning on SQuAD 2.0 \citep{squadv2}.} SQuAD 2.0 is a span-based open-domain reading comprehension dataset, consisting of $130,319$ training, $11,873$ dev, and $8,862$ test QA pairs. Before fine-tuning on the task-specific dataset, we fine-tune the encoder on the SQuAD 2.0 training set, as it has been shown to improve the performance on QA tasks \citep{techqa}. 
The hyperparameters used are the same as mentioned in \citep{squadv2}.

\noindent \textbf{Fine-tuning on TechQA Dataset: }The encoder 
is fine-tuned on the TechQA Dataset with the same training architecture used when fine-tuning on SQuAD 2.0. Since this is a QA task, a question and one of the candidate technotes separated by a special token is the input. If the technote contains the answer, the target output is the start and end token of the answer,  and it is unanswerable otherwise. The hyperparameters used are the ones mentioned in the default implementation\footnote{\url{https://github.com/IBM/techqa} - Apache-2.0 License} of~\citep{techqa}. 

\noindent \textbf{Fine-tuning on S10 QA Dataset: }The S10 Dataset is accompanied by $2$ sub-tasks - (a) \textbf{Section Retrieval} - given the question and top $10$ candidate sections retrieved using BM25 IR Method \citep{bm25}\footnote{BM25 is better than TF-IDF used in \citep{nandy-etal-2021-question-answering}}, the task is to find out the section that contains the answer. (b) \textbf{Answer Retrieval} - Given a question and the relevant E-Manual section, the task is to retrieve the answer to the question. 
For section retrieval, a (question, candidate section) pair separated by special tokens (`[CLS]' and `[SEP]' in case of BERT \citep{bert} and `\textless s\textgreater' and `\textless /s\textgreater' in case of RoBERTa \citep{roberta}) is input to the model, 
and the ground truth is $0/1$ depending on whether the section contains the answer or not. Similarly, in the case of answer retrieval, the question paired with a sentence of the section containing the answer (separated by special tokens) is the input to the model, 
and the ground truth is $0/1$ depending on whether the sentence is a part of the answer or not. In both sub-tasks, the classification token's (`[CLS]' or `\textless s\textgreater') encoder output is fed to a linear layer (followed by Softmax function) to get a probability value. 
Fine-tuning on each of the sub-tasks yields separate models which are used during inference time for completion of the respective task. 

For all the fine-tuning experiments on S10 QA Dataset, we use a batch size of $16$ (except for the pre-trained DeCLUTR model with $\text{DistilRoBERTa}_{\text{BASE}}$ backbone, where a batch size of 32 is used), and train for $4$ epochs with an AdamW optimizer \citep{adamw} and an initial learning rate of $4 \times 10^{-5}$, that decays linearly.

\begin{table}[H]
\small
\centering
\begin{tabular}{l|ccc}
\hline
                                                                                                                                & \textbf{F1}    & \textbf{HA\_F1@1} & \textbf{HA\_F1@5} \\ \hline
 \bert       & \color{red}8.63          & \color{red}16.72             & \color{red}22.52                         \\
                                                                                                        \rbe       & \color{red}13.98          & \color{red}27.1             & \color[HTML]{008000}43.02
                        \\            Longformer & \color{red}15.39 & \color{red}29.82 & \color{red}42                                                                    \\ \embert          & \color{red}10.1  & \color{red}19.56    & \color{red}29.87                       \\
                                                                                                        \emrb       & \color{red}13.62 & \color{red}26.38    & \color{red}38.67              \\
                                                                                                        DeCLUTR                 & \color{red}12.52 & \color{red}24.26    & \color{red}29.59                       \\
                                                                                                        ConSERT                 & \color{red}10.78 & \color{red}20.88    & \color[HTML]{008000}31.55                       \\
                                                                                                        SPECTER                 & \color{red}0.69  & \color{red}1.34     & \color{red}7.24                       \\ \hline
 $\fpdm\textit{(Cus.)}_{BERT}$(hier.)           & \color{red}9.12  & \color{red}17.68    & \color{red}26.52                    \\
                                                                                                        $\fpdm\textit{(Cus.)}_{BERT}$(triplet)                 & \color{red}10.76          & \color{red}20.84             & \color{red}31.81                       \\
                                                                                                        $\fpdm\textit{(Cus.)}_{BERT}$ & \color{red}7.8  & \color{red}15.11    & \color{red}24.78                       \\ \hline 
 $\fpdm\textit{(Cus.)}_{RoBERTa}$(hier.)           & \color{red}13.83 &        \color{red}26.8        & \color{red}37.84                    \\
                                                                                                        $\fpdm\textit{(Cus.)}_{RoBERTa}$(triplet)                 & \color{red}12.93 &        \color{red}25.06        & \color{red}40.84             \\
                                                                                                        $\fpdm\textit{(Cus.)}_{RoBERTa}$ & \color{red}14.89 &        \color{red}28.85 &        \color{red}39.04                       \\ \hline 
\end{tabular}%

\caption{Results for the QA downstream task on the TechQA Dataset, \textbf{without intermediate SQuAD 2.0 fine-tuning} (Values in \textcolor{red}{red}/\textcolor[HTML]{008000}{green} indicate if the values are \textcolor{red}{less than}/\textcolor[HTML]{008000}{greater than} the values got using intermediate SQuAD 2.0 fine-tuning) 
}
\label{tab:techqa_results_no_squad}
\end{table}

Table \ref{tab:techqa_results_no_squad} shows the results on the TechQA Dataset without intermediate fine-tuning on SQuAD 2.0 Dataset. Intermediate SQuAD 2.0 fine-tuning definitively improves results for $6$ out of $8$ baselines, and all the \fpdm~variants. Hence, results without intermediate fine-tuning on SQuAD 2.0 deteriorate.


\subsubsection{Scientific Domain}
\label{scientific_datasets}
We use multiple datasets from {\bf \scibert~Benchmark Datasets} (mentioned in \citep{scibert}) for training and evaluation.
The following downstream tasks and corresponding datasets are used for evaluation - (1) \ul{NER (Named Entity Recognition)}: We use the {\bf BC5CDR} \citep{bc5cdr}, {\bf JNLPBA} \citep{jnlpba}, and {\bf NCBI-Disease} \citep{ncbi} NER Datasets of the Biomedical Domain. (2) \ul{REL (Relation Classification)}: This task predicts the type of relation between entities. The {\bf ChemProt Dataset} \citep{chemprot} from the Biomedical Domain and {\bf SciERC Dataset} \citep{scierc} from the Computer Science Domain are used for evaluation. (3) \ul{CLS (Text Classification):} {\bf SciCite Dataset} \citep{scicite} gathered from Multiple Domains is used. 

\noindent {\bf Fine-tuning Setup.} 
We fine-tune and evaluate on the downstream tasks mentioned above. The hyperparameters are the same as that in \citep{scibert}.

\subsubsection{Legal Domain}
\label{cuad_desc}

\textbf{CUAD} (Contract Understanding Atticus Dataset) \citep{cuad} is used, which is annotated by legal experts for the \ul{task of Legal Contract Review}. It consists of $13,101$ clauses across $41$ types of clauses annotated from $510$ contracts. Given a contract, for each type of clause, the task requires extracting relevant clauses as spans of text related to the clause type. The dataset is split 80/20 into train/test, with a small validation set for the preliminary experiments to perform hyperparameter grid search.


\noindent {\bf Fine-tuning Setup.}
We fine-tune and evaluate on the Contract Review Task on CUAD. The hyperparameters are the same as that in \citep{cuad}.

\subsection{Experiments and Results}
\label{expts_results_section}

To assess the performance of our proposed methods, we fine-tune and evaluate these methods and baselines on the datasets described in Section \ref{downstream},
 and draw inferences. In all these experiments, we add variations by considering each of the two losses of \fpdm\ separately i.e. we use only Triplet Loss ($triplet$) and only Hierarchical Classification Loss ($hier.$). 

 




\subsubsection{Customer Support Domain}




\if{0}
\noindent{\bf Evaluation Metrics.} For the S10 Dataset, the evaluation metrics for the downstream tasks of Section Retrieval and Answer Retrieval are as follows:
\noindent \textbf{Answer Retrieval} - 
HA\_F1@1 reported for TechQA Dataset is also reported for S10 QA Dataset. However, we do not report the F1 and HA\_F1@5
metrics for the S10 Dataset, as a single answer is retrieved per question, rather than multiple answers with corresponding scores. The other metrics reported are (a).Exact Match, which is the fraction of questions for which the retrieved answer exactly matches the ground truth answer; (b). ROUGE-L \citep{rouge}, which is an F1-measure evaluation metric calculated on the basis of the longest common subsequence between the retrieved answer and the ground truth; (c). Sentence and Word Mover Similarity \citep{swms} - GloVe word vectors~\citep{glove} are weighed by the individual word frequencies to get sentence embeddings, and sentence embeddings are weighted by the sentence lengths to get the final embedding. A Linear Programming Solution is worked out to measure the distance between the embedding vectors of the retrieved answer and the ground truth.  EM, ROUGE-L F1, and S+WMS metrics, as a considerable number of questions are unanswerable ($150$ out of $600$ questions in the training set and $150$ out of $310$ questions in the development set are unanswerable), and these metrics make sense when each question has a ground truth answer.
    
    \noindent \textbf{Section Retrieval} - HITS@K, which is equal to the percentage of the questions for which, the section containing the ground truth answer is one of the top $K$ retrieved sections. We report values for $K = 1$ and $K = 3$.
    
    
\fi


\textbf{Baselines: }We compare our pre-training approach to $3$ types of pre-training baselines described below. For the sake of completeness, we also compare with baselines using span/sentence-level supervision signals. Domain-specific Continual Pre-training is carried out  on the corpus of E-Manuals for all baselines (except \bert, \rbe, and Longformer). 
\\\noindent \textbf{(1) Pre-training using masked language modeling (MLM) and/or Next Sentence Prediction (NSP)}: We use \bert~\citep{bert}, \rbe~\citep{roberta}, $\text{LinkBERT}_{\text{BASE}}$ \cite{linkbert}, Longformer \citep{longformer}, 
\embert and \emrb \citep{nandy-etal-2021-question-answering} (domain continual pre-training of \bert \citep{bert} and \rbe \citep{roberta}, respectively, on the entire E-Manuals corpus). 
\noindent\textbf{(2) Using intra-document contrastive learning}: DeCLUTR \citep{declutr} and ConSERT \citep{consert} are the intra-document contrastive learning methods. 
\noindent\textbf{(3) Using inter-document contrastive learning}: SPECTER \citep{specter} is the inter-document contrastive learning baseline used. When pre-training on E-Manuals, instead of initializing the encoder with SciBERT \citep{scibert} (as in \citep{specter}),   we initialize  the model using \embert \citep{nandy-etal-2021-question-answering}, sample about the same number of E-Manual triplets stated in \citep{specter} as inputs (using product category information), and use the first $512$ tokens per input E-Manual. 

\begin{table}[!htb]
\centering
\small
\begin{tabular}{l|ccc}
\hline
                                                                                                                                & \textbf{F1}    & \textbf{HA\_F1@1} & \textbf{HA\_F1@5} \\ \hline
 \bert       & 13.67          & 26.49             & 36.14                         \\
                                                                                                        \rbe       & 16.46          & 31.89             & 42.4
                                    \\    $\text{LinkBERT}_{\text{BASE}}$ & 14.24 & 27.59 & 36.77                       \\       Longformer & 16.57 & 32.1 & 42.66                                  \\ \embert          & 13.41          & 25.98             & 36.69                       \\
                                                                                                        \emrb       & 16.04          & 31.08             & 44.71              \\
                                                                                                        DeCLUTR                 & 15.11          & 29.28             & 38.93                       \\
                                                                                                        ConSERT                 & 11.12          & 21.54             & 30.37                       \\
                                                                                                        SPECTER                 & 12.92          & 25.03             & 34.74                       \\ 
 $\fpdm\textit{(Cus.)}_{BERT}$(hier.)           & 14.19          & 27.49             & 36.62                    \\
                                                                                                        $\fpdm\textit{(Cus.)}_{BERT}$(triplet)                 & 14.47          & 28.04             & 37.21                       \\
                                                                                                        $\fpdm\textit{(Cus.)}_{BERT}$ & 14.56          & 28.2              & 35.54                       \\ \hline 
 $\fpdm\textit{(Cus.)}_{RoBERTa}$(hier.)           & 16.52         & 32.00               & 44.77                    \\
                                                                                                        $\fpdm\textit{(Cus.)}_{RoBERTa}$(triplet)                 & 16.39          & 31.76             & \textbf{46.59}             \\
                                                                                                        $\fpdm\textit{(Cus.)}_{RoBERTa}$ & \textbf{17.52} & \textbf{33.94}    & 44.96                      \\ \hline 
  
\end{tabular}%
\caption{Results for the QA task on the TechQA Dataset. 
}
\label{tab:techqa_results}
\end{table}







\noindent{\bf Performance on TechQA Dataset } The answer-retrieval performance on the development set (as per \citep{techqa}) is reported in Table~\ref{tab:techqa_results}. The model gives five candidate answers per question and corresponding confidence scores. Each answer is assigned an `evaluation score' - If the confidence score is below a threshold provided by the model, `evaluation score' is $1$ if the question is actually unanswerable, and $0$ otherwise.  However, if the confidence score is above the threshold, the `evaluation score' is character F1 between the predicted answer and ground truth and $0$ if the question is actually unanswerable. 
The evaluation metrics used, as mentioned in ~\citep{techqa}\footnote{We do not use BEST\_F1, as a threshold is tuned on the dev. set using F1 score, which is not realistic}, are (a). \textbf{F1} - `evaluation score' for the predicted answer (with the highest confidence score) averaged across all questions.
    (b). \textbf{HA\_F1@1} -  similar to F1, except that, the averaging is done on the answerable question set ($160$ out of $310$ questions in the dev set are answerable).
    (c). \textbf{HA\_F1@5} - macro average of the 
    5 best candidate answers per question, averaged across the answerable question set.

From the results in Table~\ref{tab:techqa_results}, we can infer - (1). Among the baselines, 
(a) Longformer gives the best F1 and HA\_F1@1 and the second-best HA\_F1@5. This is because of the long sequence length of $4,096$ compared to $512$ of other models\footnote{For completeness, we have also continually pre-trained Longformer on the data used by \fpdm, and it shows inferior results to Longformer on 2/3 metrics due to the data being insufficient to adapt Longformer.}.
(b) SPECTER does not perform well, even though it uses document-level supervision, as it cannot accommodate the entire document within $512$ tokens, so only the first $512$ tokens are used which does not help much in learning. 
{(c) ConSERT performs contrastive learning on sentence inputs, prohibiting it from learning context beyond a single sentence (unlike \fpdm\ that learns inter-sentence context during pre-training due to its hierarchical architecture), thus reducing performance on QA tasks.}
(d) In general, contrastive learning baselines perform inferior to those using MLM/NSP. (2). $\fpdm\textit{(Cus.)}_{BERT}$ variants perform better than BERT-based baselines, 
and $\fpdm\textit{(Cus.)}_{RoBERTa}$ variants than almost all RoBERTa-based baselines,
suggesting that our proposed pre-training methods are better than that of baselines. (3) $\fpdm\textit{(Cus.)}_{RoBERTa}$ variants perform better than $\fpdm\textit{(Cus.)}_{BERT}$ variants, as RoBERTa \citep{roberta} performs better than BERT \citep{bert} in span-based QA tasks such as SQuAD \citep{squadv2, squadv1}.
(4) $\fpdm\textit{(Cus.)}_{RoBERTa}$ performs the best of all models {
in F1 and HA\_F1@1} and the second-best in HA\_F1@5. $\fpdm\textit{(Cus.)}_{RoBERTa}$ performs around $6\%$ \ul{better than the best baseline Longformer} both in terms of F1 and HA\_F1@1 (even though Longformer has a long sequence length, it is not able to encode most documents properly). 
 


\noindent {\bf Performance on the S10 QA Dataset } Table~\ref{tab:s10_downstream} shows the performance of baselines and proposed variants on Section Retrieval and Answer Retrieval tasks on S10 QA Dataset. Results are reported on the test set, similar to \citep{nandy-etal-2021-question-answering}.
For \textbf{Section Retrieval} we report HITS@K - the percentage of questions for which, the section containing the ground truth answer is one of the top $K$ retrieved sections. We report values for $K = 1, 3$.
In \textbf{Answer Retrieval} a single answer is retrieved, hence  HA\_F1@1 is reported. 
The other metrics reported are 
(a). ROUGE-L \footnote{used \url{https://pypi.org/project/py-rouge/}} \citep{rouge}, 
and (b). Sentence and Word Mover Similarity (S+WMS) \footnote{used \url{https://github.com/eaclark07/sms}} \citep{swms}\footnote{ROUGE-L F1, S+WMS are reported, as all questions in the S10 QA Dataset are answerable, and these metrics make sense when each question has a ground truth answer. 
}. 
    
    

We draw the following inferences from Table~\ref{tab:s10_downstream} -
(1) Longformer  does not perform well, as global attention does not help in learning local contexts required for answer retrieval.  (2) Among the baselines, \emrb gives the best HITS@1, \rbe gives the best ROUGE-L F1, and DeCLUTR gives the best S+WMS score and HA\_F1@1. This shows that MLM and span-based contrastive learning help extract non-contiguous answer spans.  (3) Similar to TechQA, $\fpdm\textit{(Cus.)}_{RoBERTa}$ variants perform better than $\fpdm\textit{(Cus.)}_{BERT}$ variants. (4) Compared to TechQA, HA\_F1@1 scores on S10 QA Dataset are better, as answering questions from a single device is easier than answering questions from diverse sources. (5) In Section Retrieval, $\fpdm\textit{(Cus.)}_{RoBERTa}$ gives the best HITS@1, suggesting that, pre-training using document-level supervision helps generalize to a device not seen during pre-training. (6) \ul{$\fpdm\textit{(Cus.)}_{RoBERTa}$ gives the best ROUGE-L F1 and the second-best S+WMS score}, while \ul{$\fpdm\textit{(Cus.)}_{RoBERTa}(hier.)$ gives the best S+WMS score, and the second-best ROUGE-L F1 and HA\_F1@1}, as mapping documents to hierarchical labels during pre-training can generalize to the context of a device E-Manual not seen during pre-training. The hierarchy is particularly robust due to the variety in hierarchical labels.
Combining it with triplet loss improves the lexical context, as can be seen from the value of ROUGE-L F1. 

\begin{table}[!htb]
\centering
\small
\begin{tabular}{l|cc|ccc}
\hline
   &
  \multicolumn{2}{c|}{\textbf{HITS@K}} &
  \multicolumn{3}{c}{\textbf{Answer Retrieval}} \\ \cline{2-6} 
 
   &
  $K=1$ &
  $K=3$ &
  \textbf{\begin{tabular}[c]{@{}c@{}}ROUGE\\-L F1\end{tabular}} &
  \textbf{\begin{tabular}[c]{@{}c@{}}S+\\WMS\end{tabular}} &
  \textbf{\begin{tabular}[c]{@{}c@{}}HA\_\\F1@1\end{tabular}} \\ \hline

  \bert &
  76.67 &
  91.11 &
  0.792 &
  0.411 &
  44.87 \\
\rbe &
  80 &
  \textbf{93.33} &
  0.812 &
  0.454 &
  45.39 \\
  Longformer & 75.56 &\textbf{93.33} & 0.768 & 0.415 & 41.1
  \\
\embert &
  \ul{81.11} &
  \textbf{93.33} &
  0.8 &
  0.429 &
  44.25 \\
\emrb &
  \textbf{82.22} &
  \textbf{93.33} &
  \ul{0.82} &
  0.444 &
  44.73 \\
  DeCLUTr &
  76.67 &
  \ul{92.22} &
  0.818 &
  0.455 &
  \textbf{46.71} 
  \\
  ConSERT &
  78.89 &
  \ul{92.22} &
  0.778 &
  0.389 &
  40.85 \\
  SPECTER &
  77.78 &
  \textbf{93.33} &
  0.802 &
  0.429 &
  43.59 \\
  \hline
  $\fpdm\textit{(Cus.)}_{BERT}$(hier.) &
  \ul{81.11} &
  \textbf{93.33} &
  0.791 &
  0.427 &
  43.18 \\
  $\fpdm\textit{(Cus.)}_{BERT}$(triplet) &
  77.78 &
  \textbf{93.33} &
  0.798 &
  0.419 &
  42.93 \\
  $\fpdm\textit{(Cus.)}_{BERT}$ &
  78.89 &
  \textbf{93.33} &
  0.79 &
  0.412 &
  41.75 \\ \hline
  $\fpdm\textit{(Cus.)}_{RoBERTa}$(hier.) &
  78.89 &
  \ul{92.22} &
  \ul{0.82} &
  \textbf{0.478} &
  \ul{46.69} \\
  
  $\fpdm\textit{(Cus.)}_{RoBERTa}$(triplet)&
  80 &
  \textbf{93.33} &
  0.811 &
  0.437 &
  43.78 \\
  $\fpdm\textit{(Cus.)}_{RoBERTa}$ &
  \textbf{82.22} &
  \textbf{93.33} &
  \textbf{0.828} &
  \ul{0.463} &
  46.22 \\ \hline
\end{tabular}%
\caption{Results on the S10 QA Dataset (Best value for each metric is marked in \textbf{bold}, while the second-best value is underlined). 
}
\label{tab:s10_downstream}
\end{table}


Additionally, we perform a qualitative analysis as follows -

\subsubsection*{\bf Qualitative Analysis of answers predicted by a proposed variant and a baseline}

We discuss qualitative results with $2$ questions from TechQA Dataset and $1$ question from S10 QA Dataset and the answers  $\fpdm_{RoBERTa}$ and a consistently well-performing baseline \emrb\footnote{Note that even though Longformer performs well on TechQA, it does not perform well on S10 QA Dataset. For compactness, we chose only one consistently well performing baseline. However, the illustrations will be similar.} provide for each question. These questions, ground truth and predicted answers are listed in Table \ref{tab:qual_analysis_full}. 
 The first question is a procedural question (`How' type), where both models give extra information w.r.t the ground truth. However, $\fpdm_{RoBERTa}$  performs better in extracting the exact number corresponding to the `Fix' which \emrb misses. 
The second question is in essence two questions together where one is  procedural (`How type') and the other is  factual (`Is' type) question. Both the models output short answers that have minimal overlap with the ground truth, suggesting that it is difficult to answer multiple questions of different types at one go. However, $\fpdm_{RoBERTa}$ is nearer to the answer, as it suggests the issue is  related to `WS-Proxies' (mentioned in the ground truth), but that does not appear in the baseline's answer.  The third question is a location-based question (`Where' type). $\fpdm_{RoBERTa}$ answers it almost correctly, with just some extra information on the paragraph containing the answer, whereas the baseline confuses `fingerprint list' for `fingerprint recognition'.
 The observations point to the proposition that 
 \textbf{$\fpdm_{RoBERTa}$ performs better} 
 \textbf{at extracting numerical entities, tackling multiple questions in a sample, and answering location-based questions.}
 
\begin{table}[H]
\centering
{%
\scriptsize
\begin{tabular}{p{0.06\textwidth}p{0.23\textwidth}p{0.18\textwidth}p{0.2\textwidth}p{0.2\textwidth}}
\hline
\textbf{Dataset} & \textbf{Question} & \textbf{Ground Truth Answer} & \fpdm$(Cus.)_{RoBERTa}$ & \emrb \\ \hline
                                 & We are using Portal Server 8.5 and when starting the Portal server we see following error:\textbackslash{}n\textbackslash{}n0000005e MBeanStarter E  com.ibm.wps.scripting.server. MBeanStarter loadExtensions failed to load extension: key: ServerExt.applications / value: com.ibm.wps.scripting.server. ApplicationServerExtensions How can we resolve this error?  
                                 & A code fix for this issue is integrated into the WebSphere\textbackslash{}n   Portal \& WCM Combined Cumulative Fix 05 (PI31198 {[}http://www-01.ibm.com/support/ docview.wss? 
 uid=swg1PI31198{]}) for Portal 8.5.0.0 available from Fix Central:
                                 & \color[HTML]{008000}{A code fix for this issue is integrated into} \color[HTML]{008000}{the WebSphere\textbackslash{}n   Portal \& WCM Combined}\color[HTML]{008000}{Cumulative Fix 05 (PI31198 {[}http://www-01} \color[HTML]{008000}{.ibm.com/support/docview. wss?uid=swg1PI31198{]})} \color[HTML]{008000}{for Portal\textbackslash{}n   8.5.0.0 available from Fix} \color[HTML]{008000}{Central:} \textcolor{red}{$<$LONG URL$>$}
                                 & \color[HTML]{008000}{A code fix for this issue is integrated into} \color[HTML]{008000}{the WebSphere\textbackslash{}n   Portal \& WCM Combined} \color[HTML]{008000}{Cumulative Fix \textcolor{red}{06} (\textcolor{red}{PI36060} {[}http://www-01} \color[HTML]{008000}{.ibm.com/support/docview. wss?uid=swg1\textcolor{red}{PI36060}{]})} \color[HTML]{008000}{for Portal\textbackslash{}n   8.5.0.0 available from Fix}\color[HTML]{008000}{ Central:} 
                    \textcolor{red}{$<$LONG URL$>$}
                                 \\
                                 
TechQA & I have made changes to a WSDL stored in DP local filesystem. How can I make the WSP reflect this change since DataPower Gateway 7.1.0 WebService Proxy WebGUI doesn't offer the \textbackslash{}"Refresh\textbackslash{}" button anymore? Is there a best practice to refresh the WSP if I modified my WSDL?                                                            & In a \textbf{WS Proxy}, you can refresh WSDL from an URL using WSDL Cache policy. However, if the WSDL is hosted on the DataPower appliance, such as in local:///, rather than on an external URL, the WSDL Cache Policy does not apply. For instance, changes made to local:///test.wsdl are not picked up by \textbf{WS Proxy} .... To refresh a WSDL in the local:/// directory, disable and re-enable the service. & {\color[HTML]{FE0000} To minimize the impact of this issue, consider creating additional \textbf{WS-Proxi}es to reduce the number of WSDLs per proxy.}                                                                                                                                                                                                                                                                                                                                                                                                                                                                        & {\color[HTML]{FE0000} Add/remove the WSDL from the WSP Gateway each time you change the WSDL. 2) Add one char to the user summary and then backspace it. The apply button will be enabled now. 3) Add a WSDL Cache Policy.}\\                                                                                                                                                                                                                                                                                                                                                                                       \hline
S10 QA Dataset                   & I need the registered fingerprint list. Where can I find this?                                                                                                                                                                                                                                                                                                                      & From Settings, tap Biometrics and security \textgreater Fingerprints for the following options: The list of registered fingerprints is at the top of this list. You can tap a fingerprint to remove or rename it.                                                                                                                                                                                                                                                                                                                                                                                                                                                                                                                                                              & \textcolor{red}{Add, delete, and rename fingerprints.} \color[HTML]{008000}{From} \color[HTML]{008000}{Settings, tap Biometrics and security \textgreater} \color[HTML]{008000}{Fingerprints for the following options: The} \color[HTML]{008000}{list of registered fingerprints is at the top of} \color[HTML]{008000}{this list. You can tap} \color[HTML]{008000}{a fingerprint to remove or rename it.}                                                                                                                                                                                                                                                                                                                                                          &\textcolor{red}{Use fingerprint recognition to verify your identity in supported apps and actions. From Settings, tap Biometrics and security \textgreater Fingerprints. This is not available on the Galaxy S10e. This is only available on the Galaxy S10e.}                                                                                                                                           
\\ \hline

\end{tabular}%
}
\caption{Qualitative Analysis of answers predicted by $\fpdm\textit{(Cus.)}_{RoBERTa}$ and the \emrb baseline on the TechQA and S10 QA Datasets. (The parts in {\color[HTML]{008000}green} overlap with the ground truth, and the parts in {\color[HTML]{FF0000}red} do not overlap.)}
\label{tab:qual_analysis_full}
\end{table}

In an effort to understand the reason behind \fpdm\ being better at extracting numerical entities or answering location-based questions, we see how well are such entities shared by anchor and positive documents compared to anchor and negative documents in Table \ref{tab:appendix_qual_ents}.

\begin{table}[H]
\scriptsize
\centering
\begin{tabular}{c|ccc}
\hline
 &
  \textbf{\begin{tabular}[c]{@{}c@{}}Number of common entities\\between anchor and positive\end{tabular}} &
  \textbf{\begin{tabular}[c]{@{}c@{}}Number of common entities\\between anchor and negative\end{tabular}} & \textbf{\begin{tabular}[c]{@{}c@{}}Number of common entities\\in (anchor, positive) and\\not in negative\end{tabular}} \\ \hline
Numerical &
 20.7  & 10.2 & 13.3
   \\
Noun Phrase & 61.5
    & 6.6 & 57.9
   \\ \hline
\end{tabular}%
\caption{Analysis of the distribution of numerical and noun phrase entities across document triplets}
\label{tab:appendix_qual_ents}
\end{table}

We observe that overlap between anchor and positive is more than that between anchor and negative. Also, number of entities in (positive, anchor) and not in negative is more than the number of common entities between anchor and negative. Hence, numerical entities and locations (subset of noun phrases) are shared across highly similar documents, which is captured in the contrastive learning task performed during pre-training \fpdm. Hence, \fpdm\ is proficient at answering numerical entity and location-based questions.

\subsubsection{Scientific Domain}
\label{sci_domain_exps}

\begin{table}[!thb]
	\centering
        \small
\begin{tabular}{lllc|ccc}
\hline
\textbf{Field}       & \textbf{Task}        & \textbf{Dataset} & \scibert & \begin{tabular}[c]{@{}c@{}}\fpdm\\\textit{\textbf{(triplet)}}\end{tabular} & \begin{tabular}[c]{@{}c@{}}\fpdm\\\textbf{\textit{(hier.)}}\end{tabular} & \fpdm \\ \hline
\multirow{4}{*}{BIO} & \multirow{3}{*}{NER} & BC5CDR           & 85.55          & 87.7 & \textbf{87.94}    & 87.81                 \\
      &     & JNLPBA & 59.5  &  75.86 & \textbf{75.97} & 75.84 \\
      &     & NCBI-D & \textbf{91.03} &   84.15 & 87.81 &  84.33 \\
      & REL & ChemProt  & 78.55  &  75.12 & 80.28 & \textbf{80.48} \\
      \hline
CS   & REL & SciERC       & 74.3  &  75.4 & 75.62 & \textbf{78.95} \\
\hline
Multi & CLS & SciCite      & 84.44  &  84.31 & \textbf{84.48} &  83.59\\
\hline
\end{tabular}

	\caption{$\fpdm(Sci.)_{BERT}$ and its variants vs. \scibert\ in tasks presented in \citep{scibert}. Following \citep{scibert}, we report macro F1 for NER (span-level), and for REL and CLS (sentence-level), except for ChemProt, where we report micro F1.}
	\label{tab:scibert_paper_tasks}
\end{table}

\noindent \textbf{Baselines: }\scibert\ \citep{scibert} (pre-trained using  MLM and NSP on a huge scientific corpus)\footnote{vocabulary used for \scibert\ is same as that of \bert for consistency among \scibert\ and \fpdm\ variants. Specifically, we use this model as \scibert\ - \url{https://s3-us-west-2.amazonaws.com/ai2-s2-research/scibert/huggingface_pytorch/scibert_basevocab_uncased.tar}}. 

\noindent \textbf{Performance on Different Datasets } We fine-tune and evaluate on the datasets mentioned in Section \ref{scientific_datasets}. The results on the test set for each task are shown in Table \ref{tab:scibert_paper_tasks}. We see that $\fpdm(Sci.)_{BERT}$ performs better than \scibert\ on $4$ out of $6$ datasets, and performs the best on the Relation Classification Tasks. However, $\fpdm(Sci.)_{BERT}(hier.)$ performs the best on $3$ datasets with NER and text classification tasks, as (1) fine-grained NER benefits from fine-grained hierarchical information, and (2) text classification dataset has samples from multiple domains, where diversity in the hierarchical categories helps. 

\noindent \textbf{Using Citations as a similarity signal. }Since recent works have used citations as a similarity signal, we report the performance of \fpdm\ using citations as a similarity signal in Table \ref{tab:appendix_scibert_paper_tasks}. This gives a satisfactory performance, showing that \fpdm\ works on different metadata types. However, on average, a system using citations does not perform as well as when using ``primary category". In line with the recent works on Contrastive Learning, we apply \fpdm\ on triplets sampled using citations as a similarity signal and denote it as $\fpdm\textit{(Sci.-Cit.)}_{BERT}$.
We can see in Table \ref{tab:appendix_scibert_paper_tasks} that on an average, $\fpdm\textit{(Sci.)}_{BERT}$ performs better than $\fpdm\textit{(Sci.-Cit.)}_{BERT}$.

\begin{table}[H]
\small
\centering

\begin{tabular}{lllccc}
\hline
\textbf{Field}       & \textbf{Task}        & \textbf{Dataset} & $\fpdm\textit{(Sci.-Cit.)}_{BERT}$  & $\fpdm\textit{(Sci.)}_{BERT}$ \\ \hline
\multirow{4}{*}{BIO} & \multirow{3}{*}{NER} & BC5CDR           &   87.55  & 87.81                 \\
      &     & JNLPBA & 75.9 & 75.84 \\
      &     & NCBI-D & 85.12 &  84.33 \\
      & REL & ChemProt  & 73.8 & 80.48 \\
      \hline
CS   & REL & SciERC       & 80.8 & 78.95 \\
\hline
Multi & CLS & SciCite      & 84.13 &  83.59\\
\hline
 &  &  AVERAGE & 81.22 & \textbf{81.83} \\ \hline
\end{tabular}
\caption{$\fpdm\textit{(Sci.)}_{BERT}$ vs. $\fpdm\textit{(Sci.-Cit.)}_{BERT}$ in tasks presented in \citep{scibert}. We report macro F1 for NER (span-level), and for REL and CLS (sentence-level), except for ChemProt, where we report micro F1.}
\label{tab:appendix_scibert_paper_tasks}
\end{table}






\subsubsection{Legal Domain}


\textbf{Baselines: } We use baselines from \citep{cuad} - \bert, \rbe, \rbe + Contracts Pre-training (domain-specific pre-training of RoBERTa-BASE on \~8GB of unlabeled contracts collected from the EDGAR database). Also, we use CDLM \cite{cdlm}, LEGAL-BERT-FP \citep{legalbert}, and LEGAL-RoBERTa-BASE \citep{legalroberta} as additional baselines.

\subsubsection*{\bf Performance on CUAD Dataset}

\begin{table}[!thb]
\centering
\small
\begin{tabular}{l|c|c}

\hline \textbf{Model} &
              \multicolumn{1}{c|}{\textbf{AUPR}}                        & \begin{tabular}[c]{@{}c@{}}\textbf{Precision@}\\ \textbf{80\% Recall})\end{tabular} \\ \hline

\bert & 32.4  & 8.2 \\
LEGAL-BERT-FP & 32.6 & 21.16 \\
\rbe & 42.6  & 31.1 \\
LEGAL-RoBERTa-BASE & 42.9 & 31.7 \\
\rbe + Contracts Pre-training & {\bf 45.2}  & 34.1 \\
CDLM & 43.2 & {\bf 34.6}                  \\ 
\hline
$\fpdm(Leg.)_{BERT}(triplet)$ &   32.5   & 8.3                  \\
$\fpdm(Leg.)_{BERT}(hier.)$ &   32.8   & 9.4                  \\
$\fpdm(Leg.)_{BERT}$ &   32.6   & 9.4                  \\
$\fpdm(Leg.)_{RoBERTa}(triplet)$ & 42.4  & 32.7                  \\ 
$\fpdm(Leg.)_{RoBERTa}(hier.)$ & 42  & 32.3                  \\ 
$\fpdm(Leg.)_{RoBERTa}$ & 44.8  & {\bf 34.6}                  \\ 
\hline
\end{tabular}%

\caption{$\fpdm(Leg.)$ and its variants vs. baselines in the Contract Review task on CUAD (AUPR - Area Under Precision-Recall Curve).}
\label{tab:cuad_results}
\end{table}

{CUAD exhibits class imbalance, rendering AUPR (Area Under Precision-Recall) and Precision@80\% Recall as suitable metrics. Furthermore, AUPR effectively encapsulates model performance across various confidence thresholds.}
From Table \ref{tab:cuad_results}, we infer - (1) All $\fpdm(Leg.)_{BERT}$ variants perform better than $\text{BERT}_{\text{BASE}}$, and $\fpdm(Leg.)_{RoBERTa}$ performs better than \rbe and Legal-RoBERTa-BASE (2) $\fpdm(Leg.)_{RoBERTa}$ performs better than CDLM, even though CDLM has a long sequence length of 4096 (3) $\fpdm(Leg.)_{RoBERTa}$ gives the best Precision@$80\%$ Recall, and second-best AUPR, 
even though it uses negligible domain-specific pre-training data compared to baselines.

\noindent{\textbf{Summary of the Experiments and Results.}} Note that although \fpdm\ uses document information, it does not use the information derived from MLM during continual pre-training that many other conventional domain-specific baselines use. Therefore, we maintain that our approach is both equitable and innovative when compared to the baselines. We observe that across various domains and different types of generalization, \fpdm\ typically outperforms (albeit modestly) the baselines, and in cases where it falls short, the difference is marginal. This happens despite using much less compute which is elaborated in Section \ref{pretraincompute}. 




\subsubsection{Ablation Analysis}

 We perform the following ablations on $\fpdm(Cus.)_{RoBERTa}$ - (1) We pre-train both the lower and higher-level encoders and fine-tune the lower encoder. This is referred to as $\fpdm(Cus.)_{RoBERTa}(FULL)$ (2) We replace the lower encoder sRoBERTa (sentence transformer) with RoBERTa-BASE (still keeping its weights frozen) and refer to it as $\fpdm(Cus.)_{RoBERTa} (lower-RoBERTa)$.

\begin{table}[H]
\centering
\small
\begin{tabular}{l|ccc}
\hline
                                                                                                                                & \textbf{F1}    & \textbf{HA\_F1@1} & \textbf{HA\_F1@5} \\ \hline
                                                                                                        
                                                                                                        $\fpdm\textit{(Cus.)}_{RoBERTa}$ (FULL) & 17.4	& 33.71	& \textbf{46.23}                      \\ 
                                                                                                        
                                                                                                        $\fpdm\textit{(Cus.)}_{RoBERTa}$ (lower-RoBERTa) & 15.76 &	30.54	& 42.52                      \\ 
                                                                                                        $\fpdm\textit{(Cus.)}_{RoBERTa}$ & \textbf{17.52} & \textbf{33.94}    & 44.96                      \\ \hline                                                                                                        
                                                                                                        
\end{tabular}%
\caption{Additional Ablation Analysis on TechQA Dataset.} 
\label{tab:techqa_additional_ablation}
\end{table}

Table \ref{tab:techqa_additional_ablation} shows the results corresponding to the ablations and \fpdm\ on TechQA Dataset. We can see that - (1) \fpdm\ performs better than $\fpdm(Cus.)_{RoBERTa} (lower-RoBERTa)$ on all 3 metrics, and gives better F1 and HA\_F1@1 than $\fpdm(Cus.)_{RoBERTa}(FULL)$ (2) Pre-training both lower and higher-level encoders (entire hierarchical architecture), followed by fine-tuning the lower encoder worsens performance, suggesting - higher-level encoder learns better task-specific features (3) replacing sBERT/sRoBERTa with BERT/RoBERTa worsens performance, suggesting - sentence transformers provide effective sentence embeddings.

\noindent \textbf{Comparison with GPT-3.5}

We compare \fpdm\ with GPT-3.5 in the zero and one-shot settings for some tasks in the Scientific Domain in Tables \ref{tab:Sci_chatgpt_zero} and \ref{tab:Sci_chatgpt_one} respectively. We can see that our proposed \fpdm\ performs much better compared to the highly capable and much larger GPT-3.5 in both zero and one-shot settings.

\begin{table}[H]
\small
	\centering
\begin{tabular}{lllcc}
\hline
\textbf{Field}       & \textbf{Task}        & \textbf{Dataset} &  \textbf{\begin{tabular}[c]{@{}c@{}}$\fpdm(Sci.)_{BERT}$\end{tabular}} & \textbf{\begin{tabular}[c]{@{}c@{}}GPT-3.5 (Zero-Shot)\end{tabular}} \\ \hline
\multirow{4}{*}{BIO} & \multirow{3}{*}{NER} & BC5CDR         &   \textbf{87.81}          & 56.04 (-36.18\%)       \\
      &     & JNLPBA &  \textbf{75.84} & 41.25 (-45.61\%) \\
      &     & NCBI-D &   \textbf{84.33} &  50.49 (-40.13\%) \\

      & REL & ChemProt  &  \textbf{80.48} & 34.16 (-57.56\%) \\
      \hline


\end{tabular}
	\caption{Results of \fpdm\ vs. zero-shot GPT-3.5  on some of the tasks presented in \citep{scibert}.}
	\label{tab:Sci_chatgpt_zero}
\end{table}

\begin{table}[H]
\small
	\centering
\begin{tabular}{lllcc}
\hline
\textbf{Field}       & \textbf{Task}        & \textbf{Dataset} &  \textbf{\begin{tabular}[c]{@{}c@{}}$\fpdm(Sci.)_{BERT}$\end{tabular}} & \textbf{\begin{tabular}[c]{@{}c@{}}GPT-3.5 (One-Shot)\end{tabular}} \\ \hline

BIO      & REL & ChemProt  &  \textbf{80.48} & 48.64 (-39.56\%) \\
      \hline


\end{tabular}
	\caption{Results of \fpdm\ vs. one-shot GPT-3.5  on some of the tasks presented in \citep{scibert}.}
	\label{tab:Sci_chatgpt_one}
\end{table}

\subsubsection{Utility of the pre-training losses: Examples}
\label{section:utility}

\begin{table}[H]
\small
\centering
\resizebox{0.9\textwidth}{!}{%
\begin{tabular}
{p{0.05\textwidth}|p{0.09\textwidth}|p{0.4\textwidth}|p{0.4\textwidth}}
\hline
 & { Dataset} & \centering\arraybackslash{\textbf{Triplet Loss is beneficial}} & \centering\arraybackslash{\textbf{Hierarchical Loss is beneficial}} \\ \hline
\textbf{Cus.} & S10 QA (QA) & Q. How can I enable the accidental touch protection ? & Q. I need the registered fingerprint list. Where can I find this?\\ \hline 
   \multicolumn{2}{c|}{Reasons} & ``accidental touch'' benefits from triplets having anchor and positive as Touch-based device E-Manuals, and negative as an E-Manual of a device without touch screen. &``fingerprint'' benefits from multiple hierarchies with ``Biometric Monitors''. \\ \hline
  \hline
\textbf{Sci.} & SciCite (Text Classification) & A primary benefit of these models is the inclusion of variability in model parameters (Parnell et al. 2010). \textbf{Output - ``background''} & The SVR can be considered as a novel training technique; the following section presents a concise introduction to the SVR [33, 35, 38]. \textbf{Output - ``background''}\\ \hline
 \multicolumn{2}{c|} {Reasons} & Using triplets with anchor and positive belonging to ``Machine Learning" help in classifying the text as ``background", as ``model parameters" is a common term used in ``Machine Learning" papers.  & Although the first sentence could lead to the inference that ``SVR" is a new method, other papers belonging to the hierarchy ``Computer Science $\rightarrow$ Machine Learning" would suggest that ``SVR" exists already.  \\ \hline
  \hline
\textbf{Leg.}      & CUAD (Clause Extraction)  & ..to make or have made the Products anywhere in the world for \textbf{import} or \textbf{sale} in the Field in the Territory in each case,.. & ..such \textbf{commercial crops} will be interplanted as \textbf{agriculture} and forestry as well as medicinal materials;.. \\ \hline
\multicolumn{2}{c|}{Reasons} & The triplet on the concepts of ``import policy" and ``sale" in the anchor and positive is beneficial. & the hierarchy ``Agriculture $\rightarrow$ Products subject to market organisation" helps here.  \\ \hline
  \hline
\end{tabular}%
}
\caption{Samples from each domain, where Triplet Loss and Hierarchical Loss are beneficial. Note that we add outputs for the SciCite Text Classification Task for more clarity.}
\label{tab:analysis_3_domains}
\end{table}

We looked into the datasets and gauged the impact of the two pre-training losses in \fpdm's performance. Specifically, we took cases where  \fpdm\ has produced better results than a well-performing baseline and chose some representative examples to present. 
Table \ref{tab:analysis_3_domains} shows examples from each domain where triplet and hierarchical losses are beneficial, along with probable reasons. We can see that domain-specific knowledge present in the metadata and taxonomy helps \fpdm\ in performing well on domain-specific downstream tasks.


\subsection{Pre-training Compute of \fpdm~relative to the baselines}
\label{pretraincompute}


\begin{table}[!htb]
\centering
\small
\begin{tabular}{c|l|c}
\hline Domain &
              \multicolumn{1}{c|}{Model}                        & \begin{tabular}[c]{@{}c@{}}Compute (in\\ GPU-hours)\end{tabular} \\ \hline
\multirow{7}{*}{\begin{tabular}[c]{@{}c@{}}Customer\\Support\end{tabular}} & \embert                        & 576                    \\
& \emrb                     & 980                   \\
& DeCLUTR  & 370 \\
& ConSERT  & 40 \\
& SPECTER  & 600 \\
& $\fpdm\textit{(Cus.)}_{BERT}$     & 0.58                  \\
& $\fpdm\textit{(Cus.)}_{RoBERTa}$  & 0.75                  \\ \hline
\multirow{2}{*}{\begin{tabular}[c]{@{}c@{}}Scientific\\Domain\end{tabular}} & \scibert & 7680 \\
& $\fpdm(Sci.)_{BERT}$ & 1.7 \\
\hline
\multirow{2}{*}{\begin{tabular}[c]{@{}c@{}}Legal\\Domain\end{tabular}} & \begin{tabular}[l]{@{}c@{}}\rbe +\\Contracts Pre-training\end{tabular} & 710\\
& $\fpdm(Leg.)_{RoBERTa}$ & 1.49 \\
\hline
\end{tabular}%

\caption{Pre-training Compute of \fpdm~vs. baselines}
\label{tab:compute}
\end{table}

We compare the compute (in terms of GPU-hours - GPUs needed multiplied by the number of hours) for pre-training \fpdm~with baselines.  
NVIDIA GeForce GTX 1080 Ti GPUs are used for pre-training.

Baselines in Customer Support and Legal Domains are continually pre-trained on the domain, while the \scibert\ baseline in Scientific Domain is pre-trained from scratch.  

\noindent \textbf{Customer Support: }Table \ref{tab:compute} shows that $\fpdm\textit{(Cus.)}_{BERT}$ and $\fpdm\textit{(Cus.)}_{RoBERTa}$ use roughly 1,000 times\footnote{$\fpdm\textit{(Cus.)}_{BERT}$ uses 33.3x less documents compared to \embert during pre-training. Additionally, $\fpdm\textit{(Cus.)}_{BERT}$ takes sentence embeddings as inputs, while \embert\ takes in token embeddings. There are 37.3 tokens per sentence in the pre-training corpus, meaning that there are 37.3x lesser samples for $\fpdm\textit{(Cus.)}_{BERT}$ w.r,t \embert\ for the same text, reducing compute further from 33.3x to 1000x (33.3 $\times$ 37 is $\approx$ 1000)} and 1,300 times less compute compared to \embert and \emrb respectively, 
and require significantly less compute than all the baselines. 
{\sl It actually takes less than 1 GPU-hour for {pre-}training} \fpdm.  ConSERT is the closest baseline in terms of compute time, as its inputs are a limited number of sentence pairs, unlike a huge number of spans in DeCLUTR, a large number of triplets in SPECTER, and several masked sentences in \embert and \emrb. 
\noindent \textbf{Legal Domain: } $\fpdm(Leg.)_{RoBERTa}$ needs around $480$ times 
less compute than continual pre-training of RoBERTa-BASE on  contracts as in \citep{cuad}.



\noindent \textbf{Scientific Domain: } $\fpdm(Sci.)_{BERT}$ needs around $4,520$ times 
less compute than \scibert\footnote{According to \citep{scibert}, it takes a minimum of $40$ days on $8$ GPUs}. 
The decrease in compute of \fpdm\ compared to the domain-specific baselines is much more compared to Customer Support and Legal Domains, as \scibert\ is pre-trained from scratch. $\fpdm(Sci.)_{BERT}$ continually pre-trains \bert\ on Scientific Domain, and its downstream task performance and domain-specific compute compared to \scibert\ shows that \textit{domain-specific pre-training from scratch is not necessary.}  

Thus, these experiments demonstrate the remarkable efficiency of the proposed pre-training paradigm, as well as the choice of the pre-training architecture used in \fpdm.

\subsection{Analysis}

In this section, we report the following analysis - (1) Catastrophic Forgetting when evaluating \fpdm\ in open-domain (2) absence of document supervision in the domain of interest (3) Effect of using a larger backbone model for \fpdm\ (4) Parameter-Efficient training on \fpdm\ as a variant (5) Reasons behind \fpdm\ working the way it does. 



\begin{table*}[!thb]
\centering
\resizebox{\textwidth}{!}{%
\begin{tabular}{l|c|c|cc|cc|cc|c|c|c}
\hline
\multicolumn{1}{c|}{\textbf{TASK}}   & \textbf{CoLA}                         & \textbf{SST2}                                 & \multicolumn{2}{c|}{\textbf{MRPC}}                                                           & \multicolumn{2}{c|}{\textbf{STS}}                                                   & \multicolumn{2}{c|}{\textbf{QQP}}                                           & \textbf{MNLI}                        & \textbf{QNLI}                                 & \textbf{RTE}                         \\ \hline
\multicolumn{1}{c|}{\textbf{METRIC}} & \begin{tabular}[c]{@{}c@{}}\textbf{Matthews}\\\textbf{CC}\end{tabular}           & \textbf{Acc.}                             & \textbf{F1-score}                            & \textbf{Acc.}                             & \begin{tabular}[c]{@{}c@{}}\textbf{Pearson}\\\textbf{CC}\end{tabular}                    & \begin{tabular}[c]{@{}c@{}}\textbf{Spearman}\\\textbf{CC}\end{tabular}         & \textbf{F1-score}                    & \textbf{Acc.}                    & \textbf{Acc.}                    & \textbf{Acc.}                             & \textbf{Acc.}                    \\ \hline
$\text{RoBERTa}_{\text{BASE}}$                     & \textbf{63.71}                        & 94.15                                         & 92.71                                        & 89.71                                         & 90.91                                         & \textbf{90.66}                      & \textbf{89.1}                        & \textbf{91.84}                       & \textbf{87.24}                       & 92.26                                         & \textbf{80.14}                       \\ \hline
\textbf{$\fpdm\textit{(Cus.)}_{RoBERTa}$}                 &  \begin{tabular}[c]{@{}c@{}}62.57\\{\color[HTML]{FD6864}(-1.14)}\end{tabular}  &  \begin{tabular}[c]{@{}c@{}}\textbf{94.27}\\{\color[HTML]{6aad77}\textbf{(+0.12)}}\end{tabular} &  \begin{tabular}[c]{@{}c@{}}\textbf{93.1}\\{\color[HTML]{579c64}\textbf{(+0.39)}}\end{tabular} &  \begin{tabular}[c]{@{}c@{}}\textbf{90.44}\\{\color[HTML]{42854f}\textbf{(+0.73)}}\end{tabular} &  \begin{tabular}[c]{@{}c@{}}\textbf{90.98}\\{\color[HTML]{80c28d}\textbf{(+0.07)}}\end{tabular} & \begin{tabular}[c]{@{}c@{}}\textbf{90.66 }\\\textbf{(0)}\end{tabular}                  &  \begin{tabular}[c]{@{}c@{}}89.08\\{\color[HTML]{FF918E}(-0.02)}\end{tabular} & \begin{tabular}[c]{@{}c@{}}\textbf{91.84}\\\textbf{(0)}\end{tabular}                   &  \begin{tabular}[c]{@{}c@{}}87.22\\{\color[HTML]{FF918E}(-0.02)}\end{tabular} &  \begin{tabular}[c]{@{}c@{}}\textbf{92.62}\\{\color[HTML]{579c64}\textbf{(+0.36)}}\end{tabular} &  \begin{tabular}[c]{@{}c@{}}79.06\\{\color[HTML]{FD6864}(-1.08)}\end{tabular} \\ \hline
$\text{EManuals}_{\text{RoBERTa}}$                 &  \begin{tabular}[c]{@{}c@{}}51.82\\{\color[HTML]{CB0000}(-11.89)}\end{tabular} &  \begin{tabular}[c]{@{}c@{}}91.97\\{\color[HTML]{FE0000}(-2.18)}\end{tabular}          &  \begin{tabular}[c]{@{}c@{}}91.42\\{\color[HTML]{FD6864}(-1.29)}\end{tabular}         &  \begin{tabular}[c]{@{}c@{}}87.99\\{\color[HTML]{FE6864}(-1.72)}\end{tabular}          &  \begin{tabular}[c]{@{}c@{}}88.4\\{\color[HTML]{FE0000}(-2.51)}\end{tabular}           &  \begin{tabular}[c]{@{}c@{}}88.36\\{\color[HTML]{FE0000}(-2.3)}\end{tabular} &  \begin{tabular}[c]{@{}c@{}}88.65\\{\color[HTML]{FD6864}(-0.45)}\end{tabular} &  \begin{tabular}[c]{@{}c@{}}91.55\\{\color[HTML]{FD8A87}(-0.29)}\end{tabular} &  \begin{tabular}[c]{@{}c@{}}85.15\\{\color[HTML]{FE0000}(-2.09)}\end{tabular} &  \begin{tabular}[c]{@{}c@{}}91.34\\{\color[HTML]{FD6864}(-0.92)}\end{tabular}          &  \begin{tabular}[c]{@{}c@{}}70.4\\{\color[HTML]{CB0000}(-9.74)}\end{tabular}  \\ \hline
\end{tabular}%
}
\caption{Dev. set results on GLUE Benchmark (CC - Correlation Co-efficient, Acc. - Accuracy)}
\label{tab:glue_results}
\end{table*}

\subsubsection{Catastrophic Forgetting in open-domain} 
\label{gluedataset}


\begin{figure}[!thb]
    \centering
    \caption{Relative change (in $Log_{10}$ Scale) in the L1-norm of different types of parameters during pre-training via MLM vs. \fpdm.}
    \includegraphics[width=0.8\textwidth]{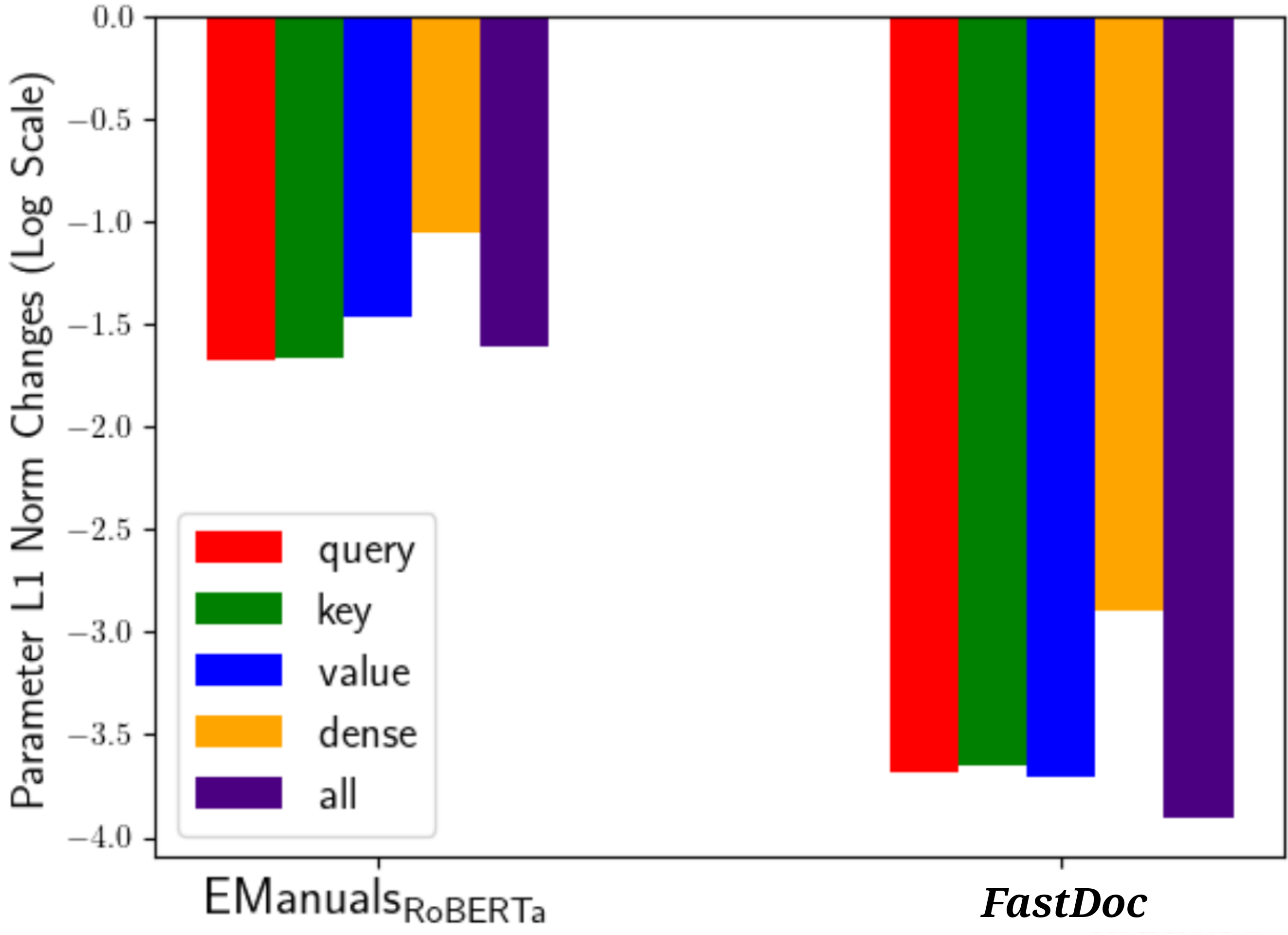}
    
    \label{fig:change_params}
\end{figure}

Recent works show that continual in-domain pre-training of transformers 
leads to a significant performance drop when fine-tuned on open-domain datasets \citep{empmultidomain,dontstop} resulting in Catastrophic Forgetting (CF). Such works start with an open-domain model (e.g. BERT/RoBERTa) and perform open-domain benchmark tasks (e.g. GLUE). Then, they consider a model pre-trained continually on a specific domain (e.g. BioBERT) and re-assess performance on those tasks. Decrease in performance of domain-specific model compared to the open-domain model determines degree of catastrophic forgetting. 

Similarly, we fine-tune \rbe (pre-trained on open-domain corpora), $\fpdm\textit{(Cus.)}_{RoBERTa}$, and \emrb from \textbf{customer support}
on the datasets of the (open-domain) GLUE \citep{glue} benchmark, and the results are shown in Table \ref{tab:glue_results}. 

We observe that - (a). $\fpdm\textit{(Cus.)}_{RoBERTa}$ performs better than \rbe in $4$ out of $8$ tasks (although the improvement is minor), even after continual pre-training on E-Manuals, while the drop in performance in the other 4 tasks is negligible. The performance improvement in tasks that require predicting relation between sentence pairs, like STS, QNLI, MRPC, could be attributed to the Contrastive Learning Objective when pre-training \fpdm\ (b).~\emrb performs considerably worse compared to \rbe on all tasks, suggesting that MLM is not robust against domain change. The possible reason behind the superior performance of $\fpdm\textit{(Cus.)}_{RoBERTa}$ is that it 
\textbf{requires only a small fraction of pre-training data} compared to what is used by domain-specific baselines such as \emrbx, hence making only \textbf{small changes in the parameter space} that helps retain open-domain knowledge while learning essential domain-specific knowledge. 
We perform an experiment to test the proposition and plot the relative change in L1-norm of different types of parameters such as attention query, key, value matrices, and dense MLP parameters (similar to \citep{noisytune}) during pre-training via MLM vs. \fpdm, as shown in Figure \ref{fig:change_params}. We observe that the relative change of parameters in \fpdm\ is about $100$ times less compared to MLM.


\subsubsection{Absence of document level information}

\begin{table}[H]
\small
\centering
\begin{tabular}{c|c|c|c}
\hline
\textbf{Model} &
  \textbf{F1} &
  \textbf{HA\_F1@1} &
  \textbf{HA\_F1@5} \\ \hline
\rbe       & 16.46          & 31.89             & 42.4
                                    \\
$\fpdm(Cus.)_{RoBERTa}$ (7 hier. levels) &
  \begin{tabular}[c]{@{}c@{}}17.52\\(+6.44\%)\end{tabular} &
  \begin{tabular}[c]{@{}c@{}}33.94\\(+6.43\%)\end{tabular} &
  \begin{tabular}[c]{@{}c@{}}44.96\\(+6.04\%)\end{tabular} \\ \hline

  \begin{tabular}[c]{@{}c@{}}$\fpdm(Cus.)_{RoBERTa}$ \\(w/o est. meta., tax., 7 hier. levels)\end{tabular} &
  \begin{tabular}[c]{@{}c@{}}15.39\\ (-6.5\%)\end{tabular} &
  \begin{tabular}[c]{@{}c@{}}29.83\\ (-6.46\%)\end{tabular} &
  \begin{tabular}[c]{@{}c@{}}44.35\\ (+4.6\%)\end{tabular} \\ \hline

  \begin{tabular}[c]{@{}c@{}}$\fpdm(Cus.)_{RoBERTa}$ \\(w/o est. meta., tax., 15 hier. levels)\end{tabular} &
  \textbf{\begin{tabular}[c]{@{}c@{}}18.01\\ (+9.42\%)\end{tabular}} &
  \textbf{\begin{tabular}[c]{@{}c@{}}34.89\\ (+9.41\%)\end{tabular}} &
  \textbf{\begin{tabular}[c]{@{}c@{}}47.53\\ (+12.1\%)\end{tabular}} \\
  
  \hline
\end{tabular}%

\caption{Results on TechQA Dataset in Customer Support Domain with and without established domain-specific document metadata and taxonomy}
\label{tab:Cus_wo_met_tax}
\end{table}

A pre-requisite of \fpdm\ has been the availability of document metadata and taxonomy. In this experiment, we go beyond that and derive document similarity 
via similarity based on the ROUGE-L score among documents, followed by creating a custom, noisy taxonomy of document category hierarchies using Hierarchical Topic Modeling \citep{bertopic}. Table \ref{tab:Cus_wo_met_tax} shows results on the Customer Support, and we can see that gives  comparable performance when considering  same number of hierarchical levels as \fpdm. However, since the taxonomy is derived using topic modeling, we are here not constrained by the number 
of hierarchies. We notice that the performance improves when a larger number of hierarchical levels are used, showing great potential for adapting \fpdm\ to any domain of interest. 
However, note that even though one can devise a (unsupervised) way to  extract triplets and document hierarchies, 
it is much more efficient to use metadata and taxonomy if and when available, as there is some time  and CPU involved in deriving content-similarity-based metrics like ROUGE-L score  due to the large size of the documents.


\subsubsection{Effect of using a larger backbone model for \fpdm}

\begin{table}[H]
\small
\centering
\resizebox{0.64\columnwidth}{!}{%
\begin{tabular}{c|c|c|c}
\hline
\textbf{Model} &
  \textbf{F1} &
  \textbf{HA\_F1@1} &
  \textbf{HA\_F1@5} \\ \hline

$\fpdm(Cus.)_{RoBERTa}$ &
  \begin{tabular}[c]{@{}c@{}}17.52\end{tabular} &
  \begin{tabular}[c]{@{}c@{}}33.94\end{tabular} &
  \begin{tabular}[c]{@{}c@{}}44.96\end{tabular} \\ 

  $\fpdm(Cus.)_{RL}$ &
  \textbf{\begin{tabular}[c]{@{}c@{}}18.48\\ (+5.48\%)\end{tabular}} &
  \textbf{\begin{tabular}[c]{@{}c@{}}35.8\\ (+5.48\%)\end{tabular}} &
  \textbf{\begin{tabular}[c]{@{}c@{}}47.8\\ (+6.32\%)\end{tabular}} \\
  
  \hline
\end{tabular}%
}
\caption{Results on TechQA Dataset in Customer Support Domain (RL - RoBERTa-LARGE)}
\label{tab:Cus_model_size}
\end{table}

\begin{table}[H]
	\centering
\resizebox{0.7\textwidth}{!}
{\begin{tabular}{lllcc}
\hline
\textbf{Field}       & \textbf{Task}        & \textbf{Dataset} &  \textbf{\begin{tabular}[c]{@{}c@{}}$\fpdm(Sci.)_{BERT}$\end{tabular}} & \textbf{\begin{tabular}[c]{@{}c@{}}$\fpdm(Sci.)_{BL}$\end{tabular}} \\ \hline
\multirow{4}{*}{BIO} & \multirow{3}{*}{NER} & BC5CDR         &   87.81          & \textbf{88.45 (+0.73\%)}       \\
      &     & JNLPBA &  75.84 & \textbf{76.53 (+0.91\%)} \\
      &     & NCBI-D &   84.33 & \textbf{86.18 (+2.19\%)} \\
      & REL & ChemProt  &  80.48 & \textbf{84 (+4.37\%)} \\
      \hline
CS   & REL & SciERC       &  78.95 & \textbf{80.26 (+1.66\%)} \\
\hline

Multi & CLS & SciCite      &   83.59 & \textbf{85.76 (+2.6\%)} \\
\hline
\end{tabular}
}
	\caption{Results on tasks presented in \citep{scibert} (BL - BERT-LARGE)}
	\label{tab:Sci_model_size}
\end{table}

\begin{table}[H]
\small
\centering
\begin{tabular}{c|cc}
\hline
\textbf{Model} & \multicolumn{1}{c}{\textbf{AUPR}}     &           \begin{tabular}[c]{@{}c@{}}\textbf{Precision@}\\ \textbf{80\% Recall}\end{tabular}                 \\ \hline
$\fpdm(Leg.)_{RoBERTa}$           & \begin{tabular}[c]{@{}c@{}}44.8 \end{tabular} & \begin{tabular}[c]{@{}c@{}}34.6 \end{tabular} \\ 

$\fpdm(Leg.)_{RL}$           & \textbf{\begin{tabular}[c]{@{}c@{}}45.3\\ (+1.12\%)\end{tabular}} & \textbf{\begin{tabular}[c]{@{}c@{}}39.5 \\ (+14.16\%)\end{tabular}} \\
\hline
\end{tabular}%
\caption{Results on CUAD Dataset in Legal Domain (RL - RoBERTa-LARGE)}
\label{tab:Leg_model_size}
\end{table}

Tables \ref{tab:Cus_model_size}, \ref{tab:Sci_model_size}, and \ref{tab:Leg_model_size} compare the impact of using a larger backbone compared to the one used in the proposed \fpdm\ (e.g. RoBERTa-LARGE vs. RoBERTa-BASE, BERT-LARGE vs. BERT-BASE). From the results, we can see that using a larger model as a backbone further improves results due to an increased number of trainable parameters.

\subsection{Parameter-Efficient training}
\label{appendix:peft}

The trainable parameters of the encoder during fine-tuning are the same as that in the domain-specific pre-training stage. Hence, as an ablation, we explore the impact of a reduced number of trainable parameters during pre-training by incorporating Parameter-Efficient Training.

\begin{table}[!thb]
\small
	\centering
\begin{tabular}{lllcc}
\hline
\textbf{Field}       & \textbf{Task}        & \textbf{Dataset} &  \textbf{\begin{tabular}[c]{@{}c@{}}$\fpdm(Sci.)_{BERT}$\end{tabular}} & \textbf{\begin{tabular}[c]{@{}c@{}}$\fpdm(Sci.)_{BERT}(LoRA)$\end{tabular}} \\ \hline
\multirow{4}{*}{BIO} & \multirow{3}{*}{NER} & BC5CDR         &   87.81          & \textbf{88.59 (+0.89\%)}       \\
      &     & JNLPBA &  \textbf{75.84} & 61.24 (-19.25\%) \\
      &     & NCBI-D &   \textbf{84.33} & 39.57 (-53.08\%) \\

      & REL & ChemProt  &  \textbf{80.48} & 74.32 (-7.65\%) \\
      \hline
CS   & REL & SciERC       &  \textbf{78.95} & 62.19 (-21.23\%) \\
\hline

Multi & CLS & SciCite      &   \textbf{83.59} & 81.35 (-2.68\%) \\
\hline      

\end{tabular}
	\caption{Results of \fpdm\ trained using LoRA vs. proposed \fpdm\ on tasks presented in \citep{scibert}.}
	\label{tab:Sci_param_eff}
\end{table}

Table \ref{tab:Sci_param_eff} shows the results of the parameter-efficient training technique of LoRA (Low-Rank Adaptation) \citep{lora} to observe the effect of using a reduced number of trainable parameters during continual domain-specific pre-training of \fpdm\ in the Scientific Domain. LoRA is applied on the upper encoder of \fpdm\ during pre-training. \fpdm\ performs significantly better compared to when using LoRA in downstream NER, when there are a large number of classes (as in JNLPBA, which has $11$ classes), or when the dataset is extremely imbalanced (as in NCBI-Disease, where $91.72\%$ of the training samples belong to a single class). We attribute this to an insufficient number of trainable parameters when using LoRA during pre-training. Similarly, LoRA performs poorly in Relation and Text Classification. On the contrary, there is a meagre reduction in compute from 1.7 to 1.66 GPU-Hours when using $\fpdm(Sci.)_{BERT}(LoRA)$ instead of $\fpdm(Sci.)_{BERT}$, suggesting that LoRA is not beneficial from a compute perspective as well.

\subsection{Conclusion}
\label{conclusion_section}
Recent studies have repeatedly stressed the importance of domain-specific pretraining but also pointed to the costly and elaborate operation that must be undertaken to achieve reasonable performance.
This work shows that leveraging 1) document-level semantics, and 2) interoperability of input sentence embeddings (during pre-training) and token embeddings (during fine-tuning), substantially reduces the compute requirements for domain-specific pre-training by at least 500 times,    
even while achieving better results on 6 different downstream tasks and 9 different datasets. 
The frugal pretraining technique has an important side-effect, it shows negligible {\em catastrophic forgetting} on the open-domain GLUE Benchmark.
{We also demonstrate that the existence of well-defined metadata and taxonomy is not mandatory; \fpdm\ performs effectively when discovering such metadata and taxonomy through unsupervised methods, illustrating its potential for future application across various domains. \textcolor{darkgreen}{\fpdm\ has a potential to expand to RAG systems and adapters for instruction-tuned LLMs based on the initial results of \fpdm\ on Question Answering in the Customer Support Domain and Parameter-Efficient Training settings respectively.}}



%% file: Back_Matter/conclusion.tex
\color{black}

Based on the findings of this thesis, we conclude that domain adaptation techniques during pre-training help to improve domain-specific language understanding. Next, we summarize the positive impacts or improvements of applying tailored continual domain-specific pre-training techniques to several domain-specific NLP tasks.

\noindent \textbf{Improvement in Downstream Task Performance.} Our work demonstrates significant downstream task improvements by carefully aligning pre-training objectives with domain-specific requirements. In Chapter 3, we showcase how RoBERTa models pre-trained on the E-Manual Corpus capture instructional syntax and rare terminology, leading to substantial gains in EMQAP tasks, as evidenced by higher Exact Match, S+WMS, and ROUGE-L F1 scores. In Chapter 4, the \clsm\ framework’s use of domain-specific metadata and step-wise ordering as supervision signals markedly enhances procedural understanding, improving entity tracking and action alignment across both domain-specific and general tasks. Chapter 5 further solidifies these improvements by employing document-level signals such as similarity and hierarchical taxonomy classification, leading to robust representations that generalize well across disparate domains like customer support and legal contracts. These improvements highlight the efficacy of tailored pre-training approaches in capturing nuanced domain-specific semantics, resulting in models that consistently outperform baseline and generic pre-training strategies across diverse downstream NLP tasks.

\noindent \textbf{Efficient Pretraining.} We advance the field of efficient pre-training by systematically leveraging domain-specific metadata and document-level signals, thereby reducing reliance on compute-intensive objectives like MLM and NSP. In Chapter 5, the \fpdm\ framework replaces local context-based objectives with document similarity and hierarchical classification, substantially lowering the computational cost of pre-training while preserving and even enhancing downstream performance. In parallel, Chapter 4’s contrastive learning and masked step modeling synergistically capture both global and local procedural features, reducing the need for extensive labeled data and pre-training steps. Chapter 3’s EMQAP pipeline also contributes to efficiency by integrating unsupervised retrieval with joint section- and answer-level extraction, avoiding exhaustive context modeling. Collectively, these contributions establish a compelling case for domain-adaptive pre-training that is not only more targeted but also significantly more resource-efficient, offering a scalable pathway for deploying robust models in low-resource and domain-specific settings.

\noindent \textbf{Resource Creation.} Our work provides a rich suite of domain-specific resources and pre-training frameworks that can be readily adopted and extended by the broader NLP community. In Chapter 3, the curation of the E-Manual Corpus—encompassing over 300,000 manuals—serves as a foundational resource for understanding instructional language and domain-specific syntax. Chapter 4’s \clsm\ framework introduces a novel contrastive learning formulation for procedural texts, along with a pre-training corpus of food recipes. Chapter 5’s \fpdm\ framework is complemented by hierarchical metadata and document-level signals, facilitating scalable pre-training even in data-constrained scenarios. Together, these contributions offer reusable resources and frameworks that not only advance domain-adaptive pre-training research but also enable practitioners to seamlessly integrate domain-specific knowledge into real-world applications, accelerating the development of robust, low-resource language models tailored to specialized domains. \textcolor{darkgreen2}{Additionally, the implementation of the solutions and analyses proposed in the thesis are publically available, and have been compiled in a website - \url{https://my-phd-thesis-code.github.io/}.}

\noindent\textcolor{darkgreen}{\textbf{Deployment. }The proposed methodologies are, in general, applicable to any domain. Specifically, they can potentially be applied to user-generated text available on the web and are likely to learn patterns associated with exposure bias. This needs to be taken into consideration before applying these solutions to user-generated text crawled from the web. Further, like many other pre-trained language models, interpretability associated with the output is rather limited, hence users should use the output carefully.}


%% file: Back_Matter/summary-of-contrib.tex
\subsection*{Self-Supervised Continual Domain-Specific Pre-training}

\subsubsection*{Question Answering over Electronic Devices: A New Benchmark Dataset and a Multi-Task Learning based QA Framework}

We propose EMQAP, an end-to-end pipeline for electronic manual question answering (EMQA) that synergizes domain-specific pre-training with a multi-task learning framework. By pre-training RoBERTa on the comprehensive E-Manual Corpus of 307,957 manuals, we substantially improve the model’s grasp of formal instructional syntax and rare domain-specific vocabulary. EMQAP achieves notable gains in Exact Match, S+WMS, and ROUGE-L F1 over strong baselines, demonstrating its effectiveness in this challenging domain. Our multi-task setup promotes shared representations that simultaneously enhance section relevance scoring and the extraction of non-contiguous answer spans. Through extensive experimentation, we find that domain-specific pre-training significantly bolsters the model’s comprehension of formal language structures, while the multi-task approach fosters balanced representations for both retrieval and extraction tasks. Looking ahead, an interesting avenue for future work involves extending EMQAP to question answering tasks in other domains, where domain-specific vocabulary and structured information play a pivotal role.

\subsection*{Self and Weakly-Supervised Domain-Specific Continual Pre-training for improving Procedural Comprehension}  

\subsubsection*{\clsm: A Multi-Task Learning Framework for Pre-training on Procedural Text}

We propose \clsm, a novel pre-training framework tailored for procedural data that harnesses the dual power of Contrastive Learning and Masked Step Modeling. The contrastive learning framework, employing hard triplets, captures the identities of entities and actions that define a process, while the masked step modeling task focuses on understanding atomic procedural steps. \clsm\ achieves superior performance compared to state-of-the-art models across various procedural tasks, including entity tracking within procedures and action alignment between them. Remarkably, despite being pre-trained solely on recipe data, \clsm\ demonstrates impressive generalizability on an open-domain procedural task with the ProPara Dataset. Our extensive ablation studies confirm the critical role of the specific designs of CL and MSM in delivering these gains. These findings highlight the promise of \clsm\ in building robust procedural representations. Looking ahead, an exciting direction for future work is to extend \clsm\ to leverage pre-training data from multiple domains containing procedural text, broadening its applicability and impact across diverse real-world tasks.

\subsubsection*{Order-Based Pre-training Strategies for Procedural Text Understanding}

We present one of the first studies exploring order-based in-domain pre-training for procedural data, aiming to enhance entity tracking performance. We introduce three novel pre-training tasks—Permutation Classification, Embedding Regression, and Skip-Clip—that explicitly model the sequential structure of procedural text. Our experiments reveal that Skip-Clip yields the best results on the in-domain NPN-Cooking task, while Permutation Classification and Embedding Regression excel on the open-domain ProPara task. These findings underscore the promise of order-aware pre-training in learning robust, transferable representations for entity tracking. Looking ahead, an exciting direction for future work is to extend these pre-training strategies to other procedural data sources such as electronic manuals and manufacturing guides, where the sequential nature of procedures is crucial.

\subsection*{Compute-Efficient Self and Weakly-Supervised Domain-Specific Continual Pre-training}

\subsubsection*{\fpdm: Domain-Specific Fast Continual Pre-training Technique using Document-Level Metadata and Taxonomy}

We propose \fpdm, a fast pre-training framework that leverages domain-specific metadata and taxonomies to drive domain-adaptive language model development. By replacing traditional local context-based supervision with document similarity and hierarchical classification objectives, \fpdm\ dramatically reduces pre-training computational requirements while preserving downstream performance. Across diverse domains such as customer support, scientific publications, and legal contracts, \fpdm\ consistently produces robust and generalizable representations, even when domain-specific pre-training data is minimal. Notably, our experiments reveal that \fpdm\ exhibits a strong resistance to catastrophic forgetting, addressing a persistent challenge in continual pre-training. These insights underscore the transformative potential of document-level signals in scaling up domain-adaptive language models efficiently. Looking ahead, an exciting avenue for future work is to extend the principles of \fpdm\ to autoregressive large language models, where leveraging document-level signals could further enhance pre-training efficiency and domain adaptation.

%% file: Back_Matter/future-reserach-directions.tex
The research presented in this thesis has made significant strides in continual domain-specific pre-training. However, there are several promising avenues for future research that could further extend and enhance the work presented here.

\noindent \textbf{Multilingual Domain-Specific NLP:} While this thesis focused primarily on English-language in-domain texts, future research could extend these domain adaptation techniques to multilingual NLP tasks, addressing the global nature of in-domain knowledge and practice.

\noindent \textbf{Ethical Domain-Specific AI:} Future work should delve deeper into the ethical implications of using AI in several domains such as Scientific Research and Legal Contracts, particularly focusing on bias, fairness, and interpretability in domain-adapted models.

\noindent \textbf{Longitudinal Studies:} Conducting longitudinal studies to assess the long-term impact and effectiveness of the proposed domain adaptation techniques in real-world settings could provide valuable insights for further improvements and practical implementations.

%% file: Back_Matter/chap-wise-future-directions.tex
Next, we describe the future research directions corresponding to each chapter.

\subsection*{Self-Supervised Continual Domain-Specific Pre-training}

\subsubsection*{Question Answering over Electronic Devices: A New Benchmark Dataset and a Multi-Task Learning based QA Framework}
For EMQAP, researchers could explore the integration of more diverse information sources in the pre-training corpus to further improve its performance. This could involve incorporating information from a wider range of online retail forums and customer support e-manuals, potentially leading to a more comprehensive understanding of the Customer Support Domain. Additionally, investigating the model's adaptability to autoregressive LLMs by posing Question Answering as a generation task could be a potential future work.

Another important avenue for future research would be developing techniques to make EMQAP more interpretable. This would allow end-users to understand the reasoning behind its answers, which is crucial for building trust and enabling effective human-AI collaboration. Techniques such as attention visualization, feature importance analysis, or the development of model-agnostic explanation methods could be explored to achieve this goal.

\subsection*{Self and Weakly-Supervised Domain-Specific Continual Pre-training for improving Procedural Comprehension}
\subsubsection*{\clsm: A Multi-Task Learning Framework for Pre-training on Procedural Text}
We plan to extend \clsm\ to other domains containing procedural text such as life processes, industrial processes, etc. To do so, we could attempt at extending the context window using a sliding window approach to incorporate procedures having larger number of steps (e.g. industrial processes). We could also add a semantic technique for identifying hard triplets while applying the contrastive loss in \clsm. 

We could also apply our method to a multimodal setup, where in, we add images corresponding to each step of the procedure during pre-training. 

\subsubsection*{Order-Based Pre-training Strategies for Procedural Text Understanding}

Similar to \clsm, this work could be extended to other domains containing procedural text. We also plan on extending this work to autoregressive LLMs by posing the order prediction task as a generation task. Also, \clsm\ and such order-based pre-training strategies can be combined together to increase the amount of supervision for LLMs.

We could also apply order-based pre-training strategies to a multimodal setup by adding images corresponding to each step of the procedure for enriched supervision.

\subsection*{Compute-Efficient Self and Weakly-Supervised Domain-Specific Continual Pre-training}

\subsubsection*{\fpdm: Domain-Specific Fast Continual Pre-training Technique using Document-Level Metadata and Taxonomy}
 
Performance of \fpdm\ in presence of high levels of noise in metadata is not guaranteed and further investigation is required to characterize it. Also, applicability of the proposed model to decoder-only and encoder-decoder models: \fpdm\ can be extended to decoder-only models like GPT-2 \cite{gpt2}, and encoder-decoder models like BART-BASE \cite{bart}.

%% file: Back_Matter/thesis_publications.tex
\begin{enumerate}
    \item Abhilash Nandy, Manav Nitin Kapadnis, Sohan Patnaik, Yash Parag Butala, Pawan Goyal, Niloy Ganguly, \textit{FastDoc: Domain-Specific Fast Continual Pre-training Technique using Document-Level Metadata and Taxonomy}, in the Transactions on Machine Learning Research, 2024, issn: 2835-8856

    \item Abhilash Nandy, Yash Kulkarni, Pawan Goyal, Niloy Ganguly, \textit{Order-Based Pre-training Strategies for Procedural Text Understanding}, in the 62nd Conference of the North American Chapter of the Association for Computational Linguistics: Human Language Technologies, pages: 821 - 828, June 16–21, 2024, Mexico City, Mexico, \\doi:10.18653/v1/2024.naacl-short.74 
    
    \item Abhilash Nandy, Manav Kapadnis, Pawan Goyal, Niloy Ganguly, \textit{CLMSM: A Multi-Task Learning Framework for Pre-training on Procedural Text}, in Findings of the 33rd Conference on Empirical Methods in Natural Language Processing (EMNLP), pages: 8793–8806, December 6–10, 2023, Singapore, doi:10.18653/v1/2023.findings-emnlp.589 

    \item Abhilash Nandy, Soumya Sharma, Shubham Maddhashiya, Kapil Sachdeva, Pawan Goyal, Niloy Ganguly, \textit{Question Answering over Electronic Devices: A New Benchmark Dataset and a Multi-Task Learning based QA Framework}, in Findings of the 31st Conference on Empirical Methods in Natural Language Processing (EMNLP), pages: 4600-4609, 7-11 November 2021, Online, doi: 10.18653/v1/2021.findings-emnlp.392 

\end{enumerate}

%% file: Back_Matter/all_publications.tex
\chapter{All Publications}

The following is a list of publications during my tenure as a student at IIT Kharagpur in reverse chronological order.

\begin{enumerate}
        
        \item Abhilash Nandy, Yash Agarwal, Ashish Patwa, Millon Madhur Das, Aman Bansal, Ankit Raj, Pawan Goyal, Niloy Ganguly, \textit{YesBut: A High-Quality Annotated Multimodal Dataset for evaluating Satire Comprehension capability of Vision-Language Models} in the 34th Conference on Empirical Methods in Natural Language Processing (EMNLP), pages 16878 – 16895, November 12–16, 2024, Miami, Florida, USA, doi: 10.18653/v1/2024.emnlp-main.937

        \item Ankan Mullick, Sombit Bose, Abhilash Nandy, Gajula Sai Chaitanya, Pawan Goyal, \textit{A Pointer Network based Approach for Joint Extraction and Detection of Multi-Label Multi-Class Intents} in Findings of the 34th Conference on Empirical Methods in Natural Language Processing (EMNLP), pages 15664 – 15680, November 12–16, 2024, Miami, Florida, USA, \\doi: 10.18653/v1/2024.findings-emnlp.919

    \item Abhilash Nandy, Manav Nitin Kapadnis, Sohan Patnaik, Yash Parag Butala, Pawan Goyal, Niloy Ganguly, \textit{FastDoc: Domain-Specific Fast Continual Pre-training Technique using Document-Level Metadata and Taxonomy}, in the Transactions on Machine Learning Research, 2024, issn: 2835-8856 

    \item Abhilash Nandy, Yash Kulkarni, Pawan Goyal, Niloy Ganguly, \textit{Order-Based Pre-training Strategies for Procedural Text Understanding}, in the 62nd Conference of the North American Chapter of the Association for Computational Linguistics: Human Language Technologies, pages: 821 - 828, June 16–21, 2024, Mexico City, Mexico, doi:10.18653/v1/2024.naacl-short.74

    \item Abhilash Nandy, Manav Kapadnis, Pawan Goyal, Niloy Ganguly, \textit{CLMSM: A Multi-Task Learning Framework for Pre-training on Procedural Text}, in Findings of the 33rd Conference on Empirical Methods in Natural Language Processing (EMNLP), pages: 8793–8806, December 6–10, 2023, Singapore, \\doi:10.18653/v1/2023.findings-emnlp.589 
    
    \item Abhilash Nandy, Soumya Sharma, Shubham Maddhashiya, Kapil Sachdeva, Pawan Goyal, Niloy Ganguly, \textit{Question Answering over Electronic Devices: A New Benchmark Dataset and a Multi-Task Learning based QA Framework}, in Findings of the 31st Conference on Empirical Methods in Natural Language Processing (EMNLP), pages: 4600-4609, 7-11 November 2021, Online, \\doi: 10.18653/v1/2021.findings-emnlp.392 

\end{enumerate}

%% file: Main.bib
@misc{openai2023gpt4,
      title={GPT-4 Technical Report}, 
      author={OpenAI and : and Josh Achiam and Steven Adler and others},
      year={2023},
      eprint={2303.08774},
      archivePrefix={arXiv},
      primaryClass={cs.CL}
}

@inproceedings{glove,
  title={Glove: Global vectors for word representation},
  author={Pennington, Jeffrey and Socher, Richard and Manning, Christopher},
  booktitle={ EMNLP},
  
  year={2014}
}

@inproceedings{word2vec,
  title={Distributed representations of words and phrases and their compositionality},
  author={Mikolov, Tomas and Sutskever, Ilya and Chen, Kai and Corrado, Greg S and Dean, Jeff},
  booktitle={Advances in NIPS},
  year={2013}
}

@inproceedings{Taolin_Zhang_2021,
    title = "{SM}ed{BERT}: A Knowledge-Enhanced Pre-trained Language Model with Structured Semantics for Medical Text Mining",
    author = "Zhang, Taolin  and
      Cai, Zerui  and
      Wang, Chengyu  and
      others",
    booktitle = "Proceedings of the 59th Annual Meeting of the Association for Computational Linguistics and the 11th International Joint Conference on Natural Language Processing (Volume 1: Long Papers)",
    month = aug,
    year = "2021",
    address = "Online",
    publisher = "Association for Computational Linguistics",
    url = "https://aclanthology.org/2021.acl-long.457",
    doi = "10.18653/v1/2021.acl-long.457",
    pages = "5882--5893",
}

@article{Stephen_Gilbert_2024,
 author = {Stephen Gilbert and  J. N. Kather and  Aidan Hogan},
 doi = {10.1038/s41746-024-01081-0},
 journal = {npj digital medicine},
 publication_type = {article},
 title = {Augmented non-hallucinating large language models as medical information curators},
 volume = {7},
 year = {2024}
}

@article{Alessio_Molinari_2022,
 author = {Alessio Molinari and  Evangelos Kanoulas},
 doi = {10.1016/j.iswa.2022.200150},
 journal = {Intelligent systems with applications},
 pages = {200150-200150},
 publication_type = {article},
 title = {Transferring knowledge between topics in systematic reviews},
 volume = {16},
 year = {2022}
}

@article{Aaron_Lawson_McLean_2024,
 author = {Aaron Lawson McLean},
 doi = {10.1093/jamia/ocae124},
 journal = {Journal of the American Medical Informatics Association},
 publication_type = {article},
 title = {Constructing knowledge: the role of AI in medical learning},
 year = {2024}
}

@article{Simone_Kresevic_2024,
 author = {Simone Kresevic and  Mauro Giuffrè and  Miloš Ajčević and  Agostino Accardo and  Lory Saveria Crocè and  Dennis L. Shung},
 doi = {10.1038/s41746-024-01091-y},
 journal = {npj digital medicine},
 publication_type = {article},
 title = {Optimization of hepatological clinical guidelines interpretation by large language models: a retrieval augmented generation-based framework},
 volume = {7},
 year = {2024}
}

@inproceedings{Ning_Liu_2019,
  author       = {Ning Liu and
                  Pan Lu and
                  Wei Zhang and
                  Jianyong Wang},
  title        = {Knowledge-Aware Deep Dual Networks for Text-Based Mortality Prediction},
  booktitle    = {35th {IEEE} International Conference on Data Engineering, {ICDE} 2019,
                  Macao, China, April 8-11, 2019},
  pages        = {1406--1417},
  publisher    = {{IEEE}},
  year         = {2019},
  url          = {https://doi.org/10.1109/ICDE.2019.00127},
  doi          = {10.1109/ICDE.2019.00127},
  bibsource    = {dblp computer science bibliography, https://dblp.org}
}

@article{Eugenio_Cesario_2023,
 author = {Eugenio Cesario and  Carmela Comito and  Ester Zumpano},
 doi = {10.1016/j.neucom.2023.127079},
 journal = {Neurocomputing},
 publication_type = {article},
 title = {A survey of the recent trends in deep learning for literature based discovery in the biomedical domain},
 year = {2023}
}

@article{Xin_Liu_2023,
 author = {Xin Liu and  Zhihao Wang},
 doi = {10.1016/j.knosys.2023.111182},
 journal = {Knowledge Based Systems},
 publication_type = {article},
 title = {Exploring iterative dual domain adaptation for neural machine translation},
 year = {2023}
}

@article{Wenxu_Wang_2023,
 author = {Wenxu Wang and  Ping Zhong},
 doi = {10.1016/j.knosys.2023.111092},
 journal = {Knowledge Based Systems},
 publication_type = {article},
 title = {Domain adaptation with contrastive and adversarial oriented transferable semantic augmentation},
 year = {2023}
}

@inproceedings{Tian_Li_2022,
  title     = {Domain-Adaptive Text Classification with Structured Knowledge from Unlabeled Data},
  author    = {Li, Tian and Chen, Xiang and Dong, Zhen and Keutzer, Kurt and Zhang, Shanghang},
  booktitle = {Proceedings of the Thirty-First International Joint Conference on
               Artificial Intelligence, {IJCAI-22}},
  publisher = {International Joint Conferences on Artificial Intelligence Organization},
  pages     = {4216--4222},
  year      = {2022},
  month     = {7},
  note      = {Main Track},
  doi       = {10.24963/ijcai.2022/585},
  url       = {https://doi.org/10.24963/ijcai.2022/585},
}

@inproceedings{Bhavitvya_Malik_2023,
    title = "{UDAPTER} - Efficient Domain Adaptation Using Adapters",
    author = "Malik, Bhavitvya  and
      Ramesh Kashyap, Abhinav  and
      Kan, Min-Yen  and
      Poria, Soujanya",
    booktitle = "Proceedings of the 17th Conference of the European Chapter of the Association for Computational Linguistics",
    month = may,
    year = "2023",
    address = "Dubrovnik, Croatia",
    publisher = "Association for Computational Linguistics",
    url = "https://aclanthology.org/2023.eacl-main.165",
    doi = "10.18653/v1/2023.eacl-main.165",
    pages = "2249--2263",
}

@article{Amit_Kumar_2022,
 author = {Amit Kumar and  Ajay Pratap and  Anil Kumar Singh and  Sriparna Saha},
 doi = {10.1016/j.eswa.2022.117039},
 journal = {Expert Systems With Applications},
 pages = {117039-117039},
 publication_type = {article},
 title = {Addressing domain shift in neural machine translation via reinforcement learning},
 volume = {201},
 year = {2022}
}

@Article{Chen2024,
author={Chen, Shan
and Guevara, Marco
and Moningi, Shalini
and others},
title={The effect of using a large language model to respond to patient messages},
journal={The Lancet Digital Health},
year={2024},
month={Jun},
day={01},
publisher={Elsevier},
volume={6},
number={6},
pages={e379-e381},
issn={2589-7500},
doi={10.1016/S2589-7500(24)00060-8},
url={https://doi.org/10.1016/S2589-7500(24)00060-8}
}

@article{williams2024,
    author = {Williams, Christopher Y. K. and Zack, Travis and Miao, Brenda Y. and others},
    title = "{Use of a Large Language Model to Assess Clinical Acuity of Adults in the Emergency Department}",
    journal = {JAMA Network Open},
    volume = {7},
    number = {5},
    pages = {e248895-e248895},
    year = {2024},
    month = {05},
    issn = {2574-3805},
    doi = {10.1001/jamanetworkopen.2024.8895},
    url = {https://doi.org/10.1001/jamanetworkopen.2024.8895},
    eprint = {https://jamanetwork.com/journals/jamanetworkopen/articlepdf/2818387/williams\_2024\_oi\_240332\_1714165663.37592.pdf},
}

@ARTICLE{wijesiriwardene2023,
  author={Wijesiriwardene, Thilini and Sheth, Amit and Shalin, Valerie L. and Das, Amitava},
  journal={IEEE Intelligent Systems}, 
  title={Why Do We Need Neurosymbolic AI to Model Pragmatic Analogies?}, 
  year={2023},
  volume={38},
  number={5},
  pages={12-16},
  doi={10.1109/MIS.2023.3305862}}

@inproceedings{liu2022knowledge,
author = {Liu, Ruibo and Zheng, Guoqing and Gupta, Shashank and Gaonkar, Radhika and Gao, Chongyang and Vosoughi, Soroush and Shokouhi, Milad and Awadallah, Ahmed},
title = {Knowledge Infused Decoding},
booktitle = {ICLR 2022},
year = {2022},
month = {April},
url = {https://www.microsoft.com/en-us/research/publication/knowledge-infused-decoding/},
}

@article{Nogueira2019DocumentEB,
  title={Document Expansion by Query Prediction},
  author={Rodrigo Nogueira and Wei Yang and Jimmy Lin and Kyunghyun Cho},
  journal={ArXiv},
  year={2019},
  volume={abs/1904.08375}
}

@inproceedings{twostage,
  title={Reading Wikipedia to Answer Open-Domain Questions},
  author={Chen, Danqi and Fisch, Adam and Weston, Jason and Bordes, Antoine},
  booktitle={Proceedings of the 55th Annual Meeting of the Association for Computational Linguistics (Volume 1: Long Papers)},
  pages={1870--1879},
  year={2017}
}

@inproceedings{end2end,
  title={Latent Retrieval for Weakly Supervised Open Domain Question Answering},
  author={Lee, Kenton and Chang, Ming-Wei and Toutanova, Kristina},
  booktitle={Proceedings of the 57th Annual Meeting of the Association for Computational Linguistics},
  pages={6086--6096},
  year={2019}
}

@article{realm,
  title={Realm: Retrieval-augmented language model pre-training},
  author={Guu, Kelvin and Lee, Kenton and Tung, Zora and Pasupat, Panupong and Chang, Ming-Wei},
  journal={arXiv preprint arXiv:2002.08909},
  year={2020}
}

@inproceedings{retrieveread,
  title={Retrieve-and-read: Multi-task learning of information retrieval and reading comprehension},
  author={Nishida, Kyosuke and Saito, Itsumi and Otsuka, Atsushi and Asano, Hisako and Tomita, Junji},
  booktitle={Proceedings of the 27th ACM International Conference on Information and Knowledge Management},
  pages={647--656},
  year={2018}
}

@article{biobert,
  title={BioBERT: a pre-trained biomedical language representation model for biomedical text mining},
  author={Lee, Jinhyuk and Yoon, Wonjin and Kim, Sungdong and Kim, Donghyeon and Kim, Sunkyu and So, Chan Ho and Kang, Jaewoo},
  journal={Bioinformatics},
  volume={36},
  number={4},
  pages={1234--1240},
  year={2020},
  publisher={Oxford University Press}
}

@inproceedings{empiricalmodelswitch,
  author    = {Kristjan Arumae and
               Qing Sun and
               Parminder Bhatia},
  editor    = {Bonnie Webber and
               Trevor Cohn and
               Yulan He and
               Yang Liu},
  title     = {An Empirical Investigation Towards Efficient Multi-Domain Language
               Model Pre-training},
  booktitle = {Proceedings of the 2020 Conference on Empirical Methods in Natural
               Language Processing, {EMNLP} 2020, Online, November 16-20, 2020},
  pages     = {4854--4864},
  publisher = {Association for Computational Linguistics},
  year      = {2020},
  url       = {https://doi.org/10.18653/v1/2020.emnlp-main.394},
  doi       = {10.18653/v1/2020.emnlp-main.394},
  bibsource = {dblp computer science bibliography, https://dblp.org}
}

@article{finbert,
  title={Finbert: Financial sentiment analysis with pre-trained language models},
  author={Araci, Dogu},
  journal={arXiv preprint arXiv:1908.10063},
  year={2019}
}

@article{roberta,
  title={Roberta: A robustly optimized bert pretraining approach},
  author={Liu, Yinhan and Ott, Myle and Goyal, Naman and Du, Jingfei and Joshi, Mandar and Chen, Danqi and Levy, Omer and Lewis, Mike and Zettlemoyer, Luke and Stoyanov, Veselin},
  journal={arXiv preprint arXiv:1907.11692},
  year={2019}
}

@inproceedings{bert,
  title={BERT: Pre-training of Deep Bidirectional Transformers for Language Understanding},
  author={Devlin, Jacob and Chang, Ming-Wei and Lee, Kenton and Toutanova, Kristina},
  booktitle={NAACL-HLT (1)},
  year={2019}
}

@article{gpt2,
  title={Language Models are Unsupervised Multitask Learners},
  author={Radford, Alec and Wu, Jeff and Child, Rewon and Luan, David and Amodei, Dario and Sutskever, Ilya},
  year={2019}
}

@article {ewc,
	author = {Kirkpatrick, James and Pascanu, Razvan and Rabinowitz, Neil and Veness, Joel and Desjardins, Guillaume and Rusu, Andrei A. and Milan, Kieran and Quan, John and Ramalho, Tiago and Grabska-Barwinska, Agnieszka and Hassabis, Demis and Clopath, Claudia and Kumaran, Dharshan and Hadsell, Raia},
	title = {Overcoming catastrophic forgetting in neural networks},
	volume = {114},
	number = {13},
	pages = {3521--3526},
	year = {2017},
	doi = {10.1073/pnas.1611835114},
	publisher = {National Academy of Sciences},
	issn = {0027-8424},
	URL = {https://www.pnas.org/content/114/13/3521},
	eprint = {https://www.pnas.org/content/114/13/3521.full.pdf},
	journal = {Proceedings of the National Academy of Sciences}
}

@inproceedings{scibert,
  author    = {Iz Beltagy and
               Kyle Lo and
               Arman Cohan},
  editor    = {Kentaro Inui and
               Jing Jiang and
               Vincent Ng and
               Xiaojun Wan},
  title     = {SciBERT: {A} Pretrained Language Model for Scientific Text},
  booktitle = {Proceedings of the 2019 Conference on Empirical Methods in Natural
               Language Processing and the 9th International Joint Conference on
               Natural Language Processing, {EMNLP-IJCNLP} 2019, Hong Kong, China,
               November 3-7, 2019},
  pages     = {3613--3618},
  publisher = {Association for Computational Linguistics},
  year      = {2019},
  url       = {https://doi.org/10.18653/v1/D19-1371},
  doi       = {10.18653/v1/D19-1371},
  bibsource = {dblp computer science bibliography, https://dblp.org}
}

@inproceedings{squad,
  author    = {Pranav Rajpurkar and
               Jian Zhang and
               Konstantin Lopyrev and
               Percy Liang},
  editor    = {Jian Su and
               Xavier Carreras and
               Kevin Duh},
  title     = {SQuAD: 100, 000+ Questions for Machine Comprehension of Text},
  booktitle = {Proceedings of the 2016 Conference on Empirical Methods in Natural
               Language Processing, {EMNLP} 2016, Austin, Texas, USA, November 1-4,
               2016},
  pages     = {2383--2392},
  publisher = {The Association for Computational Linguistics},
  year      = {2016},
  url       = {https://doi.org/10.18653/v1/d16-1264},
  doi       = {10.18653/v1/d16-1264},
  bibsource = {dblp computer science bibliography, https://dblp.org}
}

@inproceedings{glue,
    title = "{GLUE}: A Multi-Task Benchmark and Analysis Platform for Natural Language Understanding",
    author = "Wang, Alex  and
      Singh, Amanpreet  and
      Michael, Julian  and
      Hill, Felix  and
      Levy, Omer  and
      Bowman, Samuel",
    booktitle = "Proceedings of the 2018 {EMNLP} Workshop {B}lackbox{NLP}: Analyzing and Interpreting Neural Networks for {NLP}",
    month = nov,
    year = "2018",
    address = "Brussels, Belgium",
    publisher = "Association for Computational Linguistics",
    url = "https://www.aclweb.org/anthology/W18-5446",
    doi = "10.18653/v1/W18-5446",
    pages = "353--355",
}

@article{fastText,
  title={Enriching Word Vectors with Subword Information},
  author={Bojanowski, Piotr and Grave, Edouard and Joulin, Armand and Mikolov, Tomas},
  journal={Transactions of the Association for Computational Linguistics},
  volume={5},
  year={2017},
  issn={2307-387X},
  pages={135--146}
}

@article{bm25,
  author    = {Stephen E. Robertson and
               Hugo Zaragoza},
  title     = {The Probabilistic Relevance Framework: {BM25} and Beyond},
  journal   = {Found. Trends Inf. Retr.},
  volume    = {3},
  number    = {4},
  pages     = {333--389},
  year      = {2009},
  url       = {https://doi.org/10.1561/1500000019},
  doi       = {10.1561/1500000019},
  bibsource = {dblp computer science bibliography, https://dblp.org}
}

@InProceedings{InferSent,
  author    = {Conneau, Alexis  and  Kiela, Douwe  and  Schwenk, Holger  and  Barrault, Lo\"{i}c  and  Bordes, Antoine},
  title     = {Supervised Learning of Universal Sentence Representations from Natural Language Inference Data},
  booktitle = {Proceedings of the 2017 Conference on Empirical Methods in Natural Language Processing},
  month     = {September},
  year      = {2017},
  address   = {Copenhagen, Denmark},
  publisher = {Association for Computational Linguistics},
  pages     = {670--680},
  url       = {https://www.aclweb.org/anthology/D17-1070}
}

@article{raffel2019exploring,
  author    = {Colin Raffel and
               Noam Shazeer and
               Adam Roberts and
               Katherine Lee and
               Sharan Narang and
               Michael Matena and
               Yanqi Zhou and
               Wei Li and
               Peter J. Liu},
  title     = {Exploring the Limits of Transfer Learning with a Unified Text-to-Text
               Transformer},
  journal   = {J. Mach. Learn. Res.},
  volume    = {21},
  pages     = {140:1--140:67},
  year      = {2020},
  url       = {http://jmlr.org/papers/v21/20-074.html},
  bibsource = {dblp computer science bibliography, https://dblp.org}
}

@inproceedings{ernie2.0,
  title={ERNIE 2.0: A Continual Pre-Training Framework for Language Understanding.},
  author={Sun, Yu and Wang, Shuohuan and Li, Yu-Kun and Feng, Shikun and Tian, Hao and Wu, Hua and Wang, Haifeng},
  booktitle={AAAI},
  pages={8968--8975},
  year={2020}
}

@inproceedings{clark2019sentence,
  title={Sentence mover’s similarity: Automatic evaluation for multi-sentence texts},
  author={Clark, Elizabeth and Celikyilmaz, Asli and Smith, Noah A},
  booktitle={Proceedings of the 57th Annual Meeting of the Association for Computational Linguistics},
  pages={2748--2760},
  year={2019}
}

@inproceedings{long_multiple_spans,
    title = "Question Answering with Long Multiple-Span Answers",
    author = "Zhu, Ming  and
      Ahuja, Aman  and
      Juan, Da-Cheng  and
      Wei, Wei  and
      Reddy, Chandan K.",
    booktitle = "Findings of the Association for Computational Linguistics: EMNLP 2020",
    month = nov,
    year = "2020",
    address = "Online",
    publisher = "Association for Computational Linguistics",
    url = "https://www.aclweb.org/anthology/2020.findings-emnlp.342",
    doi = "10.18653/v1/2020.findings-emnlp.342",
    pages = "3840--3849",
}

@inproceedings{simple_multi_span,
    title = "A Simple and Effective Model for Answering Multi-span Questions",
    author = "Segal, Elad  and
      Efrat, Avia  and
      Shoham, Mor  and
      Globerson, Amir  and
      Berant, Jonathan",
    booktitle = "Proceedings of the 2020 Conference on Empirical Methods in Natural Language Processing (EMNLP)",
    month = nov,
    year = "2020",
    address = "Online",
    publisher = "Association for Computational Linguistics",
    url = "https://www.aclweb.org/anthology/2020.emnlp-main.248",
    doi = "10.18653/v1/2020.emnlp-main.248",
    pages = "3074--3080",
}

@inproceedings{dpr,
    title = "Dense Passage Retrieval for Open-Domain Question Answering",
    author = "Karpukhin, Vladimir  and
      Oguz, Barlas  and
      Min, Sewon  and
      Lewis, Patrick  and
      Wu, Ledell  and
      Edunov, Sergey  and
      Chen, Danqi  and
      Yih, Wen-tau",
    booktitle = "Proceedings of the 2020 Conference on Empirical Methods in Natural Language Processing (EMNLP)",
    month = nov,
    year = "2020",
    address = "Online",
    publisher = "Association for Computational Linguistics",
    url = "https://www.aclweb.org/anthology/2020.emnlp-main.550",
    doi = "10.18653/v1/2020.emnlp-main.550",
    pages = "6769--6781",
}

@article{pca,
author = { Karl   Pearson   F.R.S. },
title = {LIII. On lines and planes of closest fit to systems of points in space},
journal = {The London, Edinburgh, and Dublin Philosophical Magazine and Journal of Science},
volume = {2},
number = {11},
pages = {559-572},
year  = {1901},
publisher = {Taylor & Francis},
doi = {10.1080/14786440109462720},
}

@inproceedings{vaswani2017attention,
  title={Attention is All you Need},
  author={Vaswani, Ashish and Shazeer, Noam and Parmar, Niki and Uszkoreit, Jakob and Jones, Llion and Gomez, Aidan N and Kaiser, Lukasz and Polosukhin, Illia},
  booktitle={NIPS},
  year={2017}
}

@article{lstm,
author = {Hochreiter, Sepp and Schmidhuber, Jürgen},
year = {1997},
month = {12},
pages = {1735-80},
title = {Long Short-term Memory},
volume = {9},
journal = {Neural computation},
doi = {10.1162/neco.1997.9.8.1735}
}

@article{one_epoch,
  title={One epoch is all you need},
  author={Komatsuzaki, Aran},
  journal={arXiv preprint arXiv:1906.06669},
  year={2019}
}

@misc{s10-manual,
  title = {Link to the Samsung S10 SmartPhone E-Manual},
  howpublished = {\url{https://downloadcenter.samsung.com/content/PM/202001/20200128065515543/EB/UNL_G970U_G973U_G975U_EN_FINAL_200110/start_here.html}}
}

@misc{TV-remote-manual,
  title = {Link to the Samsung Smart TV/Remote E-Manual},
  howpublished = {\url{https://www.manualslib.com/manual/1368844/Samsung-Smart-Remote.html#manual}}
}

@inproceedings{ncet,
    title = "Tracking Discrete and Continuous Entity State for Process Understanding",
    author = "Gupta, Aditya  and
      Durrett, Greg",
    booktitle = "Proceedings of the Third Workshop on Structured Prediction for {NLP}",
    month = jun,
    year = "2019",
    address = "Minneapolis, Minnesota",
    publisher = "Association for Computational Linguistics",
    url = "https://aclanthology.org/W19-1502",
    doi = "10.18653/v1/W19-1502",
    pages = "7--12",
}

@misc{rule-based-procomp,
  doi = {10.48550/ARXIV.1804.05435},
  
  url = {https://arxiv.org/abs/1804.05435},
  
  author = {Clark, Peter and Dalvi, Bhavana and Tandon, Niket},
  
  title = {What Happened? Leveraging VerbNet to Predict the Effects of Actions in Procedural Text},
  
  publisher = {arXiv},
  
  year = {2018},
  
  copyright = {arXiv.org perpetual, non-exclusive license}
}

@article{entnet,
  doi = {10.48550/ARXIV.1612.03969},
  
  url = {https://arxiv.org/abs/1612.03969},
  
  author = {Henaff, Mikael and Weston, Jason and Szlam, Arthur and Bordes, Antoine and LeCun, Yann},
  
  title = {Tracking the World State with Recurrent Entity Networks},
  
  publisher = {arXiv},
  
  year = {2016},
  
  copyright = {arXiv.org perpetual, non-exclusive license}
}

@misc{QRN,
  doi = {10.48550/ARXIV.1606.04582},
  
  url = {https://arxiv.org/abs/1606.04582},
  
  author = {Seo, Minjoon and Min, Sewon and Farhadi, Ali and Hajishirzi, Hannaneh},
  
  title = {Query-Reduction Networks for Question Answering},
  
  publisher = {arXiv},
  
  year = {2016},
  
  copyright = {arXiv.org perpetual, non-exclusive license}
}

@inproceedings{SGD,
  title={Automatic differentiation in PyTorch},
  author={Adam Paszke and Sam Gross and Soumith Chintala and Gregory Chanan and Edward Yang and Zach DeVito and Zeming Lin and Alban Desmaison and Luca Antiga and Adam Lerer},
  year={2017}
}

@misc{adamw,
  doi = {10.48550/ARXIV.1711.05101},
  
  url = {https://arxiv.org/abs/1711.05101},
  
  author = {Loshchilov, Ilya and Hutter, Frank},
  
  title = {Decoupled Weight Decay Regularization},
  
  publisher = {arXiv},
  
  year = {2017},
  
  copyright = {arXiv.org perpetual, non-exclusive license}
}

@inproceedings{recipe_alignment,
    title = "Aligning Actions Across Recipe Graphs",
    author = {Donatelli, Lucia  and
      Schmidt, Theresa  and
      Biswas, Debanjali  and
      K{\"o}hn, Arne  and
      Zhai, Fangzhou  and
      Koller, Alexander},
    booktitle = "Proceedings of the 2021 Conference on Empirical Methods in Natural Language Processing",
    month = nov,
    year = "2021",
    address = "Online and Punta Cana, Dominican Republic",
    publisher = "Association for Computational Linguistics",
    url = "https://aclanthology.org/2021.emnlp-main.554",
    doi = "10.18653/v1/2021.emnlp-main.554",
    pages = "6930--6942",
}

@inproceedings{chinese_recipes,
author = {Chen, Jingjing and Ngo, Chong-wah},
title = {Deep-Based Ingredient Recognition for Cooking Recipe Retrieval},
year = {2016},
isbn = {9781450336031},
publisher = {Association for Computing Machinery},
address = {New York, NY, USA},
url = {https://doi.org/10.1145/2964284.2964315},
doi = {10.1145/2964284.2964315},
booktitle = {Proceedings of the 24th ACM International Conference on Multimedia},
pages = {32–41},
numpages = {10},
location = {Amsterdam, The Netherlands},
series = {MM '16}
}

@misc{recipe1m+,
  doi = {10.48550/ARXIV.1810.06553},
  
  url = {https://arxiv.org/abs/1810.06553},
  
  author = {Marin, Javier and Biswas, Aritro and Ofli, Ferda and Hynes, Nicholas and Salvador, Amaia and Aytar, Yusuf and Weber, Ingmar and Torralba, Antonio},
  
  title = {Recipe1M+: A Dataset for Learning Cross-Modal Embeddings for Cooking Recipes and Food Images},
  
  publisher = {arXiv},
  
  year = {2018},
  
  copyright = {arXiv.org perpetual, non-exclusive license}
}

@inproceedings{Zhang_2021,
	doi = {10.1145/3442381.3450126},
  
	url = {https://doi.org/10.1145%2F3442381.3450126},
  
	year = 2021,
	month = {apr},
  
	publisher = {{ACM}
},
  
	author = {Zhihan Zhang and Xiubo Geng and Tao Qin and Yunfang Wu and Daxin Jiang},
  
	title = {Knowledge-Aware Procedural Text Understanding with Multi-Stage Training},
  
	booktitle = {Proceedings of the Web Conference 2021}
}

@misc{SLM,
  doi = {10.48550/ARXIV.2010.16249},
  
  url = {https://arxiv.org/abs/2010.16249},
  
  author = {Lee, Haejun and Hudson, Drew A. and Lee, Kangwook and Manning, Christopher D.},
  
  title = {SLM: Learning a Discourse Language Representation with Sentence Unshuffling},
  
  publisher = {arXiv},
  
  year = {2020},
  
  copyright = {arXiv.org perpetual, non-exclusive license}
}

@inproceedings{legalbert,
  title={LEGAL-BERT: The Muppets straight out of Law School},
  author={Chalkidis, Ilias and Fergadiotis, Manos and Malakasiotis, Prodromos and Aletras, Nikolaos and Androutsopoulos, Ion},
  booktitle={Findings of the Association for Computational Linguistics: EMNLP 2020},
  pages={2898--2904},
  year={2020}
}

@inbook{vbnet,
author = {Barkan, Oren and Caciularu, Avi and Rejwan, Idan and Katz, Ori and Weill, Jonathan and Malkiel, Itzik and Koenigstein, Noam},
title = {Representation Learning via Variational Bayesian Networks},
year = {2021},
isbn = {9781450384469},
publisher = {Association for Computing Machinery},
address = {New York, NY, USA},
url = {https://doi.org/10.1145/3459637.3482363},
booktitle = {Proceedings of the 30th ACM International Conference on Information &amp; Knowledge Management},
pages = {78–88},
numpages = {11}
}

@inproceedings{cline,
  title={CLINE: Contrastive Learning with Semantic Negative Examples for Natural Language Understanding},
  author={Wang, Dong and Ding, Ning and Li, Piji and Zheng, Haitao},
  booktitle={Proceedings of the 59th Annual Meeting of the Association for Computational Linguistics and the 11th International Joint Conference on Natural Language Processing (Volume 1: Long Papers)},
  pages={2332--2342},
  year={2021}
}

@inproceedings{consert,
  author    = {Yuanmeng Yan and
               Rumei Li and
               Sirui Wang and
               Fuzheng Zhang and
               Wei Wu and
               Weiran Xu},
  editor    = {Chengqing Zong and
               Fei Xia and
               Wenjie Li and
               Roberto Navigli},
  title     = {ConSERT: {A} Contrastive Framework for Self-Supervised Sentence Representation
               Transfer},
  booktitle = {Proceedings of the 59th Annual Meeting of the Association for Computational
               Linguistics and the 11th International Joint Conference on Natural
               Language Processing, {ACL/IJCNLP} 2021, (Volume 1: Long Papers), Virtual
               Event, August 1-6, 2021},
  pages     = {5065--5075},
  publisher = {Association for Computational Linguistics},
  year      = {2021},
  url       = {https://doi.org/10.18653/v1/2021.acl-long.393},
  doi       = {10.18653/v1/2021.acl-long.393},
  bibsource = {dblp computer science bibliography, https://dblp.org}
}

@inproceedings{declutr,
  author    = {John M. Giorgi and
               Osvald Nitski and
               Bo Wang and
               Gary D. Bader},
  editor    = {Chengqing Zong and
               Fei Xia and
               Wenjie Li and
               Roberto Navigli},
  title     = {DeCLUTR: Deep Contrastive Learning for Unsupervised Textual Representations},
  booktitle = {Proceedings of the 59th Annual Meeting of the Association for Computational
               Linguistics and the 11th International Joint Conference on Natural
               Language Processing, {ACL/IJCNLP} 2021, (Volume 1: Long Papers), Virtual
               Event, August 1-6, 2021},
  pages     = {879--895},
  publisher = {Association for Computational Linguistics},
  year      = {2021},
  url       = {https://doi.org/10.18653/v1/2021.acl-long.72},
  doi       = {10.18653/v1/2021.acl-long.72},
  bibsource = {dblp computer science bibliography, https://dblp.org}
}

@inproceedings{techqa,
  author    = {Vittorio Castelli and
               Rishav Chakravarti and
               Saswati Dana and
               Anthony Ferritto and
               Radu Florian and
               Martin Franz and
               Dinesh Garg and
               Dinesh Khandelwal and
               J. Scott McCarley and
               Mike McCawley and
               Mohamed Nasr and
               Lin Pan and
               Cezar Pendus and
               John F. Pitrelli and
               Saurabh Pujar and
               Salim Roukos and
               Andrzej Sakrajda and
               Avirup Sil and
               Rosario Uceda{-}Sosa and
               Todd Ward and
               Rong Zhang},
  editor    = {Dan Jurafsky and
               Joyce Chai and
               Natalie Schluter and
               Joel R. Tetreault},
  title     = {The TechQA Dataset},
  booktitle = {Proceedings of the 58th Annual Meeting of the Association for Computational
               Linguistics, {ACL} 2020, Online, July 5-10, 2020},
  pages     = {1269--1278},
  publisher = {Association for Computational Linguistics},
  year      = {2020},
  url       = {https://doi.org/10.18653/v1/2020.acl-main.117},
  doi       = {10.18653/v1/2020.acl-main.117},
  bibsource = {dblp computer science bibliography, https://dblp.org}
}

@article{longformer,
  title={Longformer: The long-document transformer},
  author={Beltagy, Iz and Peters, Matthew E and Cohan, Arman},
  journal={arXiv preprint arXiv:2004.05150},
  year={2020}
}

@INPROCEEDINGS{hard_parameter_sharing,
    author = {Richard Caruana},
    title = {Multitask Learning: A Knowledge-Based Source of Inductive Bias},
    booktitle = {Proceedings of the Tenth International Conference on Machine Learning},
    year = {1993},
    pages = {41--48},
    publisher = {Morgan Kaufmann}
}

@article{distilbert,
  title={DistilBERT, a distilled version of BERT: smaller, faster, cheaper and lighter},
  author={Sanh, Victor and Debut, Lysandre and Chaumond, Julien and Wolf, Thomas},
  journal={arXiv preprint arXiv:1910.01108},
  year={2019}
}

@inproceedings{Chandu2019StoryboardingOR,
  title={Storyboarding of Recipes: Grounded Contextual Generation},
  author={Khyathi Raghavi Chandu and Eric Nyberg and Alan W. Black},
  booktitle={ACL},
  year={2019}
}

@misc{bodhiswatta_paper,
  doi = {10.48550/ARXIV.1909.00105},
  
  url = {https://arxiv.org/abs/1909.00105},
  
  author = {Majumder, Bodhisattwa Prasad and Li, Shuyang and Ni, Jianmo and McAuley, Julian},
  
  title = {Generating Personalized Recipes from Historical User Preferences},
  
  publisher = {arXiv},
  
  year = {2019},
  
  copyright = {arXiv.org perpetual, non-exclusive license}
}

@misc{recipe1M_paper,
  doi = {10.48550/ARXIV.1810.06553},
  
  url = {https://arxiv.org/abs/1810.06553},
  
  author = {Marin, Javier and Biswas, Aritro and Ofli, Ferda and Hynes, Nicholas and Salvador, Amaia and Aytar, Yusuf and Weber, Ingmar and Torralba, Antonio},
  
  title = {Recipe1M+: A Dataset for Learning Cross-Modal Embeddings for Cooking Recipes and Food Images},
  
  publisher = {arXiv},
  
  year = {2018},
  
  copyright = {arXiv.org perpetual, non-exclusive license}
}

@article{t5,
  title={Exploring the limits of transfer learning with a unified text-to-text transformer},
  author={Raffel, Colin and Shazeer, Noam and Roberts, Adam and Lee, Katherine and Narang, Sharan and Matena, Michael and Zhou, Yanqi and Li, Wei and Liu, Peter J},
  journal={The Journal of Machine Learning Research},
  volume={21},
  number={1},
  pages={5485--5551},
  year={2020},
  publisher={JMLRORG}
}

@misc{npn_paper,
  doi = {10.48550/ARXIV.1711.05313},
  
  url = {https://arxiv.org/abs/1711.05313},
  
  author = {Bosselut, Antoine and Levy, Omer and Holtzman, Ari and Ennis, Corin and Fox, Dieter and Choi, Yejin},
  
  title = {Simulating Action Dynamics with Neural Process Networks},
  
  publisher = {arXiv},
  
  year = {2017},
  
  copyright = {arXiv.org perpetual, non-exclusive license}
}

@misc{roberta-paper,
  doi = {10.48550/ARXIV.1907.11692},
  
  url = {https://arxiv.org/abs/1907.11692},
  
  author = {Liu, Yinhan and Ott, Myle and Goyal, Naman and Du, Jingfei and Joshi, Mandar and Chen, Danqi and Levy, Omer and Lewis, Mike and Zettlemoyer, Luke and Stoyanov, Veselin},
  
  title = {RoBERTa: A Robustly Optimized BERT Pretraining Approach},
  
  publisher = {arXiv},
  
  year = {2019},
  
  copyright = {arXiv.org perpetual, non-exclusive license}
}

@misc{bertpaper,
  doi = {10.48550/ARXIV.1810.04805},
  
  url = {https://arxiv.org/abs/1810.04805},
  
  author = {Devlin, Jacob and Chang, Ming-Wei and Lee, Kenton and Toutanova, Kristina},
  
  title = {BERT: Pre-training of Deep Bidirectional Transformers for Language Understanding},
  
  publisher = {arXiv},
  
  year = {2018},
  
  copyright = {arXiv.org perpetual, non-exclusive license}
}

@inproceedings{squadv2,
  title={Know What You Don’t Know: Unanswerable Questions for SQuAD},
  author={Rajpurkar, Pranav and Jia, Robin and Liang, Percy},
  booktitle={Proceedings of the 56th Annual Meeting of the Association for Computational Linguistics (Volume 2: Short Papers)},
  pages={784--789},
  year={2018}
}

@misc{TSLM,
  doi = {10.48550/ARXIV.2104.07635},
  
  url = {https://arxiv.org/abs/2104.07635},
  
  author = {Faghihi, Hossein Rajaby and Kordjamshidi, Parisa},
  
  title = {Time-Stamped Language Model: Teaching Language Models to Understand the Flow of Events},
  
  publisher = {arXiv},
  
  year = {2021},
  
  copyright = {arXiv.org perpetual, non-exclusive license}
}

@inproceedings{ALBERT,
title={ALBERT: A Lite BERT for Self-supervised Learning of Language Representations},
author={Zhenzhong Lan and Mingda Chen and Sebastian Goodman and Kevin Gimpel and Piyush Sharma and Radu Soricut},
booktitle={International Conference on Learning Representations},
year={2020},
url={https://openreview.net/forum?id=H1eA7AEtvS}
}

@article{impr_specter,
  title={Neighborhood contrastive learning for scientific document representations with citation embeddings},
  author={Ostendorff, Malte and Rethmeier, Nils and Augenstein, Isabelle and Gipp, Bela and Rehm, Georg},
  journal={arXiv preprint arXiv:2202.06671},
  year={2022}
}

@inproceedings{contextanalysis,
  title={Context analysis for pre-trained masked language models},
  author={Lai, Yi-An and Lalwani, Garima and Zhang, Yi},
  booktitle={Findings of the Association for Computational Linguistics: EMNLP 2020},
  pages={3789--3804},
  year={2020}
}

@inproceedings{dontstop,
    title = "Don{'}t Stop Pretraining: Adapt Language Models to Domains and Tasks",
    author = "Gururangan, Suchin  and
      Marasovi{\'c}, Ana  and
      Swayamdipta, Swabha  and
      Lo, Kyle  and
      Beltagy, Iz  and
      Downey, Doug  and
      Smith, Noah A.",
    booktitle = "Proceedings of the 58th Annual Meeting of the Association for Computational Linguistics",
    month = jul,
    year = "2020",
    address = "Online",
    publisher = "Association for Computational Linguistics",
    url = "https://aclanthology.org/2020.acl-main.740",
    doi = "10.18653/v1/2020.acl-main.740",
    pages = "8342--8360",
}

@inproceedings{empmultidomain,
  title={An Empirical Investigation Towards Efficient Multi-Domain Language Model Pre-training},
  author={Arumae, Kristjan and Sun, Qing and Bhatia, Parminder},
  booktitle={Proceedings of the 2020 Conference on Empirical Methods in Natural Language Processing (EMNLP)},
  pages={4854--4864},
  year={2020}
}

@misc{videotaskformer,
      title={Learning and Verification of Task Structure in Instructional Videos}, 
      author={Medhini Narasimhan and Licheng Yu and Sean Bell and Ning Zhang and Trevor Darrell},
      year={2023},
      eprint={2303.13519},
      archivePrefix={arXiv},
      primaryClass={cs.CV}
}

@article{eloundou2023gpts,
  title={Gpts are gpts: An early look at the labor market impact potential of large language models},
  author={Eloundou, Tyna and Manning, Sam and Mishkin, Pamela and Rock, Daniel},
  journal={arXiv preprint arXiv:2303.10130},
  year={2023}
}

@article{icl,
  title={A survey for in-context learning},
  author={Dong, Qingxiu and Li, Lei and Dai, Damai and Zheng, Ce and Wu, Zhiyong and Chang, Baobao and Sun, Xu and Xu, Jingjing and Sui, Zhifang},
  journal={arXiv preprint arXiv:2301.00234},
  year={2022}
}

@misc{dynapro,
  doi = {10.48550/ARXIV.2003.13878},
  
  url = {https://arxiv.org/abs/2003.13878},
  
  author = {Amini, Aida and Bosselut, Antoine and Mishra, Bhavana Dalvi and Choi, Yejin and Hajishirzi, Hannaneh},
  
  title = {Procedural Reading Comprehension with Attribute-Aware Context Flow},
  
  publisher = {arXiv},
  
  year = {2020},
  
  copyright = {arXiv.org perpetual, non-exclusive license}
}

@misc{KGMRC,
  doi = {10.48550/ARXIV.1810.05682},
  
  url = {https://arxiv.org/abs/1810.05682},
  
  author = {Das, Rajarshi and Munkhdalai, Tsendsuren and Yuan, Xingdi and Trischler, Adam and McCallum, Andrew},
  
  title = {Building Dynamic Knowledge Graphs from Text using Machine Reading Comprehension},
  
  publisher = {arXiv},
  
  year = {2018},
  
  copyright = {arXiv.org perpetual, non-exclusive license}
}

@inproceedings{now_you_are_cooking_dataset,
    title = "Globally Coherent Text Generation with Neural Checklist Models",
    author = "Kiddon, Chlo{\'e}  and
      Zettlemoyer, Luke  and
      Choi, Yejin",
    booktitle = "Proceedings of the 2016 Conference on Empirical Methods in Natural Language Processing",
    month = nov,
    year = "2016",
    address = "Austin, Texas",
    publisher = "Association for Computational Linguistics",
    url = "https://aclanthology.org/D16-1032",
    doi = "10.18653/v1/D16-1032",
    pages = "329--339",
}

@inproceedings{recipenlg,
title = "{R}ecipe{NLG}: A Cooking Recipes Dataset for Semi-Structured Text Generation",
author = "Bie{\'n}, Micha{\l}  and
  Gilski, Micha{\l}  and
  Maciejewska, Martyna  and
  Taisner, Wojciech  and
  Wisniewski, Dawid  and
  Lawrynowicz, Agnieszka",
booktitle = "Proceedings of the 13th International Conference on Natural Language Generation",
month = dec,
year = "2020",
address = "Dublin, Ireland",
publisher = "Association for Computational Linguistics",
url = "https://www.aclweb.org/anthology/2020.inlg-1.4",
pages = "22--28"
}

@misc{bart,
  doi = {10.48550/ARXIV.1910.13461},
  
  url = {https://arxiv.org/abs/1910.13461},
  
  author = {Lewis, Mike and Liu, Yinhan and Goyal, Naman and Ghazvininejad, Marjan and Mohamed, Abdelrahman and Levy, Omer and Stoyanov, Ves and Zettlemoyer, Luke},
  
  title = {BART: Denoising Sequence-to-Sequence Pre-training for Natural Language Generation, Translation, and Comprehension},
  
  publisher = {arXiv},
  
  year = {2019},
  
  copyright = {arXiv.org perpetual, non-exclusive license}
}

@inproceedings{specter,
  title={{SPECTER: Document-level Representation Learning using Citation-informed Transformers}},
  author={Arman Cohan and Sergey Feldman and Iz Beltagy and Doug Downey and Daniel S. Weld},
  booktitle={ACL},
  year={2020}
}

@inproceedings{sbert,
  title={Sentence-BERT: Sentence Embeddings using Siamese BERT-Networks},
  author={Reimers, Nils and Gurevych, Iryna},
  booktitle={Proceedings of the 2019 Conference on Empirical Methods in Natural Language Processing and the 9th International Joint Conference on Natural Language Processing (EMNLP-IJCNLP)},
  pages={3982--3992},
  year={2019}
}

@misc{propara-paper,
  doi = {10.48550/ARXIV.1805.06975},
  
  url = {https://arxiv.org/abs/1805.06975},
  
  author = {Mishra, Bhavana Dalvi and Huang, Lifu and Tandon, Niket and Yih, Wen-tau and Clark, Peter},
  
  title = {Tracking State Changes in Procedural Text: A Challenge Dataset and Models for Process Paragraph Comprehension},
  
  publisher = {arXiv},
  
  year = {2018},
  
  copyright = {arXiv.org perpetual, non-exclusive license}
}

@inproceedings{xpad,
  title={Everything happens for a reason: Discovering the purpose of actions in procedural text},
  author={Dalvi, Bhavana and Tandon, Niket and Bosselut, Antoine and Yih, Wen-tau and Clark, Peter},
  booktitle={Proceedings of the 2019 Conference on Empirical Methods in Natural Language Processing and the 9th International Joint Conference on Natural Language Processing (EMNLP-IJCNLP)},
  pages={4496--4505},
  year={2019}
}

@inproceedings{longrange,
  title={Do Long-Range Language Models Actually Use Long-Range Context?},
  author={Sun, Simeng and Krishna, Kalpesh and Mattarella-Micke, Andrew and Iyyer, Mohit},
  booktitle={Proceedings of the 2021 Conference on Empirical Methods in Natural Language Processing},
  pages={807--822},
  year={2021}
}

@inproceedings{jigsaw,
  title={Unsupervised learning of visual representations by solving jigsaw puzzles},
  author={Noroozi, Mehdi and Favaro, Paolo},
  booktitle={Computer Vision--ECCV 2016: 14th European Conference, Amsterdam, The Netherlands, October 11-14, 2016, Proceedings, Part VI},
  pages={69--84},
  year={2016},
  organization={Springer}
}

@inproceedings{emb_reg,
author = {Korba, Anna and Garcia, Alexandre and d'Alch\'{e}-Buc, Florence},
title = {A Structured Prediction Approach for Label Ranking},
year = {2018},
publisher = {Curran Associates Inc.},
address = {Red Hook, NY, USA},
booktitle = {Proceedings of the 32nd International Conference on Neural Information Processing Systems},
pages = {9008–9018},
numpages = {11},
location = {Montr\'{e}al, Canada},
series = {NIPS'18}
}

@inproceedings{ien,
    title = "Understanding Procedural Text using Interactive Entity Networks",
    author = "Tang, Jizhi  and
      Feng, Yansong  and
      Zhao, Dongyan",
    booktitle = "Proceedings of the 2020 Conference on Empirical Methods in Natural Language Processing (EMNLP)",
    month = nov,
    year = "2020",
    address = "Online",
    publisher = "Association for Computational Linguistics",
    url = "https://aclanthology.org/2020.emnlp-main.591",
    doi = "10.18653/v1/2020.emnlp-main.591",
    pages = "7281--7290",
}

@article{skipclip,
  title={Skip-clip: Self-supervised spatiotemporal representation learning by future clip order ranking},
  author={El-Nouby, Alaaeldin and Zhai, Shuangfei and Taylor, Graham W and Susskind, Joshua M},
  journal={arXiv preprint arXiv:1910.12770},
  year={2019}
}

@article{falcon,
  title={The RefinedWeb dataset for Falcon LLM: outperforming curated corpora with web data, and web data only},
  author={Penedo, Guilherme and Malartic, Quentin and Hesslow, Daniel and Cojocaru, Ruxandra and Cappelli, Alessandro and Alobeidli, Hamza and Pannier, Baptiste and Almazrouei, Ebtesam and Launay, Julien},
  journal={arXiv preprint arXiv:2306.01116},
  year={2023}
}

@article{llama2,
  title={Llama 2: Open foundation and fine-tuned chat models},
  author={Touvron, Hugo and Martin, Louis and Stone, Kevin and Albert, Peter and Almahairi, Amjad and Babaei, Yasmine and Bashlykov, Nikolay and Batra, Soumya and Bhargava, Prajjwal and Bhosale, Shruti and others},
  journal={arXiv preprint arXiv:2307.09288},
  year={2023}
}

@online{gpt35turbo,
    title = {GPT-3.5 Turbo Documentation},
    author = {OpenAI},
    url = {https://platform.openai.com/docs/models/gpt-3-5},
    year={2021}
}

@article{kendalltau,
 ISSN = {00063444},
 URL = {http://www.jstor.org/stable/2332226},
 author = {M. G. Kendall},
 journal = {Biometrika},
 number = {1/2},
 pages = {81--93},
 publisher = {[Oxford University Press, Biometrika Trust]},
 title = {A New Measure of Rank Correlation},
 urldate = {2023-12-15},
 volume = {30},
 year = {1938}
}

@ARTICLE{hamming,
  author={Hamming, R. W.},
  journal={The Bell System Technical Journal}, 
  title={Error detecting and error correcting codes}, 
  year={1950},
  volume={29},
  number={2},
  pages={147-160},
  doi={10.1002/j.1538-7305.1950.tb00463.x}}

@article{infonce1,
  title={Improved deep metric learning with multi-class n-pair loss objective},
  author={Sohn, Kihyuk},
  journal={Advances in neural information processing systems},
  volume={29},
  pages={1857--1865},
  year={2016}
}

@misc{adversarialattack,
  title={Adversarial examples in the physical world},
  author={Kurakin, Alexey and Goodfellow, Ian and Bengio, Samy and others},
  year={2016}
}

@article{wordnet,
author = {Miller, George A.},
title = {WordNet: A Lexical Database for English},
year = {1995},
issue_date = {Nov. 1995},
publisher = {Association for Computing Machinery},
address = {New York, NY, USA},
volume = {38},
number = {11},
issn = {0001-0782},
url = {https://doi.org/10.1145/219717.219748},
doi = {10.1145/219717.219748},
journal = {Commun. ACM},
month = {nov},
pages = {39–41},
numpages = {3}
}

@inproceedings{rouge,
    title = "{ROUGE}: A Package for Automatic Evaluation of Summaries",
    author = "Lin, Chin-Yew",
    booktitle = "Text Summarization Branches Out",
    month = jul,
    year = "2004",
    address = "Barcelona, Spain",
    publisher = "Association for Computational Linguistics",
    url = "https://aclanthology.org/W04-1013",
    pages = "74--81",
}

@inproceedings{swms,
  title={Sentence mover’s similarity: Automatic evaluation for multi-sentence texts},
  author={Clark, Elizabeth and Celikyilmaz, Asli and Smith, Noah A},
  booktitle={Proceedings of the 57th Annual Meeting of the Association for Computational Linguistics},
  pages={2748--2760},
  year={2019}
}

@article{hierclassfn,
  title={A survey of hierarchical classification across different application domains},
  author={Silla, Carlos N and Freitas, Alex A},
  journal={Data Mining and Knowledge Discovery},
  volume={22},
  number={1},
  pages={31--72},
  year={2011},
  publisher={Springer}
}

@inproceedings{squadv1,
  title={SQuAD: 100,000+ Questions for Machine Comprehension of Text},
  author={Rajpurkar, Pranav and Zhang, Jian and Lopyrev, Konstantin and Liang, Percy},
  booktitle={Proceedings of the 2016 Conference on Empirical Methods in Natural Language Processing},
  pages={2383--2392},
  year={2016}
}

@inproceedings{bayesianhier,
    title = "{B}ayesian Hierarchical Words Representation Learning",
    author = "Barkan, Oren  and
      Rejwan, Idan  and
      Caciularu, Avi  and
      Koenigstein, Noam",
    booktitle = "Proceedings of the 58th Annual Meeting of the Association for Computational Linguistics",
    month = jul,
    year = "2020",
    address = "Online",
    publisher = "Association for Computational Linguistics",
    url = "https://aclanthology.org/2020.acl-main.356",
    doi = "10.18653/v1/2020.acl-main.356",
    pages = "3871--3877",
}

@inproceedings{sdr,
    title = "Self-Supervised Document Similarity Ranking via Contextualized Language Models and Hierarchical Inference",
    author = "Ginzburg, Dvir  and
      Malkiel, Itzik  and
      Barkan, Oren  and
      Caciularu, Avi  and
      Koenigstein, Noam",
    booktitle = "Findings of the Association for Computational Linguistics: ACL-IJCNLP 2021",
    month = aug,
    year = "2021",
    address = "Online",
    publisher = "Association for Computational Linguistics",
    url = "https://aclanthology.org/2021.findings-acl.272",
    doi = "10.18653/v1/2021.findings-acl.272",
    pages = "3088--3098",
}

@inproceedings{cdlm,
  title={CDLM: Cross-Document Language Modeling},
  author={Caciularu, Avi and Cohan, Arman and Beltagy, Iz and Peters, Matthew E and Cattan, Arie and Dagan, Ido},
  booktitle={Findings of the Association for Computational Linguistics: EMNLP 2021},
  pages={2648--2662},
  year={2021}
}

@inproceedings{scifact,
    title = "Fact or Fiction: Verifying Scientific Claims",
    author = "Wadden, David  and
      Lin, Shanchuan  and
      Lo, Kyle  and
      Wang, Lucy Lu  and
      van Zuylen, Madeleine  and
      Cohan, Arman  and
      Hajishirzi, Hannaneh",
    booktitle = "Proceedings of the 2020 Conference on Empirical Methods in Natural Language Processing (EMNLP)",
    month = nov,
    year = "2020",
    address = "Online",
    publisher = "Association for Computational Linguistics",
    url = "https://aclanthology.org/2020.emnlp-main.609",
    doi = "10.18653/v1/2020.emnlp-main.609",
    pages = "7534--7550",
}

@article{bc5cdr,
    author = {Li, Jiao and Sun, Yueping and Johnson, Robin J. and Sciaky, Daniela and Wei, Chih-Hsuan and Leaman, Robert and Davis, Allan Peter and Mattingly, Carolyn J. and Wiegers, Thomas C. and Lu, Zhiyong},
    title = "{BioCreative V CDR task corpus: a resource for chemical disease relation extraction}",
    journal = {Database},
    volume = {2016},
    year = {2016},
    month = {05},
    issn = {1758-0463},
    doi = {10.1093/database/baw068},
    url = {https://doi.org/10.1093/database/baw068},
    note = {baw068},
    eprint = {https://academic.oup.com/database/article-pdf/doi/10.1093/database/baw068/8224483/baw068.pdf},
}

@inproceedings{jnlpba,
  title={Introduction to the bio-entity recognition task at JNLPBA},
  author={Kim, Jin-Dong and Ohta, Tomoko and Tsuruoka, Yoshimasa and Tateisi, Yuka and Collier, Nigel},
  booktitle={Proceedings of the international joint workshop on natural language processing in biomedicine and its applications},
  pages={70--75},
  year={2004},
  organization={Citeseer}
}

@article{ncbi,
  title={NCBI disease corpus: a resource for disease name recognition and concept normalization},
  author={Do{\u{g}}an, Rezarta Islamaj and Leaman, Robert and Lu, Zhiyong},
  journal={Journal of biomedical informatics},
  volume={47},
  pages={1--10},
  year={2014},
  publisher={Elsevier}
}

@article{chemprot,
  title={ChemProt-3.0: a global chemical biology diseases mapping},
  author={Kringelum, Jens and Kjaerulff, Sonny Kim and Brunak, S{\o}ren and Lund, Ole and Oprea, Tudor I and Taboureau, Olivier},
  journal={Database: The Journal of Biological Databases and Curation},
  volume={2016},
  year={2016},
  publisher={Oxford University Press}
}

@inproceedings{scierc,
  title={Multi-Task Identification of Entities, Relations, and Coreference for Scientific Knowledge Graph Construction},
  author={Luan, Yi and He, Luheng and Ostendorf, Mari and Hajishirzi, Hannaneh},
  booktitle={Proceedings of the 2018 Conference on Empirical Methods in Natural Language Processing},
  pages={3219--3232},
  year={2018}
}

@inproceedings{scicite,
  title={Structural Scaffolds for Citation Intent Classification in Scientific Publications},
  author={Cohan, Arman and Ammar, Waleed and van Zuylen, Madeleine and Cady, Field},
  booktitle={Proceedings of the 2019 Conference of the North American Chapter of the Association for Computational Linguistics: Human Language Technologies, Volume 1 (Long and Short Papers)},
  pages={3586--3596},
  year={2019}
}

@inproceedings{linkbert,
  title={LinkBERT: Pretraining Language Models with Document Links},
  author={Yasunaga, Michihiro and Leskovec, Jure and Liang, Percy},
  booktitle={Proceedings of the 60th Annual Meeting of the Association for Computational Linguistics (Volume 1: Long Papers)},
  pages={8003--8016},
  year={2022}
}

@inproceedings{metadata1,
  title={GGPONC: A Corpus of German Medical Text with Rich Metadata Based on Clinical Practice Guidelines},
  author={Borchert, Florian and Lohr, Christina and Modersohn, Luise and Langer, Thomas and Follmann, Markus and Sachs, Jan Philipp and Hahn, Udo and Schapranow, Matthieu-P},
  booktitle={Proceedings of the 11th International Workshop on Health Text Mining and Information Analysis},
  pages={38--48},
  year={2020}
}

@inproceedings{metadata2,
  title={GGPONC 2.0-the German clinical guideline corpus for oncology: Curation workflow, annotation policy, baseline NER taggers},
  author={Borchert, Florian and Lohr, Christina and Modersohn, Luise and Witt, Jonas and Langer, Thomas and Follmann, Markus and Gietzelt, Matthias and Arnrich, Bert and Hahn, Udo and Schapranow, Matthieu-P},
  booktitle={Proceedings of the Thirteenth Language Resources and Evaluation Conference},
  pages={3650--3660},
  year={2022}
}

@article{metadata3,
  title={Medical subject headings (MeSH)},
  author={Lipscomb, Carolyn E},
  journal={Bulletin of the Medical Library Association},
  volume={88},
  number={3},
  pages={265},
  year={2000},
  publisher={Medical Library Association}
}

@InProceedings{taxonomy1,
author="Margiotta, Daniele
and Croce, Danilo
and Rotoloni, Marco
and Cacciamani, Barbara
and Basili, Roberto",
editor="Bandini, Stefania
and Gasparini, Francesca
and Mascardi, Viviana
and Palmonari, Matteo
and Vizzari, Giuseppe",
title="Knowledge-Based Neural Pre-training for Intelligent Document Management",
booktitle="AIxIA 2021 -- Advances in Artificial Intelligence",
year="2022",
publisher="Springer International Publishing",
address="Cham",
pages="564--579",
isbn="978-3-031-08421-8"
}

@inproceedings{taxonomy2,
  title={TXtract: Taxonomy-Aware Knowledge Extraction for Thousands of Product Categories},
  author={Karamanolakis, Giannis and Ma, Jun and Dong, Xin Luna},
  booktitle={Proceedings of the 58th Annual Meeting of the Association for Computational Linguistics},
  pages={8489--8502},
  year={2020}
}

@inproceedings{metricbert,
  title={Metricbert: Text Representation Learning Via Self-Supervised Triplet Training},
  author={Malkiel, Itzik and Ginzburg, Dvir and Barkan, Oren and Caciularu, Avi and Weill, Yoni and Koenigstein, Noam},
  booktitle={ICASSP 2022-2022 IEEE International Conference on Acoustics, Speech and Signal Processing (ICASSP)},
  pages={1--5},
  year={2022},
  organization={IEEE}
}

@article{cuad,
      title={CUAD: An Expert-Annotated NLP Dataset for Legal Contract Review}, 
      author={Dan Hendrycks and Collin Burns and Anya Chen and Spencer Ball},
      journal={NeurIPS},
      year={2021}
}

@inproceedings{eurlex,
    title = "Large-Scale Multi-Label Text Classification on {EU} Legislation",
    author = "Chalkidis, Ilias  and Fergadiotis, Manos  and Malakasiotis, Prodromos  and Androutsopoulos, Ion",
    booktitle = "Proceedings of the 57th Annual Meeting of the Association for Computational Linguistics",
    year = "2019",
    address = "Florence, Italy",
    publisher = "Association for Computational Linguistics",
    url = "https://www.aclweb.org/anthology/P19-1636",
    doi = "10.18653/v1/P19-1636",
    pages = "6314--6322"
}

@inproceedings{noisytune,
    title = "{N}oisy{T}une: A Little Noise Can Help You Finetune Pretrained Language Models Better",
    author = "Wu, Chuhan  and
      Wu, Fangzhao  and
      Qi, Tao  and
      Huang, Yongfeng",
    booktitle = "Proceedings of the 60th Annual Meeting of the Association for Computational Linguistics (Volume 2: Short Papers)",
    month = may,
    year = "2022",
    address = "Dublin, Ireland",
    publisher = "Association for Computational Linguistics",
    url = "https://aclanthology.org/2022.acl-short.76",
    doi = "10.18653/v1/2022.acl-short.76",
    pages = "680--685",
}

@inproceedings{hibert,
    title = "{HIBERT}: Document Level Pre-training of Hierarchical Bidirectional Transformers for Document Summarization",
    author = "Zhang, Xingxing  and
      Wei, Furu  and
      Zhou, Ming",
    booktitle = "Proceedings of the 57th Annual Meeting of the Association for Computational Linguistics",
    month = jul,
    year = "2019",
    address = "Florence, Italy",
    publisher = "Association for Computational Linguistics",
    url = "https://aclanthology.org/P19-1499",
    doi = "10.18653/v1/P19-1499",
    pages = "5059--5069",
}

@inproceedings{bert2bert,
    title = "bert2{BERT}: Towards Reusable Pretrained Language Models",
    author = "Chen, Cheng  and
      Yin, Yichun  and
      Shang, Lifeng  and
      Jiang, Xin  and
      Qin, Yujia  and
      Wang, Fengyu  and
      Wang, Zhi  and
      Chen, Xiao  and
      Liu, Zhiyuan  and
      Liu, Qun",
    booktitle = "Proceedings of the 60th Annual Meeting of the Association for Computational Linguistics (Volume 1: Long Papers)",
    month = may,
    year = "2022",
    address = "Dublin, Ireland",
    publisher = "Association for Computational Linguistics",
    url = "https://aclanthology.org/2022.acl-long.151",
    doi = "10.18653/v1/2022.acl-long.151",
    pages = "2134--2148",
}

@article{legalroberta,
  title={Legal transformer models may not always help},
  author={Geng, Saibo and Lebret, R{\'e}mi and Aberer, Karl},
  journal={arXiv preprint arXiv:2109.06862},
  year={2021}
}

@inproceedings{prob_bert,
    title = "{BERT} Rediscovers the Classical {NLP} Pipeline",
    author = "Tenney, Ian  and
      Das, Dipanjan  and
      Pavlick, Ellie",
    booktitle = "Proceedings of the 57th Annual Meeting of the Association for Computational Linguistics",
    month = jul,
    year = "2019",
    address = "Florence, Italy",
    publisher = "Association for Computational Linguistics",
    url = "https://aclanthology.org/P19-1452",
    doi = "10.18653/v1/P19-1452",
    pages = "4593--4601",
}

@inproceedings{probe_qa,
author = {van Aken, Betty and Winter, Benjamin and L\"{o}ser, Alexander and Gers, Felix A.},
title = {How Does BERT Answer Questions? A Layer-Wise Analysis of Transformer Representations},
year = {2019},
isbn = {9781450369763},
publisher = {Association for Computing Machinery},
address = {New York, NY, USA},
url = {https://doi.org/10.1145/3357384.3358028},
doi = {10.1145/3357384.3358028},
booktitle = {Proceedings of the 28th ACM International Conference on Information and Knowledge Management},
pages = {1823–1832},
numpages = {10},
location = {Beijing, China},
series = {CIKM '19}
}

@misc{eurlex_darmstadt,
url = { https://tudatalib.ulb.tu-darmstadt.de/handle/tudatalib/2937 },
author = { Loza Mencia, Eneldo and Fürnkranz, Johannes and loza },
publisher = { Technical University of Darmstadt },
year = { 2010 },
title = { EUR-Lex Dataset }
}

@inproceedings{
lora,
title={Lo{RA}: Low-Rank Adaptation of Large Language Models},
author={Edward J Hu and yelong shen and Phillip Wallis and Zeyuan Allen-Zhu and Yuanzhi Li and Shean Wang and Lu Wang and Weizhu Chen},
booktitle={International Conference on Learning Representations},
year={2022},
url={https://openreview.net/forum?id=nZeVKeeFYf9}
}

@article{bertopic,
  title={BERTopic: Neural topic modeling with a class-based TF-IDF procedure},
  author={Grootendorst, Maarten},
  journal={arXiv preprint arXiv:2203.05794},
  year={2022}
}

@inproceedings{
feng2022rethinking,
title={Rethinking Supervised Pre-Training for Better Downstream Transferring},
author={Yutong Feng and Jianwen Jiang and Mingqian Tang and Rong Jin and Yue Gao},
booktitle={International Conference on Learning Representations},
year={2022},
url={https://openreview.net/forum?id=Jjcv9MTqhcq}
}

@inproceedings{clmsm,
    title = "{CLMSM}: A Multi-Task Learning Framework for Pre-training on Procedural Text",
    author = "Nandy, Abhilash  and
      Kapadnis, Manav  and
      Goyal, Pawan  and
      Ganguly, Niloy",
    editor = "Bouamor, Houda  and
      Pino, Juan  and
      Bali, Kalika",
    booktitle = "Findings of the Association for Computational Linguistics: EMNLP 2023",
    month = dec,
    year = "2023",
    address = "Singapore",
    publisher = "Association for Computational Linguistics",
    url = "https://aclanthology.org/2023.findings-emnlp.589",
    doi = "10.18653/v1/2023.findings-emnlp.589",
    pages = "8793--8806",
}

@inproceedings{mvp,
    title = "{MVP}: Multi-task Supervised Pre-training for Natural Language Generation",
    author = "Tang, Tianyi  and
      Li, Junyi  and
      Zhao, Wayne Xin  and
      Wen, Ji-Rong",
    editor = "Rogers, Anna  and
      Boyd-Graber, Jordan  and
      Okazaki, Naoaki",
    booktitle = "Findings of the Association for Computational Linguistics: ACL 2023",
    month = jul,
    year = "2023",
    address = "Toronto, Canada",
    publisher = "Association for Computational Linguistics",
    url = "https://aclanthology.org/2023.findings-acl.558",
    doi = "10.18653/v1/2023.findings-acl.558",
    pages = "8758--8794",
}

@inproceedings{clip,
  title={Learning transferable visual models from natural language supervision},
  author={Radford, Alec and Kim, Jong Wook and Hallacy, Chris and Ramesh, Aditya and Goh, Gabriel and Agarwal, Sandhini and Sastry, Girish and Askell, Amanda and Mishkin, Pamela and Clark, Jack and others},
  booktitle={International conference on machine learning},
  pages={8748--8763},
  year={2021},
  organization={PMLR}
}

@inproceedings{ntxent,
  title={A simple framework for contrastive learning of visual representations},
  author={Chen, Ting and Kornblith, Simon and Norouzi, Mohammad and Hinton, Geoffrey},
  booktitle={International conference on machine learning},
  pages={1597--1607},
  year={2020},
  organization={PMLR}
}

@inproceedings{margin1,
  title={Deep metric learning via lifted structured feature embedding},
  author={Oh Song, Hyun and Xiang, Yu and Jegelka, Stefanie and Savarese, Silvio},
  booktitle={Proceedings of the IEEE conference on computer vision and pattern recognition},
  pages={4004--4012},
  year={2016}
}

@article{margin2,
  title={Distance metric learning for large margin nearest neighbor classification.},
  author={Weinberger, Kilian Q and Saul, Lawrence K},
  journal={Journal of machine learning research},
  volume={10},
  number={2},
  year={2009}
}


%% file: anthology.bib
@inproceedings{nandy-etal-2021-question-answering,
    title = "Question Answering over Electronic Devices: A New Benchmark Dataset and a Multi-Task Learning based {QA} Framework",
    author = "Nandy, Abhilash  and
      Sharma, Soumya  and
      Maddhashiya, Shubham  and
      Sachdeva, Kapil  and
      Goyal, Pawan  and
      Ganguly, NIloy",
    booktitle = "Findings of the Association for Computational Linguistics: EMNLP 2021",
    month = nov,
    year = "2021",
    address = "Punta Cana, Dominican Republic",
    publisher = "Association for Computational Linguistics",
    url = "https://aclanthology.org/2021.findings-emnlp.392",
    doi = "10.18653/v1/2021.findings-emnlp.392",
    pages = "4600--4609",
}

@inproceedings{bien-etal-2020-recipenlg,
    title = "{R}ecipe{NLG}: A Cooking Recipes Dataset for Semi-Structured Text Generation",
    author = "Bie{\'n}, Micha{\l}  and
      Gilski, Micha{\l}  and
      Maciejewska, Martyna  and
      Taisner, Wojciech  and
      Wisniewski, Dawid  and
      Lawrynowicz, Agnieszka",
    booktitle = "Proceedings of the 13th International Conference on Natural Language Generation",
    month = dec,
    year = "2020",
    address = "Dublin, Ireland",
    publisher = "Association for Computational Linguistics",
    url = "https://aclanthology.org/2020.inlg-1.4",
    pages = "22--28",
}

@inproceedings{lin-etal-2020-recipe,
    title = "A Recipe for Creating Multimodal Aligned Datasets for Sequential Tasks",
    author = "Lin, Angela  and
      Rao, Sudha  and
      Celikyilmaz, Asli  and
      Nouri, Elnaz  and
      Brockett, Chris  and
      Dey, Debadeepta  and
      Dolan, Bill",
    booktitle = "Proceedings of the 58th Annual Meeting of the Association for Computational Linguistics",
    month = jul,
    year = "2020",
    address = "Online",
    publisher = "Association for Computational Linguistics",
    url = "https://aclanthology.org/2020.acl-main.440",
    doi = "10.18653/v1/2020.acl-main.440",
    pages = "4871--4884",
}

@inproceedings{lin-2004-rouge,
    title = "{ROUGE}: A Package for Automatic Evaluation of Summaries",
    author = "Lin, Chin-Yew",
    booktitle = "Text Summarization Branches Out",
    month = jul,
    year = "2004",
    address = "Barcelona, Spain",
    publisher = "Association for Computational Linguistics",
    url = "https://aclanthology.org/W04-1013",
    pages = "74--81",
}
